\documentclass[10pt,twocolumn,letterpaper]{article}

\usepackage[pagenumbers]{cvpr} 

\renewcommand{\paragraph}[1]{\vspace{.5em}\noindent\textbf{#1.}}

\usepackage{tableof}
\definecolor{cvprblue}{rgb}{0.21,0.49,0.74}
\usepackage[pagebackref,breaklinks,colorlinks,allcolors=cvprblue]{hyperref}

\usepackage{booktabs}
\usepackage{multirow}
\usepackage{graphicx}
\usepackage[table,xcdraw]{xcolor}
\usepackage{pifont}

\usepackage{amsmath}
\usepackage{amsfonts}
\usepackage{amssymb}
\usepackage{stix}
\usepackage{soul}
\newcommand{\ourapproach}{TACO}

\newcommand{\startpara}[1]{\noindent\textbf{\ul{#1}}}

\usepackage{makecell}
\usepackage{longtable}

\usepackage{makecell}

\usepackage{minted}
\usepackage{listings}
\definecolor{mintedbg}{rgb}{0.95,0.95,0.95}

\def\confName{CVPR}
\def\confYear{2027}

\title{A transductive framework for boosting zero-shot out-of-distribution detection}

\author{Matheus V. Todescato$^{1}$\qquad Galadrielle Humblot-Renaux$^{2,3}$\\Thomas B. Moeslund$^{2,3}$\qquad Joel L. Carbonera$^{1}$\\%
$^1$Federal University of Rio Grande do Sul, BR\quad $^2$Aalborg University, DK\quad $^3$Pioneer Centre for AI, DK\\%
{\tt\small mvtodescato@inf.ufrgs.br}\qquad {\tt\small \{gegeh,tbm\}@create.aau.dk} \qquad {\tt\small jlcarbonera@inf.ufrgs.br}}

\begin{document}

\maketitle

\begin{abstract}
Zero-shot image classification approaches based on vision-language models (VLMs) typically follow the inductive inference paradigm, treating test samples independently. To compensate for the lack of labeled data, a growing body of work instead leverages information from the entire unlabeled test set to improve predictive performance - this is known as \textbf{transduction}. However, existing zero-shot transductive approaches such as GTA-CLIP, ADAPT, and ZLaP were developed under the closed-set assumption that all test samples belong to a known class. This work is the \textbf{first} to consider the more challenging yet more realistic scenario in which zero-shot transductive inference is performed in an \textit{open-set} setting, with out-of-distribution (OOD) samples contaminating the test set. We investigate the open-set robustness of transductive classifiers, revealing large performance differences. Since no existing approach provides an explicit OOD detection mechanism, we propose \textbf{\ourapproach} (\textbf{T}ransductive \textbf{A}nchor-based \textbf{C}LIP for \textbf{O}OD detection), a versatile framework that can be integrated with existing transductive classifiers. TACO consistently boosts OOD detection performance by a large margin, especially when committing to a specific detection threshold. We validate TACO across a wide range of benchmarks, showing the strong potential of transductive OOD detection. Code is available at \href{https://github.com/mvtodescato/TACO}{github.com/mvtodescato/TACO}.
\end{abstract}

\section{Introduction}

\begin{figure}[t]
    \centering

    \includegraphics[width=\linewidth]{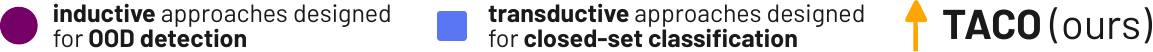}
    
    \vspace{0.5em}

    \includegraphics[width=0.49\linewidth]{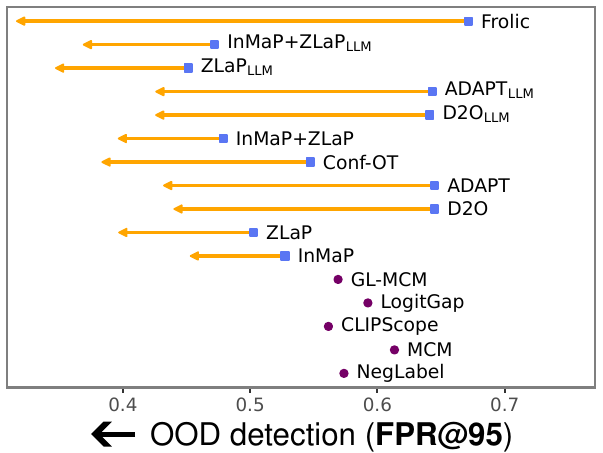}
    \includegraphics[width=0.49\linewidth]{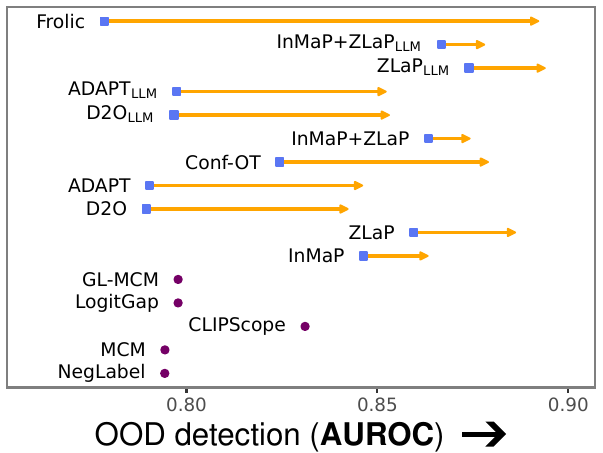}

    \vspace{0.7em}
    \includegraphics[width=\linewidth]{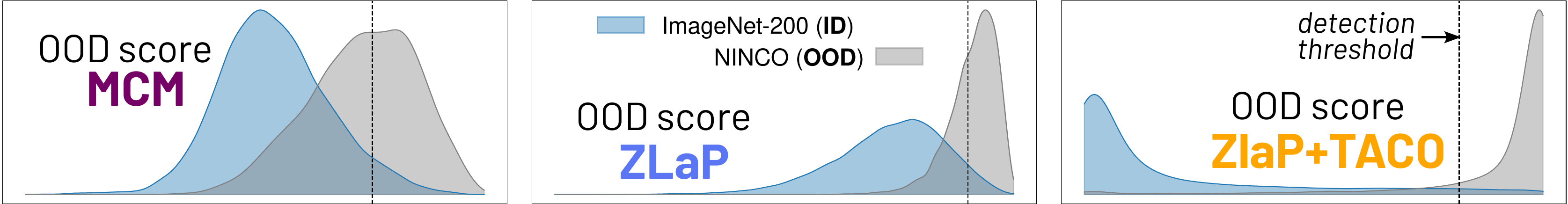}
    
    \caption{Across 15 ID/OOD dataset pairs, TACO boosts the \textbf{OOD detection} capabilities of transductive classifiers and largely surpasses inductive baselines. As an example, we show how TACO significantly improves the separability between ID and OOD samples on a challenging near-OOD pair from OpenOOD~\cite{openood_1.5_2023}, reaching an FPR@95 of $\approx$12\%.
    Results based on zero-shot CLIP B/16.
    }
    \label{fig:placeholder}
\end{figure}

By aligning visual and textual representations, vision-language models (VLMs) like CLIP \cite{clip-2021} achieve strong performance in zero-shot image classification using only class descriptions, without requiring task-specific training~\cite{vlms-vision-survey_2024}.
Many training-free strategies have been proposed to improve upon the standard zero-shot image classification pipeline~\cite{novack2023chils,saha2024improved,cupl_2023}. However, these studies predominantly align with the standard \textit{inductive} paradigm, where each test image is processed independently of the others. In many practical applications, it is common for a large pool of unlabeled test samples to be available at once~\cite{sun2016return,extending-wilds_2022,benthicnet-2025}. The unlabeled test set as a whole contains valuable information about the target domain.

In this work, we specifically build on a growing body of research that leverages the full unlabeled test set during CLIP-based inference to counteract the lack of labeled data~\cite{zlap_2024,inmap_2023,transclip_2024,gta-clip_2025,em-dirichlet_2024,confot_2026,frolic_2024}, following the \textit{transductive inference} paradigm. Unlike induction, transduction involves joint, offline inference over all test samples. 
By exploiting the structure and statistics of the test distribution, \textbf{transductive methods have consistently outperformed their inductive counterparts in label-scarce settings}~\cite{belhasin2022transboost,transclip_2024,rs-transclip_2025}. 

Despite recent advances, \textbf{all zero-shot transductive approaches assume a closed-set setting}, where every test image belongs to one of the predefined classes. Yet, the closed-set assumption rarely holds in practice, as the test set may contain images from \textit{unknown} classes due to imperfect data collection pipelines~\cite{ning2022active,mao2024inconsistency} and open-world deployment scenarios~\cite{azeem2026prompt,xi2025ow}. For example, a collection of images from a camera trap in the wild may not only contain species of interest, but also new, irrelevant, or no species at all~\cite{openset-deep-networks_2016,snapshot-serengeti_2015,open-insect_2025}. Open-set scenarios require accurate classification of pre-defined classes, but also effective mechanisms for identifying out-of-distribution (OOD) examples~\cite{toward-openset-rec_2013,survey-osr-2021,barcinablanco2024managingunknownsurveyopen,yang2024generalized}. To this date, the effect of OOD samples on zero-shot transduction has not been investigated, and no zero-shot transductive method has been explicitly designed to model or detect the presence of OOD samples in the test set.

Conversely, while many strategies have been developed to equip zero-shot CLIP with OOD detection capabilities~\cite{recent-advances-clip-ood_2025}, these operate in the default inductive setting and have been shown to underperform in challenging domains, as they are inherently limited by CLIP's off-the-shelf classification performance~\cite{cooked_2025}. \textbf{We argue that transductive learning, by leveraging the test set as a whole, is an unexplored yet promising direction for improving zero-shot OOD detection without the need for labeled data.} We first investigate whether current transductive zero-shot classifiers are robust when the closed-set assumption is violated, and whether they have potential as OOD detectors. We then propose a novel approach that leverages the output of transductive classifiers to model the global structure of the test data, thereby boosting OOD detection performance. Our main contributions are as follows:
\begin{itemize}
    \item We present the first benchmark of transductive zero-shot classifiers in open-set conditions, providing novel insights into the strengths and weaknesses of different strategies. We show that the presence of OOD samples significantly widens the performance gap between methods, with some of them being surprisingly robust.
    \item Building on these insights, we present \textbf{TACO} (\textbf{T}ransductive
\textbf{A}nchor-based \textbf{C}LIP for \textbf{O}OD detection), which for the \textbf{first time} explicitly enables transductive zero-shot OOD detection. \ourapproach\ is training-free and can be integrated with existing transductive classifiers.
    \item We extensively evaluate \ourapproach\ on challenging near- and far- OOD detection benchmarks, demonstrating consistent improvements over state-of-the-art transductive classifiers, as summarized in Fig.~\ref{fig:placeholder}.
\end{itemize}

\section{Related Work}
\label{sec:rel_works}

\startpara{Zero-shot OOD detection with VLMs.} Given the popularity of VLMs for zero-shot classification~\cite{xu2026survey} and the importance of flagging unknown images in practical deployment, many methods have been proposed for zero-shot OOD detection - largely based on CLIP. See~\cite{generalized-ood-clip_2025,recent-advances-clip-ood_2025,task-oritented-ood-survey_2025,yang2024generalized} for an overview. Some approaches rely exclusively on CLIP and ID class names~\cite{mcm_clip_2022,gl_mcm_2025} and others use external concepts or models~\cite{zeroshot-ood-clip-2022,clipscope_2025,neglabel-2024}. While these methods achieve strong OOD detection performance in ImageNet-like domains, they operate in an inductive setting and process each test sample independently, ignoring potentially useful information contained in the test data distribution. They are also constrained by the inherent limitations of zero-shot CLIP, and adapting them to new ID domains often comes with a performance drop, both in OOD detection and classification accuracy~\cite{cooked_2025}. Our work is the first to investigate the potential of VLM-based transductive OOD detection.

\startpara{Transduction for zero-shot learning.} In the transductive paradigm, inference is performed jointly and offline on a large pool of samples~\cite{learning-by-transduction_1998,Vapnik2006,Joachims1999TransductiveIF}. Unlike induction, transductive inference does not aim to learn a test-independent decision rule for future, unseen samples; the prediction for a given test sample depends on which other samples are available during inference. Transduction is an effective way to compensate for a lack of available labeled data by conditioning predictions on the specific characteristics of the test set. In the context of image classification, transduction first gained popularity in the few-shot learning literature, with many works leveraging a few labeled samples along with statistics of the unlabeled test set to outperform inductive methods~\cite{realistic-eval-transductive-fewshot_2021,liu2019fewTPN,transductive-fsl-labelprop_2023}.
More recently, several works have extended transduction to zero-shot learning, leading to significant improvements over standard VLM classification.

One research trend relies on \textit{distribution modeling}, refining pseudo-labels by estimating class distributions over the test data. For example, the Expectation Maximization (EM) framework of~\cite{em-dirichlet_2024} models the data in class probability space with Dirichlet distributions, while TransCLIP~\cite{transclip_2024}, ADAPT~\cite{adapt-transductive-clip_2025}, and StatA~\cite{stata_2025} adapt CLIP by fitting a multivariate Gaussian model to the test features. Frolic~\cite{frolic_2024} and GTA-CLIP~\cite{gta-clip_2025} follow a similar transductive strategy but improve class representations by leveraging LLM-generated descriptions, while D2O~\cite{d2o_2026} (built as a plug-in for ADAPT) focuses on logit debiasing via style-aware routing before fitting the Gaussian model. Conversely, other works focus on \textit{refining class assignments} rather than explicitly modeling each class's distribution. InMaP~\cite{inmap_2023} uses pseudo-labels (calibrated with a specific temperature and threshold) to update class representations, claiming that the optimal proxy lies in the vision space. ZLaP~\cite{zlap_2024} encodes the global structure of unlabeled data via label propagation into geodesic distances in a locally Euclidean space, aiming to improve consistency across similar images. Conf-OT~\cite{confot_2026} reframes the assignments as an optimal transport problem and improves calibration in the query-text-driven similarity matrix.

Despite their impressive performance gains on fine-grained classification benchmarks, none of these works consider the possibility that \textit{some test samples may not belong to any known classes} in their design or their evaluation. We therefore probe their limits in the open-set setting and propose a new, complementary mechanism for OOD detection.

\startpara{Open-set transduction.} The challenge of transductive classification in open-set scenarios has received very little attention. To the best of our knowledge, EOL~\citep{eol-osr_2024} and OSLO~\citep{oslo-osr-transductive_2023} are currently the only two approaches in this direction, explicitly modeling the presence of outliers. However, unlike our work, they operate in the \textit{few-shot} setting (with access to a small number of labeled test examples), use \textit{vision-only} encoders, and limit their evaluation to a \textit{small number} of ID and OOD classes. In contrast, we leverage VLMs to construct a \textit{zero-shot} transductive method for OOD detection and evaluate it on challenging, \textit{large-scale} benchmarks.

\section{How do zero-shot transductive approaches perform in an open-set set-up?}\label{sec:robustness-benchmark}

\begin{figure}[t]
    \centering
    \includegraphics[width=0.93\linewidth,trim={0 1.25cm 0 0},clip]{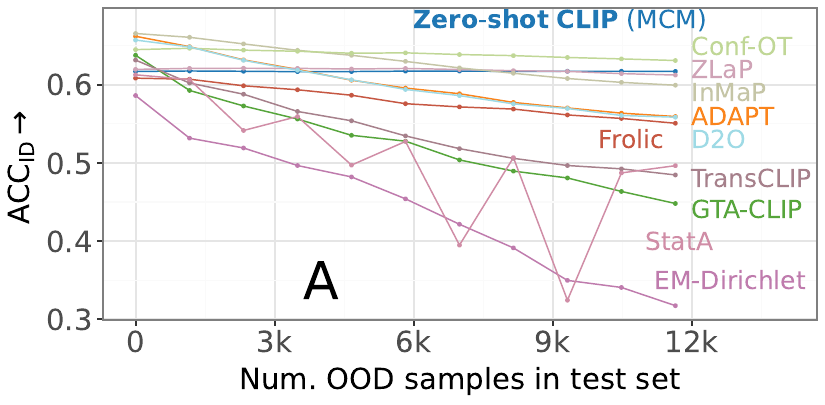}
    \includegraphics[width=0.93\linewidth,trim={0 0 0 0.1cm},clip]{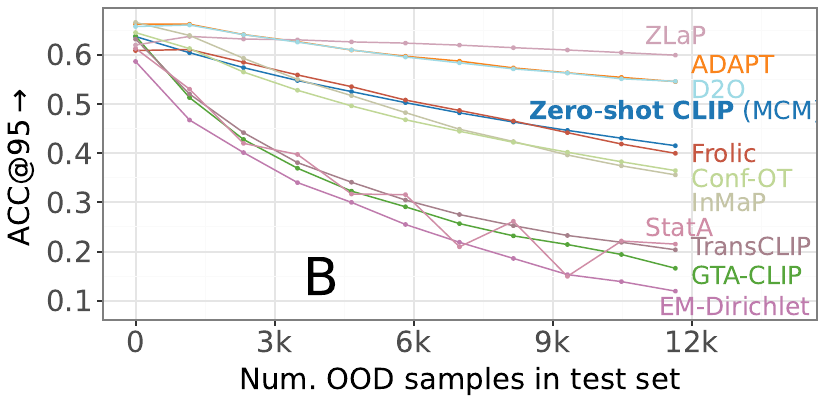}
    \caption{Classification accuracy of state-of-the-art zero-shot transduction methods on ImageNet P1 when the test set is increasingly contaminated by OOD samples, computed either on \textbf{images which are truly ID (A)}, or on \textbf{images which are detected as ID} by the OOD detection threshold \textbf{(B)}.}
    \label{fig:ratiotest_plot}
\end{figure}

A natural question is whether transductive methods specifically designed for open-set scenarios are actually necessary. To answer this question, we loosen the standard closed-set assumption and analyze how OOD samples in the test set affect the performance of state-of-the-art zero-shot transductive methods, and whether they can be detected. \textbf{This has not been investigated in prior work.} We adopt the evaluation protocol P1 proposed by~\cite{open-set-protocols_2023}, designed to reflect realistic, fine-grained open-set scenarios. The protocol treats all 116 dog classes from ImageNet-1K as ID (5800 images) and 233 other classes as OOD. The OOD images include 166 non-animal classes (distant from the ID distribution) and 67 four-legged animals (closer to the ID distribution).
To evaluate the robustness of the methods under increasing open-set contamination, we vary the ID/OOD ratio by randomly subsampling the OOD set in fractions of 10\%, ranging from 0\% (closed-set setting, no OOD images) to 100\% (all 11650 OOD images included), with 3 seeds per fraction. To the best of our knowledge, we include \textbf{all} zero-shot transductive approaches from the literature (described above) in our comparison. We assess not only their ability to classify ID images correctly, but also their potential as OOD detectors. We simply take the transductive classifier confidence as an OOD score (MaxLogit~\cite{hendrycks2019scaling} or MSP~\cite{msp-2017}, depending on what the classifier returns), and compare this to MCM~\cite{mcm_clip_2022}, a seminal work in zero-shot OOD detection, which simply takes the temperature-scaled logits of zero-shot CLIP as the OOD score. Fig.~\ref{fig:ratiotest_plot} summarizes performance across seeds.

\startpara{Evaluation metrics.} Fig.~\ref{fig:ratiotest_plot}A reports the standard test set classification accuracy computed only on ID samples (ACC\textsubscript{ID}). However, in open-set scenarios, ACC\textsubscript{ID} provides an optimistic estimate of performance because it ignores the OOD rejection mechanism. In practice, the OOD score determines whether a sample is considered ID or OOD, and the class prediction is only used if the sample is considered ID. To evaluate this realistic setting, we select the OOD decision threshold that yields 95\% true positive rate (TPR) on ID samples, following the standard FPR@95 evaluation protocol in OOD detection~\cite{recent-advances-clip-ood_2025}.
We then measure ACC@95, the classification accuracy for samples \textit{predicted} as ID at this threshold. 
Unlike ACC\textsubscript{ID}, ACC@95 penalizes both incorrectly classified ID samples and incorrectly accepted OOD samples, making it a more appropriate metric for practical open-set conditions.
Fig.~\ref{fig:ratiotest_plot}B reports the resulting ACC@95 values, with only three methods outperforming the inductive baseline MCM on this test set.

\startpara{What works?} All transductive approaches degrade progressively as the proportion of OOD samples increases, but at widely different rates. The open-set setting reveals significant discrepancies between the approaches, and we observe that stronger closed-set performance is not necessarily indicative of open-set robustness. TransCLIP, GTA-CLIP, StatA, and EM-Dirichlet are particularly sensitive to violations of the closed-set assumption and are ill-suited as OOD detectors, with a sharp degradation in both ACC\textsubscript{ID} and ACC@95 as the proportion of OOD samples increases.  All 4 methods rely on density estimation to model the class-conditional distribution and lack any OOD detection mechanism. InMaP, Frolic, and Conf-OT exhibit similar behavior but with much weaker degradation.
ADAPT and D2O's performance suggest that density estimation can be more robust when there is an explicit mechanism for filtering out low-confidence samples. ZLaP stands out as the most robust approach, showing the potential of label propagation in open-set settings. Beyond this specific dataset, we find that many transductive methods remain competitive as classifiers in an open-set setting, especially when the OOD:ID contamination ratio is < 1:1, but are not necessarily more effective than MCM as OOD detectors (as shown in Table~\ref{tab:results_aggregate}). 
Considering that no existing zero-shot transductive classifier was designed to detect OOD samples in the test set, we develop a complementary mechanism that leverages existing transductive classifiers to improve OOD detection and can be integrated as a plug-in component.

\begin{figure*}[t]
    \centering
    \includegraphics[width=\linewidth]{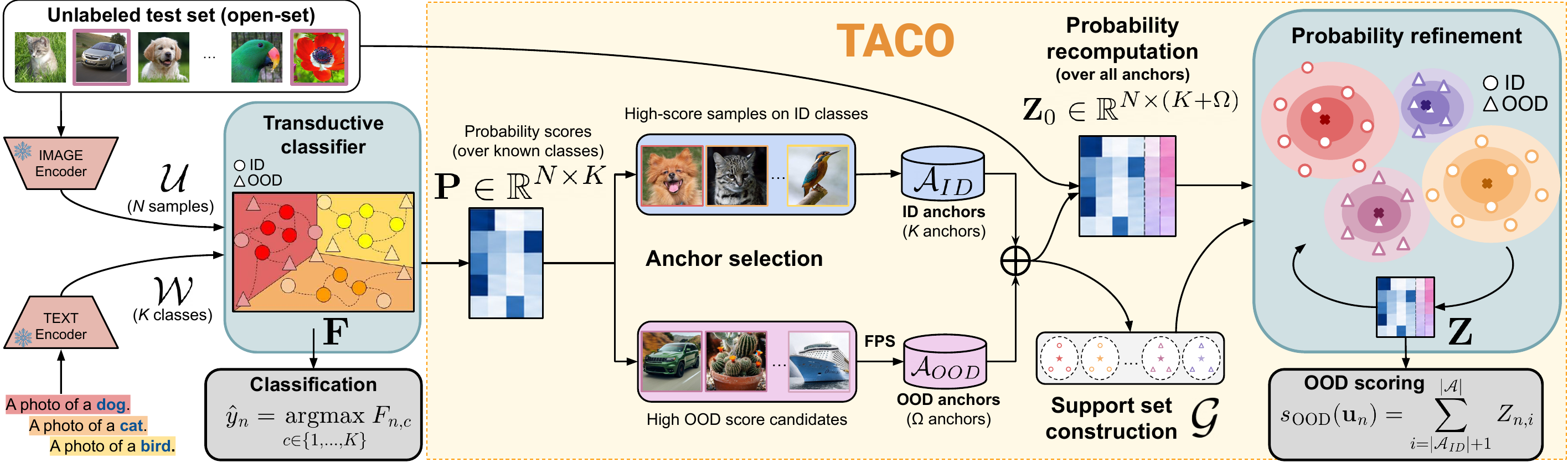}
    \caption{Overview of \ourapproach. Given the unlabeled test set and ID class prototypes, a base transductive classifier produces the refined assignment matrix $\mathbf{F}$, which we then transform into a probability matrix $\mathbf{P}$. These probabilities are used to select representative ID anchors and OOD anchors from a set of candidate samples. We then construct a pseudo-support set $\mathcal{G}$ and use the selected anchors to initialize a new probability matrix $\mathbf{Z}_0$. Finally, a Gaussian mixture optimization jointly refines the probabilities for both ID and OOD, producing the final probability matrix, from which the OOD score of each test sample is computed by aggregating the OOD anchor probabilities.}
    \label{fig:diagram}
\end{figure*}

\section{Proposed Approach}
\label{sec:approach}

In this section, we present \ourapproach, our approach for enhancing zero-shot OOD detection of transductive classifiers in open-set scenarios, illustrated in Fig.~\ref{fig:diagram}. \ourapproach\ takes advantage of the refined logits from transductive classifiers and introduces a mechanism that explicitly models both the ID and OOD regions jointly, rather than treating OOD detection as a byproduct of ID classification confidence. To the best of our knowledge, TACO is the first zero-shot transductive approach to model and directly detect the OOD space. Based on a novel anchor selection mechanism, we identify representative ID and OOD candidates, enabling a clearer separation between ID and OOD samples and yielding a more reliable OOD score (Fig.~\ref{fig:placeholder}).
Additional details regarding the approach can be found in Appendix~\ref{suppsec:approach}. 

\subsection{Preliminaries} Following the zero-shot transduction literature~\cite{zlap_2024,transclip_2024}, we assume access only to the names of the $K$ known classes and an unlabeled test set of $N$ images. However, unlike these works, we consider that the test set contains both in-distribution (ID) and out-of-distribution (OOD) samples.
Let $\mathcal{C}=\{c_1,\ldots,c_K\}$ denote the set of known (ID) classes. We denote the $\ell_2$-normalized CLIP image embeddings as \(\mathcal{U}=\{\mathbf{u}_1,\ldots,\mathbf{u}_N\}\) and the $\ell_2$-normalized CLIP text embeddings as \(
\mathcal{W}=\{\mathbf{w}_1,\ldots,\mathbf{w}_K\}
\) which we call \textit{class prototypes}. Following standard practice, class prototypes are either obtained by encoding a basic prompt template ``a photo of a $ c_i$.''~\cite{clip-2021} for each class or by encoding LLM-generated descriptions for each class and averaging them~\cite{cupl_2023,saha2024improved}.

Given class prototypes and image embeddings of the unlabeled test set, we first apply a zero-shot transductive classifier (e.g., ZLaP or Frolic). We do not make any assumptions about the specific method - we show that TACO is effective across the board. The output of the transductive classifier is an assignment matrix
\(
\mathbf{F}\in\mathbb{R}^{N\times K}
\)
whose $n$-th row contains the refined assignment scores of image $\mathbf{u}_n$ over the $K$ known classes. When the scores in $\mathbf{F}$ are not normalized probabilities, we apply a row-wise softmax, obtaining the probability matrix \(
\mathbf{P}\in\mathbb{R}^{N\times K}
\). We use these transductive class probabilities as the starting point for \ourapproach.

\subsection{\ourapproach\ for transductive OOD detection}

The key idea behind our approach is to extend transductive density estimation from the conventional closed-set setting to the open-set scenario. While existing methods model only the distributions of the known (ID) classes~\cite{em-dirichlet_2024,transclip_2024,gta-clip_2025}, we additionally model representative regions of the OOD space, allowing unknown samples to form their own groups rather than being forced into known classes. To this end, we first select representative ID and OOD samples, referred to as \emph{anchors}, using the refined probabilities in $\mathbf{P}$.

\startpara{Anchor selection.} To select the ID anchors, we consider each known class $c_i\in\mathcal{C}$ independently. The unlabeled samples are ranked according to their probability scores in the $i$-th column of $\mathbf{P}$, and the highest-scoring sample is selected as the representative anchor for class $c_i$. Selected image embeddings form the set of ID anchors,
\(
\mathcal{A}_{ID}=\{\mathbf{a}^{id}_1,\ldots,\mathbf{a}^{id}_K\}
\)

To initialize the OOD region, we first rank the test samples according to the negative maximum confidence,
\[
S_n=-\max_c P_{n,c}
\]
which serves as an initial OOD score. The top-$M$ highest-scoring samples are retained as OOD candidates forming a subset \(\mathcal{O}=\{o_1,\ldots,o_M\}\). In practice, we set $M$ based on a ratio $\lambda \in (0,1) $ of the number of test samples $N$: $M=\lambda \cdot N$.

To encourage diversity among the OOD anchors, we apply Farthest Point Sampling (FPS) to $\mathcal{O}$ to select $\Omega\in [2,M)$ samples. By using FPS, each selected sample maximizes its minimum Euclidean distance to all other anchors in $\mathbf{P}$ space, ensuring the chosen anchors cover diverse OOD spaces. The resulting set is denoted by
\(
\mathcal{A}_{OOD}=
\{\mathbf{a}^{ood}_1,\ldots,\mathbf{a}^{ood}_\Omega\}
\)
Finally, we define the complete anchor set as
\[
\mathcal{A}=
\mathcal{A}_{ID}\cup\mathcal{A}_{OOD}
\]

\startpara{Support set construction and probability recomputation.} After selecting the anchors, we construct a support set for each anchor to guide the subsequent refinement stage. For the ID set, the support set is formed by selecting the top-$k$ samples with the highest assignment scores in $\mathbf{P}$ for the corresponding class, following the same ranking procedure used during ID anchor selection. For the OOD set, each support group consists of the anchor itself and its $k-1$ nearest samples, measured by the Euclidean distance in the $\mathbf{P}$ space. Formally, the support set is denoted by
\(
\mathcal{G}
\)
where each $\mathcal{G}_i$ contains $k$ samples that serve as pseudo-labeled support samples during the subsequent refinement stage.

Since the selected anchors provide an initial representation of both the ID and OOD regions, we recompute the assignment probabilities by measuring the cosine similarity between the CLIP image embeddings of every sample in $\mathcal{U}$ and every anchor in $\mathcal{A}$, followed by a softmax normalization. This produces the updated probability matrix
\[
\mathbf{Z}_0\in
\mathbb{R}^{N\times (K+\Omega)}
\]
which contains the probability that each sample belongs to each of the ID classes and OOD pseudo-classes.

\startpara{Probability refinement.} To refine sample-wise assignments and improve ID/OOD separability, we adapt the Gaussian Mixture Model (GMM)-based clustering proposed in TransCLIP~\cite{transclip_2024}, originally designed for closed-set classification. Our contribution lies in three key modifications. First, we omit the graph Laplacian regularization, since the transductive logits already capture the structure of the test data. Second, while TransCLIP assumes a closed, fixed label space, we model an open-set scenario, treating ID and OOD anchors as pseudo-classes and their support sets as soft few-shot samples. Thirdly, we use the anchor-based $\mathbf{Z}_0$ to guide and constrain the optimization of $\mathbf{Z}$, rather than the original closed-set and misaligned CLIP probabilities. The optimization objective becomes
\begin{equation}
\min_{\Theta,\mathbf{Z}}
-
\sum_{n=1}^{N}
\sum_{i=1}^{|\mathcal{A}|}
Z_{n,i}
\log
\mathcal{N}
(
\mathbf{u}_n
|
\boldsymbol{\mu}_i,
\boldsymbol{\Sigma}_i
)
+
D_{KL}
(
\mathbf{Z}
\|
\mathbf{Z}_0
)
\label{eq:objective}
\end{equation}
where
$\Theta=\{\boldsymbol{\mu}_i,\boldsymbol{\Sigma}_i\}_{i=1}^{|\mathcal{A}|}$
denotes the Gaussian parameters. Following EM optimization, $\mathbf{Z}$ is updated in the E-step as
\begin{equation}
Z_{n,i}
=
\frac{
Z^{0}_{n,i}
\exp\!\left(\ell_{n,i}/\tau\right)
}{
\sum_{j=1}^{|\mathcal{A}|}
Z^{0}_{n,j}
\exp\!\left(\ell_{n,j}/\tau\right)
}
\label{eq:z_update}
\end{equation}
where
$\ell_{ni}=\log\mathcal{N}(\mathbf{u}_n|\boldsymbol{\mu}_i,\boldsymbol{\Sigma}_i)$
is the Gaussian log-likelihood and $\tau$ is the temperature parameter. Gaussian parameters are then updated during the M-step, where each support group $\mathcal{G}_i$ is treated as a pseudo-labeled support set associated with anchor $i$ with weight $\gamma$ in the update. The E-step in Eq.~(\ref{eq:z_update}) and the M-step alternate for $T_{\mathrm{EM}}$ iterations. Appendix~\ref{suppsec:approach} includes the full formulation.

\startpara{OOD scoring.}
After the refinement stage, the assignment matrix $\mathbf{Z}$ contains the confidence of every sample with respect to all ID and OOD anchors. Since the first $|\mathcal{A}_{ID}|$ columns correspond to the ID anchors and the remaining columns correspond to the $\Omega$ OOD anchors, we define the OOD score of sample $\mathbf{u}_n$ as
\begin{equation}
s_{\mathrm{OOD}}(\mathbf{u}_n)
=
\sum_{i=|\mathcal{A}_{ID}|+1}^{|\mathcal{A}|}
Z_{n,i}
\label{eq:ood_score}
\end{equation}
A larger $s_{\mathrm{OOD}}$ indicates that the sample is more likely to be OOD than to belong to a known class. For evaluation, we use $-s_{\mathrm{OOD}}$ as the score, treating the OOD set as negative.

\section{Experimental set-up}\label{sec:experiments}

Here we succinctly describe the baseline methods, datasets, metrics, and hyperparameters used for evaluation. Appendix~\ref{suppsec:xpsetup} provides the full implementation details.

\subsection{State-of-the-art baselines}

Since there is no existing approach exploring zero-shot transductive OOD detection, we compare \ourapproach\ against zero-shot VLM-based baselines from two related fields: zero-shot OOD detection (which focuses on designing better OOD scoring mechanisms for CLIP, but in an inductive paradigm, and \textbf{without changing CLIP's class predictions}), and zero-shot transductive classification (which adapts CLIP logits to the \textbf{whole test set} to improve closed-set accuracy and \textbf{is not designed for OOD detection}).

\startpara{Zero-shot OOD detection.} We compare to five representative approaches, with a mix of well-established and recent methods. All are \textit{inductive} (each test sample scored independently) and differ in how they compute an OOD score and in whether/how they rely on external knowledge. MCM~\cite{mcm_clip_2022} (introduced above) and LogitGap~\cite{logitgap-2025} only require CLIP's classification logits as input. GL-MCM~\cite{gl_mcm_2025} incorporates local features. CLIPScope~\cite{clipscope_2025} and NegLabel~\cite{neglabel-2024}  are more challenging baselines, as they both rely on negative/OOD concepts mined from word banks.

\startpara{Zero-shot transductive classification.} As introduced in Sec.~\ref{sec:robustness-benchmark}, we include \textbf{all} approaches designed to operate offline on an entire test set like TACO:  EM-Dirichlet, InMaP, TransCLIP, ZlaP, Frolic, GTA-CLIP, StatA, D2O, Conf-OT, ADAPT. These were designed for classification, but we take the classifier confidence (MaxLogit or MSP) as OOD score.

\begin{table}[b]
\centering
\resizebox{\linewidth}{!}{%
\begin{tabular}{l|l|l|}
\cline{2-3}
\multicolumn{1}{c|}{} & \multicolumn{1}{c|}{\textbf{ID datasets}} & \multicolumn{1}{c|}{\textbf{OOD datasets}} \\ \hline
\multicolumn{1}{|c|}{\multirow{5}{*}{OpenOOD}} & \multirow{3}{*}{ImageNet-1K \footnotesize{\textcolor{gray}{(1000 classes, 45000 imgs)}}} & [near] NINCO \footnotesize{\textcolor{gray}{(64 classes, 5879 imgs)}} \\
\multicolumn{1}{|l|}{} &  & [near] SSB-Hard \footnotesize{\textcolor{gray}{(980 classes, 49000 imgs)}} \\ 
\multicolumn{1}{|l|}{} &  & [far] OpenImage-O \footnotesize{\textcolor{gray}{(3951 classes, 15869 imgs)}} \\ \cline{2-2}
\multicolumn{1}{|l|}{} & \multirow{2}{*}{ImageNet-200 \footnotesize{\textcolor{gray}{(200 classes, 9000 imgs)}}} & [far] iNaturalist \footnotesize{\textcolor{gray}{(110 classes, 10000 imgs)}} \\
\multicolumn{1}{|l|}{} &  & [far] Textures \footnotesize{\textcolor{gray}{(43 classes, 5160 imgs)}} \\ \hline \hline
\multicolumn{1}{|l|}{\multirow{3}{*}{\begin{tabular}[c]{@{}l@{}}Semantic\\Shift\end{tabular}}} & FGVC-Aircraft\textsubscript{ID} \footnotesize{\textcolor{gray}{(50 classes, 1668 imgs)}} & FGVC-Aircraft\textsubscript{OOD}  \footnotesize{\textcolor{gray}{(50 classes, 1665 imgs)}} \\ \cline{2-3} 
\multicolumn{1}{|l|}{} & CUB\textsubscript{ID} \footnotesize{\textcolor{gray}{(100 classes, 2884 imgs)}} & CUB\textsubscript{OOD}  \footnotesize{\textcolor{gray}{(100 classes, 2910 imgs)}} \\ \cline{2-3} 
\multicolumn{1}{|l|}{} & Stanford Cars\textsubscript{ID} \footnotesize{\textcolor{gray}{(98 classes, 3948 imgs)}} & Stanford Cars\textsubscript{OOD}  \footnotesize{\textcolor{gray}{(98 classes, 4093 imgs)}} \\ \hline \hline
\multicolumn{1}{|l|}{\multirow{2}{*}{OODDB}} & PatternNet\textsubscript{ID} \footnotesize{\textcolor{gray}{(19 classes, 7600 imgs)}} & PatternNet\textsubscript{OOD}  \footnotesize{\textcolor{gray}{(19 classes, 7600 imgs)}} \\ \cline{2-3} 
\multicolumn{1}{|l|}{} & Textures\textsubscript{ID} \footnotesize{\textcolor{gray}{(23 classes, 960 imgs)}} & Textures\textsubscript{OOD} \footnotesize{\textcolor{gray}{(24 classes, 960 imgs)}} \\
\hline
\end{tabular}
}
\caption{We construct 15 test sets by combining each ID dataset with one of its corresponding OOD datasets (e.g. ImageNet200 + NINCO, CUB\textsubscript{ID} + CUB\textsubscript{OOD}).}
\label{tab:dataset-overview}
\end{table}

\begin{table*}[ht!]
\caption{Average open-set performance in each benchmark and across benchmarks. Top-3/worst-3 per section are in green/red.}
\label{tab:results_aggregate}
\resizebox{\textwidth}{!}{%
\begin{tabular}{lcccccccccccccccccccccccc}
\toprule
Benchmark & \multicolumn{4}{c}{\textbf{OpenOOD ImageNet-1K}} &  & \multicolumn{4}{c}{\textbf{OpenOOD ImageNet-200}} &  & \multicolumn{4}{c}{\textbf{OODDB}} &  & \multicolumn{4}{c}{\textbf{Semantic Shift}} &  & \multicolumn{4}{c}{\textbf{Average across benchmarks}} \\
Metric & \makecell{ACC\\ID} & \makecell{AUROC} & \makecell{FPR\\@95} & \makecell{ACC\\@95} &  & \makecell{ACC\\ID} & \makecell{AUROC} & \makecell{FPR\\@95} & \makecell{ACC\\@95} &  & \makecell{ACC\\ID} & \makecell{AUROC} & \makecell{FPR\\@95} & \makecell{ACC\\@95} &  & \makecell{ACC\\ID} & \makecell{AUROC} & \makecell{FPR\\@95} & \makecell{ACC\\@95} &  & \makecell{ACC\\ID} & \makecell{AUROC} & \makecell{FPR\\@95} & \makecell{ACC\\@95} \\
\midrule
\multicolumn{25}{l}{\textbf{Inductive Methods}} \\
MCM & 66.72 & 82.26 & 61.30 & 56.38 &  & 91.39 & 91.94 & 32.94 & 64.95 &  & 64.59 & 68.73 & 90.99 & 34.35 &  & 60.53 & 61.03 & 88.97 & 32.18 &  & 70.81 & 75.99 & 68.55 & 46.97 \\
NegLabel &  & 84.90 & 48.67 & 56.61 &  &  & 91.71 & 34.91 & 63.50 &  &  & \cellcolor[HTML]{DC373A}58.58 & \cellcolor[HTML]{DC373A}93.78 & \cellcolor[HTML]{F1AF8A}34.23 &  &  & 63.74 & 85.04 & 31.88 &  &  & 74.73 & 65.60 & 46.55 \\
LogitGap &  & 82.97 & 58.45 & 57.28 &  &  & 92.66 & 28.78 & 67.45 &  &  & \cellcolor[HTML]{E67362}68.22 & \cellcolor[HTML]{E67362}91.42 & \cellcolor[HTML]{E67362}34.14 &  &  & 60.70 & 89.93 & 32.27 &  &  & 76.14 & 67.15 & 47.79 \\
GL-MCM &  & 83.64 & 53.24 & 57.70 &  &  & 92.58 & 27.62 & 67.98 &  &  & 69.71 & 90.08 & \cellcolor[HTML]{DC373A}34.13 &  &  & 58.72 & 89.73 & \cellcolor[HTML]{F1AF8A}31.80 &  &  & 76.16 & 65.17 & 47.90 \\
CLIPScope &  & 85.61 & 55.06 & 57.64 &  &  & 93.51 & 30.47 & 65.17 &  &  & 70.32 & 84.46 & 35.23 &  &  & \cellcolor[HTML]{AFDD96}70.12 & 81.90 & 33.70 &  &  & 79.89 & 62.97 & 47.93 \\
\midrule
\multicolumn{25}{l}{\textbf{Transductive Methods}} \\
TransCLIP & 69.12 & \cellcolor[HTML]{E67362}66.57 & \cellcolor[HTML]{F1AF8A}86.82 & 55.71 &  & 90.42 & \cellcolor[HTML]{E67362}82.88 & \cellcolor[HTML]{E67362}65.24 & 50.58 &  & 71.22 & \cellcolor[HTML]{F1AF8A}68.68 & \cellcolor[HTML]{F1AF8A}91.06 & 37.50 &  & 63.53 & \cellcolor[HTML]{E67362}57.38 & \cellcolor[HTML]{E67362}92.35 & 33.18 &  & 73.57 & \cellcolor[HTML]{E67362}68.87 & \cellcolor[HTML]{E67362}83.87 & 44.24 \\
\rowcolor{gray!15}
\quad+ \textbf{TACO} &  & 77.69 & 65.30 & 58.20 &  &  & 90.02 & 29.46 & 66.12 &  &  & 76.75 & 85.81 & 38.90 &  &  & 60.83 & 86.74 & 34.07 &  &  & 76.32\thinspace\thinspace({\footnotesize \textbf{+7.45}}) & 66.83\thinspace\thinspace({\footnotesize \textbf{-17.04}}) & 49.32\thinspace\thinspace({\footnotesize \textbf{+5.08}}) \\
StatA & 52.69 & \cellcolor[HTML]{F1AF8A}66.62 & \cellcolor[HTML]{E67362}87.66 & \cellcolor[HTML]{F1AF8A}42.27 &  & 88.72 & \cellcolor[HTML]{F1AF8A}83.88 & \cellcolor[HTML]{F1AF8A}63.29 & \cellcolor[HTML]{F1AF8A}50.50 &  & 69.50 & 71.55 & 89.11 & 36.98 &  & 62.30 & \cellcolor[HTML]{F1AF8A}57.57 & \cellcolor[HTML]{F1AF8A}91.64 & 32.64 &  & 68.30 & \cellcolor[HTML]{F1AF8A}69.90 & \cellcolor[HTML]{F1AF8A}82.92 & \cellcolor[HTML]{F1AF8A}40.60 \\
\rowcolor{gray!15}
\quad+ \textbf{TACO} &  & 76.53 & 62.28 & 44.76 &  &  & 90.14 & 30.81 & 63.30 &  &  & 79.45 & \cellcolor[HTML]{37AA58}73.65 & 40.62 &  &  & 62.31 & 84.43 & 34.06 &  &  & 77.11\thinspace\thinspace({\footnotesize \textbf{+7.21}}) & 62.79\thinspace\thinspace({\footnotesize \textbf{-20.13}}) & 45.69\thinspace\thinspace({\footnotesize \textbf{+5.09}}) \\
EM-Dirichlet & 38.43 & \cellcolor[HTML]{DC373A}51.53 & \cellcolor[HTML]{DC373A}92.66 & \cellcolor[HTML]{DC373A}30.57 &  & 62.27 & \cellcolor[HTML]{DC373A}60.83 & \cellcolor[HTML]{DC373A}83.24 & \cellcolor[HTML]{DC373A}32.08 &  & 69.77 & 70.94 & 89.72 & 36.92 &  & 54.67 & \cellcolor[HTML]{DC373A}53.58 & \cellcolor[HTML]{DC373A}92.51 & \cellcolor[HTML]{DC373A}28.34 &  & 56.28 & \cellcolor[HTML]{DC373A}59.22 & \cellcolor[HTML]{DC373A}89.53 & \cellcolor[HTML]{DC373A}31.98 \\
\rowcolor{gray!15}
\quad+ \textbf{TACO} &  & 83.36 & 36.86 & \cellcolor[HTML]{E67362}35.25 &  &  & 84.87 & 44.31 & \cellcolor[HTML]{E67362}41.73 &  &  & 77.88 & \cellcolor[HTML]{73C477}74.14 & \cellcolor[HTML]{73C477}41.62 &  &  & 67.84 & 81.39 & \cellcolor[HTML]{E67362}30.70 &  &  & 78.49\thinspace\thinspace({\footnotesize \textbf{+19.27}}) & 59.17\thinspace\thinspace({\footnotesize \textbf{-30.36}}) & \cellcolor[HTML]{E67362}37.32\thinspace\thinspace({\footnotesize \textbf{+5.34}}) \\
D2O & 69.52 & 78.54 & 69.68 & 57.43 &  & 90.90 & 90.20 & 42.11 & 59.04 &  & 74.30 & 69.24 & 85.42 & 40.11 &  & 65.02 & 67.31 & 79.21 & 36.25 &  & 74.93 & 76.33 & 69.11 & 48.21 \\
\rowcolor{gray!15}
\quad+ \textbf{TACO} &  & 86.91 & 36.48 & 62.39 &  &  & 96.78 & 11.46 & \cellcolor[HTML]{AFDD96}76.22 &  &  & 76.93 & 86.66 & 40.60 &  &  & 63.19 & 84.02 & 35.73 &  &  & 80.95\thinspace\thinspace({\footnotesize \textbf{+4.62}}) & 54.65\thinspace\thinspace({\footnotesize \textbf{-14.46}}) & 53.74\thinspace\thinspace({\footnotesize \textbf{+5.53}}) \\
ADAPT & 69.90 & 79.03 & 69.85 & 57.82 &  & 90.98 & 90.26 & 41.75 & 59.47 &  & 73.98 & 69.36 & 85.45 & 39.97 &  & 64.76 & 66.78 & 79.54 & 35.98 &  & 74.90 & 76.36 & 69.15 & 48.31 \\
\rowcolor{gray!15}
\quad+ \textbf{TACO} &  & 87.29 & 35.10 & 62.92 &  &  & 96.91 & \cellcolor[HTML]{73C477}10.90 & \cellcolor[HTML]{73C477}76.58 &  &  & 78.23 & 86.82 & 40.37 &  &  & 63.38 & 83.08 & 35.88 &  &  & 81.45\thinspace\thinspace({\footnotesize \textbf{+5.09}}) & 53.97\thinspace\thinspace({\footnotesize \textbf{-15.18}}) & \cellcolor[HTML]{73C477}53.94\thinspace\thinspace({\footnotesize \textbf{+5.63}}) \\
InMaP & 70.06 & 88.68 & 47.28 & 61.87 &  & 90.92 & 93.93 & 25.94 & 68.39 &  & 71.83 & 77.83 & 85.16 & 39.28 &  & 64.19 & 66.97 & 84.95 & 35.16 &  & 74.25 & 81.85 & 60.83 & 51.18 \\
\rowcolor{gray!15}
\quad+ \textbf{TACO} &  & 89.16 & 40.68 & 62.28 &  &  & 96.42 & 15.97 & 73.53 &  &  & \cellcolor[HTML]{AFDD96}80.90 & 81.60 & 40.19 &  &  & 67.88 & 79.27 & 36.30 &  &  & 83.59\thinspace\thinspace({\footnotesize \textbf{+1.74}}) & 54.38\thinspace\thinspace({\footnotesize \textbf{-6.45}}) & 53.08\thinspace\thinspace({\footnotesize \textbf{+1.90}}) \\
InMaP+ZLaP & 70.46 & 90.13 & 42.31 & \cellcolor[HTML]{AFDD96}63.21 &  & 91.26 & 95.95 & 18.89 & 72.53 &  & 74.41 & 79.50 & 81.07 & \cellcolor[HTML]{AFDD96}41.46 &  & 64.94 & 68.58 & 83.38 & 36.14 &  & 75.27 & 83.54 & 56.41 & 53.34 \\
\rowcolor{gray!15}
\quad+ \textbf{TACO} &  & \cellcolor[HTML]{AFDD96}91.47 & \cellcolor[HTML]{73C477}28.54 & \cellcolor[HTML]{37AA58}64.55 &  &  & \cellcolor[HTML]{73C477}97.23 & 12.27 & 75.71 &  &  & \cellcolor[HTML]{73C477}82.63 & 78.89 & \cellcolor[HTML]{37AA58}41.88 &  &  & 67.02 & 79.21 & \cellcolor[HTML]{37AA58}36.74 &  &  & \cellcolor[HTML]{AFDD96}84.59\thinspace\thinspace({\footnotesize \textbf{+1.05}}) & \cellcolor[HTML]{73C477}49.73\thinspace\thinspace({\footnotesize \textbf{-6.68}}) & \cellcolor[HTML]{37AA58}54.72\thinspace\thinspace({\footnotesize \textbf{+1.38}}) \\
Conf-OT & 68.33 & 86.15 & 49.46 & 60.16 &  & 90.96 & 93.91 & 27.95 & 67.08 &  & 70.42 & 73.58 & 84.02 & 38.80 &  & 64.39 & 63.08 & 88.59 & 34.56 &  & 73.52 & 79.18 & 62.50 & 50.15 \\
\rowcolor{gray!15}
\quad+ \textbf{TACO} &  & \cellcolor[HTML]{37AA58}92.49 & \cellcolor[HTML]{37AA58}25.05 & \cellcolor[HTML]{73C477}63.22 &  &  & \cellcolor[HTML]{37AA58}97.69 & \cellcolor[HTML]{37AA58}9.84 & \cellcolor[HTML]{37AA58}77.36 &  &  & 80.08 & 85.73 & 38.07 &  &  & 68.66 & \cellcolor[HTML]{AFDD96}78.10 & \cellcolor[HTML]{73C477}36.70 &  &  & \cellcolor[HTML]{73C477}84.73\thinspace\thinspace({\footnotesize \textbf{+5.55}}) & \cellcolor[HTML]{37AA58}49.68\thinspace\thinspace({\footnotesize \textbf{-12.82}}) & \cellcolor[HTML]{AFDD96}53.84\thinspace\thinspace({\footnotesize \textbf{+3.69}}) \\
ZLaP & 67.87 & 88.27 & 47.94 & 59.78 &  & 90.23 & 94.90 & 26.01 & 66.37 &  & 69.13 & 77.48 & \cellcolor[HTML]{AFDD96}78.68 & 39.18 &  & 62.50 & \cellcolor[HTML]{37AA58}72.82 & \cellcolor[HTML]{73C477}75.63 & \cellcolor[HTML]{AFDD96}36.50 &  & 72.44 & 83.37 & 57.06 & 50.46 \\
\rowcolor{gray!15}
\quad+ \textbf{TACO} &  & \cellcolor[HTML]{73C477}91.67 & \cellcolor[HTML]{AFDD96}29.95 & 61.86 &  &  & \cellcolor[HTML]{AFDD96}97.10 & \cellcolor[HTML]{AFDD96}11.19 & 75.45 &  &  & \cellcolor[HTML]{37AA58}83.27 & 86.81 & 36.95 &  &  & \cellcolor[HTML]{73C477}72.43 & \cellcolor[HTML]{37AA58}73.55 & 36.38 &  &  & \cellcolor[HTML]{37AA58}86.12\thinspace\thinspace({\footnotesize \textbf{+2.75}}) & \cellcolor[HTML]{AFDD96}50.38\thinspace\thinspace({\footnotesize \textbf{-6.68}}) & 52.66\thinspace\thinspace({\footnotesize \textbf{+2.20}}) \\
\midrule
\midrule
\multicolumn{25}{l}{\textbf{Transductive Methods w/ LLM desc}} \\
GTA-CLIP & 63.59 & \cellcolor[HTML]{DC373A}60.74 & \cellcolor[HTML]{DC373A}90.90 & \cellcolor[HTML]{DC373A}50.88 &  & 86.40 & \cellcolor[HTML]{DC373A}76.26 & \cellcolor[HTML]{DC373A}81.17 & \cellcolor[HTML]{DC373A}43.21 &  & 81.90 & \cellcolor[HTML]{F1AF8A}69.32 & \cellcolor[HTML]{DC373A}87.52 & \cellcolor[HTML]{DC373A}43.97 &  & 66.43 & \cellcolor[HTML]{DC373A}58.11 & \cellcolor[HTML]{DC373A}92.74 & \cellcolor[HTML]{DC373A}34.62 &  & 74.58 & \cellcolor[HTML]{DC373A}66.11 & \cellcolor[HTML]{DC373A}88.08 & \cellcolor[HTML]{DC373A}43.17 \\
\rowcolor{gray!15}
\quad+ \textbf{TACO} &  & 82.53 & 48.11 & \cellcolor[HTML]{E67362}55.63 &  &  & \cellcolor[HTML]{F1AF8A}88.99 & 37.02 & \cellcolor[HTML]{F1AF8A}57.75 &  &  & 72.37 & 74.15 & 47.09 &  &  & \cellcolor[HTML]{E67362}61.36 & \cellcolor[HTML]{F1AF8A}87.46 & \cellcolor[HTML]{E67362}35.46 &  &  & \cellcolor[HTML]{E67362}76.31\thinspace\thinspace({\footnotesize \textbf{+10.20}}) & 61.68\thinspace\thinspace({\footnotesize \textbf{-26.40}}) & \cellcolor[HTML]{E67362}48.98\thinspace\thinspace({\footnotesize \textbf{+5.81}}) \\
ADAPT\textsubscript{LLM} & 69.94 & 79.87 & \cellcolor[HTML]{F1AF8A}70.15 & 57.92 &  & 91.25 & 90.61 & 41.08 & 59.01 &  & 82.28 & \cellcolor[HTML]{E67362}69.21 & \cellcolor[HTML]{F1AF8A}83.90 & \cellcolor[HTML]{F1AF8A}44.30 &  & 69.01 & 68.45 & 80.20 & 37.98 &  & 78.12 & 77.04 & \cellcolor[HTML]{F1AF8A}68.83 & 49.80 \\
\rowcolor{gray!15}
\quad+ \textbf{TACO} &  & 86.99 & 36.71 & 62.55 &  &  & 95.38 & 15.91 & 75.11 &  &  & 84.07 & 68.51 & 49.99 &  &  & 65.63 & 81.17 & \cellcolor[HTML]{AFDD96}38.56 &  &  & 83.02\thinspace\thinspace({\footnotesize \textbf{+5.98}}) & 50.58\thinspace\thinspace({\footnotesize \textbf{-18.25}}) & 56.55\thinspace\thinspace({\footnotesize \textbf{+6.75}}) \\ 
D2O\textsubscript{LLM} & 69.74 & \cellcolor[HTML]{F1AF8A}79.55 & 69.71 & 57.72 &  & 91.24 & 90.60 & \cellcolor[HTML]{F1AF8A}41.26 & 58.92 &  & 82.24 & \cellcolor[HTML]{DC373A}68.91 & \cellcolor[HTML]{E67362}84.16 & \cellcolor[HTML]{E67362}44.17 &  & 68.90 & 68.86 & 79.55 & 38.11 &  & 78.03 & 76.98 & 68.67 & 49.73 \\
\rowcolor{gray!15}
\quad+ \textbf{TACO} &  & 87.14 & 36.84 & 62.39 &  &  & 95.21 & 16.99 & 74.70 &  &  & 84.54 & 64.27 & \cellcolor[HTML]{AFDD96}51.39 &  &  & 65.75 & 81.94 & 38.45 &  &  & 83.16\thinspace\thinspace({\footnotesize \textbf{+6.18}}) & 50.01\thinspace\thinspace({\footnotesize \textbf{-18.66}}) & 56.73\thinspace\thinspace({\footnotesize \textbf{+7.00}}) \\
InMaP+ZLaP\textsubscript{LLM} & 70.62 & 89.42 & 43.43 & 63.24 &  & 91.24 & 95.24 & 21.44 & 71.12 &  & 83.37 & 84.20 & 68.36 & 50.28 &  & 68.66 & \cellcolor[HTML]{AFDD96}69.50 & 82.39 & 38.19 &  & 78.47 & 84.59 & 53.91 & 55.71 \\
\rowcolor{gray!15}
\quad+ \textbf{TACO} &  & \cellcolor[HTML]{AFDD96}90.72 & \cellcolor[HTML]{AFDD96}29.99 & \cellcolor[HTML]{37AA58}64.42 &  &  & \cellcolor[HTML]{AFDD96}96.91 & \cellcolor[HTML]{AFDD96}12.10 & \cellcolor[HTML]{AFDD96}75.70 &  &  & \cellcolor[HTML]{73C477}86.04 & \cellcolor[HTML]{73C477}56.96 & \cellcolor[HTML]{73C477}54.43 &  &  & 68.43 & \cellcolor[HTML]{AFDD96}77.95 & \cellcolor[HTML]{73C477}38.89 &  &  & \cellcolor[HTML]{AFDD96}85.53\thinspace\thinspace({\footnotesize \textbf{+0.94}}) & \cellcolor[HTML]{AFDD96}44.25\thinspace\thinspace({\footnotesize \textbf{-9.66}}) & \cellcolor[HTML]{73C477}58.36\thinspace\thinspace({\footnotesize \textbf{+2.65}}) \\
ZLaP\textsubscript{LLM} & 69.31 & 90.08 & 42.37 & 62.07 &  & 91.47 & 96.17 & 18.38 & 72.36 &  & 78.72 & 79.45 & 70.49 & 46.45 &  & 65.40 & \cellcolor[HTML]{37AA58}73.60 & \cellcolor[HTML]{73C477}77.41 & 37.29 &  & 76.23 & 84.83 & 52.16 & 54.54 \\
\rowcolor{gray!15}
\quad+ \textbf{TACO} &  & \cellcolor[HTML]{37AA58}92.69 & \cellcolor[HTML]{73C477}25.65 & \cellcolor[HTML]{73C477}63.67 &  &  & \cellcolor[HTML]{73C477}97.34 & \cellcolor[HTML]{73C477}11.20 & \cellcolor[HTML]{73C477}76.55 &  &  & \cellcolor[HTML]{AFDD96}85.24 & \cellcolor[HTML]{AFDD96}59.61 & 50.38 &  &  & \cellcolor[HTML]{73C477}72.90 & \cellcolor[HTML]{37AA58}74.00 & 37.94 &  &  & \cellcolor[HTML]{73C477}87.04\thinspace\thinspace({\footnotesize \textbf{+2.21}}) & \cellcolor[HTML]{73C477}42.61\thinspace\thinspace({\footnotesize \textbf{-9.55}}) & \cellcolor[HTML]{AFDD96}57.14\thinspace\thinspace({\footnotesize \textbf{+2.60}}) \\
Frolic & 68.85 & \cellcolor[HTML]{E67362}76.56 & \cellcolor[HTML]{E67362}71.10 & \cellcolor[HTML]{F1AF8A}57.22 &  & 91.27 & \cellcolor[HTML]{E67362}86.48 & \cellcolor[HTML]{E67362}47.99 & \cellcolor[HTML]{E67362}56.97 &  & 81.45 & 81.16 & 73.79 & 47.26 &  & 68.23 & \cellcolor[HTML]{F1AF8A}63.39 & \cellcolor[HTML]{E67362}88.10 & \cellcolor[HTML]{F1AF8A}36.42 &  & 77.45 & \cellcolor[HTML]{F1AF8A}76.90 & \cellcolor[HTML]{E67362}70.25 & \cellcolor[HTML]{F1AF8A}49.47 \\
\rowcolor{gray!15}
\quad+ \textbf{TACO} &  & \cellcolor[HTML]{73C477}92.38 & \cellcolor[HTML]{37AA58}22.91 & \cellcolor[HTML]{AFDD96}63.53 &  &  & \cellcolor[HTML]{37AA58}97.40 & \cellcolor[HTML]{37AA58}9.19 & \cellcolor[HTML]{37AA58}77.80 &  &  & \cellcolor[HTML]{37AA58}90.30 & \cellcolor[HTML]{37AA58}42.44 & \cellcolor[HTML]{37AA58}60.50 &  &  & 69.11 & 78.05 & \cellcolor[HTML]{37AA58}38.98 &  &  & \cellcolor[HTML]{37AA58}87.29\thinspace\thinspace({\footnotesize \textbf{+10.39}}) & \cellcolor[HTML]{37AA58}38.15\thinspace\thinspace({\footnotesize \textbf{-32.10}}) & \cellcolor[HTML]{37AA58}60.20\thinspace\thinspace({\footnotesize \textbf{+10.73}}) \\
\bottomrule
\end{tabular}
}
\end{table*}

\startpara{Backbone and prompts.} We use OpenAI CLIP B/16~\cite{clip-2021} as a backbone for all the experiments in the main paper. Results for other backbones are reported in Appendix~\ref{suppsec:moreres}. We use ``a photo of a [cls].'' as a basic prompt for class prototype construction across all datasets, where [cls] corresponds to a known (ID) class name. Some transductive classifiers rely on class-wise LLM descriptions by design (Frolic, GTA-CLIP) while others include them as an add-on (ADAPT, ZLaP, D2O). We therefore separately evaluate the basic prompt setting and the LLM description setting. Descriptions are generated using CuPL prompt templates from~\cite{cupl_2023} and Mistral Large 3~\cite{mistralai2025mistrallarge3} (details in Appendix~\ref{suppsec:xpsetup}).

\subsection{Datasets}

We construct open-set test sets using well-established OOD detection and open-set recognition (OSR) benchmarks, cf. Table~\ref{tab:dataset-overview}. ID datasets range from ImageNet variants~\cite{ILSVRC15}, to fine-grained vehicle or bird classification benchmarks~\cite{stanfordcars_2013,maji13fine-grained,wah2011caltech}, to texture and satellite images~\cite{dtd-2014,patternnet_2018}. In this way, we cover many domains, semantic shift types, test set sizes, and ID:OOD ratios. Each test set is constructed by combining an ID dataset with one of its corresponding OOD datasets. \textbf{OpenOOD}~\cite{openood_1.5_2023} provides splits in which the known vs. unknown classes are drawn from \textit{different} datasets. We use the widely used set of near-OOD and far-OOD datasets for ImageNet~\cite{ninco-2023,semantic-shift-benchmark_2022,vim-2022,inaturalist-2018,dtd-2014}. \textbf{The Semantic Shift Benchmark (SSB)}~\cite{semantic-shift-benchmark_2022} provides curated OSR splits, where known vs. unknown classes are taken from the \textit{same} fine-grained recognition dataset. 
Lastly, \textbf{OODDB} also provides OSR splits but with random splitting and in domains that have been shown to be difficult for CLIP~\cite{ooddb-benchmark_2024,cooked_2025}.

\subsection{Evaluation metrics}

For OOD detection, we report the standard metrics \textbf{AUROC} and FPR@TPR95 (\textbf{FPR@95}), treating ID samples as positive as recommended by~\cite{beyond-auroc_2023}. These measure whether the OOD score is a reliable binary indicator of OODness, with AUROC computed across all possible thresholds and FPR@95 computed at the specific threshold where 95\% of ID samples are correctly detected as ID (95\% TPR). For classification, we report \textbf{ACC\textsubscript{ID}}, the standard closed-set \textbf{accuracy} on \textbf{truly} ID samples and  \textbf{ACC@95}, the open-set accuracy on samples \textbf{detected} as ID (thus also penalizing OOD detection errors, as introduced in Sec.~\ref{sec:robustness-benchmark}). Note that TACO inherits the same \textbf{ACC\textsubscript{ID}} as its base classifier, but improves \textbf{ACC@95} thanks to the OOD detection mechanism. 

\subsection{Parameters}

Our approach introduces three hyper-parameters: $\lambda$, $\Omega$, $k$. In practice, we set $k=10$ throughout the experiments, and we set $\lambda$ and $\Omega$ based on the test set size. We use $\Omega = 1000$ and  $\lambda=0.1$ for ImageNet-1K test sets as they are significantly larger than the rest. For all others, we use $\lambda=0.2$ and $\Omega = 200$. The chosen values are solid, sensible defaults, but not necessarily optimal - we analyze their effect in the ablations below. 
For EM in the probability refinement step, we use: $\gamma = 0.2$, $\tau = 50$, and $T_{\mathrm{EM}} = 10$ (details in Appendix~\ref{suppsec:approach}).

\section{Results}

We first show TACO's effectiveness as an OOD detector, and then provide further insights into its individual components and robustness. Unless otherwise specified, all results (\ourapproach\ and baselines) are the average across 3 seeds. 

\subsection{Main results}

Table~\ref{tab:results_aggregate} summarizes the open-set performance (statistical tests and individual test set results are in Appendix~\ref{suppsec:rawres}). The gap between inductive and the top transductive approaches widens in domains far from ImageNet, highlighting the importance of domain-diverse evaluation.
Among the transductive classifiers, only InMaP and ZLaP consistently outperform the original CLIP (MCM) and other inductive baselines across all metrics without relying on LLM descriptions. On the other hand, DirichletSoft, StatA, GTA-CLIP, and TransCLIP achieve worse performance than inductive methods when used as standalone OOD detectors.
Importantly, TACO consistently pushes OOD performance further, with gains of up to 32 p.p. (percentage points) in FPR@95, 19.27 p.p. in AUROC, and 10 p.p. in ACC@95. Overall, TACO-based OOD detection achieves the top performance across all benchmarks and all metrics, except AUROC on the SSB benchmark where ZLaP slightly outperforms ZLaP+TACO. Averaged across base classifiers, TACO represents an improvement of 6.04 p.p. in AUROC, 16.29 p.p. in FPR@95, and 4.76 p.p. in ACC@95, with no single case for which TACO does not improve the results. With TACO as an add-on, all methods except TransCLIP surpass CLIPScope (the best inductive baseline) in FPR@95. Notably, Frolic+TACO is the best overall, despite Frolic's sub-par performance as a standalone method. TACO pushes Frolic from among the worst in its category to the best, improving by over 10 p.p. in all open-set metrics.

\subsection{Ablations and further analysis}\label{sec:ablations}

Here we present observations on TACO's hyperparameters, design, performance and applicability. We use ZLaP as our base classifier for these analyses, since it showed strong robustness to high OOD contamination in Sec.~\ref{sec:robustness-benchmark} and ranks among the top baselines in Sec.~\ref{tab:results_aggregate}. We observe similar behavior for other base classifiers (cf. Appendix~\ref{suppsec:moreres}).

\begin{figure}[t]
    \centering
    \includegraphics[height=2.5cm]{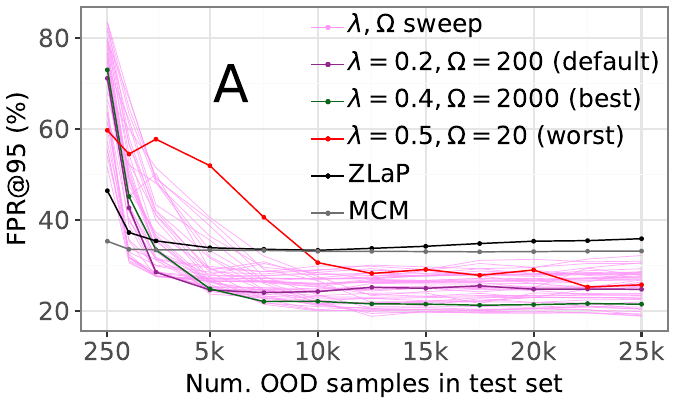}\hfill\includegraphics[height=2.5cm,trim={0.65cm 0 0 0},clip]{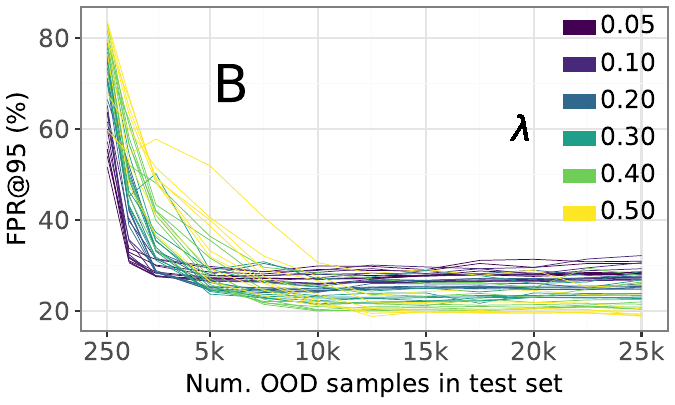}
    \caption{OOD detection performance of ZLaP+TACO as the number of mixed OOD samples added to the ImageNet-200 test set (9000 ID images) increases. We plot all valid combinations of $\lambda \in \{0.05, 0.1, 0.2, 0.3, 0.4, 0.5\}$ and $\Omega \in \{20, 50, 100, 200, 400, 500, 1000, 2000\}$ (one line per combination). \textbf{(A)} shows ZLaP and MCM's performance for reference, and TACO's best- and worst-performing hyperparameter combinations on this dataset (based on average performance across OOD ratios). \textbf{(B)} highlights the link between optimal $\lambda$ and OOD contamination.}
    \label{fig:ratiotest_plot_ours}
\end{figure}

\startpara{Hyper-parameter sensitivity.} We analyse $k$, $\lambda$ and $\Omega$ in detail in Appendix~\ref{supp:hyperparams}. When sweeping $k \in \{ 2, 5, 10, 20, 50 \}$ (number of support samples for each ID or OOD anchor), we find $k=10$ to be a good default across datasets. Lowering $k$ degrades performance due to insufficient support samples in the GMM. Increasing $k$ helps in some cases, but hurts in others: it increases the odds of including ID samples when modeling the OOD space. 
To evaluate the role of $\lambda$ (ratio of the test set to select OOD candidates) and $\Omega$ (number of OOD anchors selected from the OOD candidates set) and their relation to the OOD contamination rate, we first construct a mixed OOD set for ImageNet-200, combining 5000 randomly selected images from each of its 5 OOD datasets (Table~\ref{tab:dataset-overview}). We then progressively incorporate increasing fractions of this OOD set into the test set (similarly to the experiment in Fig.~\ref{fig:ratiotest_plot}) while performing a hyper-parameter sweep. Fig.~\ref{fig:ratiotest_plot_ours} shows the resulting OOD detection performance. 
First, this experiment shows that \textbf{TACO remains effective when a mix of unknown classes from \textit{many different OOD datasets} is included in the test set}. Under high open-set contamination, even when varying $\lambda$ by up to a factor of 10 and $\Omega$ by up to a factor of 100, TACO continues to outperform MCM, while ZLaP progressively loses effectiveness. Compared to the default settings, TACO's performance can be pushed even further by adjusting $\lambda$ based on the expected level of contamination. Regarding $\Omega$, larger values generally improve coverage of the OOD space. Even under low contamination, maintaining a sufficiently large number of anchors (e.g., default $\Omega=200$) is preferable, while higher contamination levels benefit from even larger values. Lastly, since TACO explicitly models the OOD space, its benefits compared to ZLaP diminish as the number of OOD samples decreases.

\startpara{Design choices.}
Table~\ref{tab:designchoices_results}(A) shows the benefit of FPS for OOD anchor selection, the GMM probability refinement module, the chosen OOD scoring function, the classification output, and TACO overall. Random sampling gives similar performance to FPS on average, but introduces non-determinism. 
Although $\mathbf{Z}_0$ provides transductive OOD estimation via anchor-based assignments, its effectiveness is limited without the GMM probability refinement step.
Using max instead of the sum of the OOD probabilities in $\mathbf{Z}$ is ineffective. Moreover, unlike ZLaP logits $\mathbf{F}$, which are designed for classification, our $\mathbf{Z}$ is designed for OOD detection and is ill-suited for classification.

\startpara{Alternative OOD detectors.} First, in Table~\ref{tab:designchoices_results}(B) we show that applying more advanced logit- or probability-based scores to transductive classifiers does not improve OOD detection. Second, we also emphasize that TACO's benefit comes from its specific design, not simply from having access to the full test set. Since no directly comparable baseline to TACO exists in the literature, we construct two types of matched-access baselines operating on top of a transductive classifier like TACO: distance-based OOD detectors (using our selected ID or OOD anchors as a reference), and the reference-free outlier detection baselines from~\cite{oslo-osr-transductive_2023}. Table~\ref{tab:designchoices_results}(C) and (D) show results for the strongest variants (all variants are described and evaluated in Appendix~\ref{supp:alternative-ood}). Despite operating on the full test set, none of them outperform the simple ZLaP+MaxLogit baseline. Distance-based variants are even outperformed by TACO \textit{when using oracle anchors} instead of our selected anchors (Table~\ref{tab:designchoices_results}(E)).

\begin{table}[t]
\caption{Comparing ZLaP+TACO to lower and upper baselines (average performance across 15 test sets). For non-deterministic methods, we report the mean ($\pm$ std. dev) across 6 runs.}
\label{tab:designchoices_results}
\resizebox{\linewidth}{!}{\begin{tabular}{lcccc}
\toprule
 & Acc. & AUROC & FPR@95 & ACC@95 \\
\midrule
\multicolumn{5}{c}{\textbf{(A) Ablations on TACO's components}} \\
\midrule
\rowcolor{gray!15}
\textbf{TACO (default)} & \textbf{74.33} & \textbf{88.68} & 39.36 & \textbf{58.35} \\
our $\mathbf{Z}$ instead of $\mathbf{F}$ for classification & \textcolor{red}{70.68} & - & - & 55.64 \\
random sampling instead of FPS & - & 88.63 $\pm$ 0.60 & \textbf{38.13} $\pm$ 1.35 & 58.09 $\pm$ 0.45 \\
$\mathbf{Z}_0$ for OOD detection & - & \textcolor{red}{79.21} & 55.28 & 52.66 \\
max instead of sum in $s_{\mathrm{OOD}}$ & - & 83.94 & \textcolor{red}{63.55} & \textcolor{red}{51.27} \\
\midrule
\multicolumn{5}{c}{\textbf{(B) Lower baselines: applying logit-based OOD detection methods to ZLaP}} \\
\midrule
\rowcolor{gray!15}
ZLaP + MaxLogit~\cite{hendrycks2019scaling} (default in our eval) & - & \textbf{85.92} & \textbf{50.13} & \textbf{54.56} \\
ZLaP + MSP~\cite{msp-2017} & - & 85.88 & 50.24 & 54.55 \\
ZLaP + LogitGap~\cite{logitgap-2025} & - & 85.45 & 51.25 & 54.37 \\
ZLaP + Energy~\cite{liu2020energy} & - & \textcolor{red}{82.20} & \textcolor{red}{56.79} & \textcolor{red}{50.78} \\
\midrule
\multicolumn{5}{c}{\textbf{(C) Lower baselines: applying distance-based OOD detection methods to ZLaP}} \\
\midrule
ZLaP + Mahalanobis dist. to ID anchors & - & \textbf{84.77} & \textbf{53.12} & \textbf{52.80} \\
ZLaP + KL div. to nearest OOD anchor & - & 84.64 & 55.55 & 52.53 \\
ZLaP + KL div. to furthest ID anchor & - & \textcolor{red}{82.83} & \textcolor{red}{59.43} & \textcolor{red}{50.64} \\
\midrule
\multicolumn{5}{c}{\textbf{(D) Lower baselines: applying outlier detection methods to ZLaP}} \\
\midrule
ZLaP + PCA \cite{sarinnapakorn2003novel} & - & \textbf{84.75} & \textbf{51.80} & \textbf{53.45} \\
ZLaP + k-NN \cite{ramaswamy2000efficient} & - & 66.92 & 80.33 & 44.23 \\
ZLaP + iForest \cite{liu2008isolation} & - & \textcolor{red}{62.66} $\pm$ 2.96 & \textcolor{red}{85.70} $\pm$ 3.18 & \textcolor{red}{43.96} $\pm$ 0.90 \\
\midrule
\multicolumn{5}{c}{\textbf{(E) Oracle baselines: using ground truth anchors and support sets}} \\
\midrule
ZLaP + KL div. to nearest oracle OOD anchor & - & 87.75 $\pm$ 0.30 & 45.35 $\pm$ 1.27 & 53.28 $\pm$ 0.40 \\
ZLaP + KL div. to furthest oracle ID anchor & - & \textcolor{red}{83.47} $\pm$ 1.04 & \textcolor{red}{57.92} $\pm$ 4.77 & \textcolor{red}{51.06} $\pm$ 1.59 \\
ZLaP + Mahalanobis dist. to oracle ID anchors & - & 85.18 $\pm$ 0.07 & 51.97 $\pm$ 0.26 & 53.00 $\pm$ 0.07 \\
\textbf{TACO} with oracle ID anchors & - & 88.80 $\pm$ 0.03 & 38.98 $\pm$ 0.13 & 58.46 $\pm$ 0.05 \\
\textbf{TACO} with oracle OOD anchors & - & 92.89 $\pm$ 0.30 & 28.44 $\pm$ 1.42 & 59.95 $\pm$ 0.58 \\
\textbf{TACO} with oracle ID \& OOD anchors & - & 92.99 $\pm$ 0.30 & 28.07 $\pm$ 1.45 & 60.11 $\pm$ 0.59 \\
\textbf{TACO} with oracle anchors and support sets & - & \textbf{97.29} $\pm$ 0.17 & \textbf{12.05} $\pm$ 0.77 & \textbf{67.49} $\pm$ 0.42 \\
\bottomrule
\end{tabular}}
\end{table}

\begin{figure}
    \centering
    \includegraphics[width=\columnwidth]{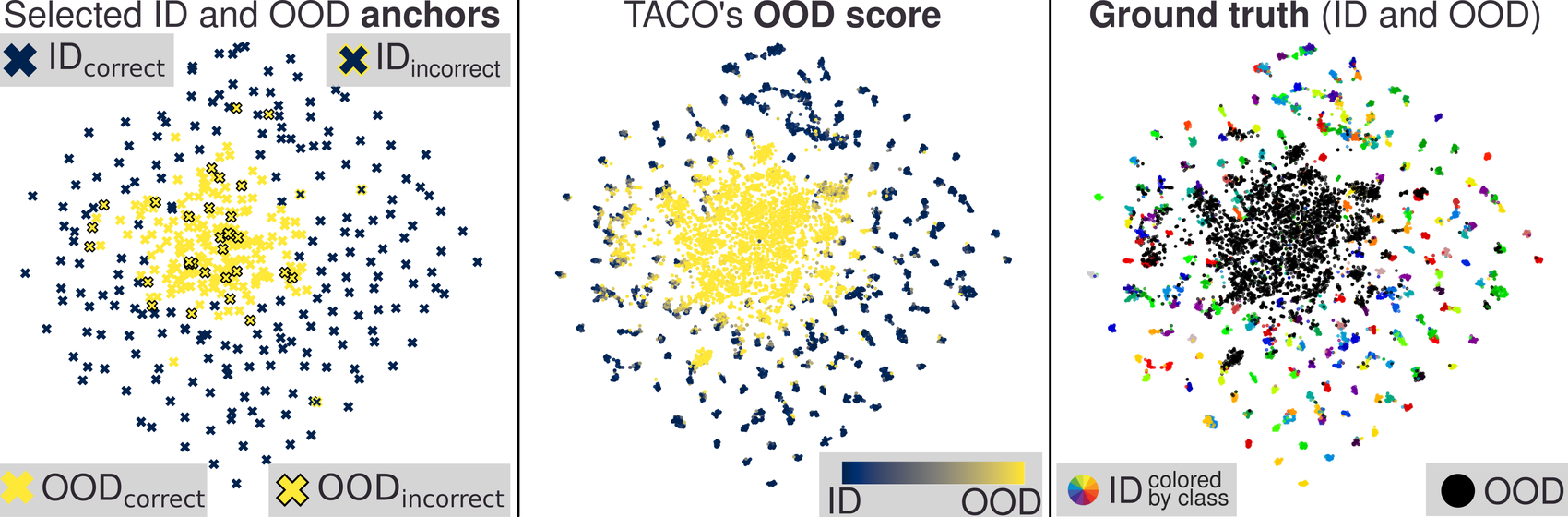}
    \caption{t-SNE~\cite{tsne_2008} visualization ($\mathbf{P}$ space) of ZLaP+TACO's anchor-based OOD detection on ImageNet200+Textures.}
    \label{fig:anchors}
\end{figure}

\startpara{Anchor selection.} Fig.~\ref{fig:anchors} qualitatively shows how anchors serve as a basis for modeling the ID and OOD space. The accuracy of selected anchors depends on the underlying base classifier (cf. Appendix~\ref{supp:anchorselection}). To investigate the performance ceiling, in Table~\ref{tab:designchoices_results}(C) we evaluate different upper baselines using oracle anchor and support selection. When a \textit{correct} anchor is selected for each ID class, the performance is similar to the default ZLaP+TACO (less than 0.15\% difference in AUROC), despite the ID anchor selection accuracy of 78.3\%, indicating robustness to imperfect ID anchors. Incorporating correct \textit{OOD} anchors and support sets raises performance significantly, which supports the validity of our density estimation pipeline.

\startpara{Other backbones?} We use CLIP B/16 for main results and ablations, but TACO outperforms baselines consistently on smaller and larger CLIP backbones (RN50, B/32, L/14, ConvNeXt-XXL, H/14), and other pre-training objectives (EVA~\cite{eva02_2024}, CoCa~\cite{coca_2022}) - cf. Appendix~\ref{supp:backbones}. For instance, switching out CLIP B/16 for EVA02-E-14, ZLaP+TACO's FPR@95 on PatternNet drops to 10.8\% vs. 24.1\% for ZLaP and 63.6\% for MCM.

\startpara{Practical considerations.}
Like the other transductive approaches in our comparison, \ourapproach\ is designed to operate on a full unlabeled test set, making it unsuitable for online or streaming applications. Instead, it is best suited for offline curation scenarios, where a collection of unlabeled images is available.  Similarly to density-based transductive inference approaches, its computational overhead increases with the number of test samples (cf. Appendix~\ref{supp:compute}).
Finally, this work focuses on improving the OOD detection capabilities of existing transductive classifiers. Future work could investigate strategies to jointly improve transductive classification and OOD detection.

\section{Conclusion}
\label{sec:conclusion}

Our work is the first to tackle zero-shot OOD detection through the lens of transductive inference. We provide novel insights into the open-set robustness of existing transductive classifiers, and present TACO, a novel plugin that enhances OOD detection. We show that modeling both known and unknown classes in the test set via transduction significantly outperforms inductive OOD detection. \ourapproach\ is training-free, generic and can be applied to new base classifiers, ID domains, or VLMs. We hope this will encourage new research at the intersection of zero-shot learning, OOD detection, and transductive inference.

\section{LLM Usage Statement}

The paper was researched and drafted without the use of LLMs. For minor grammar/spelling editing of specific sentences, Grammarly was used, as well as ChatGPT in a few cases. Illustrations and bibliography were made by hand. We used LLM assistance (GitHub Copilot and Claude) for some parts of the code, such as plot/table formatting, batch run scripts, and refactoring. LLM code assistance was not used for implementing core functionality, algorithm design, or idea generation. All code and outputs were manually reviewed.

\section{Acknowledgements}

\paragraph{Funding} This work was made possible by a visit grant from the Danish Data Science Academy (DDSA). This work is also supported by the Pioneer Centre for AI (DNRF grant P1), the Grundfos
Foundation (“REPAI”, grant no. 83648813). The authors would also like to acknowledge Petrobras and the Brazilian National Agency of Petroleum, Natural Gas and Biofuels (ANP) for their financial support of the project SAGA through cooperation agreement No. 0050.0131292.25.9 (SIGITEC 2024/00163–1). This research was supported in part by CAPES, Finance Code 001, and by the Brazilian National Council for Scientific and Technological Development (CNPq), Grant No. 313367/2025-6.

\paragraph{People} Thanks to Neelu Madan, Marco Parola, Rikke Gade, and Manuel Benavent for providing feedback on the manuscript. 

\paragraph{Compute} Part of the computation done for this project
was performed on the UCloud interactive HPC system, which is managed by the eScience Center at the University of Southern Denmark. Part of the computation was also performed on the Gefion supercomputer, thanks to a pilot project from Danish Centre for AI Innovation (DCAI).
{
    \small
    \bibliographystyle{ieeenat_fullname}
    \bibliography{main}
}

\maketitlesupplementary

\appendix
\raggedbottom

\toftagstart{supplementary}

These supplementary materials aim to support reproducibility and support the results presented in the main paper. Here we provide the details about our approach~(\ref{suppsec:approach}), and our experimental setup~(\ref{suppsec:xpsetup}). We then show the individual results for every benchmark in~(\ref{suppsec:rawres}) and include additional results in~(\ref{suppsec:moreres}) where we ablate TACO's components and hyper-parameters, evaluate TACO across base classifiers and backbones, compare TACO to a wide range of baselines, zoom into TACO's anchor selection and OOD scoring mechanisms and measure compute cost.
The code is available at \url{https://github.com/mvtodescato/TACO} and includes our approach's implementation and evaluation (including MCM, InMaP, ZLaP and TransCLIP as baselines), the file lists for every ID/OOD set and the LLM descriptions.

\nexttocwithtags{supplementary}{}
\tableofcontents

\section{TACO's building blocks}\label{suppsec:approach}

In this section, we provide a more complete description and details for our approach (some parts are repeated from the main text for convenience).

\subsection{Preliminaries} Following the zero-shot transduction literature~\cite{zlap_2024,transclip_2024}, we assume access only to the names of the $K$ known classes and an unlabeled test set of $N$ images. However, unlike these works, we consider that the test set contains both in-distribution (ID) and out-of-distribution (OOD) samples.
Let $\mathcal{C}=\{c_1,\ldots,c_K\}$ denote the set of known (ID) classes. We denote the $\ell_2$-normalized CLIP image embeddings as \(\mathcal{U}=\{\mathbf{u}_1,\ldots,\mathbf{u}_N\}\) and the $\ell_2$-normalized CLIP text embeddings as \(
\mathcal{W}=\{\mathbf{w}_1,\ldots,\mathbf{w}_K\}
\) which we call \textit{class prototypes}. Following standard practice, class prototypes are either obtained by encoding a basic prompt template ``a photo of a $ c_i$.''~\cite{clip-2021} for each class or by encoding LLM-generated descriptions for each class and averaging them~\cite{cupl_2023,saha2024improved} (see Appendix C for more details on the descriptions used in the experiments).

Given class prototypes and image embeddings of the unlabeled test set, we first apply a zero-shot transductive classifier (e.g., ZLaP or Frolic). We do not make any assumptions about the specific method - we show that TACO is effective across the board. The output of the transductive classifier is an assignment matrix
\(
\mathbf{F}\in\mathbb{R}^{N\times K}
\)
whose $n$-th row contains the refined assignment scores of image $\mathbf{u}_n$ over the $K$ known classes. When the scores in $\mathbf{F}$ are not normalized probabilities, we apply a row-wise softmax with temperature 1, obtaining the probability matrix \(
\mathbf{P}\in\mathbb{R}^{N\times K}
\). We use these transductive class probabilities as the starting point for \ourapproach.

\subsection{\ourapproach\ for transductive OOD detection}

The key idea behind our approach is to extend transductive density estimation from the conventional closed-set setting to the open-set scenario. While existing methods model only the distributions of the known (ID) classes~\cite{em-dirichlet_2024,transclip_2024,gta-clip_2025}, we additionally model representative regions of the OOD space, allowing unknown samples to form their own groups rather than being forced into known classes. To this end, we first select representative ID and OOD samples, referred to as \emph{anchors}, using the refined probabilities in $\mathbf{P}$.

\paragraph{Anchor selection}
Since $\mathbf{P}$ captures the global structure of the unlabeled test set, it provides a more reliable estimate of the correspondence between visual samples and semantic classes than the original VLM predictions. We therefore use it to select representative samples, referred to as \emph{anchors}. Since we lack knowledge of the OOD classes, the ID and OOD anchors are selected using different strategies.

To select the ID anchors, we consider each known class $c_i\in\mathcal{C}$ independently. The unlabeled samples are ranked according to their probability scores in the $i$-th column of $\mathbf{P}$, and the highest-scoring sample is selected as the representative anchor for class $c_i$. Selected image embeddings form the set of ID anchors,
\(
\mathcal{A}_{ID}=\{\mathbf{a}^{id}_1,\ldots,\mathbf{a}^{id}_K\}
\)

To initialize the OOD region, we first rank the test samples according to the negative maximum confidence,
\[
S_n=-\max_c P_{n,c}
\]
which serves as an initial OOD score. The top-$M$ highest-scoring samples are retained as OOD candidates forming a subset \(\mathcal{O}=\{o_1,\ldots,o_M\}\). In practice, we set $M$ based on a ratio $\lambda \in (0,1) $ of the number of test samples $N$: $M=\lambda \cdot N$. The idea behind the parameter $\lambda$ is to control the range in which there is a certain confidence that samples in this range are more likely to be OOD. Thus, selecting a higher $M$ can be problematic, potentially leading to an undesirable number of ID samples in the selection.

To encourage diversity among the OOD anchors, we apply Farthest Point Sampling (FPS) to $\mathcal{O}$ to select $\Omega\in [2,M)$ samples. By using FPS, each selected sample maximizes its minimum Euclidean distance to all other anchors in $\mathbf{P}$ space, ensuring the chosen anchors cover diverse OOD spaces. In this process, the initially selected anchor is always $o_1$, making the process deterministic. After selecting the initial anchor, FPS iteratively maintains, for each candidate $o_m\in\mathcal{O}$, its minimum squared Euclidean distance to the set of already selected anchors,
\[
d_m=\min_{\mathbf{a}\in\mathcal{A}_{OOD}}
\|\mathbf{p}_m-\mathbf{a}\|_2^2,
\]
where $\mathbf{p}_m\in P$ denotes the probability vector of candidate $o_m$. At each iteration, the next anchor is selected as
\[
\mathbf{a}^{ood}
=
\arg\max_{o_m\in\mathcal{O}}
d_m.
\]
After adding this anchor to $\mathcal{A}_{OOD}$, the distances $d_m$ are updated by comparing every candidate with the newly selected anchor and retaining the minimum distance. This process is repeated until $\Omega$ anchors have been selected.

The parameter $\Omega$ controls the granularity of this representation. A small value may fail to capture important OOD regions, whereas a larger value allows modeling a broader portion of the OOD space at the expense of selecting anchors from nearby regions. The effectiveness of this strategy ultimately depends on the quality of the candidate set $\mathcal{O}$, which in turn relies on the reliability of the initial OOD scores used to construct it.

The resulting set is denoted by
\(
\mathcal{A}_{OOD}=
\{\mathbf{a}^{ood}_1,\ldots,\mathbf{a}^{ood}_\Omega\}.
\)
Finally, we define the complete anchor set as
\[
\mathcal{A}=
\mathcal{A}_{ID}\cup\mathcal{A}_{OOD}.
\]

\paragraph{Support set construction and probability recomputation} In addition to selecting the anchors, we construct a support set for each anchor to guide the subsequent refinement stage. Once again, since we lack knowledge of the OOD classes, the ID and OOD support sets are selected using different strategies.

For the ID set, the idea is to cover the space using samples with higher confidence of being in each class. Then, the support set is formed by selecting the top-$k$ samples with the highest assignment scores in $\mathbf{P}$ for the corresponding class, following the same ranking procedure used during ID anchor selection. For the OOD set, each support group consists of the anchor itself and its $k-1$ nearest samples, measured by the Euclidean distance in the $\mathbf{P}$ space. In this case, the goal is to cover the space around the anchor, since there is no class to represent it. Also, this selection does not account for repeated samples, so there may be some in these different support sets.

Formally, the support set is denoted by
\(
\mathcal{G},
\)
where each $\mathcal{G}_i$ contains $k$ samples that serve as pseudo-labeled support samples during the subsequent refinement stage. The parameter $k$ controls the number of samples that receive higher weight in the refinement process. With a small number of samples, the space may not be fully covered. However, a higher value increases the likelihood of an incorrect assignment.

Since the selected anchors provide an initial representation of both the ID and OOD regions, we recompute the assignment probabilities by measuring the cosine similarity between the CLIP image embeddings of every sample in $\mathcal{U}$ and every anchor in $\mathcal{A}$, followed by a softmax normalization. This produces the updated probability matrix
\[
\mathbf{Z}_0\in
\mathbb{R}^{N\times (K+\Omega)}
\]
which contains the probability that each sample belongs to each of the ID classes and OOD pseudo-classes.

\paragraph{Probability refinement} To refine sample-wise assignments and improve ID/OOD separability, we adapt the Gaussian Mixture Model (GMM)-based clustering proposed in TransCLIP~\cite{transclip_2024}, originally designed for closed-set classification. Our contribution lies in three key modifications. First, we omit the graph Laplacian regularization, since the transductive logits already capture the structure of the test data. Second, while TransCLIP assumes a closed, fixed label space, we model an open-set scenario, treating ID and OOD anchors as pseudo-classes and their support sets as soft few-shot samples. Thirdly, we use the anchor-based $\mathbf{Z}_0$ to guide and constrain the optimization of $\mathbf{Z}$, rather than the original closed-set and misaligned CLIP probabilities.

Let
\[
\Theta=\{\boldsymbol{\mu}_i,\boldsymbol{\Sigma}_i\}_{i=1}^{|\mathcal{A}|}
\]
denote the Gaussian parameters associated with each anchor. Given the initial probability matrix $\mathbf{Z}_0$, the objective is to jointly estimate the posterior assignment matrix $\mathbf{Z}$ and the Gaussian parameters by minimizing

\begin{equation}
\min_{\Theta,\mathbf{Z}}
-
\sum_{n=1}^{N}
\sum_{i=1}^{|\mathcal{A}|}
Z_{n,i}
\log
\mathcal{N}
(
\mathbf{u}_n
|
\boldsymbol{\mu}_i,
\boldsymbol{\Sigma}_i
)
+
D_{KL}
(
\mathbf{Z}
\|
\mathbf{Z}_0
)
\label{suppeq:objective}
\end{equation}

where the first term maximizes the Gaussian likelihood of the assignments, while the KL-divergence regularizes the refined probabilities toward the initial assignments.

The optimization is performed using Expectation-Maximization (EM). During the E-step, the posterior assignment probabilities are updated according to

\begin{equation}
Z_{n,i}
=
\frac{
Z^{0}_{n,i}
\exp\!\left(\ell_{n,i}/\tau\right)
}{
\sum_{j=1}^{|\mathcal{A}|}
Z^{0}_{n,j}
\exp\!\left(\ell_{n,j}/\tau\right)
}
\label{suppeq:z_update}
\end{equation}

where

\[
\ell_{n,i}
=
\log
\mathcal{N}
(
\mathbf{u}_n
|
\boldsymbol{\mu}_i,
\boldsymbol{\Sigma}_i
)
\]

is the Gaussian log-likelihood and $\tau$ is a temperature parameter (50 by default).

In the original TransCLIP formulation, the E-step also includes a graph Laplacian regularization term that propagates assignments via an affinity matrix constructed from the query and support samples. Since our method already exploits the structural information of a transductive classifier, we omit the graph regularization term and rely exclusively on $\mathbf{Z}_0$ as the prior distribution. The KL-divergence is also modified as, in the original, it is attached to the CLIP assignment matrix, whereas in our formulation it is attached to the new assignment matrix generated using the anchors. The original formulation also included a parameter called $\lambda$, which only makes sense in a few-shot evaluation, and we do not include it in our adaptation.

During the M-step, the Gaussian parameters
$\Theta=\{\boldsymbol{\mu}_i,\boldsymbol{\Sigma}\}_{i=1}^{|\mathcal{A}|}$
are updated by maximizing the expected complete-data likelihood while incorporating the pseudo-labeled support groups. We adapted the few-shot formulation of TransCLIP to use the pseudo-support samples, whereas each support group
$\mathcal{G}_i$
is treated as the support set associated with anchor $i$.

The Gaussian means are updated in closed form as

\begin{equation}
\boldsymbol{\mu}_i=
\frac{
\sum_{n=1}^{N} Z_{n,i}\mathbf{u}_n
+
\frac{\gamma}{|\mathcal{G}_i|}
\sum_{\mathbf{g}\in\mathcal{G}_i}\mathbf{g}
}
{
\sum_{n=1}^{N} Z_{n,i}
+
\gamma
},
\label{eq:mu_update}
\end{equation}

where $\gamma$ controls the contribution of the support samples. Larger values of $\gamma$ force the Gaussian mean to remain closer to the support samples, whereas $\gamma=0$ reduces the update to the standard EM estimate based solely on the unlabeled assignments. That is why we choose $\gamma = 0.2$, the largest value considered in the original TransCLIP.

Then, a single diagonal covariance matrix is shared across all classes and updated as

\begin{equation}
\begin{gathered}
\operatorname{diag}\left(\boldsymbol{\Sigma}\right) = \\[6pt]
\frac{
\displaystyle
\sum_{i=1}^{|\mathcal{A}|}
\sum_{n=1}^{N}
Z_{n,i}
(\mathbf{u}_n-\boldsymbol{\mu}_i)^2
+
\gamma
\sum_{i=1}^{|\mathcal{A}|}
\frac{1}{|\mathcal{G}_i|}
\sum_{\mathbf{g}\in\mathcal{G}_i}
(\mathbf{g}-\boldsymbol{\mu}_i)^2
}{
\displaystyle
\sum_{i=1}^{|\mathcal{A}|}
\sum_{n=1}^{N}
Z_{n,i}
+
\gamma|\mathcal{A}|
}
\end{gathered}
\label{eq:sigma_update}
\end{equation}
The E-step in Eq.~(\ref{suppeq:z_update}) and the closed-form M-step updates in Eqs.~(\ref{eq:mu_update}) and~(\ref{eq:sigma_update}) are alternated for $T_{\mathrm{EM}}=10$ iterations.

\paragraph{OOD scoring} After the refinement stage, the assignment matrix $\mathbf{Z}$ contains the confidence of every sample with respect to all ID and OOD anchors. During the refinement stage, it is expected that the OOD samples increase their probabilities for the pseudo-classes represented by the OOD anchors. Since we are not modeling OOD classes but the OOD space, we computed the sum of the probabilities of all pseudo-OOD classes as the OOD score.
As the first $|\mathcal{A}_{ID}|$ columns correspond to the ID anchors and the remaining columns correspond to the OOD anchors, we define the final OOD score of sample $\mathbf{u}_n$ as
\begin{equation}
s_{\mathrm{OOD}}(\mathbf{u}_n)
=
\sum_{i=|\mathcal{A}_{ID}|+1}^{|\mathcal{A}|}
Z_{n,i}
\label{suppeq:ood_score}
\end{equation}
$s_{\mathrm{OOD}}$ ranges from 0 to 1. A larger $s_{\mathrm{OOD}}$ indicates that the sample is more likely to be OOD than to belong to a known class. For evaluation, we use $-s_{\mathrm{OOD}}$ as the score, treating the OOD set as negative.

\section{Experimental set-up}\label{suppsec:xpsetup}

\subsection{CLIP model and pre-processing}\label{app:sec:clip}

We use the OpenAI CLIP weights and implementation, with ViT-B/16 as the default backbone (used to report results in the main paper). In the ablations (results below), we also evaluate other OpenAI CLIP backbones: RN50, ViT-B/32, and ViT-L/14, as well as other backbones and pre-training weights from the \verb|open_clip| library~\cite{openclip_2021}: ViT-H/14 trained on 
DFN5B
~\cite{dfn_2023}
CoCa models trained on Laion2B
~\cite{coca_2022,laion-5b}, EVA models~\cite{eva02_2024}, and ConvNext-XXLarge trained on Laion2B
~\cite{convnext_2022,laion-5b}.

For fair comparison, we use the same CLIP library, weights, pre-processing and basic prompt template ( \verb|'a photo of a {}.'|) for all baselines and \ourapproach\ (except baselines or variants which explicitly rely on LLM descriptions - see below). 
Listing~\ref{lst:clip-preprocess} shows the default CLIP pre-processing we use.

\begin{listing}
\caption{CLIP pre-processing}
\label{lst:clip-preprocess}
\vspace{4mm}
\begin{lstlisting}[
  language=Python,
  tabsize=2,
  breaklines=true,
  frame=lines,
]
Compose([
Resize(224, interpolation=BICUBIC),
CenterCrop(224),
_convert_image_to_rgb,
ToTensor(),
Normalize(
    (0.48145466, 0.4578275, 0.40821073),
    (0.26862954, 0.26130258, 0.27577711)
),
])
\end{lstlisting}
\end{listing}

\subsection{Evaluation metrics}

Let $\mathcal{U}$ be the test set containing a mix of ID and OOD samples  $\mathcal{U} = \mathcal{U}_{ID} \cup \mathcal{U}_{OOD}$. Each ID sample is associated with a ground truth label $y \in \{1,\dots,K\}$ corresponding to one of the $K$ known/ID classes. For OOD detection, we also define a binary label over the entire test set indicating if a sample is ID or OOD, treating ID samples as the positive class following the recommendation of~\cite{beyond-auroc_2023}: \[o_n = \begin{cases} 1, & \mathbf{u_n} \in \mathcal{U}_{\mathrm{ID}},\\ 0, & \mathbf{u_n} \in \mathcal{U}_{\mathrm{OOD}}. \end{cases}\]
Each method produces, for each sample $\mathbf{u}_n\in\mathcal{U}$, a predicted ID class $\hat{y}_n \in \{1,\dots,K\}$ and a continuous OOD score $s_n = S_{\mathrm{OOD}}(\mathbf{u}_n)$. Since some methods assign higher scores to OOD samples while others assign lower scores, we standardize all methods such that a lower score indicates a higher likelihood of being OOD. To maximize open-set recognition performance, the method should consistently assign lower OOD scores to samples in $\mathcal{U_{OOD}}$ than to samples in $\mathcal{U_{ID}}$, while also correctly classifying the samples in $\mathcal{U_{ID}}$. 

In practice, the predicted OOD score $s_n$ is binarized by applying a threshold $T$, indicating whether the sample $\mathbf{u}_n$ was detected as ID: \[\hat{o}_n = \begin{cases} 1, & s_n \geq T,\\ 0, & \mathrm{otherwise}. \end{cases}\]
We evaluate performance using the following metrics:

\paragraph{ACC\textsubscript{ID}}: standard classification accuracy computed over all ID samples, regardless of the OOD prediction.

\[
\mathrm{ACC}_{ID}
=
\frac{1}{|\mathcal{U_{ID}}|}
\sum_{\mathbf{u}_n\in\mathcal{U_{ID}}}
\mathbf{1}(\hat{y}_n=y_n).
\]
A perfect classifier has an ACC\textsubscript{ID} of 1. 

\paragraph{AUROC} (Area Under the ROC curve), which evaluates OOD detection at all possible thresholds.
\[
\mathrm{AUROC}
=
\int_{-\infty}^{\infty}
\mathrm{TPR}(T)\,
d\,\mathrm{FPR}(T),
\]where TPR(T) and FPR(T) are the True Positive Rate and False Positive Rate computed over all samples in $\mathcal{U}$, comparing $\hat{o}_n$ and $o_n$ at threshold T. A perfect OOD detector has an AUROC of 1.

\paragraph{FPR@95TPR} also evaluates OOD detection but at a specific threshold. It is the False Positive Rate $\mathrm{FPR}(T_{95})$ over all samples in $\mathcal{U}$ measured at the specific threshold
$T_{95}$ satisfying
\[
\mathrm{TPR}(T_{95})=0.95
\] Note that this threshold $T_{95}$ only depends on scores assigned to positive (ID) samples. Simply put, the FPR@95TPR measures the ratio of OOD samples which were falsely flagged as ID, given that 95\% of ID samples are correctly flagged as ID. A perfect OOD detector has an FPR@95TPR of 0. 

\paragraph{ACC@95} measures the classification accuracy, but at the same specific OOD detection threshold as FPR@95TPR, thus discarding all samples with $s_n < T_{95}$ (detected as OOD). Let $\mathcal{A}$ be the set of accepted samples: $\mathcal{A} = \{n | s_n \geq T_{95}\}$ (which may contain a mix of ID and OOD samples) and let $c$ be a binary correctness indicator, which penalizes both misclassification of ID samples \textbf{and} false acceptance of OOD samples:
\[
c_n = \begin{cases}
    1, & \hat{o}_n = o_n = 1, \hat{y}_n = y \\
    0, & \mathrm{otherwise}
\end{cases}
\]
We compute
\[
\mathrm{ACC@95}
=
\frac{1}{|\mathcal{A}|}
\sum_{n\in\mathcal{A}} c_n
\]
This metric provides a less optimistic measure of classification accuracy than ACC\textsubscript{ID}, as it does not assume that every classified sample is ID: it also penalizes OOD samples that slipped through the detector. A perfect classifier and OOD detector have an ACC@95 of 1.

\subsection{Datasets and classnames}\label{app:sec:data}

Table~\ref{tab:classnames} lists the classnames for every ID dataset in our experiments (except ImageNet-1K, due to space). The code includes the file list for every ID and OOD set used in the experiments (as txt files) and the dataloading procedure. 

\paragraph{ImageNet Protocols P1} For the experiment in Figure 2 (main text), we use the open-set P1 split provided by~\cite{open-set-protocols_2023}, where all 116 ImageNet1K dog classes are treated as ID (5800 images). The protocol defines 166 "unknown" classes (non-animal classes) and 67 "negative" classes (other 4-legged animals), which we combined into a single OOD set of 11650 images.

\paragraph{OpenOOD ImageNet1K and ImageNet200} We use the ImageNet1K~\cite{ILSVRC15} test split provided by OpenOOD~\cite{openood_1.5_2023}, containing 45000 images. As classnames, we use the ImageNet1K classnames from OpenAI CLIP (which is standard in the zero-shot OOD detection literature), except that we fix 2 duplicate classnames: both n03773504 and n04008634 are mapped to "missile", and both n04356056 and n04355933 are mapped "sunglasses", which is problematic for evaluation. We instead map n04355933 to "sunglass" and n04008634 to "projectile", based on the original ILSVRC2012 synsets.

For ImageNet200, we use the 9000 images from the ImageNet200 test split provided by OpenOOD~\cite{openood_1.5_2023}. As classnames, we use the same source as for ImageNet1K above.

Following OpenOOD, we use the same set of OOD datasets for ImageNet1K and ImageNet200: SSB-Hard~\cite{semantic-shift-benchmark_2022}, NINCO~\cite{ninco-2023}, iNaturalist~\cite{inaturalist-2018}, Textures~\cite{dtd-2014} and OpenImage-O~\cite{vim-2022}. These OOD datasets were curated to not have any semantic overlap with ImageNet1K.

\paragraph{Semantic Shift Benchmark (SSB)} This benchmark~\cite{semantic-shift-benchmark_2022} provides curated open-set splits for multiple fine-grained recognition datasets: ImageNet, CUB~\cite{wah2011caltech}, FGVC-Aircraft~\cite{maji13fine-grained} and Stanford Cars~\cite{stanfordcars_2013}. Since ImageNet1K + SSB-Hard is already in the OpenOOD benchmark, we use the other 3 datasets. For every dataset, SSB provides easy, medium, and hard sets of unknown classes, which we combine into a single OOD dataset. For instance, for FGVC-Aircraft, we treat the 50 known classes as ID, and the 50 easy, medium and hard open-set classes as OOD. 

\paragraph{OOD Detection Benchmark (OODDB)} This benchmark by~\citet{ooddb-benchmark_2024} provides random open-set splits for multiple datasets: DomainNet, Textures, PatternNet, Stanford Cars, SUN. Since natural object-centric images are already well represented in the other benchmarks, we focus on PatternNet (satellite images) and Textures. These two datasets have been shown to be challenging for zero-shot OOD detection in prior work~\cite{cooked_2025}. For these two datasets, OODDB provides 3 random open-set splits (with an equal number of ID and OOD samples in each split). We use split 0 in our experiments, similar to~\cite{cooked_2025}.

\subsection{OOD subsets and mixing}

In Figure 2 and Figure 4 (main text), we create OOD sets to systematically evaluate robustness. We describe them below, and file-lists for these mixed and subsampled OOD datasets are provided in the code, ensuring that the experiments can be reproduced.

\paragraph{Figure 2} For this experiment, we use the ImageNet P1 ID/OOD dataset as a starting point. The ID dataset stays fixed, and we vary the size of the OOD dataset by randomly sampling a given fraction of the original OOD dataset. We sweep the following fractions: \{0.1, 0.2, 0.3, 0.4, 0.5, 0.6, 0.7, 0.8, 0.9\}. For each fraction, we create 3 different versions by varying the random seed. We also evaluate the models in the closed-set setting (fraction of 0, no OOD samples in the test set) and on the original OOD dataset (fraction of 1.0, all 11650 OOD samples in the test set). For fractions 0 and 1, the models are run repeatededly with 3 random seeds, such that for every model we obtain 3 datapoints for every fraction $\in [0,1]$. We report the average performance across the 3 seeds.

\paragraph{Figure 4} For this experiment, we use the 5 OpenOOD ImageNet200 ID/OOD pairs (ImageNet200 as ID + SSB-Hard/NINCO/iNaturalist/Textures/OpenImage-O as OOD) as a starting point. We create a single OOD dataset called \textbf{OOD-Mix} by randomly sampling 5000 images from each of the 5 OOD datasets (totalling 25000 images), thus ensuring a diverse and equal representation of different OOD sources. We then vary the size of OOD-Mix similarly to Figure 2, with fractions \{0.01, 0.05, 0.1, 0.2, 0.3, 0.4, 0.5, 0.6, 0.7, 0.8, 0.9\} sampled randomly, with 3 seeds per fraction. We also include evaluation over the full OOD-mix (fraction of 1.0), with 3 repeated model runs (different seeds). We report average performance across the 3 seeds for each fraction.

\subsection{Inductive OOD detection baselines}

Here we include implementation details for the zero-shot OOD detection baseline in our experiments. Note that these baselines are inductive: the OOD score assigned to an image does not depend on other images in the test set. We aimed to include a diverse and representative set of state-of-the-art approaches that do not rely on external models beyond the VLM itself.

\paragraph{MCM~\cite{mcm_clip_2022}} Following the official implementation, we implement MCM by applying softmax with a temperature of 1 to CLIP logits, and taking the maximum class probability per sample as OOD score. CLIP logits are the cosine similarities between l2-normalized image and text features.

\paragraph{GL-MCM~\cite{gl_mcm_2025}} We use the official Github implementation with default hyper-parameters (Listing~\ref{lst:glmcm-params}).

\begin{listing}[h]%
\caption{GL-MCM parameters}
\label{lst:glmcm-params}
\vspace{4mm}
\begin{lstlisting}[
  language=Python,
  tabsize=2,
  breaklines=true,
  frame=lines,
]
"T": 1   # temp. for CLIP logits
"lambda_local": 0.5  # weight for local score
\end{lstlisting}
\end{listing}

\paragraph{NegLabel~\cite{neglabel-2024}} We use the official Github implementation for both concept mining and OOD scoring, with default hyper-parameters except the use of a single default template (cf. Listing~\ref{lst:neglabel-params}). We generate a set of negative concepts/labels for every ID dataset in our experiments, using the WordNet subset provided in the official repository as a wordbank. 

\begin{listing}[h]
\caption{NegLabel parameters}
\label{lst:neglabel-params}
\vspace{4mm}
\begin{lstlisting}[
  language=Python,
  tabsize=2,
  breaklines=true,
  frame=lines,
]
# negative label generation parameters
wordnet_database='./txtfiles/',
prompt_templates=['a photo of a {}.'],
txt_exclude=None,
neg_subsample=-1,
neg_topk=0.15,
emb_batchsize=1000,
prompt_idx_pos=0,
prompt_idx_neg=0,
exclude_super_class=None,
pencentile=0.95,
pos_topk=None

# OOD detection parameters
t=1,  # Note: t = 1 means temperature is set to 0.01. See mmcls/models/classifiers/multi_modal.py L.188. 
\end{lstlisting}
\end{listing}

\paragraph{CLIPScope~\cite{clipscope_2025}} We use the official Github implementation for both concept mining and OOD scoring with default hyper-parameters (cf Listing~\ref{lst:clipscope-params}). We generate a set of negative/OOD concepts/labels for every ID dataset in our experiments using all the nouns in WordNet as a wordbank.

\begin{listing}[h]
\caption{CLIPScope parameters}
\label{lst:clipscope-params}
\vspace{4mm}
    \begin{lstlisting}[
  language=Python,
  tabsize=2,
  breaklines=true,
  frame=lines,
]
# negative label generation parameters
nltk.download("wordnet")

nouns = list({
    lemma.name().replace("_", " ")
    for synset in wn.all_synsets(pos=wn.NOUN)
    for lemma in synset.lemmas()
})

eta=0.05 # 5-th percentile of the negative cosine similarities, used to define distance for each OOD label to the ID labels 

# OOD scoring parameters
k=5000 # used to select the top-k and bottom-k OOD labels

    \end{lstlisting}
\end{listing}

\paragraph{LogitGap~\cite{logitgap-2025}} We use the official Github implementation with default hyper-parameters (cf Listing~\ref{lst:logitgap-params}). 
\vspace{4mm}
\begin{listing}[h]
 \caption{LogitGap parameters}
 \label{lst:logitgap-params}
 \vspace{4mm}
     \begin{lstlisting}[
  language=Python,
  tabsize=2,
  breaklines=true,
  frame=lines,
]
     "score": "logitgap_topN"
     "method": "zsclip"
     k=1, topn=0.2*num_classes
     \end{lstlisting}
\end{listing}

\subsection{Transductive classification baselines}

Here we include implementation details for the CLIP-based transductive classification baselines in our experiments. We consider state-of-the-art methods designed to perform transductive inference over the entire test set, excluding those that do not leverage the full test set. Since these methods were originally designed for closed-set classification, none provides an explicit OOD scoring mechanism. To adapt them to the open-set setting, we use the classification logits or probabilities produced by each method, taking the maximum across classes for each sample as an OOD score (higher $\rightarrow$ more ID). This corresponds to taking the Maximum Softmax Probability (MSP)~\cite{msp-2017} or MaxLogit~\cite{hendrycks2019scaling}, if the classifier returns probabilities or logits, respectively.

\paragraph{InMap~\cite{inmap_2023}} We use the official Github implementation with default hyper-parameters (Listing~\ref{lst:inmap-params}).

\begin{listing}[h]%
\caption{InMaP parameters}%
\label{lst:inmap-params}%
\vspace{4mm}
\begin{lstlisting}[
  language=Python,
  tabsize=2,
  breaklines=true,
  frame=lines,
]
"iters_proxy": 2000
"iters_sinkhorn": 20
"lr": 10
"tau_t": 0.01
"tau_i": 0.04
"alpha": 0.6
"gamma": 0.0
\end{lstlisting}
\end{listing}

\paragraph{EM-Dirichlet~\cite{em-dirichlet_2024}} We use the official Github implementation with default hyper-parameters (Listing~\ref{lst:hardem-params}).

\begin{listing}[h]%
\caption{EM-Dirichlet parameters}%
\label{lst:hardem-params}%
\vspace{4mm}
\begin{lstlisting}[
  language=Python,
  tabsize=2,
  breaklines=true,
  frame=lines,
]
T = 30 # temp. for CLIP logits

iter = 10 
lambd = int(num_classes / 5) * n_query
eps = 1e-15
iter_mm = 1000 
\end{lstlisting}
\end{listing}

\paragraph{InMap+Frolic~\cite{frolic_2024}}  We use the official Github implementation. Since the implementation is very incomplete, we did our best to fill the missing functions using other Github repositories.

\begin{listing}[h]%
\caption{Frolic parameters}%
\label{lst:frolic-params}%
\vspace{4mm}
\begin{lstlisting}[
  language=Python,
  tabsize=2,
  breaklines=true,
  frame=lines,
]
"iters_proxy": 2000
"iters_sinkhorn": 20
"lr": 10
"tau_t": 0.01
"tau_i": 0.04
"alpha": 0.6
"gamma": 1.0
\end{lstlisting}
\end{listing}

\begin{listing}[h]%
\caption{ADAPT parameters}%
\label{lst:adapt-params}%
\vspace{4mm}
\begin{lstlisting}[
  language=Python,
  tabsize=2,
  breaklines=true,
  frame=lines,
]
"cbank_size": 6 # knowledge bank size L
"alpha": 0.9 # alpha for EMA
"CLIPlogits_T": 100 # temp. for CLIP logits
custom_scale = { # dataset-specific
    "imagenet_p1": 20.0,
    "imagenet1k": 20.0,
    "imagenet200": 20.0,
    "ooddb_patternnet_0": 100.0,
    "ssb_cub": 100.0,
    "ssb_fgvc_aircraft": 100.0,
    "ssb_stanford_cars": 60.0,
    "ooddb_dtd_0": 60.0,
}
\end{lstlisting}
\end{listing}

\paragraph{ADAPT~\cite{adapt-transductive-clip_2025}} We use the official Github implementation with default hyper-parameters (Listing~\ref{lst:adapt-params}). For the dataset-specific scale parameter, we selected reasonable values for our datasets based on the already provided (e.g. we used the same value for PatternNet as for EuroSAT, and we use the same value for ImageNet variants as for ImageNet1K).

\paragraph{StatA~\cite{stata_2025}} We use the official Github implementation with default hyper-parameters (Listing~\ref{lst:stata-params}).

\begin{listing}[h]%
\caption{StatA parameters}%
\label{lst:stata-params}%
\vspace{4mm}
\begin{lstlisting}[
  language=Python,
  tabsize=2,
  breaklines=true,
  frame=lines,
]
'alpha': 1.0,
'lambda_y_hat': 1,
'lambda_laplacian': 1.0,
'n_neighbors':3,
'soft_beta': False
\end{lstlisting}
\end{listing}

\paragraph{ZLaP~\cite{zlap_2024}}
We use the official Github implementation with default hyper-parameters (Listing~\ref{lst:zlap-params}).

\begin{listing}[h]%
\caption{ZLaP parameters}%
\label{lst:zlap-params}%
\vspace{4mm}
\begin{lstlisting}[
  language=Python,
  tabsize=2,
  breaklines=true,
  frame=lines,
]
'k': 5,
'gamma': 5.0,
'alpha': 0.3
\end{lstlisting}
\end{listing}

\paragraph{TransCLIP~\cite{transclip_2024}} We use the implementation inside GTA-CLIP GitHub repository,  with default hyper-parameters (Listing~\ref{lst:tranclip-params}).

\begin{listing}[!h]%
\caption{TransCLIP parameters}%
\label{lst:tranclip-params}%
\vspace{4mm}
\begin{lstlisting}[
  language=Python,
  tabsize=2,
  breaklines=true,
  frame=lines,
]
'n_neighbors': 3
'max_iter': 10
'lambda': 1
'gamma': 0
\end{lstlisting}
\end{listing}

\paragraph{GTA-CLIP~\cite{gta-clip_2025}} We use the official Github implementation with default hyper-parameters (Listing~\ref{lst:gta-params}).

\begin{listing}[!h]%
\caption{GTA-CLIP parameters}%
\label{lst:gta-params}%
\vspace{4mm}
\begin{lstlisting}[
  language=Python,
  tabsize=2,
  breaklines=true,
  frame=lines,
]
'n_neighbors': 3
'max_iter': 10
'lambda': 1
'gamma': 0
'EPOCHS': 30
'optimizer' = optim.AdamW([
        {'params': main_parameters, 'lr': 2e-7, 'weight_decay' : 1e-4},
        {'params': [clip_model.text_projection, clip_model.visual.proj], 'lr': 1e-6, 'weight_decay' : 1e-4},
        ], betas=(0.9,0.98),eps=1e-6) 
\end{lstlisting}
\end{listing}

In the official implementation of GTA-CLIP, the reported accuracy corresponds to the best performance achieved throughout optimization on the test set:
\vspace{4mm}
\begin{lstlisting}[
  language=Python,
  tabsize=2,
  breaklines=true,
  frame=lines,
]
acc_i = cls_acc(z, query_labels)
if acc_i > acc:
    acc = acc_i
\end{lstlisting}
Consequently, the final result is the maximum test accuracy observed across all epochs. We consider this unfair, as it requires access to test labels (to assess test set performance), which are unavailable in practice. To ensure a consistent evaluation protocol across all methods, we instead report accuracy and OOD detection performance using the model accuracy obtained at the final epoch.

In addition to class-wise LLM descriptions/attributes (described in the next section), GTA-CLIP relies on LLM-generated expanded attribute lists that distinguish pairs of commonly confused classes. The official repository only provides these for a limited subset of datasets and class pairs. Therefore, we followed a similar procedure to generate attributes for all ID class pairs across the 8 ID datasets in our experiments. For this, we used the following model, parameters, and prompt shown in Listing~\ref{lst:gtaclip-llama}.

\begin{listing}[!h]
    \caption{GTA-CLIP class pair attributes, generated using the ollama library}\label{lst:gtaclip-llama}
\vspace{4mm}
\begin{lstlisting}[
  language=Python,
  tabsize=2,
  breaklines=true,
  frame=lines,
  literate={•}{{\textbullet}}1
]
messages = [{
"role": "user",
"content": "I have the following attributes for " + pairs_c[0] + " as:\n" + attr_list_0 + "\n\nI have the following attributes for " + pairs_c[1] + " as:\n" + attr_list_1 + "\n\n Provide an exhaustive list of the most distinguishable attributes for " + c_i + " which are useful to differentiate it from " + other_c + ". Provide attributes in the same format as given above. While the new attributes should help to differentiate between these two classes, the texts themselves should only contain " + c_i + " and not " + other_c + ". Please provide the attributes as a bulleted list with • ."
}]

chat(model="llama3.1:8b", messages=messages, options={"temperature": 0.0, "max_tokens": 1000, "seed": 42})

response_parsed = response.message.content
texts_c_i = re.findall(r"• (.+)", response_parsed)
                
\end{lstlisting}

\end{listing}

\paragraph{D2O~\cite{d2o_2026}} We use the official Github implementation,  with default hyper-parameters (Listing~\ref{lst:td2o-params}).

\begin{listing}[!h]%
\caption{D2O parameters}%
\label{lst:td2o-params}%
\vspace{4mm}
\begin{lstlisting}[
  language=Python,
  tabsize=2,
  breaklines=true,
  frame=lines,
]
"bank_size": 6 # the bank size L
"alpha": 0.9 # the alpha for EMA
"prior": "logits" # ADAPT prior used in the closed-form fusion
"gamma_env": 0.1 # for all datasets, except dtd with 0.01
'cpen_max_samples': 128
'cpen_shrinkage': 0.1
'cpen_var_ratio': 0.6
'cpen_max_rank': 16
'cpen_min_mp_ratio': 0.05
'cpen_style_dim': 8
'cpen_lambda_proj': 0.4
'cpen_max_clusters': 16
'cpen_min_cluster_count': 5
'env_rho': 0.05
'env_max_abs': 2.0
\end{lstlisting}
\end{listing}

\paragraph{Conf-OT~\cite{confot_2026}} We use the official Github implementation,  with default hyper-parameters (Listing~\ref{lst:confot-params}). Unlike the other baseline methods, Conf-OT relies on a calibration set to estimate the marginal label distribution. We therefore use part of the test set for this, providing the ID class label counts to the method (a form of privileged information). Classification predictions and OOD scores are obtained on the full test set, for one-to-one comparison for the other methods.

\begin{listing}[!h]%
\caption{Conf-OT parameters}%
\label{lst:confot-params}%
\vspace{4mm}
\begin{lstlisting}[
  language=Python,
  tabsize=2,
  breaklines=true,
  frame=lines,
]
'epsilon': 1.0 # Entropic multiplier term (temp. scaling)
'ot_iters': 3 # Iterations during OT cost matrix adjustment
'observed_marginal': True

# Conformal prediction hyperparameters
'alpha': 0.1 # Value for the desired coverage.
'ncscore': 'lac' # Non-conformity score

# Experimental setting (data) hyperparameters
'p': 0.5 #Percentage of calibration data
\end{lstlisting}
\end{listing}

\subsection{LLM descriptions}

GTA-CLIP, Frolic, and certain variants of ZLaP, ADAPT, and D2O rely on LLM descriptions for each ID class. Since some of our ID datasets do not have publicly available descriptions, we generate new CuPL descriptions (from~\citet{cupl_2023}) for every ID dataset using a recent open-weight Mistral model, Mistral Large 3~\cite{mistralai2025mistrallarge3}. 

Specifically, we use the \verb|mistral-large-2512| via Mistral AI Studio with the parameters in Listing~\ref{lst:mistral-params}. Table~\ref{tab:prompt_templates} lists the prompt templates used for each ID dataset, which are largely based on the CuPL handwritten prompt templates described in the supplementary of~\citet{cupl_2023}. Following CuPL, for each ID class we generate 10 descriptions per prompt template (totaling between 20 and 90 descriptions per class, depending on the dataset).

\begin{listing}[h]%
\caption{LLM description generation parameters for a given ID class name}%
\label{lst:mistral-params}
\vspace{4mm}
\begin{lstlisting}[
  language=Python,
  tabsize=2,
  breaklines=true,
  frame=lines,
]
"max_tokens": 50,  
"temperature": 1.5,  
"top_p": 1.0,  
"messages": [
{
    "role": "system",  
    "content": "Be concise in your response (max 50 words). Only include a single sentence containing what you are describing and the most important details, with no special formatting." 
},
{
    "role": "user",  
    "content": prompt_template
}
]
\end{lstlisting}

\end{listing}

The number of tokens used for description generation adds up to approximately 5.84 million tokens, with a cost of 4.76 euro. For reproducibility, the descriptions and the scripts used to generate them are included in the released code.

\subsection{Computing infrastructure} We run experiments (TACO and baselines) on two HPC clusters, one with a NVIDIA H100 GPU (CUDA 13.0) and dual Intel Xeon Platinum 8480C processors, and another with a NVIDIA B200 GPU (CUDA 13.4) and dual AMD EPYC 9655 processors. Full software requirements and instructions for running TACO are included in the released code.

\section{Main results}\label{suppsec:rawres}

Tables~\ref{tab:results_raw_ImageNet-1K},~\ref{tab:results_raw_ImageNet-200}, and~\ref{tab:results_raw_PatternNet_Textures_FGVC-Aircraft_Stanford_Cars_CUB} show the results of our approach and baselines on each individual test set (average across 3 seeds/runs).  Like in the main paper, the top-3 values per section are highlighted in green (darker $\rightarrow$ better), the bottom-3 values per section are highlighted in red (darker $\rightarrow$ worse).

\paragraph{Statistical tests} To compare TACO with the strongest baseline ZLaP, we use the Almost Stochastic Order (ASO) test \citep{del2018optimal, dror2019deep} as implemented by \citet{ulmer2022deep}, designed to compare the performance of pairs of deep learning models/algorithms without making assumptions about the distribution of performance scores. Given the test $ASO[A>B]$, A can be considered better than B with confidence level $\alpha$  if $\epsilon_{min} < 0.5$. $\epsilon_{min}$ is an upper bound to the violation ratio of the stochastic order. 

We compare the performance of \textbf{TACO variants} (ZLaP + TACO, InMaP+ZLaP + TACO, ZLaP\textsubscript{LLM} + TACO, InMaP+ZLaP\textsubscript{LLM} + TACO) vs. \textbf{ZLaP variants} (ZLaP, InMaP+ZLaP, ZLaP\textsubscript{LLM}, InMaP+ZLaP\textsubscript{LLM}) on each test set, with 3 seeds/runs and 4 CLIP backbones per variant (same backbones as Figure~\ref{fig:ablation_backbones} below). We apply ASO with a confidence level of $\alpha = 0.05$ (before Bonferroni correction to adjust for all pair-wise comparisons), and in Table~\ref{tab:aso_results} we report the resulting $\epsilon_{min}$. 

Looking at Table~\ref{tab:aso_results}, ZLaP variants are not stochastically dominant over TACO variants on any of the test sets (red). TACO variants are stochastically dominant over ZLaP variants (green) on the vast majority of test sets, especially in terms of OOD detection performance (FPR@95).

\begin{table}[h]
\caption{ASO test result ($\epsilon_{min}$) comparing TACO and ZLaP variants on each test set.}
\label{tab:aso_results}
\resizebox{\linewidth}{!}{%
\begin{tabular}{lcccc}
\toprule
 & \multicolumn{2}{c}{FPR@95} & \multicolumn{2}{c}{ACC@95} \\
Dataset pair (ID + OOD) & TACO $>$ ZLaP & ZLaP $>$ TACO & TACO $>$ ZLaP & ZLaP $>$ TACO \\
\midrule
CUB + CUB & \cellcolor{green!20} 0.0181 & \cellcolor{red!20} 1.0000 & \cellcolor{green!20} 0.4208 & \cellcolor{red!20} 1.0000 \\
FGVC-Aircraft + FGVC-Aircraft & \cellcolor{green!20} 0.0864 & \cellcolor{red!20} 1.0000 & \cellcolor{red!20} 0.7164 & \cellcolor{red!20} 1.0000 \\
ImageNet-1K + NINCO & \cellcolor{green!20} 0.0000 & \cellcolor{red!20} 0.9971 & \cellcolor{red!20} 0.6055 & \cellcolor{red!20} 1.0000 \\
ImageNet-1K + OOD-Mix & \cellcolor{green!20} 0.0000 & \cellcolor{red!20} 0.9945 & \cellcolor{green!20} 0.4632 & \cellcolor{red!20} 1.0000 \\
ImageNet-1K + OpenImage-O & \cellcolor{green!20} 0.0000 & \cellcolor{red!20} 0.9932 & \cellcolor{green!20} 0.4018 & \cellcolor{red!20} 1.0000 \\
ImageNet-1K + SSB-Hard & \cellcolor{green!20} 0.0000 & \cellcolor{red!20} 0.9968 & \cellcolor{green!20} 0.0046 & \cellcolor{red!20} 1.0000 \\
ImageNet-1K + Textures & \cellcolor{green!20} 0.0000 & \cellcolor{red!20} 0.9988 & \cellcolor{red!20} 0.5817 & \cellcolor{red!20} 1.0000 \\
ImageNet-1K + iNaturalist & \cellcolor{green!20} 0.0000 & \cellcolor{red!20} 0.9877 & \cellcolor{red!20} 0.9861 & \cellcolor{red!20} 1.0000 \\
ImageNet-200 + NINCO & \cellcolor{green!20} 0.0000 & \cellcolor{red!20} 0.9945 & \cellcolor{green!20} 0.0070 & \cellcolor{red!20} 1.0000 \\
ImageNet-200 + OOD-Mix & \cellcolor{green!20} 0.1400 & \cellcolor{red!20} 1.0000 & \cellcolor{green!20} 0.4767 & \cellcolor{red!20} 1.0000 \\
ImageNet-200 + OpenImage-O & \cellcolor{green!20} 0.0003 & \cellcolor{red!20} 0.9922 & \cellcolor{green!20} 0.0331 & \cellcolor{red!20} 1.0000 \\
ImageNet-200 + SSB-Hard & \cellcolor{green!20} 0.0000 & \cellcolor{red!20} 0.9924 & \cellcolor{green!20} 0.0034 & \cellcolor{red!20} 0.9944 \\
ImageNet-200 + Textures & \cellcolor{green!20} 0.0000 & \cellcolor{red!20} 0.9866 & \cellcolor{green!20} 0.0245 & \cellcolor{red!20} 1.0000 \\
ImageNet-200 + iNaturalist & \cellcolor{green!20} 0.0000 & \cellcolor{red!20} 0.9851 & \cellcolor{green!20} 0.1326 & \cellcolor{red!20} 1.0000 \\
PatternNet + PatternNet & \cellcolor{green!20} 0.4638 & \cellcolor{red!20} 1.0000 & \cellcolor{green!20} 0.3279 & \cellcolor{red!20} 1.0000 \\
Stanford Cars + Stanford Cars & \cellcolor{red!20} 1.0000 & \cellcolor{red!20} 1.0000 & \cellcolor{red!20} 0.9798 & \cellcolor{red!20} 1.0000 \\
Textures + Textures & \cellcolor{green!20} 0.0951 & \cellcolor{red!20} 1.0000 & \cellcolor{red!20} 0.7064 & \cellcolor{red!20} 1.0000 \\
\bottomrule
\end{tabular}}
\end{table}

\section{Ablations and further analysis}\label{suppsec:moreres}

Here we elaborate on the ablations from the main paper, which zoom in on hyperparameter sensitivity, the design of TACO, alternative OOD detectors, anchor selection, compatibility with other backbones, and inference cost. We expand to include not only ZLaP but also other baselines as base classifiers for TACO (InMaP, Frolic, Conf-OT, and TransCLIP), which show similar behavior. The tables show the average across 6 seeds, over all 15 test sets used in the main results.

\subsection{Hyper-parameters}\label{supp:hyperparams}

In Figure~\ref{fig:ablations_k_per_idood} we show the performance of ZLaP + TACO and InMaP+ZLaP + TACO on each test set as a function of $k$, with $k$ ranging from 2 to 50. In Figure~\ref{fig:ablations_omega_per_idood} we jointly sweep the value of $\Omega$ and $\lambda$.
Note that depending on the test set size, some combinations of $\Omega$ and $\lambda$ are invalid and are thus not shown, as $\Omega$ cannot be larger than $\lambda \cdot N$ (N being the number of samples in the test set).

\subsection{Design choices}\label{supp:designchoices}

(A) section in Tables ~\ref{tab:supp:designchoices_results_ZLaP_basic_prompt}, \ref{tab:supp:designchoices_results_InMaP_ZLaP_basic_prompt}, \ref{tab:supp:designchoices_results_InMaP_basic_prompt}, \ref{tab:supp:designchoices_results_ADAPT_basic_prompt}, \ref{tab:supp:designchoices_results_Conf-OT_basic_prompt},~\ref{tab:supp:designchoices_results_Frolic_basic_prompt},~\ref{tab:supp:designchoices_results_TransCLIP_basic_prompt},~\ref{tab:supp:designchoices_results_ZLaP_gpt_prompt},~\ref{tab:supp:designchoices_results_ADAPT_gpt_prompt} shows the benefit of each design choice we made in our approach. 
Detailed explanation of each result:
\begin{itemize}
    \item \textbf{TACO (default):} Represents the default version of our approach used on top of each classifier. It achieves the best overall classification performance.

    \item \textbf{our $\mathbf{Z}$ instead of classifier's $\mathbf{F}$ for classification:} In the default approach, the class prediction is obtained from the classifier output matrix $\mathbf{F}$. In this experiment, we instead predict the class using the refined probability matrix,
    \[
    \hat{y}_n=\arg\max_c Z_{n,c},
    \]
    which is otherwise used only for OOD scoring. The results indicate that this matrix is not sufficiently reliable for ID classification.

    \item \textbf{random sampling instead of FPS:} Instead of selecting the OOD anchors ($\mathcal{A}_{OOD}$) using Farthest Point Sampling (FPS), we randomly sample the anchors without considering their distances (equal probability for all samples of being selected). Although this variant surprisingly sometimes achieves better results than the default, it also exhibits the highest standard deviation across both metrics, indicating it is considerably less stable due to stochasticity.

    \item \textbf{$\mathbf{Z}_0$ for OOD detection:} In this variant, we remove the probability refinement stage and directly use
    \[
    \mathbf{Z}_0 \in \mathbb{R}^{N\times(K+\Omega)},
    \]
    obtained by recomputing the assignment probabilities from the cosine similarity between every sample in $\mathcal{U}$ and every anchor in $\mathcal{A}$. The results show that the refinement stage is essential for achieving the best performance even using a simple transductive inference.

    \item \textbf{max instead of sum in $s_{\mathrm{OOD}}$:} Here, we replace the sum over the OOD probabilities with a maximum, yielding
    \[
    s_{\mathrm{OOD}}(\mathbf{u}_n)=\max_i Z_{n,i}.
    \]
    This modification results in considerably worse performance, indicating that aggregating information across all OOD anchors is more effective.

\end{itemize}

\subsection{Alternative OOD detectors}\label{supp:alternative-ood}

Sections (B), (C), and (D) sections in Tables ~\ref{tab:supp:designchoices_results_ZLaP_basic_prompt}, \ref{tab:supp:designchoices_results_InMaP_ZLaP_basic_prompt}, \ref{tab:supp:designchoices_results_InMaP_basic_prompt}, \ref{tab:supp:designchoices_results_ADAPT_basic_prompt}, \ref{tab:supp:designchoices_results_Conf-OT_basic_prompt},~\ref{tab:supp:designchoices_results_Frolic_basic_prompt},~\ref{tab:supp:designchoices_results_TransCLIP_basic_prompt},~\ref{tab:supp:designchoices_results_ZLaP_gpt_prompt},~\ref{tab:supp:designchoices_results_ADAPT_gpt_prompt}  show the performance of possible alternatives to TACO, with all variants shown (vs. only the strongest variants shown in the main text) and for other base classifiers than ZLaP. All baselines operate on top of transductive classifiers logits/probabilities. Performance is taken as the average performance across 15 test sets across 6 seeds (std. dev is shown for non-deterministic results), with CLIP B/16 as a backbone, as in the main text.

These results confirm the effectiveness of TACO, with no alternative method consistently outperforming TACO. 

Details about the implementations:

\paragraph{Logit-based methods} These methods generate different OOD scores based on the transductive classifier's output. MaxLogit~\cite{hendrycks2019scaling} simply takes the maximum value of each logit. MSP~\cite{msp-2017} takes the maximum softmax probability at temperature 1 (equivalent to MCM). Energy~\cite{liu2020energy} computes LogSumExp using temperature 1. These are well-established post-hoc OOD scoring methods commonly used in the OOD detection literature~\cite{neglabel-2024,openood_1.5_2023}. LogitGap~\cite{logitgap-2025} is explained above, and is a more recent state-of-the-art approach. All are \textit{inductive} methods (each test sample is scored independently of the other). Note that these baselines completely replace TACO.

\paragraph{Distance-based methods} For these approaches, we used the anchors and support set from TACO as reference, and derive an OOD score by comparing each test sample to this reference, inspired by distance-based post-hoc scoring methods~\cite{mds-2018,knn-2022}. The first one fits a Gaussian to the reference samples and computes the Mahalanobis distance of each test-set sample to these references. The second baseline calculates the KL divergence for each sample using either the K-nearest or the K-furthest anchor or support sets as the reference, following the baseline implementation in~\cite{oslo-osr-transductive_2023}. We use K=1 when using anchors and K=5 for support sets.
Note that these baselines still partially rely on TACO's anchor and support set mechanism, but bypass the density modeling.

\paragraph{Outlier detection baselines} We used the implementation from \cite{oslo-osr-transductive_2023} that uses pyod \cite{zhao2019pyod} library. For PCA \cite{sarinnapakorn2003novel}, we used $n\_components=2$, $whiten=True$, and $contamination=0.5$. For k-NN \cite{ramaswamy2000efficient} $n\_neighbors=3$, $method=mean$, and $contamination=0.5$. For iForest \cite{liu2008isolation} $n\_estimators=100$, and $contamination=0.5$. For COPOD \cite{li2020copod}, we used $contamination=0.5$. We keep the remaining hyperparameters at their default values. Note that these baselines completely replace TACO.

\paragraph{Oracle baselines} Section (E) in the tables shows results obtained using \textbf{ground-truth} anchors and support samples, simulating a perfect anchor/support selection. These are privileged upper baselines only meant to contextualize the results, as the selected anchors and support samples are imperfect in practice. For the ID classes, oracle anchors and support samples are randomly selected from true ID samples, taking 1 anchor per ID class and $k$ support samples per ID class. For the OOD set, $\Omega$ anchors are randomly selected from true OOD samples, while the support samples consist of the $k$ closest ground-truth OOD samples to each anchor.

\begin{table}[htbp]
\caption{\textbf{ZLaP}+TACO vs. lower and upper baselines.}
\label{tab:supp:designchoices_results_ZLaP_basic_prompt}
\resizebox{0.95\linewidth}{!}{\begin{tabular}{lcccc}
\toprule
 & Acc. & AUROC & FPR@95 & ACC@95 \\
\midrule
\multicolumn{5}{c}{\textbf{(A) Ablations on TACO's components}} \\
\midrule
\rowcolor{gray!15}
\textbf{TACO (default)} & \textbf{74.33} & \textbf{88.68} & 39.36 & \textbf{58.35} \\
our $\mathbf{Z}$ instead of $\mathbf{F}$ for classification & \textcolor{red}{70.68} & - & - & 55.64 \\
random sampling instead of FPS & - & 88.63 $\pm$ 0.60 & \textbf{38.13} $\pm$ 1.35 & 58.09 $\pm$ 0.45 \\
$\mathbf{Z}_0$ for OOD detection & - & \textcolor{red}{79.21} & 55.28 & 52.66 \\
max instead of sum in $s_{\mathrm{OOD}}$ & - & 83.94 & \textcolor{red}{63.55} & \textcolor{red}{51.27} \\
\midrule
\multicolumn{5}{c}{\textbf{(B) Lower baselines: applying logit-based OOD detection methods to ZLaP}} \\
\midrule
\rowcolor{gray!15}
ZLaP + MaxLogit (default in our eval) & - & \textbf{85.92} & \textbf{50.13} & \textbf{54.56} \\
ZLaP + MSP & - & 85.88 & 50.24 & 54.55 \\
ZLaP + LogitGap & - & 85.45 & 51.25 & 54.37 \\
ZLaP + Energy & - & \textcolor{red}{82.20} & \textcolor{red}{56.79} & \textcolor{red}{50.78} \\
\midrule
\multicolumn{5}{c}{\textbf{(C) Lower baselines: applying distance-based OOD detection methods to ZLaP}} \\
\midrule
ZLaP + Mahalanobis dist. to ID anchors & - & 84.77 & 53.12 & 52.80 \\
ZLaP + Mahalanobis dist. to ID support & - & \textbf{84.78} & 53.03 & \textbf{52.82} \\
ZLaP + Mahalanobis dist. to OOD anchors & - & 84.50 & 53.35 & 52.65 \\
ZLaP + Mahalanobis dist. to OOD support & - & 84.61 & 53.30 & 52.67 \\
ZLaP + KL div. to nearest ID anchor & - & \textcolor{red}{39.20} & \textcolor{red}{98.58} & \textcolor{red}{41.00} \\
ZLaP + KL div. to nearest ID support & - & 50.87 & 96.79 & 41.81 \\
ZLaP + KL div. to nearest OOD anchor & - & 84.64 & 55.55 & 52.53 \\
ZLaP + KL div. to nearest OOD support & - & 84.50 & 54.24 & 52.42 \\
ZLaP + KL div. to furthest ID anchor & - & 82.83 & 59.43 & 50.64 \\
ZLaP + KL div. to furthest ID support & - & 83.09 & 59.24 & 50.70 \\
ZLaP + KL div. to furthest OOD anchor & - & 84.65 & \textbf{53.02} & 52.72 \\
ZLaP + KL div. to furthest OOD support & - & 84.65 & \textbf{53.02} & 52.72 \\
\midrule
\multicolumn{5}{c}{\textbf{(D) Lower baselines: applying outlier detection methods to ZLaP}} \\
\midrule
ZLaP + PCA & - & \textbf{84.75} & \textbf{51.80} & \textbf{53.45} \\
ZLaP + k-NN & - & 66.92 & 80.33 & 44.23 \\
ZLaP + iForest & - & 62.66 $\pm$ 2.96 & \textcolor{red}{85.70} $\pm$ 3.18 & 43.96 $\pm$ 0.90 \\
ZLaP + COPOD & - & \textcolor{red}{60.44} & 80.79 & \textcolor{red}{43.75} \\
\midrule
\multicolumn{5}{c}{\textbf{(E) Oracle baselines: using ground truth anchors and support sets}} \\
\midrule
ZLaP + Mahalanobis dist. to oracle ID anchors & - & 85.18 $\pm$ 0.07 & 51.97 $\pm$ 0.26 & 53.00 $\pm$ 0.07 \\
ZLaP + Mahalanobis dist. to oracle OOD anchors & - & 84.54 $\pm$ 0.09 & 53.28 $\pm$ 0.31 & 52.71 $\pm$ 0.08 \\
ZLaP + Mahalanobis dist. to oracle ID support & - & 85.17 $\pm$ 0.06 & 51.99 $\pm$ 0.23 & 52.99 $\pm$ 0.06 \\
ZLaP + Mahalanobis dist. to oracle OOD support & - & 84.55 $\pm$ 0.03 & 53.35 $\pm$ 0.13 & 52.70 $\pm$ 0.04 \\
ZLaP + KL div. to nearest oracle ID anchor & - & \textcolor{red}{38.19} $\pm$ 1.71 & \textcolor{red}{98.76} $\pm$ 0.31 & \textcolor{red}{40.85} $\pm$ 0.15 \\
ZLaP + KL div. to nearest oracle ID support & - & 44.40 $\pm$ 0.59 & 97.59 $\pm$ 0.22 & 41.26 $\pm$ 0.07 \\
ZLaP + KL div. to nearest oracle OOD anchor & - & 87.75 $\pm$ 0.30 & 45.35 $\pm$ 1.27 & 53.28 $\pm$ 0.40 \\
ZLaP + KL div. to nearest oracle OOD support & - & 88.66 $\pm$ 0.20 & 42.90 $\pm$ 1.02 & 53.94 $\pm$ 0.32 \\
ZLaP + KL div. to furthest oracle ID anchor & - & 83.47 $\pm$ 1.04 & 57.92 $\pm$ 4.77 & 51.06 $\pm$ 1.59 \\
ZLaP + KL div. to furthest oracle ID support & - & 84.07 $\pm$ 0.47 & 55.80 $\pm$ 2.19 & 51.83 $\pm$ 0.69 \\
ZLaP + KL div. to furthest oracle OOD anchor & - & 83.78 $\pm$ 0.89 & 56.25 $\pm$ 3.63 & 51.85 $\pm$ 1.03 \\
ZLaP + KL div. to furthest oracle OOD support & - & 83.78 $\pm$ 0.89 & 56.25 $\pm$ 3.63 & 51.85 $\pm$ 1.03 \\
\textbf{TACO} with oracle ID anchors & - & 88.80 $\pm$ 0.03 & 38.98 $\pm$ 0.13 & 58.46 $\pm$ 0.05 \\
\textbf{TACO} with oracle OOD anchors & - & 92.89 $\pm$ 0.30 & 28.44 $\pm$ 1.42 & 59.95 $\pm$ 0.58 \\
\textbf{TACO} with oracle ID \& OOD anchors & - & 92.99 $\pm$ 0.30 & 28.07 $\pm$ 1.45 & 60.11 $\pm$ 0.59 \\
\textbf{TACO} with oracle anchors and support sets & - & \textbf{97.29} $\pm$ 0.17 & \textbf{12.05} $\pm$ 0.77 & \textbf{67.49} $\pm$ 0.42 \\
\bottomrule
\end{tabular}}
\end{table}

\begin{table}[htbp]
\caption{\textbf{ZLaP\textsubscript{LLM}}+TACO vs. lower and upper baselines.}
\label{tab:supp:designchoices_results_ZLaP_gpt_prompt}
\resizebox{0.94\linewidth}{!}{\begin{tabular}{lcccc}
\toprule
 & Acc. & AUROC & FPR@95 & ACC@95 \\
\midrule
\multicolumn{5}{c}{\textbf{(A) Ablations on TACO's components}} \\
\midrule
\rowcolor{gray!15}
\textbf{TACO (default)} & \textbf{77.14} & 89.33 & 34.82 & 61.17 \\
our $\mathbf{Z}$ instead of $\mathbf{F}$ for classification & \textcolor{red}{73.39} & - & - & 58.23 \\
random sampling instead of FPS & - & \textbf{89.40} $\pm$ 0.52 & \textbf{33.92} $\pm$ 1.09 & \textbf{61.23} $\pm$ 0.43 \\
$\mathbf{Z}_0$ for OOD detection & - & \textcolor{red}{79.04} & 53.96 & 54.86 \\
max instead of sum in $s_{\mathrm{OOD}}$ & - & 84.46 & \textcolor{red}{59.99} & \textcolor{red}{54.26} \\
\midrule
\multicolumn{5}{c}{\textbf{(B) Lower baselines: applying logit-based OOD detection methods to ZLaP\textsubscript{LLM}}} \\
\midrule
\rowcolor{gray!15}
ZLaP\textsubscript{LLM} + MaxLogit (default in our eval) & - & 87.24 & \textbf{45.89} & \textbf{58.10} \\
ZLaP\textsubscript{LLM} + MSP & - & \textbf{87.25} & 46.04 & 58.08 \\
ZLaP\textsubscript{LLM} + LogitGap & - & 86.99 & 47.04 & 57.86 \\
ZLaP\textsubscript{LLM} + Energy & - & \textcolor{red}{83.64} & \textcolor{red}{51.23} & \textcolor{red}{54.50} \\
\midrule
\multicolumn{5}{c}{\textbf{(C) Lower baselines: applying distance-based OOD detection methods to ZLaP\textsubscript{LLM}}} \\
\midrule
ZLaP\textsubscript{LLM} + Mahalanobis dist. to ID anchors & - & 86.31 $\pm$ nan & \textbf{46.65} $\pm$ nan & \textbf{57.13} $\pm$ nan \\
ZLaP\textsubscript{LLM} + Mahalanobis dist. to ID support & - & \textbf{86.31} $\pm$ nan & 46.69 $\pm$ nan & 57.12 $\pm$ nan \\
ZLaP\textsubscript{LLM} + Mahalanobis dist. to OOD anchors & - & 85.95 $\pm$ nan & 48.02 $\pm$ nan & 56.70 $\pm$ nan \\
ZLaP\textsubscript{LLM} + Mahalanobis dist. to OOD support & - & 86.06 $\pm$ nan & 47.75 $\pm$ nan & 56.74 $\pm$ nan \\
ZLaP\textsubscript{LLM} + KL div. to nearest ID anchor & - & \textcolor{red}{41.75} $\pm$ nan & \textcolor{red}{98.92} $\pm$ nan & \textcolor{red}{42.40} $\pm$ nan \\
ZLaP\textsubscript{LLM} + KL div. to nearest ID support & - & 56.79 $\pm$ nan & 97.06 $\pm$ nan & 43.19 $\pm$ nan \\
ZLaP\textsubscript{LLM} + KL div. to nearest OOD anchor & - & 86.15 $\pm$ nan & 50.69 $\pm$ nan & 56.45 $\pm$ nan \\
ZLaP\textsubscript{LLM} + KL div. to nearest OOD support & - & 86.16 $\pm$ nan & 47.89 $\pm$ nan & 56.72 $\pm$ nan \\
ZLaP\textsubscript{LLM} + KL div. to furthest ID anchor & - & 84.06 $\pm$ nan & 54.30 $\pm$ nan & 53.90 $\pm$ nan \\
ZLaP\textsubscript{LLM} + KL div. to furthest ID support & - & 84.71 $\pm$ nan & 53.19 $\pm$ nan & 54.63 $\pm$ nan \\
ZLaP\textsubscript{LLM} + KL div. to furthest OOD anchor & - & 86.15 $\pm$ nan & 47.33 $\pm$ nan & 56.81 $\pm$ nan \\
ZLaP\textsubscript{LLM} + KL div. to furthest OOD support & - & 86.14 $\pm$ nan & 47.76 $\pm$ nan & 56.73 $\pm$ nan \\
\midrule
\multicolumn{5}{c}{\textbf{(D) Lower baselines: applying outlier detection methods to ZLaP\textsubscript{LLM}}} \\
\midrule
ZLaP\textsubscript{LLM} + PCA & - & \textbf{86.22} $\pm$ nan & \textbf{46.20} $\pm$ nan & \textbf{57.49} $\pm$ nan \\
ZLaP\textsubscript{LLM} + k-NN & - & 68.89 $\pm$ nan & 78.49 $\pm$ nan & 46.16 $\pm$ nan \\
ZLaP\textsubscript{LLM} + iForest & - & 63.01 $\pm$ nan & \textcolor{red}{83.91} $\pm$ nan & 46.12 $\pm$ nan \\
ZLaP\textsubscript{LLM} + COPOD & - & \textcolor{red}{60.87} $\pm$ nan & 79.54 $\pm$ nan & \textcolor{red}{45.47} $\pm$ nan \\
\midrule
\multicolumn{5}{c}{\textbf{(E) Oracle baselines: using ground truth anchors and support sets}} \\
\midrule
ZLaP\textsubscript{LLM} + Mahalanobis dist. to oracle ID anchors & - & 86.82 $\pm$ nan & 46.28 $\pm$ nan & 57.14 $\pm$ nan \\
ZLaP\textsubscript{LLM} + Mahalanobis dist. to oracle OOD anchors & - & 86.04 $\pm$ nan & 47.55 $\pm$ nan & 56.84 $\pm$ nan \\
ZLaP\textsubscript{LLM} + Mahalanobis dist. to oracle ID support & - & 86.81 $\pm$ nan & 46.26 $\pm$ nan & 57.14 $\pm$ nan \\
ZLaP\textsubscript{LLM} + Mahalanobis dist. to oracle OOD support & - & 86.03 $\pm$ nan & 47.50 $\pm$ nan & 56.84 $\pm$ nan \\
ZLaP\textsubscript{LLM} + KL div. to nearest oracle ID anchor & - & \textcolor{red}{38.16} $\pm$ nan & \textcolor{red}{98.77} $\pm$ nan & \textcolor{red}{42.33} $\pm$ nan \\
ZLaP\textsubscript{LLM} + KL div. to nearest oracle ID support & - & 43.84 $\pm$ nan & 97.42 $\pm$ nan & 42.75 $\pm$ nan \\
ZLaP\textsubscript{LLM} + KL div. to nearest oracle OOD anchor & - & 89.36 $\pm$ nan & 40.16 $\pm$ nan & 57.11 $\pm$ nan \\
ZLaP\textsubscript{LLM} + KL div. to nearest oracle OOD support & - & 90.27 $\pm$ nan & 37.91 $\pm$ nan & 57.72 $\pm$ nan \\
ZLaP\textsubscript{LLM} + KL div. to furthest oracle ID anchor & - & 84.64 $\pm$ nan & 53.23 $\pm$ nan & 55.17 $\pm$ nan \\
ZLaP\textsubscript{LLM} + KL div. to furthest oracle ID support & - & 85.17 $\pm$ nan & 50.31 $\pm$ nan & 55.80 $\pm$ nan \\
ZLaP\textsubscript{LLM} + KL div. to furthest oracle OOD anchor & - & 85.84 $\pm$ nan & 49.94 $\pm$ nan & 55.97 $\pm$ nan \\
ZLaP\textsubscript{LLM} + KL div. to furthest oracle OOD support & - & 86.15 $\pm$ nan & 48.93 $\pm$ nan & 56.31 $\pm$ nan \\
\textbf{TACO} with oracle ID anchors & - & 89.43 $\pm$ 0.03 & 34.55 $\pm$ 0.12 & 61.28 $\pm$ 0.04 \\
\textbf{TACO} with oracle OOD anchors & - & 93.93 $\pm$ 0.27 & 23.70 $\pm$ 1.34 & 64.17 $\pm$ 0.62 \\
\textbf{TACO} with oracle ID \& OOD anchors & - & 94.00 $\pm$ 0.28 & 23.48 $\pm$ 1.34 & 64.28 $\pm$ 0.63 \\
\textbf{TACO} with oracle anchors and support sets & - & \textbf{97.31} $\pm$ 0.20 & \textbf{11.89} $\pm$ 0.91 & \textbf{69.88} $\pm$ 0.55 \\
\bottomrule
\end{tabular}}
\end{table}

\begin{table}[htbp]
\caption{\textbf{InMaP}+TACO vs. lower and upper baselines.}
\label{tab:supp:designchoices_results_InMaP_basic_prompt}
\resizebox{0.95\linewidth}{!}{\begin{tabular}{lcccc}
\toprule
 & Acc. & AUROC & FPR@95 & ACC@95 \\
\midrule
\multicolumn{5}{c}{\textbf{(A) Ablations on TACO's components}} \\
\midrule
\rowcolor{gray!15}
\textbf{TACO (default)} & \textbf{76.08} & 86.21 & 45.12 $\pm$ 0.03 & \textbf{57.96} $\pm$ 0.01 \\
our $\mathbf{Z}$ instead of $\mathbf{F}$ for classification & \textcolor{red}{72.24} $\pm$ 0.01 & - & - & 55.19 $\pm$ 0.01 \\
random sampling instead of FPS & - & \textbf{86.33} $\pm$ 0.62 & \textbf{42.42} $\pm$ 1.24 & 57.95 $\pm$ 0.45 \\
$\mathbf{Z}_0$ for OOD detection & - & \textcolor{red}{78.03} $\pm$ 0.01 & 57.62 $\pm$ 0.01 & 54.24 $\pm$ 0.01 \\
max instead of sum in $s_{\mathrm{OOD}}$ & - & 82.32 & \textcolor{red}{67.08} $\pm$ 0.01 & \textcolor{red}{50.03} $\pm$ 0.01 \\
\midrule
\multicolumn{5}{c}{\textbf{(B) Lower baselines: applying logit-based OOD detection methods to InMaP}} \\
\midrule
\rowcolor{gray!15}
InMaP + MaxLogit (default in our eval) & - & \textbf{84.63} & 52.47 & 55.78 \\
InMaP + MSP & - & 84.36 & \textbf{51.98} & \textbf{55.96} \\
InMaP + LogitGap & - & 83.79 & 53.39 & 55.56 \\
InMaP + Energy & - & \textcolor{red}{40.66} & \textcolor{red}{98.45} $\pm$ 0.01 & \textcolor{red}{42.09} \\
\midrule
\multicolumn{5}{c}{\textbf{(C) Lower baselines: applying distance-based OOD detection methods to InMaP}} \\
\midrule
InMaP + Mahalanobis dist. to ID anchors & - & 80.92 $\pm$ 0.02 & 54.10 $\pm$ 0.01 & 54.68 \\
InMaP + Mahalanobis dist. to ID support & - & 81.95 $\pm$ 0.01 & \textbf{53.06} $\pm$ 0.04 & \textbf{54.85} $\pm$ 0.01 \\
InMaP + Mahalanobis dist. to OOD anchors & - & \textcolor{red}{46.18} & 95.73 & 42.89 \\
InMaP + Mahalanobis dist. to OOD support & - & 47.79 & \textcolor{red}{95.99} & \textcolor{red}{42.89} \\
InMaP + KL div. to nearest ID anchor & - & 77.51 & 68.69 & 50.53 \\
InMaP + KL div. to nearest ID support & - & 79.30 & 64.76 & 52.34 \\
InMaP + KL div. to nearest OOD anchor & - & 82.33 $\pm$ 0.01 & 57.26 $\pm$ 0.01 & 53.29 \\
InMaP + KL div. to nearest OOD support & - & \textbf{83.03} & 55.79 $\pm$ 0.06 & 53.47 $\pm$ 0.01 \\
InMaP + KL div. to furthest ID anchor & - & 66.14 & 83.20 & 45.43 \\
InMaP + KL div. to furthest ID support & - & 66.93 & 83.14 & 45.39 \\
InMaP + KL div. to furthest OOD anchor & - & 69.71 & 78.45 & 46.55 \\
InMaP + KL div. to furthest OOD support & - & 68.63 & 81.91 & 45.99 \\
\midrule
\multicolumn{5}{c}{\textbf{(D) Lower baselines: applying outlier detection methods to InMaP}} \\
\midrule
InMaP + PCA & - & \textbf{72.73} & \textbf{72.04} & \textbf{48.99} \\
InMaP + k-NN & - & \textcolor{red}{58.27} & \textcolor{red}{90.85} & \textcolor{red}{42.86} \\
InMaP + iForest & - & 62.84 $\pm$ 2.36 & 85.90 $\pm$ 2.71 & 44.72 $\pm$ 0.52 \\
InMaP + COPOD & - & 59.26 & 88.25 & 44.20 \\
\midrule
\multicolumn{5}{c}{\textbf{(E) Oracle baselines: using ground truth anchors and support sets}} \\
\midrule
InMaP + Mahalanobis dist. to oracle ID anchors & - & 88.34 $\pm$ 0.48 & 40.78 $\pm$ 1.38 & 56.58 $\pm$ 0.46 \\
InMaP + Mahalanobis dist. to oracle OOD anchors & - & \textcolor{red}{42.57} $\pm$ 1.84 & \textcolor{red}{97.48} $\pm$ 0.43 & \textcolor{red}{42.58} $\pm$ 0.10 \\
InMaP + Mahalanobis dist. to oracle ID support & - & 88.91 $\pm$ 0.41 & 39.68 $\pm$ 1.16 & 56.98 $\pm$ 0.39 \\
InMaP + Mahalanobis dist. to oracle OOD support & - & 44.57 $\pm$ 0.59 & 96.39 $\pm$ 0.22 & 42.95 $\pm$ 0.05 \\
InMaP + KL div. to nearest oracle ID anchor & - & 76.62 $\pm$ 1.45 & 74.57 $\pm$ 3.31 & 47.65 $\pm$ 0.86 \\
InMaP + KL div. to nearest oracle ID support & - & 84.62 $\pm$ 0.38 & 57.62 $\pm$ 1.42 & 53.51 $\pm$ 0.38 \\
InMaP + KL div. to nearest oracle OOD anchor & - & 88.53 $\pm$ 0.65 & 39.49 $\pm$ 1.79 & 55.80 $\pm$ 0.63 \\
InMaP + KL div. to nearest oracle OOD support & - & 91.32 $\pm$ 0.41 & 31.55 $\pm$ 1.35 & 58.22 $\pm$ 0.50 \\
InMaP + KL div. to furthest oracle ID anchor & - & 66.70 $\pm$ 1.27 & 82.76 $\pm$ 2.29 & 45.44 $\pm$ 0.52 \\
InMaP + KL div. to furthest oracle ID support & - & 67.04 $\pm$ 0.57 & 82.43 $\pm$ 0.92 & 45.53 $\pm$ 0.20 \\
InMaP + KL div. to furthest oracle OOD anchor & - & 70.18 $\pm$ 1.17 & 76.49 $\pm$ 2.37 & 46.53 $\pm$ 0.53 \\
InMaP + KL div. to furthest oracle OOD support & - & 70.46 $\pm$ 0.73 & 75.96 $\pm$ 1.51 & 46.65 $\pm$ 0.39 \\
\textbf{TACO} with oracle ID anchors & - & 86.36 $\pm$ 0.03 & 44.71 $\pm$ 0.16 & 58.06 $\pm$ 0.04 \\
\textbf{TACO} with oracle OOD anchors & - & 93.21 $\pm$ 0.37 & 25.77 $\pm$ 1.49 & 62.62 $\pm$ 0.65 \\
\textbf{TACO} with oracle ID \& OOD anchors & - & 93.31 $\pm$ 0.37 & 25.56 $\pm$ 1.45 & 62.72 $\pm$ 0.64 \\
\textbf{TACO} with oracle anchors and support sets & - & \textbf{97.43} $\pm$ 0.19 & \textbf{11.42} $\pm$ 0.83 & \textbf{69.14} $\pm$ 0.50 \\
\bottomrule
\end{tabular}}
\end{table}

\begin{table}[htbp]
\caption{\textbf{InMaP+ZLaP}+TACO vs. lower and upper baselines.}
\label{tab:supp:designchoices_results_InMaP_ZLaP_basic_prompt}
\resizebox{0.95\linewidth}{!}{\begin{tabular}{lcccc}
\toprule
 & Acc. & AUROC & FPR@95 & ACC@95 \\
\midrule
\multicolumn{5}{c}{\textbf{(A) Ablations on TACO's components}} \\
\midrule
\rowcolor{gray!15}
\textbf{TACO (default)} & \textbf{76.84} & \textbf{87.32} & \textbf{39.65} $\pm$ 0.04 & \textbf{59.79} $\pm$ 0.02 \\
our $\mathbf{Z}$ instead of $\mathbf{F}$ for classification & \textcolor{red}{72.09} & - & - & 56.30 $\pm$ 0.02 \\
random sampling instead of FPS & - & 86.89 $\pm$ 0.33 & 40.56 $\pm$ 0.87 & 59.11 $\pm$ 0.25 \\
$\mathbf{Z}_0$ for OOD detection & - & \textcolor{red}{79.92} & \textcolor{red}{53.32} $\pm$ 0.01 & \textcolor{red}{55.21} \\
max instead of sum in $s_{\mathrm{OOD}}$ & - & 85.22 $\pm$ 0.02 & 52.68 $\pm$ 0.20 & 55.82 $\pm$ 0.07 \\
\midrule
\multicolumn{5}{c}{\textbf{(B) Lower baselines: applying logit-based OOD detection methods to InMaP+ZLaP}} \\
\midrule
\rowcolor{gray!15}
InMaP+ZLaP + MaxLogit (default in our eval) & - & 86.35 & 47.71 & 58.07 \\
InMaP+ZLaP + MSP & - & 86.32 & 47.74 & 58.07 \\
InMaP+ZLaP + LogitGap & - & \textcolor{red}{86.20} & \textcolor{red}{48.02} & \textcolor{red}{58.00} \\
InMaP+ZLaP + Energy & - & \textbf{86.96} & \textbf{45.03} & \textbf{58.49} \\
\midrule
\multicolumn{5}{c}{\textbf{(C) Lower baselines: applying distance-based OOD detection methods to InMaP+ZLaP}} \\
\midrule
InMaP+ZLaP + Mahalanobis dist. to ID anchors & - & 86.61 & 46.77 & 58.24 \\
InMaP+ZLaP + Mahalanobis dist. to ID support & - & 86.61 & 46.74 & 58.25 \\
InMaP+ZLaP + Mahalanobis dist. to OOD anchors & - & 86.47 & 47.40 & 58.04 \\
InMaP+ZLaP + Mahalanobis dist. to OOD support & - & 86.49 & 47.05 & 58.16 \\
InMaP+ZLaP + KL div. to nearest ID anchor & - & \textcolor{red}{28.28} & \textcolor{red}{99.88} & \textcolor{red}{42.08} \\
InMaP+ZLaP + KL div. to nearest ID support & - & 39.57 & 99.56 & 42.12 \\
InMaP+ZLaP + KL div. to nearest OOD anchor & - & 86.55 & 48.21 $\pm$ 0.01 & 58.00 \\
InMaP+ZLaP + KL div. to nearest OOD support & - & \textbf{86.74} & 46.87 $\pm$ 0.01 & 58.17 \\
InMaP+ZLaP + KL div. to furthest ID anchor & - & 85.49 & 50.18 & 56.98 \\
InMaP+ZLaP + KL div. to furthest ID support & - & 85.03 & 51.16 & 56.56 \\
InMaP+ZLaP + KL div. to furthest OOD anchor & - & 86.63 & \textbf{46.62} $\pm$ 0.01 & \textbf{58.29} \\
InMaP+ZLaP + KL div. to furthest OOD support & - & 86.59 & 46.92 & 58.24 \\
\midrule
\multicolumn{5}{c}{\textbf{(D) Lower baselines: applying outlier detection methods to InMaP+ZLaP}} \\
\midrule
InMaP+ZLaP + PCA & - & \textbf{85.68} & \textbf{47.68} $\pm$ 0.01 & \textbf{58.25} \\
InMaP+ZLaP + k-NN & - & 82.97 & 48.49 $\pm$ 0.01 & 55.98 \\
InMaP+ZLaP + iForest & - & 73.13 $\pm$ 2.03 & 68.90 $\pm$ 4.33 & 52.74 $\pm$ 1.28 \\
InMaP+ZLaP + COPOD & - & \textcolor{red}{62.77} & \textcolor{red}{84.13} & \textcolor{red}{44.51} \\
\midrule
\multicolumn{5}{c}{\textbf{(E) Oracle baselines: using ground truth anchors and support sets}} \\
\midrule
InMaP+ZLaP + Mahalanobis dist. to oracle ID anchors & - & 86.68 $\pm$ 0.04 & 46.60 $\pm$ 0.30 & 58.27 $\pm$ 0.08 \\
InMaP+ZLaP + Mahalanobis dist. to oracle OOD anchors & - & 86.54 $\pm$ 0.09 & 46.99 $\pm$ 0.83 & 58.20 $\pm$ 0.22 \\
InMaP+ZLaP + Mahalanobis dist. to oracle ID support & - & 86.68 $\pm$ 0.03 & 46.65 $\pm$ 0.23 & 58.27 $\pm$ 0.06 \\
InMaP+ZLaP + Mahalanobis dist. to oracle OOD support & - & 86.62 $\pm$ 0.03 & 46.51 $\pm$ 0.20 & 58.35 $\pm$ 0.06 \\
InMaP+ZLaP + KL div. to nearest oracle ID anchor & - & 18.85 $\pm$ 0.38 & \textcolor{red}{99.65} $\pm$ 0.06 & \textcolor{red}{41.94} $\pm$ 0.21 \\
InMaP+ZLaP + KL div. to nearest oracle ID support & - & \textcolor{red}{17.24} $\pm$ 0.17 & 99.34 $\pm$ 0.08 & 42.00 $\pm$ 0.13 \\
InMaP+ZLaP + KL div. to nearest oracle OOD anchor & - & 89.45 $\pm$ 0.19 & 39.26 $\pm$ 0.53 & 59.33 $\pm$ 0.20 \\
InMaP+ZLaP + KL div. to nearest oracle OOD support & - & 89.87 $\pm$ 0.17 & 38.38 $\pm$ 0.61 & 59.58 $\pm$ 0.21 \\
InMaP+ZLaP + KL div. to furthest oracle ID anchor & - & 85.93 $\pm$ 0.64 & 49.59 $\pm$ 2.40 & 57.21 $\pm$ 0.68 \\
InMaP+ZLaP + KL div. to furthest oracle ID support & - & 85.45 $\pm$ 0.59 & 50.41 $\pm$ 1.94 & 56.85 $\pm$ 0.57 \\
InMaP+ZLaP + KL div. to furthest oracle OOD anchor & - & 86.18 $\pm$ 0.55 & 47.64 $\pm$ 1.67 & 57.84 $\pm$ 0.48 \\
InMaP+ZLaP + KL div. to furthest oracle OOD support & - & 86.41 $\pm$ 0.40 & 47.23 $\pm$ 1.51 & 57.96 $\pm$ 0.43 \\
\textbf{TACO} with oracle ID anchors & - & 87.47 $\pm$ 0.04 & 39.41 $\pm$ 0.12 & 59.87 $\pm$ 0.05 \\
\textbf{TACO} with oracle OOD anchors & - & 92.00 $\pm$ 0.37 & 29.32 $\pm$ 1.55 & 62.30 $\pm$ 0.57 \\
\textbf{TACO} with oracle ID \& OOD anchors & - & 92.14 $\pm$ 0.37 & 28.95 $\pm$ 1.58 & 62.43 $\pm$ 0.59 \\
\textbf{TACO} with oracle anchors and support sets & - & \textbf{97.17} $\pm$ 0.22 & \textbf{12.18} $\pm$ 0.79 & \textbf{69.80} $\pm$ 0.48 \\
\bottomrule
\end{tabular}}
\end{table}

\begin{table}[htbp]
\caption{\textbf{TransCLIP}+TACO vs. lower and upper baselines.}
\label{tab:supp:designchoices_results_TransCLIP_basic_prompt}
\resizebox{0.95\linewidth}{!}{\begin{tabular}{lcccc}
\toprule
 & Acc. & AUROC & FPR@95 & ACC@95 \\
\midrule
\multicolumn{5}{c}{\textbf{(A) Ablations on TACO's components}} \\
\midrule
\rowcolor{gray!15}
\textbf{TACO (default)} & \textbf{75.33} & 78.41 & 59.44 $\pm$ 0.01 & 53.87 $\pm$ 0.01 \\
our $\mathbf{Z}$ instead of $\mathbf{F}$ for classification & \textcolor{red}{70.54} & - & - & 50.81 $\pm$ 0.01 \\
random sampling instead of FPS & - & \textbf{79.69} $\pm$ 0.49 & \textbf{53.52} $\pm$ 1.53 & \textbf{55.02} $\pm$ 0.47 \\
$\mathbf{Z}_0$ for OOD detection & - & 78.34 & 56.24 $\pm$ 0.01 & 53.83 \\
max instead of sum in $s_{\mathrm{OOD}}$ & - & \textcolor{red}{70.96} $\pm$ 0.01 & \textcolor{red}{85.29} $\pm$ 0.02 & \textcolor{red}{44.67} \\
\midrule
\multicolumn{5}{c}{\textbf{(B) Lower baselines: applying logit-based OOD detection methods to TransCLIP}} \\
\midrule
\rowcolor{gray!15}
TransCLIP + MaxLogit (default in our eval) & - & 70.47 & 81.39 & 47.03 \\
TransCLIP + MSP & - & 70.47 & 81.36 & 47.03 \\
TransCLIP + LogitGap & - & \textcolor{red}{70.47} & \textcolor{red}{81.39} & \textcolor{red}{47.02} \\
TransCLIP + Energy & - & \textbf{70.64} & \textbf{79.79} & \textbf{47.58} \\
\midrule
\multicolumn{5}{c}{\textbf{(C) Lower baselines: applying distance-based OOD detection methods to TransCLIP}} \\
\midrule
TransCLIP + Mahalanobis dist. to ID anchors & - & \textbf{73.00} & \textbf{75.30} & \textbf{49.46} \\
TransCLIP + Mahalanobis dist. to ID support & - & 71.86 & 75.75 & 49.35 \\
TransCLIP + Mahalanobis dist. to OOD anchors & - & 70.77 & 80.06 & 47.48 \\
TransCLIP + Mahalanobis dist. to OOD support & - & 71.01 & 79.90 & 47.51 \\
TransCLIP + KL div. to nearest ID anchor & - & 69.41 & 81.88 & 46.71 \\
TransCLIP + KL div. to nearest ID support & - & 70.02 & 82.63 & 46.56 \\
TransCLIP + KL div. to nearest OOD anchor & - & 70.94 $\pm$ 0.01 & 82.48 $\pm$ 0.01 & 46.98 \\
TransCLIP + KL div. to nearest OOD support & - & \textcolor{red}{65.48} & \textcolor{red}{84.88} $\pm$ 0.01 & \textcolor{red}{46.25} $\pm$ 0.01 \\
TransCLIP + KL div. to furthest ID anchor & - & 70.62 & 80.01 & 47.50 \\
TransCLIP + KL div. to furthest ID support & - & 70.62 & 80.01 & 47.50 \\
TransCLIP + KL div. to furthest OOD anchor & - & 70.61 & 79.98 & 47.52 \\
TransCLIP + KL div. to furthest OOD support & - & 70.47 & 79.93 & 47.52 \\
\midrule
\multicolumn{5}{c}{\textbf{(D) Lower baselines: applying outlier detection methods to TransCLIP}} \\
\midrule
TransCLIP + PCA & - & \textbf{82.03} & \textbf{62.45} & \textbf{52.02} \\
TransCLIP + k-NN & - & 66.66 & \textcolor{red}{94.52} & \textcolor{red}{43.38} \\
TransCLIP + iForest & - & 61.01 $\pm$ 2.01 & 89.04 $\pm$ 1.60 & 44.35 $\pm$ 0.40 \\
TransCLIP + COPOD & - & \textcolor{red}{55.29} & 86.93 & 44.72 \\
\midrule
\multicolumn{5}{c}{\textbf{(E) Oracle baselines: using ground truth anchors and support sets}} \\
\midrule
TransCLIP + Mahalanobis dist. to oracle ID anchors & - & 83.86 $\pm$ 0.50 & 60.30 $\pm$ 1.56 & 51.57 $\pm$ 0.47 \\
TransCLIP + Mahalanobis dist. to oracle OOD anchors & - & \textcolor{red}{57.42} $\pm$ 2.95 & 85.15 $\pm$ 1.86 & 45.64 $\pm$ 0.48 \\
TransCLIP + Mahalanobis dist. to oracle ID support & - & 84.02 $\pm$ 0.47 & 60.12 $\pm$ 1.52 & 51.62 $\pm$ 0.47 \\
TransCLIP + Mahalanobis dist. to oracle OOD support & - & 60.60 $\pm$ 0.91 & 82.47 $\pm$ 0.61 & 46.71 $\pm$ 0.19 \\
TransCLIP + KL div. to nearest oracle ID anchor & - & 69.53 $\pm$ 1.49 & \textcolor{red}{91.92} $\pm$ 1.94 & \textcolor{red}{42.19} $\pm$ 0.43 \\
TransCLIP + KL div. to nearest oracle ID support & - & 75.63 $\pm$ 0.50 & 69.46 $\pm$ 1.52 & 48.11 $\pm$ 0.40 \\
TransCLIP + KL div. to nearest oracle OOD anchor & - & 81.54 $\pm$ 0.80 & 69.30 $\pm$ 2.69 & 45.51 $\pm$ 0.62 \\
TransCLIP + KL div. to nearest oracle OOD support & - & 82.10 $\pm$ 0.74 & 69.46 $\pm$ 1.71 & 45.40 $\pm$ 0.45 \\
TransCLIP + KL div. to furthest oracle ID anchor & - & 70.62 & 80.01 & 47.50 \\
TransCLIP + KL div. to furthest oracle ID support & - & 70.62 & 80.01 & 47.50 \\
TransCLIP + KL div. to furthest oracle OOD anchor & - & 70.65 $\pm$ 0.02 & 79.96 $\pm$ 0.04 & 47.52 $\pm$ 0.01 \\
TransCLIP + KL div. to furthest oracle OOD support & - & 70.63 $\pm$ 0.01 & 79.98 $\pm$ 0.03 & 47.51 $\pm$ 0.01 \\
\textbf{TACO} with oracle ID anchors & - & 79.14 $\pm$ 0.06 & 57.75 $\pm$ 0.18 & 54.24 $\pm$ 0.05 \\
\textbf{TACO} with oracle OOD anchors & - & 89.42 $\pm$ 0.49 & 38.63 $\pm$ 1.65 & 57.33 $\pm$ 0.50 \\
\textbf{TACO} with oracle ID \& OOD anchors & - & 89.70 $\pm$ 0.48 & 37.90 $\pm$ 1.57 & 57.52 $\pm$ 0.50 \\
\textbf{TACO} with oracle anchors and support sets & - & \textbf{97.20} $\pm$ 0.20 & \textbf{12.62} $\pm$ 0.96 & \textbf{68.14} $\pm$ 0.54 \\
\bottomrule
\end{tabular}}
\end{table}

\begin{table}[htbp]
\caption{\textbf{Frolic}+TACO vs. lower and upper baselines.}
\label{tab:supp:designchoices_results_Frolic_basic_prompt}
\resizebox{0.95\linewidth}{!}{\begin{tabular}{lcccc}
\toprule
 & Acc. & AUROC & FPR@95 & ACC@95 \\
\midrule
\multicolumn{5}{c}{\textbf{(A) Ablations on TACO's components}} \\
\midrule
\rowcolor{gray!15}
\textbf{TACO (default)} & \textbf{77.88} & \textbf{89.12} & 31.97 $\pm$ 0.02 & 62.97 $\pm$ 0.01 \\
our $\mathbf{Z}$ instead of $\mathbf{F}$ for classification & \textcolor{red}{74.46} $\pm$ 0.01 & - & - & 60.51 $\pm$ 0.01 \\
random sampling instead of FPS & - & 89.02 $\pm$ 0.35 & \textbf{31.74} $\pm$ 1.02 & \textbf{63.45} $\pm$ 0.38 \\
$\mathbf{Z}_0$ for OOD detection & - & 82.36 & 45.97 $\pm$ 0.02 & 57.06 $\pm$ 0.01 \\
max instead of sum in $s_{\mathrm{OOD}}$ & - & \textcolor{red}{66.90} & \textcolor{red}{83.08} $\pm$ 0.01 & \textcolor{red}{46.13} \\
\midrule
\multicolumn{5}{c}{\textbf{(B) Lower baselines: applying logit-based OOD detection methods to Frolic}} \\
\midrule
\rowcolor{gray!15}
Frolic + MaxLogit (default in our eval) & - & 77.85 & \textbf{67.16} & \textbf{51.65} \\
Frolic + MSP & - & \textcolor{red}{69.69} & \textcolor{red}{83.05} & \textcolor{red}{47.31} \\
Frolic + LogitGap & - & 75.26 & 70.52 & 50.77 \\
Frolic + Energy & - & \textbf{77.85} & 67.16 & 51.64 \\
\midrule
\multicolumn{5}{c}{\textbf{(C) Lower baselines: applying distance-based OOD detection methods to Frolic}} \\
\midrule
Frolic + Mahalanobis dist. to ID anchors & - & 76.72 & 65.90 & 53.47 \\
Frolic + Mahalanobis dist. to ID support & - & \textbf{77.66} & \textbf{64.47} & \textbf{53.80} \\
Frolic + Mahalanobis dist. to OOD anchors & - & \textcolor{red}{38.62} & \textcolor{red}{98.41} & \textcolor{red}{44.44} \\
Frolic + Mahalanobis dist. to OOD support & - & 39.60 & 98.22 & 44.69 \\
Frolic + KL div. to nearest ID anchor & - & 44.07 & 92.92 & 45.51 \\
Frolic + KL div. to nearest ID support & - & 43.90 & 93.43 & 45.44 \\
Frolic + KL div. to nearest OOD anchor & - & 57.42 & 87.99 & 46.94 \\
Frolic + KL div. to nearest OOD support & - & 58.02 & 87.98 & 46.95 \\
Frolic + KL div. to furthest ID anchor & - & 57.19 & 87.14 & 47.57 \\
Frolic + KL div. to furthest ID support & - & 56.70 & 87.47 & 47.50 \\
Frolic + KL div. to furthest OOD anchor & - & 56.76 & 87.46 & 47.52 \\
Frolic + KL div. to furthest OOD support & - & 57.07 & 87.21 & 47.55 \\
\midrule
\multicolumn{5}{c}{\textbf{(D) Lower baselines: applying outlier detection methods to Frolic}} \\
\midrule
Frolic + PCA & - & \textbf{82.23} & \textbf{63.09} & \textbf{50.28} \\
Frolic + k-NN & - & 69.57 & 84.75 & 46.93 \\
Frolic + iForest & - & \textcolor{red}{51.60} $\pm$ 2.17 & \textcolor{red}{91.43} $\pm$ 1.48 & \textcolor{red}{44.90} $\pm$ 0.34 \\
Frolic + COPOD & - & 62.25 & 80.76 & 46.87 \\
\midrule
\multicolumn{5}{c}{\textbf{(E) Oracle baselines: using ground truth anchors and support sets}} \\
\midrule
Frolic + Mahalanobis dist. to oracle ID anchors & - & 88.12 $\pm$ 0.35 & 40.88 $\pm$ 1.37 & 58.33 $\pm$ 0.49 \\
Frolic + Mahalanobis dist. to oracle OOD anchors & - & 33.67 $\pm$ 2.13 & \textcolor{red}{99.37} $\pm$ 0.22 & \textcolor{red}{44.43} $\pm$ 0.13 \\
Frolic + Mahalanobis dist. to oracle ID support & - & 88.90 $\pm$ 0.31 & 39.02 $\pm$ 1.03 & 59.02 $\pm$ 0.41 \\
Frolic + Mahalanobis dist. to oracle OOD support & - & \textcolor{red}{33.40} $\pm$ 0.65 & 98.67 $\pm$ 0.16 & 44.73 $\pm$ 0.17 \\
Frolic + KL div. to nearest oracle ID anchor & - & 43.64 $\pm$ 1.10 & 93.64 $\pm$ 0.73 & 45.35 $\pm$ 0.14 \\
Frolic + KL div. to nearest oracle ID support & - & 43.08 $\pm$ 0.60 & 93.79 $\pm$ 0.42 & 45.36 $\pm$ 0.08 \\
Frolic + KL div. to nearest oracle OOD anchor & - & 59.18 $\pm$ 0.74 & 87.16 $\pm$ 0.30 & 47.38 $\pm$ 0.05 \\
Frolic + KL div. to nearest oracle OOD support & - & 58.66 $\pm$ 0.35 & 87.30 $\pm$ 0.32 & 47.34 $\pm$ 0.09 \\
Frolic + KL div. to furthest oracle ID anchor & - & 56.74 $\pm$ 1.45 & 87.61 $\pm$ 1.21 & 47.27 $\pm$ 0.25 \\
Frolic + KL div. to furthest oracle ID support & - & 56.56 $\pm$ 0.88 & 87.89 $\pm$ 0.54 & 47.26 $\pm$ 0.16 \\
Frolic + KL div. to furthest oracle OOD anchor & - & 59.69 $\pm$ 1.09 & 85.97 $\pm$ 0.71 & 47.77 $\pm$ 0.16 \\
Frolic + KL div. to furthest oracle OOD support & - & 59.45 $\pm$ 0.38 & 86.07 $\pm$ 0.27 & 47.74 $\pm$ 0.05 \\
\textbf{TACO} with oracle ID anchors & - & 89.10 $\pm$ 0.06 & 32.38 $\pm$ 0.10 & 63.07 $\pm$ 0.04 \\
\textbf{TACO} with oracle OOD anchors & - & 92.01 $\pm$ 0.36 & 29.44 $\pm$ 1.38 & 62.43 $\pm$ 0.65 \\
\textbf{TACO} with oracle ID \& OOD anchors & - & 92.11 $\pm$ 0.36 & 29.17 $\pm$ 1.38 & 62.53 $\pm$ 0.63 \\
\textbf{TACO} with oracle anchors and support sets & - & \textbf{96.80} $\pm$ 0.21 & \textbf{14.21} $\pm$ 1.14 & \textbf{69.04} $\pm$ 0.52 \\
\bottomrule
\end{tabular}}
\end{table}

\begin{table}[htbp]
\caption{\textbf{Conf-OT}+TACO vs. lower and upper baselines.}
\label{tab:supp:designchoices_results_Conf-OT_basic_prompt}
\resizebox{0.95\linewidth}{!}{\begin{tabular}{lcccc}
\toprule
 & Acc. & AUROC & FPR@95 & ACC@95 \\
\midrule
\multicolumn{5}{c}{\textbf{(A) Ablations on TACO's components}} \\
\midrule
\rowcolor{gray!15}
\textbf{TACO (default)} & \textbf{75.36} & \textbf{87.80} & \textbf{38.68} $\pm$ 0.01 & \textbf{59.28} $\pm$ 0.01 \\
our $\mathbf{Z}$ instead of $\mathbf{F}$ for classification & \textcolor{red}{72.79} $\pm$ 0.01 & - & - & 57.44 $\pm$ 0.01 \\
random sampling instead of FPS & - & 86.53 $\pm$ 0.27 & 39.75 $\pm$ 0.87 & 58.36 $\pm$ 0.28 \\
$\mathbf{Z}_0$ for OOD detection & - & \textcolor{red}{80.44} & 51.77 $\pm$ 0.01 & 54.60 $\pm$ 0.01 \\
max instead of sum in $s_{\mathrm{OOD}}$ & - & 83.36 & \textcolor{red}{56.99} $\pm$ 0.02 & \textcolor{red}{53.56} $\pm$ 0.01 \\
\midrule
\multicolumn{5}{c}{\textbf{(B) Lower baselines: applying logit-based OOD detection methods to Conf-OT}} \\
\midrule
\rowcolor{gray!15}
Conf-OT + MSP (default in our eval) & - & 82.45 & 54.72 & 54.50 \\
Conf-OT + LogitGap & - & \textcolor{red}{82.34} & \textcolor{red}{54.86} & \textcolor{red}{54.46} \\
Conf-OT + Energy & - & \textbf{83.26} & \textbf{52.29} $\pm$ 0.02 & \textbf{55.23} \\
\midrule
\multicolumn{5}{c}{\textbf{(C) Lower baselines: applying distance-based OOD detection methods to Conf-OT}} \\
\midrule
Conf-OT + Mahalanobis dist. to ID anchors & - & 80.83 & 54.27 $\pm$ 0.01 & 54.06 \\
Conf-OT + Mahalanobis dist. to ID support & - & 82.69 & \textbf{50.48} & 55.21 \\
Conf-OT + Mahalanobis dist. to OOD anchors & - & \textbf{83.85} & 52.11 & 55.30 \\
Conf-OT + Mahalanobis dist. to OOD support & - & 83.63 & 52.11 & \textbf{55.30} \\
Conf-OT + KL div. to nearest ID anchor & - & 82.24 & \textcolor{red}{65.80} & 52.36 \\
Conf-OT + KL div. to nearest ID support & - & 82.29 & 65.72 & 53.00 \\
Conf-OT + KL div. to nearest OOD anchor & - & \textcolor{red}{74.62} & 64.23 & \textcolor{red}{51.69} \\
Conf-OT + KL div. to nearest OOD support & - & 80.09 & 55.73 & 53.84 \\
Conf-OT + KL div. to furthest ID anchor & - & 77.37 & 59.51 & 52.01 \\
Conf-OT + KL div. to furthest ID support & - & 77.83 & 58.16 & 52.55 \\
Conf-OT + KL div. to furthest OOD anchor & - & 77.55 & 57.26 & 53.40 \\
Conf-OT + KL div. to furthest OOD support & - & 77.63 & 56.25 & 53.76 \\
\midrule
\multicolumn{5}{c}{\textbf{(D) Lower baselines: applying outlier detection methods to Conf-OT}} \\
\midrule
Conf-OT + PCA & - & \textbf{85.37} & \textbf{50.26} & \textbf{55.91} \\
Conf-OT + k-NN & - & 67.50 & \textcolor{red}{95.40} & \textcolor{red}{42.93} \\
Conf-OT + iForest & - & \textcolor{red}{62.63} $\pm$ 3.34 & 76.05 $\pm$ 4.11 & 45.94 $\pm$ 1.07 \\
Conf-OT + COPOD & - & 70.34 & 76.26 & 45.24 \\
\midrule
\multicolumn{5}{c}{\textbf{(E) Oracle baselines: using ground truth anchors and support sets}} \\
\midrule
Conf-OT + Mahalanobis dist. to oracle ID anchors & - & 81.57 $\pm$ 1.01 & 67.52 $\pm$ 3.58 & 48.32 $\pm$ 0.78 \\
Conf-OT + Mahalanobis dist. to oracle OOD anchors & - & \textcolor{red}{54.94} $\pm$ 2.67 & \textcolor{red}{79.60} $\pm$ 2.89 & 47.01 $\pm$ 0.94 \\
Conf-OT + Mahalanobis dist. to oracle ID support & - & 83.92 $\pm$ 0.74 & 58.62 $\pm$ 2.97 & 50.59 $\pm$ 0.61 \\
Conf-OT + Mahalanobis dist. to oracle OOD support & - & 77.02 $\pm$ 0.48 & 55.54 $\pm$ 0.51 & 54.70 $\pm$ 0.13 \\
Conf-OT + KL div. to nearest oracle ID anchor & - & 81.40 $\pm$ 1.12 & 75.49 $\pm$ 6.19 & 47.39 $\pm$ 2.10 \\
Conf-OT + KL div. to nearest oracle ID support & - & 86.50 $\pm$ 0.21 & 54.10 $\pm$ 0.96 & 55.26 $\pm$ 0.24 \\
Conf-OT + KL div. to nearest oracle OOD anchor & - & 75.83 $\pm$ 0.74 & 71.35 $\pm$ 2.25 & \textcolor{red}{45.80} $\pm$ 0.78 \\
Conf-OT + KL div. to nearest oracle OOD support & - & 79.81 $\pm$ 0.75 & 65.97 $\pm$ 1.65 & 46.96 $\pm$ 0.56 \\
Conf-OT + KL div. to furthest oracle ID anchor & - & 76.72 $\pm$ 1.26 & 60.32 $\pm$ 2.85 & 51.72 $\pm$ 0.93 \\
Conf-OT + KL div. to furthest oracle ID support & - & 77.58 $\pm$ 0.56 & 58.74 $\pm$ 1.39 & 52.19 $\pm$ 0.46 \\
Conf-OT + KL div. to furthest oracle OOD anchor & - & 77.83 $\pm$ 0.81 & 57.39 $\pm$ 2.12 & 52.78 $\pm$ 0.71 \\
Conf-OT + KL div. to furthest oracle OOD support & - & 78.20 $\pm$ 0.56 & 56.18 $\pm$ 1.40 & 53.14 $\pm$ 0.55 \\
\textbf{TACO} with oracle ID anchors & - & 87.95 $\pm$ 0.04 & 38.49 $\pm$ 0.08 & 59.33 $\pm$ 0.03 \\
\textbf{TACO} with oracle OOD anchors & - & 92.35 $\pm$ 0.38 & 27.92 $\pm$ 1.68 & 61.29 $\pm$ 0.65 \\
\textbf{TACO} with oracle ID \& OOD anchors & - & 92.48 $\pm$ 0.38 & 27.57 $\pm$ 1.65 & 61.42 $\pm$ 0.66 \\
\textbf{TACO} with oracle anchors and support sets & - & \textbf{97.13} $\pm$ 0.19 & \textbf{12.78} $\pm$ 0.90 & \textbf{67.70} $\pm$ 0.45 \\
\bottomrule
\end{tabular}}
\end{table}

\begin{table}[htbp]
\caption{\textbf{ADAPT}+TACO vs. lower and upper baselines.}
\label{tab:supp:designchoices_results_ADAPT_basic_prompt}
\resizebox{0.95\linewidth}{!}{\begin{tabular}{lcccc}
\toprule
 & Acc. & AUROC & FPR@95 & ACC@95 \\
\midrule
\multicolumn{5}{c}{\textbf{(A) Ablations on TACO's components}} \\
\midrule
\rowcolor{gray!15}
\textbf{TACO (default)} & \textbf{76.44} & 84.51 & 43.52 $\pm$ 0.01 & \textbf{59.06} $\pm$ 0.01 \\
our $\mathbf{Z}$ instead of $\mathbf{F}$ for classification & \textcolor{red}{72.54} $\pm$ 0.01 & - & - & 56.23 $\pm$ 0.01 \\
random sampling instead of FPS & - & \textbf{84.81} $\pm$ 0.37 & \textbf{42.81} $\pm$ 0.76 & 59.00 $\pm$ 0.26 \\
$\mathbf{Z}_0$ for OOD detection & - & 79.82 & 52.92 $\pm$ 0.01 & 55.17 $\pm$ 0.01 \\
max instead of sum in $s_{\mathrm{OOD}}$ & - & \textcolor{red}{68.56} & \textcolor{red}{84.27} $\pm$ 0.01 & \textcolor{red}{45.43} \\
\midrule
\multicolumn{5}{c}{\textbf{(B) Lower baselines: applying logit-based OOD detection methods to ADAPT}} \\
\midrule
\rowcolor{gray!15}
ADAPT + MaxLogit (default in our eval) & - & \textbf{79.03} & \textbf{64.50} & 51.62 \\
ADAPT + MSP & - & \textcolor{red}{71.54} & \textcolor{red}{81.89} & \textcolor{red}{47.11} \\
ADAPT + LogitGap & - & 77.39 & 67.08 & \textbf{51.89} \\
ADAPT + Energy & - & 78.96 & 64.88 & 51.39 \\
\midrule
\multicolumn{5}{c}{\textbf{(C) Lower baselines: applying distance-based OOD detection methods to ADAPT}} \\
\midrule
ADAPT + Mahalanobis dist. to ID anchors & - & \textbf{74.53} & 77.74 & 47.91 \\
ADAPT + Mahalanobis dist. to ID support & - & 71.77 & \textbf{71.82} & \textbf{48.88} \\
ADAPT + Mahalanobis dist. to OOD anchors & - & 71.17 & 81.24 & 47.23 \\
ADAPT + Mahalanobis dist. to OOD support & - & 70.99 & 81.12 & 47.25 \\
ADAPT + KL div. to nearest ID anchor & - & 73.36 & 80.80 & 47.38 \\
ADAPT + KL div. to nearest ID support & - & 73.79 & 81.01 & 47.37 \\
ADAPT + KL div. to nearest OOD anchor & - & 53.46 & 92.01 & 44.17 \\
ADAPT + KL div. to nearest OOD support & - & \textcolor{red}{41.21} & \textcolor{red}{97.81} & \textcolor{red}{42.43} \\
ADAPT + KL div. to furthest ID anchor & - & 62.81 & 84.91 & 45.04 \\
ADAPT + KL div. to furthest ID support & - & 65.33 & 79.86 & 46.71 \\
ADAPT + KL div. to furthest OOD anchor & - & 61.61 & 86.04 & 45.21 \\
ADAPT + KL div. to furthest OOD support & - & 62.58 $\pm$ 1.61 & 82.96 $\pm$ 3.33 & 45.90 $\pm$ 0.75 \\
\midrule
\multicolumn{5}{c}{\textbf{(D) Lower baselines: applying outlier detection methods to ADAPT}} \\
\midrule
ADAPT + PCA & - & \textbf{83.11} & \textbf{57.98} & \textbf{51.47} \\
ADAPT + k-NN & - & 70.25 & \textcolor{red}{87.37} & 45.93 \\
ADAPT + iForest & - & \textcolor{red}{55.58} $\pm$ 1.99 & 86.87 $\pm$ 1.43 & \textcolor{red}{45.22} $\pm$ 0.33 \\
ADAPT + COPOD & - & 64.00 & 81.89 & 45.52 \\
\midrule
\multicolumn{5}{c}{\textbf{(E) Oracle baselines: using ground truth anchors and support sets}} \\
\midrule
ADAPT + Mahalanobis dist. to oracle ID anchors & - & 69.73 $\pm$ 1.59 & 70.71 $\pm$ 2.23 & 48.34 $\pm$ 0.53 \\
ADAPT + Mahalanobis dist. to oracle OOD anchors & - & \textcolor{red}{47.74} $\pm$ 3.80 & \textcolor{red}{94.77} $\pm$ 1.38 & \textcolor{red}{43.58} $\pm$ 0.29 \\
ADAPT + Mahalanobis dist. to oracle ID support & - & 74.38 $\pm$ 1.19 & 67.34 $\pm$ 2.09 & 48.63 $\pm$ 0.52 \\
ADAPT + Mahalanobis dist. to oracle OOD support & - & 49.18 $\pm$ 1.39 & 89.52 $\pm$ 0.46 & 45.31 $\pm$ 0.11 \\
ADAPT + KL div. to nearest oracle ID anchor & - & 72.92 $\pm$ 1.33 & 84.28 $\pm$ 3.83 & 45.20 $\pm$ 1.03 \\
ADAPT + KL div. to nearest oracle ID support & - & 76.50 $\pm$ 0.33 & 71.92 $\pm$ 0.99 & 48.98 $\pm$ 0.26 \\
ADAPT + KL div. to nearest oracle OOD anchor & - & 76.60 $\pm$ 0.70 & 78.15 $\pm$ 2.12 & 44.41 $\pm$ 0.35 \\
ADAPT + KL div. to nearest oracle OOD support & - & 76.92 $\pm$ 0.49 & 78.33 $\pm$ 1.17 & 44.27 $\pm$ 0.18 \\
ADAPT + KL div. to furthest oracle ID anchor & - & 63.38 $\pm$ 3.58 & 84.53 $\pm$ 7.83 & 45.64 $\pm$ 1.79 \\
ADAPT + KL div. to furthest oracle ID support & - & 65.26 $\pm$ 1.47 & 79.03 $\pm$ 2.00 & 46.90 $\pm$ 0.46 \\
ADAPT + KL div. to furthest oracle OOD anchor & - & 68.73 $\pm$ 2.35 & 77.92 $\pm$ 4.02 & 46.40 $\pm$ 1.01 \\
ADAPT + KL div. to furthest oracle OOD support & - & 68.73 $\pm$ 2.35 & 77.92 $\pm$ 4.02 & 46.40 $\pm$ 1.01 \\
\textbf{TACO} with oracle ID anchors & - & 84.80 $\pm$ 0.04 & 42.93 $\pm$ 0.14 & 59.21 $\pm$ 0.05 \\
\textbf{TACO} with oracle OOD anchors & - & 90.75 $\pm$ 0.33 & 34.24 $\pm$ 1.38 & 59.63 $\pm$ 0.52 \\
\textbf{TACO} with oracle ID \& OOD anchors & - & 90.93 $\pm$ 0.32 & 33.86 $\pm$ 1.41 & 59.74 $\pm$ 0.53 \\
\textbf{TACO} with oracle anchors and support sets & - & \textbf{97.02} $\pm$ 0.17 & \textbf{13.51} $\pm$ 0.87 & \textbf{68.25} $\pm$ 0.53 \\
\bottomrule
\end{tabular}}
\end{table}

\begin{table}[htbp]
\caption{\textbf{ADAPT\textsubscript{LLM}}+TACO vs. lower and upper baselines.}
\label{tab:supp:designchoices_results_ADAPT_gpt_prompt}
\resizebox{0.95\linewidth}{!}{\begin{tabular}{lcccc}
\toprule
 & Acc. & AUROC & FPR@95 & ACC@95 \\
\midrule
\multicolumn{5}{c}{\textbf{(A) Ablations on TACO's components}} \\
\midrule
\rowcolor{gray!15}
\textbf{TACO (default)} & \textbf{78.51} & 85.12 & 42.92 $\pm$ 0.02 & 60.26 $\pm$ 0.01 \\
our $\mathbf{Z}$ instead of $\mathbf{F}$ for classification & \textcolor{red}{74.22} $\pm$ 0.01 & - & - & 57.38 $\pm$ 0.01 \\
random sampling instead of FPS & - & \textbf{85.79} $\pm$ 0.52 & \textbf{38.68} $\pm$ 0.73 & \textbf{61.84} $\pm$ 0.30 \\
$\mathbf{Z}_0$ for OOD detection & - & 79.60 & 52.77 $\pm$ 0.01 & 56.58 $\pm$ 0.01 \\
max instead of sum in $s_{\mathrm{OOD}}$ & - & \textcolor{red}{66.39} & \textcolor{red}{85.55} $\pm$ 0.01 & \textcolor{red}{45.85} \\
\midrule
\multicolumn{5}{c}{\textbf{(B) Lower baselines: applying logit-based OOD detection methods to ADAPT\textsubscript{LLM}}} \\
\midrule
\rowcolor{gray!15}
ADAPT\textsubscript{LLM} + MaxLogit (default in our eval) & - & \textbf{79.75} & \textbf{64.30} & 52.48 \\
ADAPT\textsubscript{LLM} + MSP & - & \textcolor{red}{70.05} & \textcolor{red}{84.30} & \textcolor{red}{47.52} \\
ADAPT\textsubscript{LLM} + LogitGap & - & 77.93 & 67.26 & \textbf{53.03} \\
ADAPT\textsubscript{LLM} + Energy & - & 79.74 & 64.34 & 52.37 \\
\midrule
\multicolumn{5}{c}{\textbf{(C) Lower baselines: applying distance-based OOD detection methods to ADAPT\textsubscript{LLM}}} \\
\midrule
ADAPT\textsubscript{LLM} + Mahalanobis dist. to ID anchors & - & \textbf{74.08} & 80.26 & 48.18 \\
ADAPT\textsubscript{LLM} + Mahalanobis dist. to ID support & - & 71.21 & \textbf{75.29} & \textbf{48.97} \\
ADAPT\textsubscript{LLM} + Mahalanobis dist. to OOD anchors & - & 69.33 & 83.66 & 47.65 \\
ADAPT\textsubscript{LLM} + Mahalanobis dist. to OOD support & - & 69.07 & 83.46 & 47.68 \\
ADAPT\textsubscript{LLM} + KL div. to nearest ID anchor & - & 72.97 & 81.51 & 47.95 \\
ADAPT\textsubscript{LLM} + KL div. to nearest ID support & - & 73.59 & 81.71 & 47.96 \\
ADAPT\textsubscript{LLM} + KL div. to nearest OOD anchor & - & 53.56 & 92.48 & 44.99 \\
ADAPT\textsubscript{LLM} + KL div. to nearest OOD support & - & \textcolor{red}{38.91} & \textcolor{red}{99.00} & \textcolor{red}{43.07} \\
ADAPT\textsubscript{LLM} + KL div. to furthest ID anchor & - & 62.55 & 88.09 & 45.70 \\
ADAPT\textsubscript{LLM} + KL div. to furthest ID support & - & 65.11 & 82.62 & 46.97 \\
ADAPT\textsubscript{LLM} + KL div. to furthest OOD anchor & - & 61.40 & 88.86 & 45.81 \\
ADAPT\textsubscript{LLM} + KL div. to furthest OOD support & - & 64.02 & 84.23 & 46.65 \\
\midrule
\multicolumn{5}{c}{\textbf{(D) Lower baselines: applying outlier detection methods to ADAPT\textsubscript{LLM}}} \\
\midrule
ADAPT\textsubscript{LLM} + PCA & - & \textbf{83.80} & \textbf{58.47} & \textbf{52.23} \\
ADAPT\textsubscript{LLM} + k-NN & - & 69.18 & 87.26 & 46.87 \\
ADAPT\textsubscript{LLM} + iForest & - & \textcolor{red}{54.27} $\pm$ 2.08 & \textcolor{red}{87.35} $\pm$ 1.56 & \textcolor{red}{46.20} $\pm$ 0.38 \\
ADAPT\textsubscript{LLM} + COPOD & - & 63.22 & 82.12 & 46.57 \\
\midrule
\multicolumn{5}{c}{\textbf{(E) Oracle baselines: using ground truth anchors and support sets}} \\
\midrule
ADAPT\textsubscript{LLM} + Mahalanobis dist. to oracle ID anchors & - & 69.98 $\pm$ 1.50 & 69.74 $\pm$ 2.10 & 49.71 $\pm$ 0.36 \\
ADAPT\textsubscript{LLM} + Mahalanobis dist. to oracle OOD anchors & - & 50.64 $\pm$ 4.08 & \textcolor{red}{94.15} $\pm$ 1.58 & \textcolor{red}{44.71} $\pm$ 0.36 \\
ADAPT\textsubscript{LLM} + Mahalanobis dist. to oracle ID support & - & 75.21 $\pm$ 1.39 & 65.65 $\pm$ 2.12 & 50.09 $\pm$ 0.39 \\
ADAPT\textsubscript{LLM} + Mahalanobis dist. to oracle OOD support & - & \textcolor{red}{48.33} $\pm$ 1.40 & 90.73 $\pm$ 0.41 & 46.02 $\pm$ 0.11 \\
ADAPT\textsubscript{LLM} + KL div. to nearest oracle ID anchor & - & 71.75 $\pm$ 1.53 & 85.82 $\pm$ 3.41 & 45.83 $\pm$ 0.71 \\
ADAPT\textsubscript{LLM} + KL div. to nearest oracle ID support & - & 75.41 $\pm$ 0.27 & 76.03 $\pm$ 0.67 & 48.89 $\pm$ 0.21 \\
ADAPT\textsubscript{LLM} + KL div. to nearest oracle OOD anchor & - & 77.13 $\pm$ 0.77 & 77.74 $\pm$ 1.27 & 45.59 $\pm$ 0.25 \\
ADAPT\textsubscript{LLM} + KL div. to nearest oracle OOD support & - & 77.37 $\pm$ 0.40 & 78.53 $\pm$ 0.93 & 45.38 $\pm$ 0.19 \\
ADAPT\textsubscript{LLM} + KL div. to furthest oracle ID anchor & - & 61.93 $\pm$ 3.49 & 88.44 $\pm$ 5.27 & 45.64 $\pm$ 1.16 \\
ADAPT\textsubscript{LLM} + KL div. to furthest oracle ID support & - & 64.25 $\pm$ 1.15 & 83.69 $\pm$ 2.35 & 46.79 $\pm$ 0.57 \\
ADAPT\textsubscript{LLM} + KL div. to furthest oracle OOD anchor & - & 68.70 $\pm$ 2.24 & 78.28 $\pm$ 3.52 & 47.36 $\pm$ 0.86 \\
ADAPT\textsubscript{LLM} + KL div. to furthest oracle OOD support & - & 67.60 $\pm$ 1.63 & 77.83 $\pm$ 2.20 & 47.53 $\pm$ 0.43 \\
\textbf{TACO} with oracle ID anchors & - & 85.39 $\pm$ 0.07 & 42.29 $\pm$ 0.18 & 60.42 $\pm$ 0.07 \\
\textbf{TACO} with oracle OOD anchors & - & 91.23 $\pm$ 0.26 & 32.00 $\pm$ 1.39 & 61.67 $\pm$ 0.56 \\
\textbf{TACO} with oracle ID \& OOD anchors & - & 91.37 $\pm$ 0.26 & 31.79 $\pm$ 1.39 & 61.70 $\pm$ 0.53 \\
\textbf{TACO} with oracle anchors and support sets & - & \textbf{97.00} $\pm$ 0.20 & \textbf{13.37} $\pm$ 1.01 & \textbf{70.01} $\pm$ 0.54 \\
\bottomrule
\end{tabular}}
\end{table}

\clearpage

\onecolumn

\subsection{Anchor selection}\label{supp:anchorselection}

We evaluate TACO's anchor selection mechanism both quantitatively and qualitatively.

\begin{figure*}[h]
    \centering
    \onecolumn \includegraphics[width=\linewidth,clip]{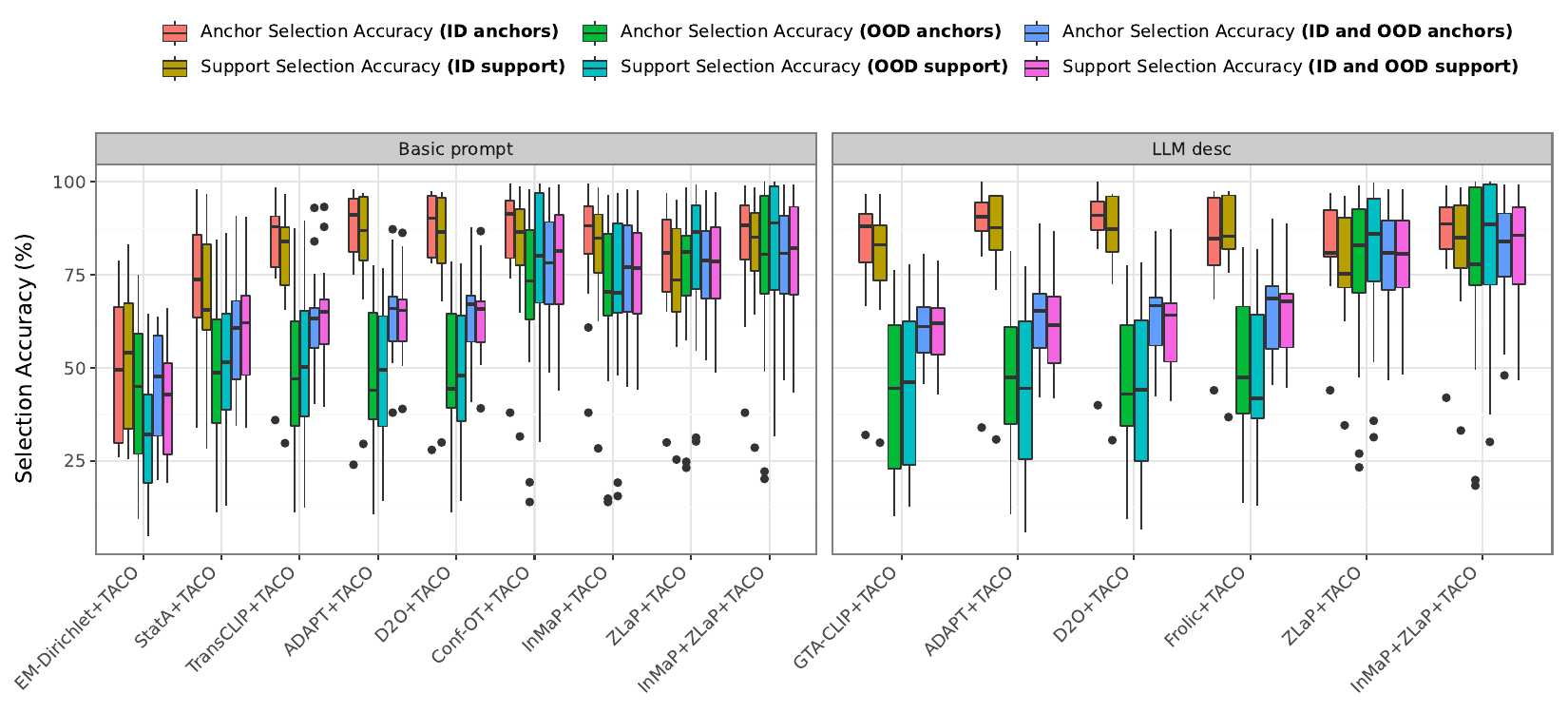}
    \caption{Boxplot of TACO's anchor/support set selection accuracy across 15 test sets for different base classifiers. Backbone: CLIP B/16.}
    \label{fig:supp:anchor-selection-boxplot}
\end{figure*}

\begin{figure*}[h]
    \centering
    \onecolumn \includegraphics[width=\linewidth,trim={2cm 11cm 0 0},clip]{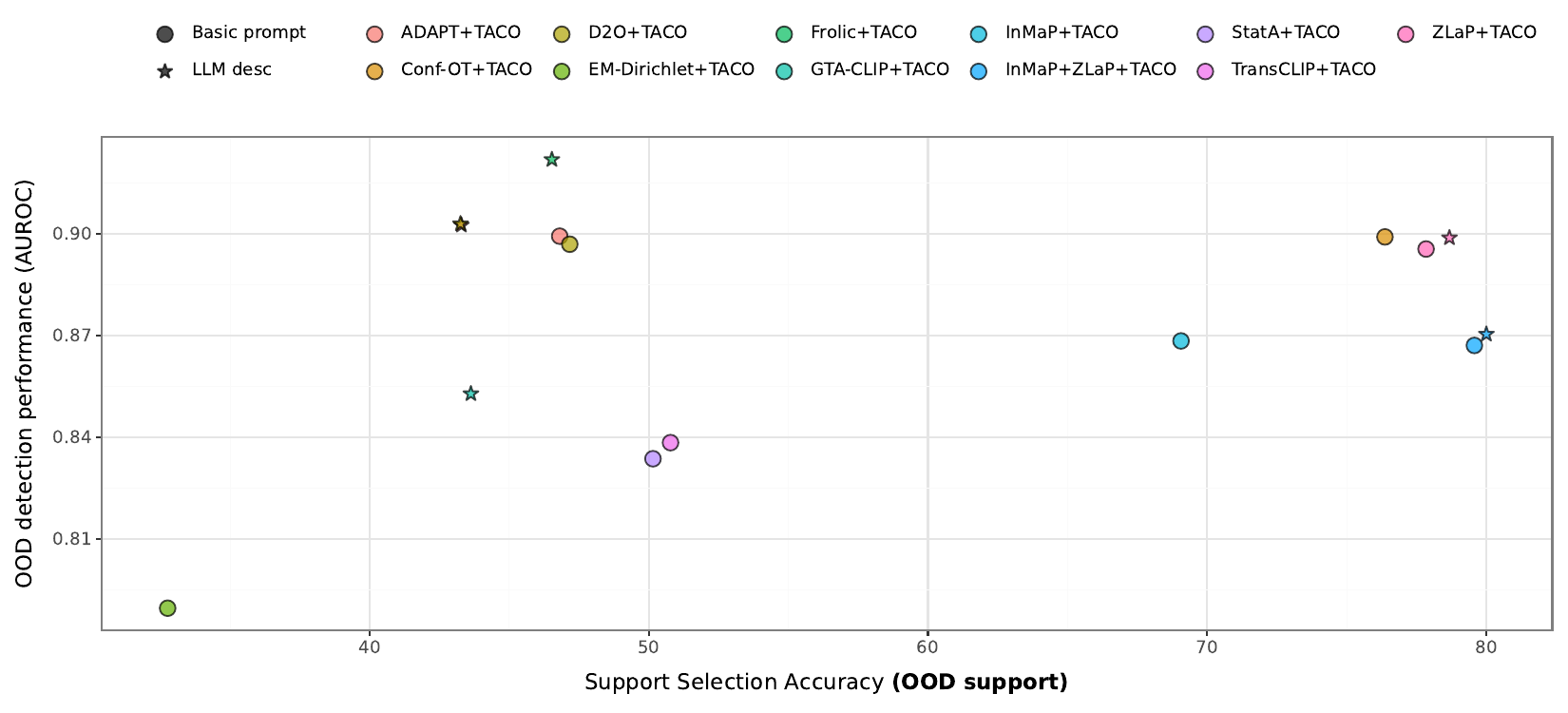}

    \includegraphics[width=0.3\linewidth]{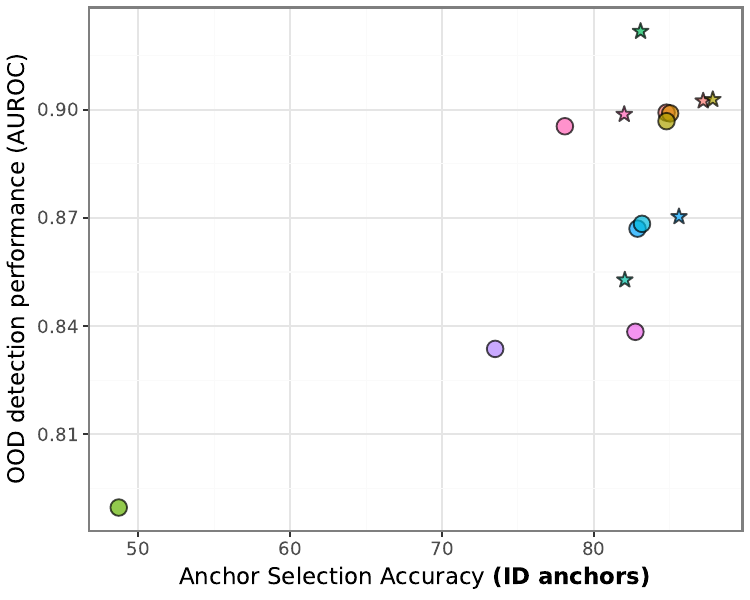}\hfill\includegraphics[width=0.3\linewidth]{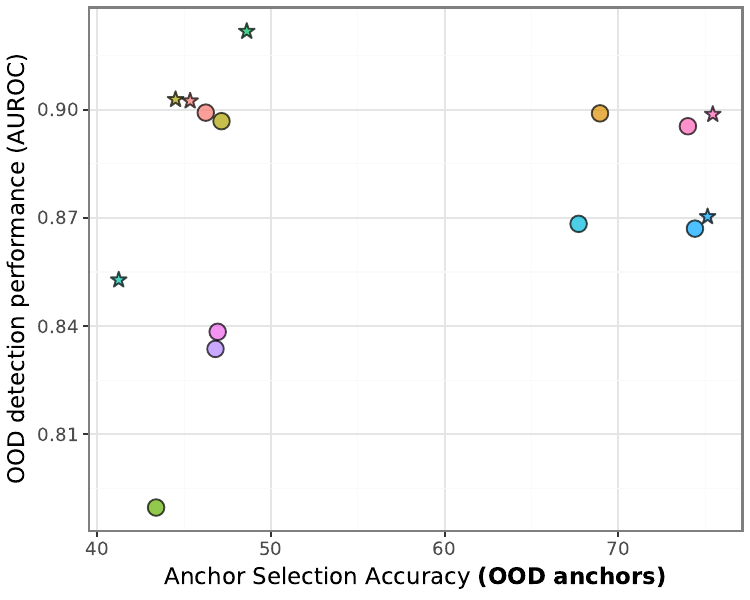}\hfill\includegraphics[width=0.3\linewidth]{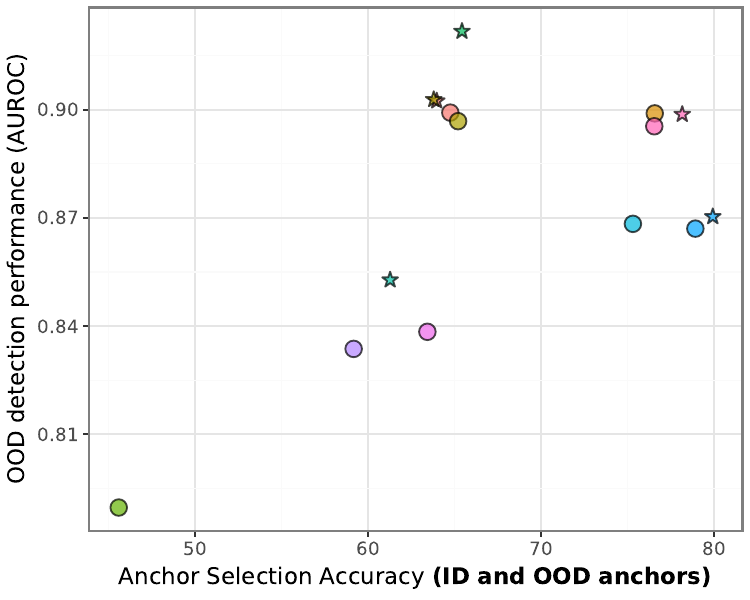}
    \caption{TACO's OOD detection performance for different base classifiers, as a function of the anchor selection accuracy. Both metrics are taken as the average performance across 15 test sets. Backbone: CLIP B/16.}
    \label{fig:supp:anchor-selection-vs-auroc}
\end{figure*}

\paragraph{Anchor selection performance} In Figure~\ref{fig:supp:anchor-selection-vs-auroc} and~\ref{fig:supp:anchor-selection-boxplot} we show how the accuracy of the ID vs. OOD anchors and support sets selected by TACO varies across base classifiers. The anchor selection accuracy is the fraction of selected ID and/or OOD anchors which is truly ID/OOD. Similarly, the support set accuracy is the fraction of selected ID and/or OOD support samples which is truly ID/OOD.

Interestingly, for density-based transductive classifiers (EM-Dirichlet, StatA, TransCLIP, ADAPT, D2O, GTA-CLIP and Frolic), there is a much bigger gap between ID vs. OOD anchor selection accuracy than for the label propagation methods (InMaP, ZLaP, Conf-OT). We observe a clear grouping between the two categories of methods in the middle plot of Figure~\ref{fig:supp:anchor-selection-vs-auroc}, where density-based methods lead to poor OOD anchor selection accuracy. However, this does not necessarily lead to poor OOD detection performance: TACO can be highly robust to ID samples contaminating the OOD anchors, as evidenced by the high OOD detection performance of Frolic+TACO, ADAPT and D2O. ID anchor selection accuracy appears to be a much stronger indicator of the OOD detection performance (left of Figure~\ref{fig:supp:anchor-selection-vs-auroc}).

\begin{figure}[b]
    \centering
    \includegraphics[width=0.41\linewidth]{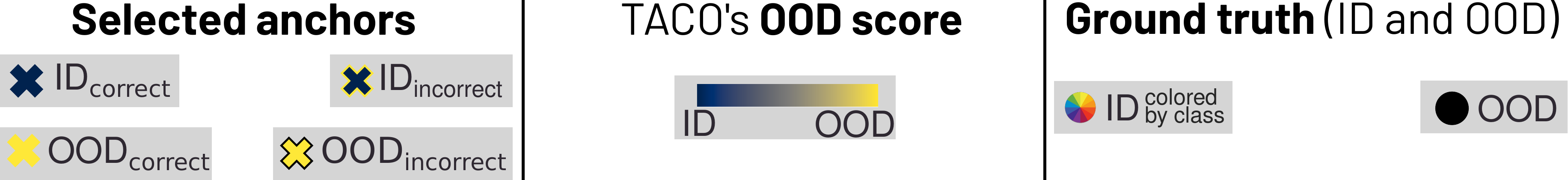}\hfill\includegraphics[width=0.41\linewidth]{supplementary_figs/supp_tsne_legend_compressed.pdf}
    
    \begin{subfigure}{0.42\textwidth}
    \centering
    ZLaP
    \includegraphics[width=1\linewidth]{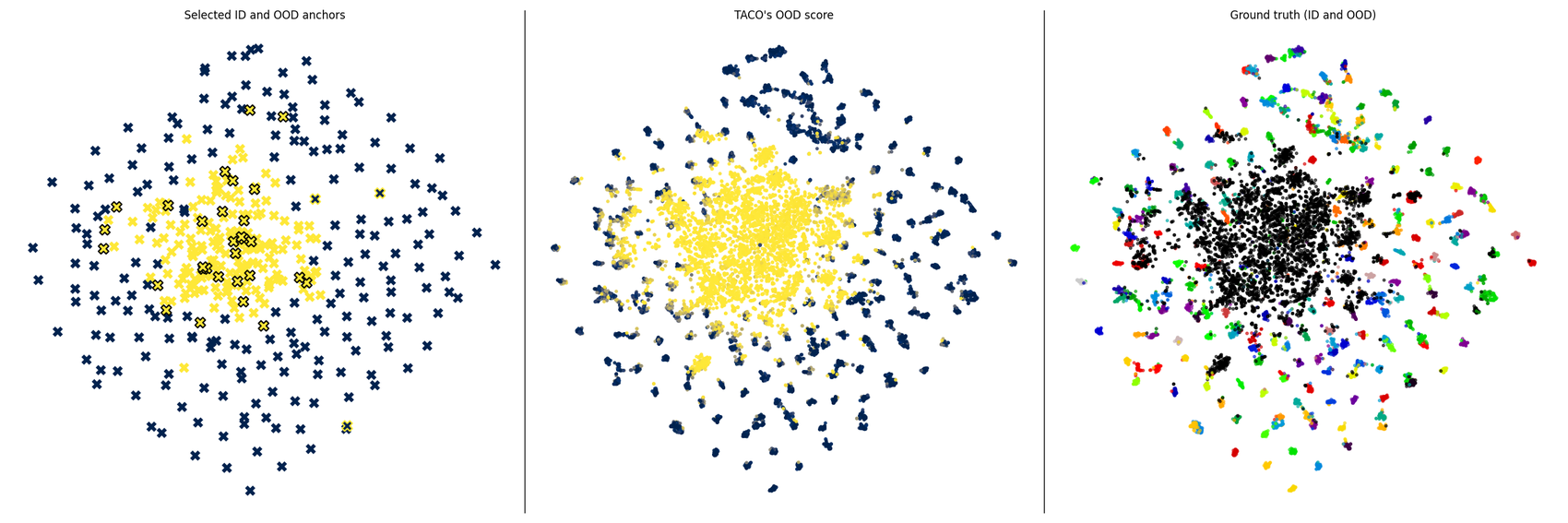}
    InMaP
    \includegraphics[width=1\linewidth]{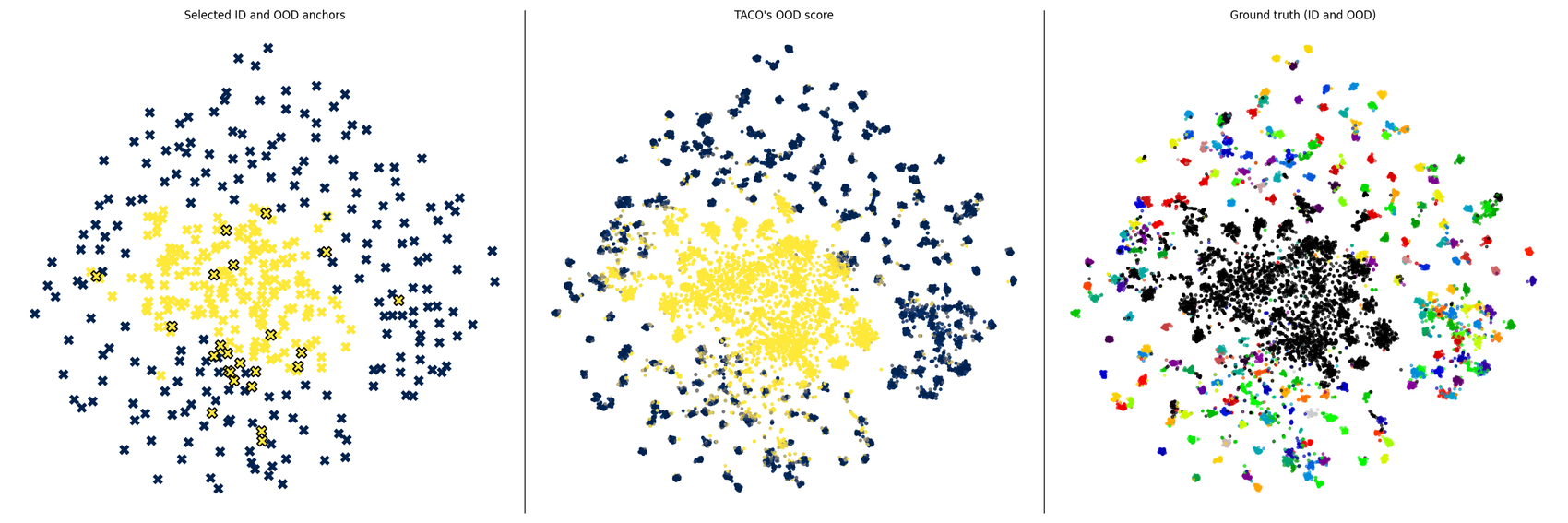}
    InMaP+ZLaP
    \hfill\includegraphics[width=1\linewidth]{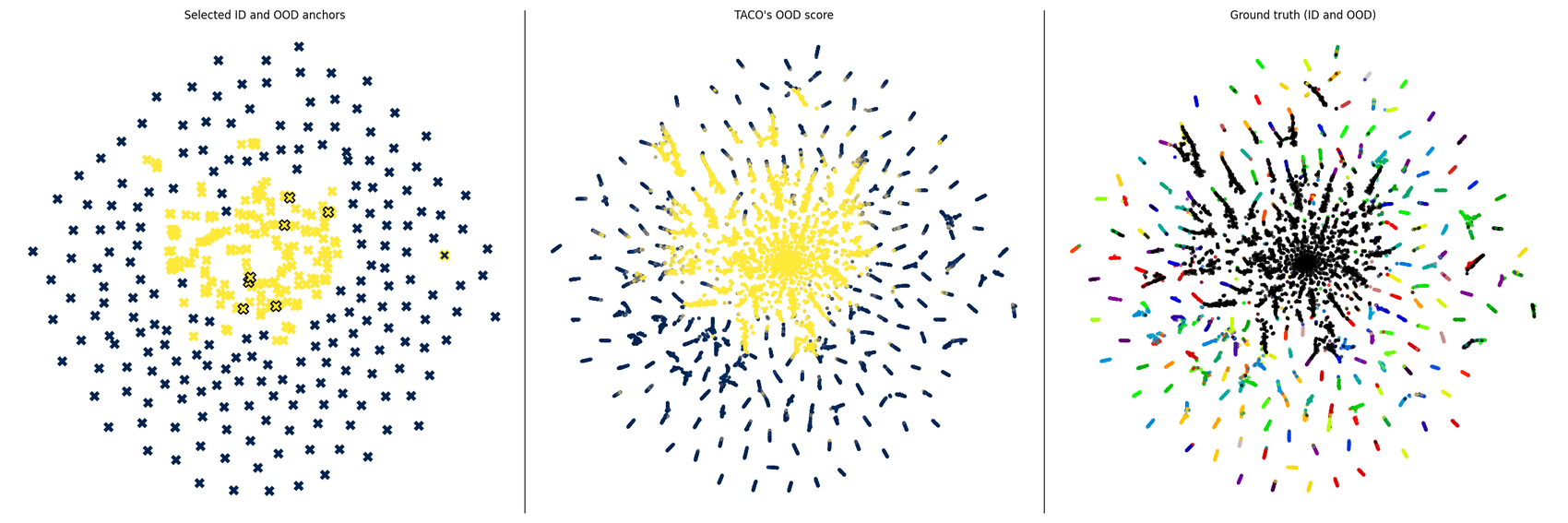}
    TransCLIP
    \hfill\includegraphics[width=1\linewidth]{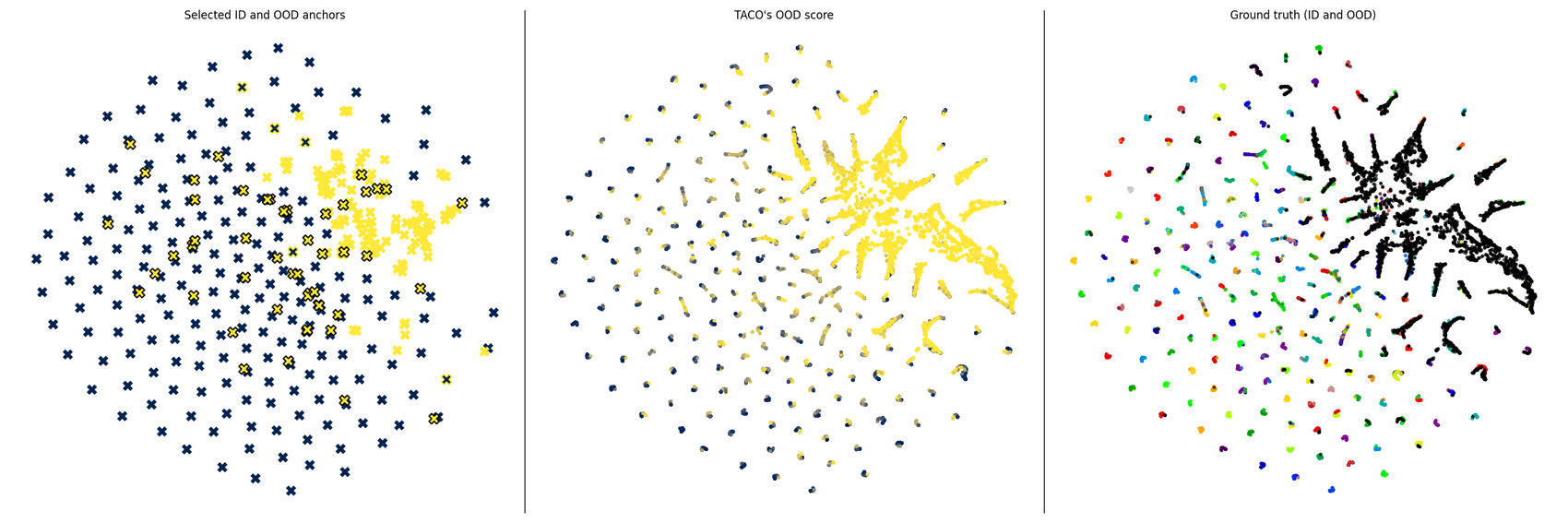}
    Frolic
    \hfill\includegraphics[width=1\linewidth]{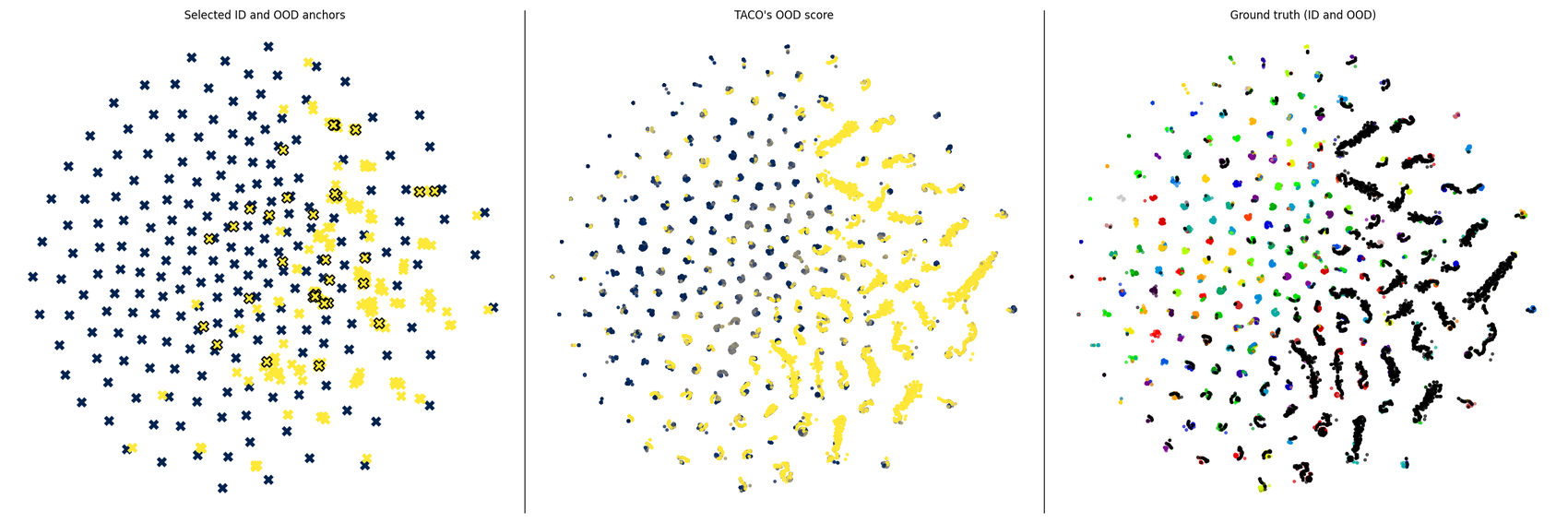}
    Conf-OT
    \hfill\includegraphics[width=1\linewidth]{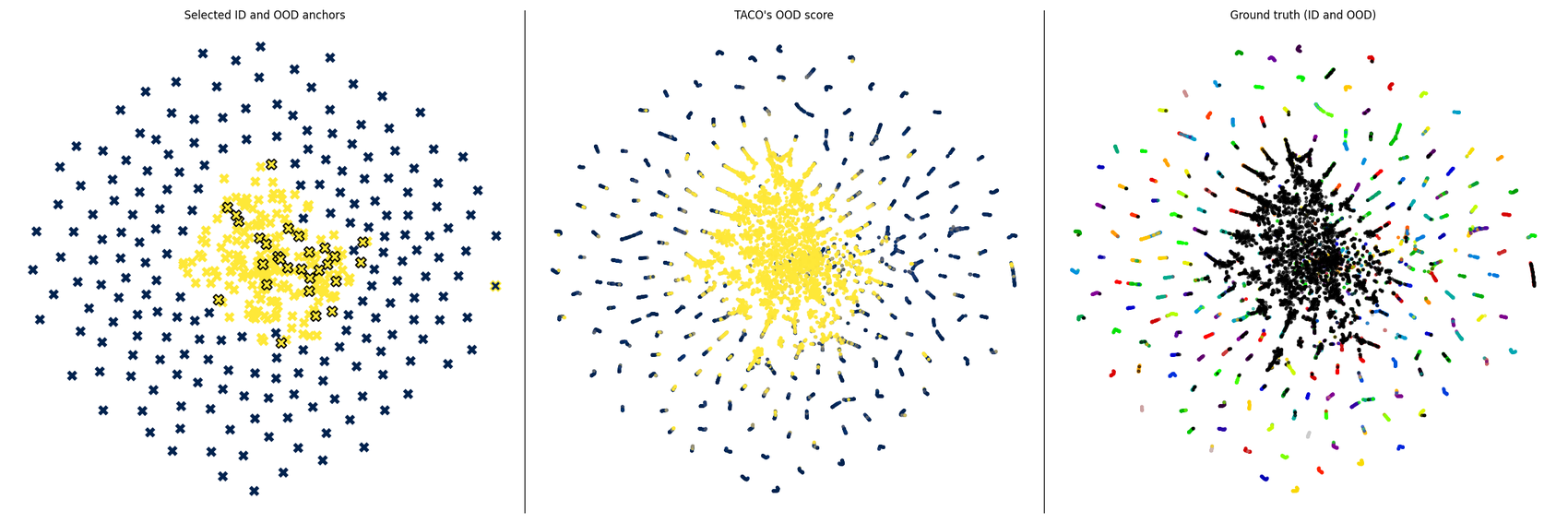}
    \caption{ImageNet200 vs. Textures}
    \label{fig:supp:anchor-tsne1}
    \end{subfigure}%
    \hfill
    \begin{subfigure}{0.42\textwidth}
    \centering
    ZLaP
    \includegraphics[width=1\linewidth]{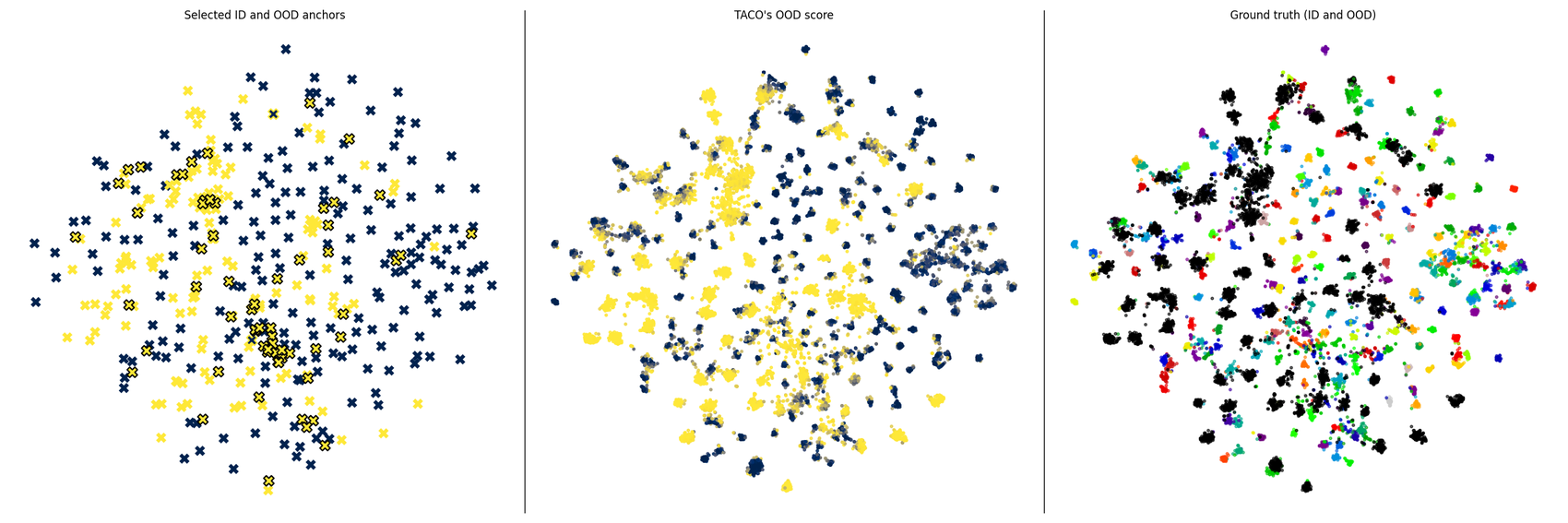}
    InMaP
    \includegraphics[width=1\linewidth]{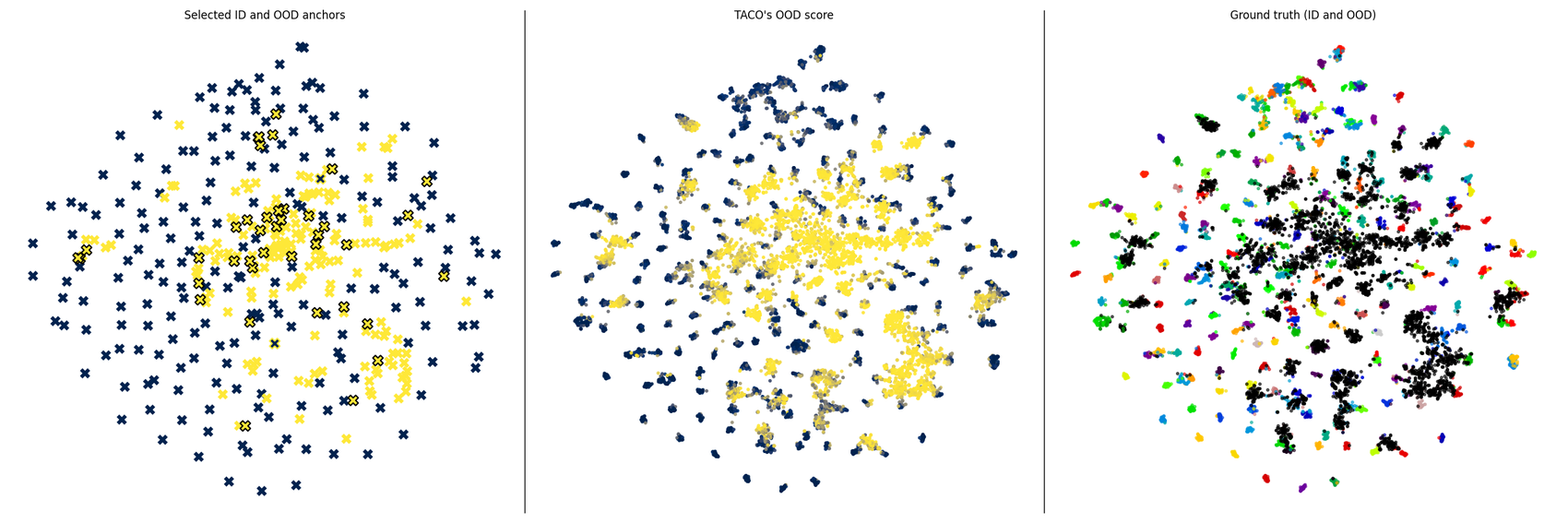}
    InMaP+ZLaP
    \hfill\includegraphics[width=1\linewidth]{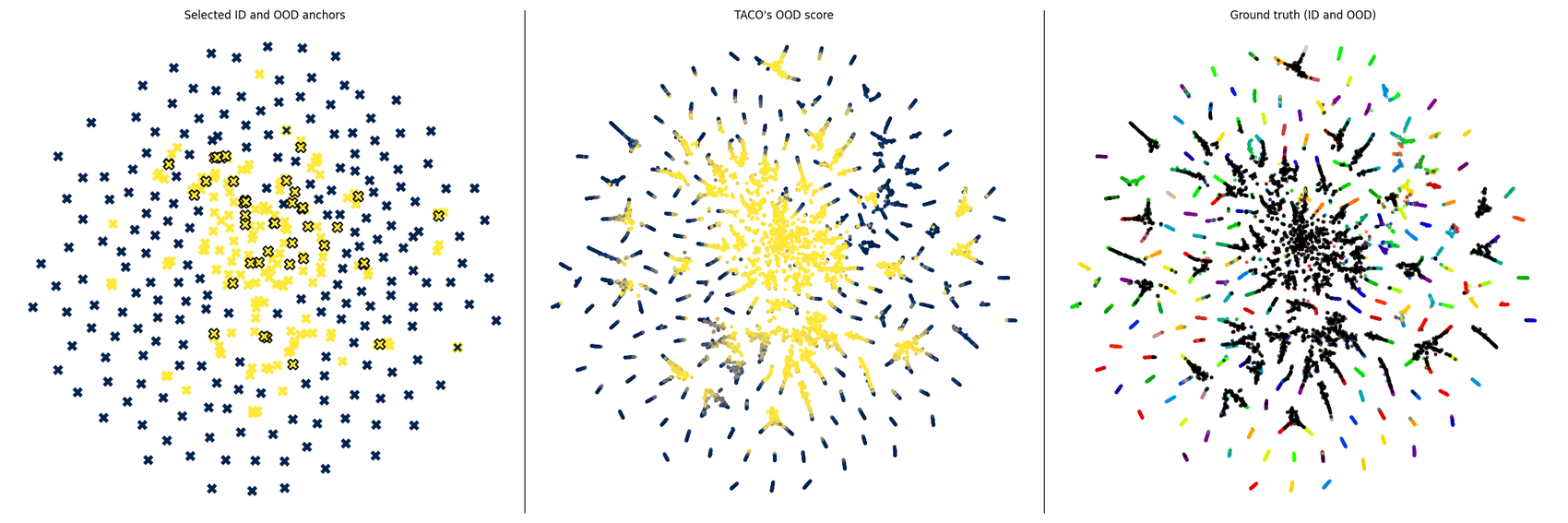}
    TransCLIP
    \hfill\includegraphics[width=1\linewidth]{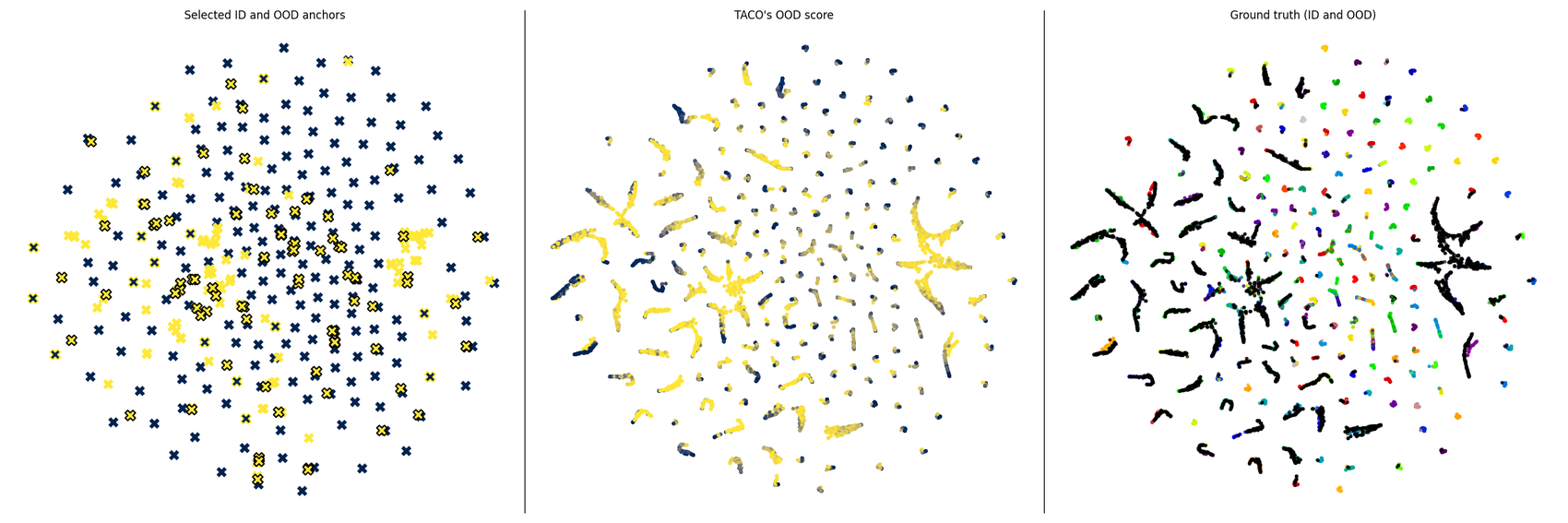}
    Frolic
    \hfill\includegraphics[width=1\linewidth]{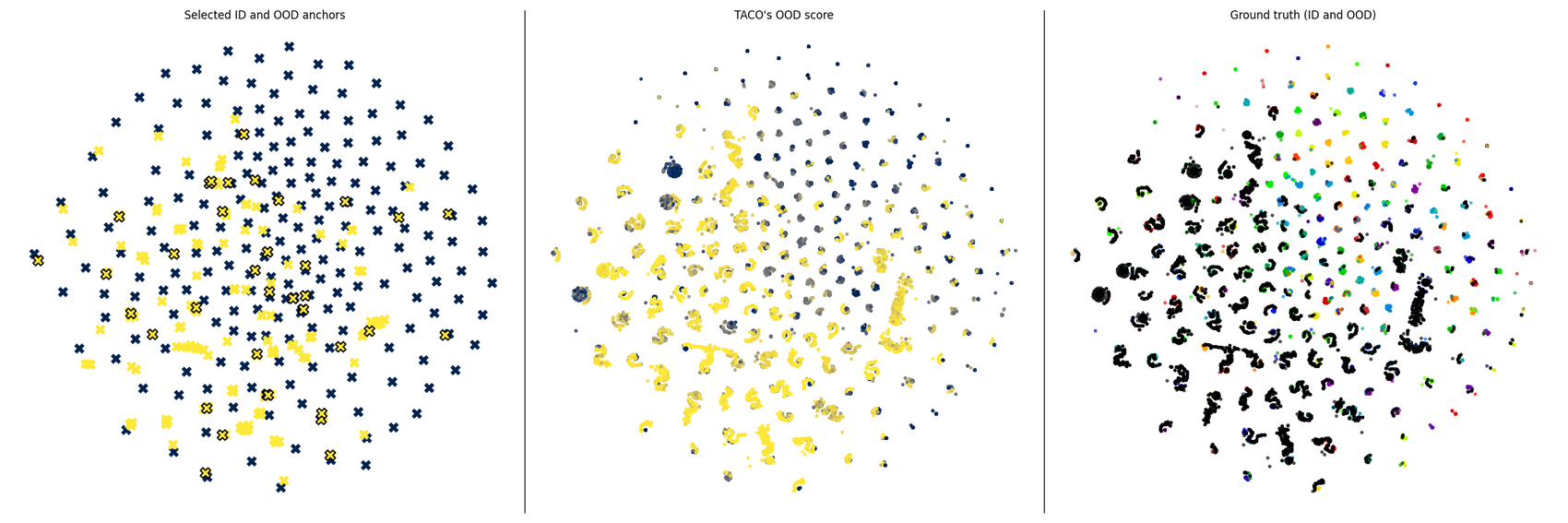}
    Conf-OT
    \hfill\includegraphics[width=1\linewidth]{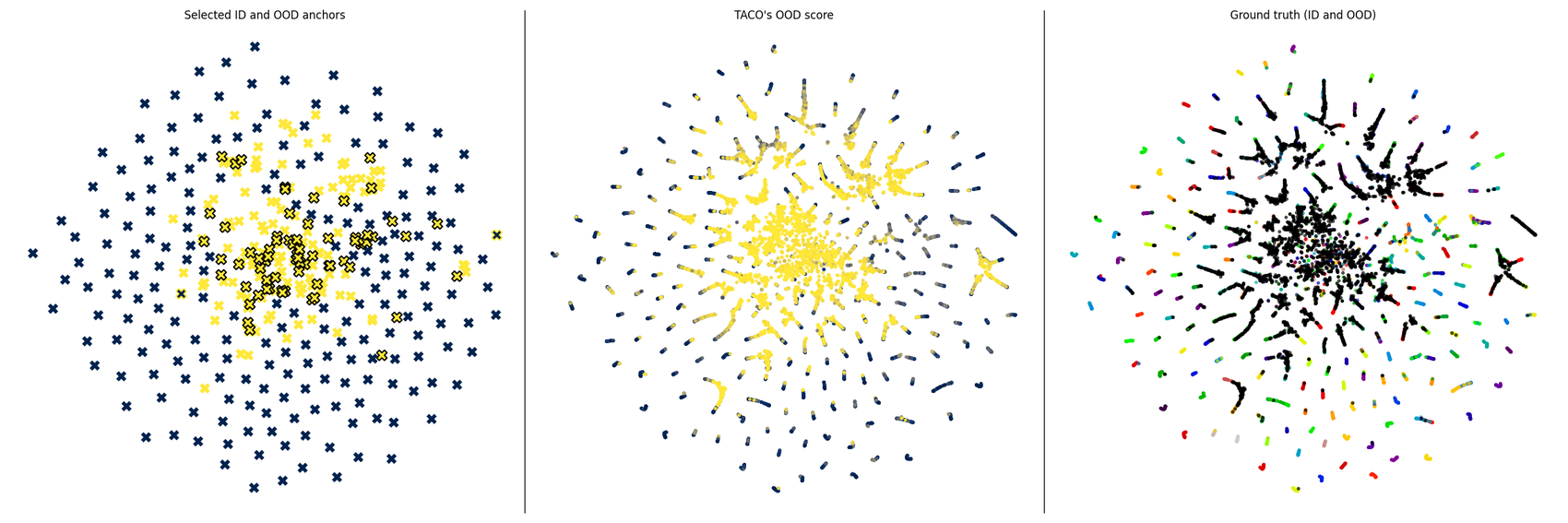}
    \caption{ImageNet200 vs. NINCO}
    \label{fig:supp:anchor-tsne2}
    \end{subfigure}
    \caption{Anchor selection process on ImageNet200 (far and near)}
    \label{fig:supp:anchors1}
\end{figure}

\begin{figure}[b]
    \centering
    \includegraphics[width=0.42\linewidth]{supplementary_figs/supp_tsne_legend_compressed.pdf}\hfill\includegraphics[width=0.42\linewidth]{supplementary_figs/supp_tsne_legend_compressed.pdf}
    
    \begin{subfigure}{0.42\textwidth}
    \centering
    ZLaP
    \includegraphics[width=1\linewidth]{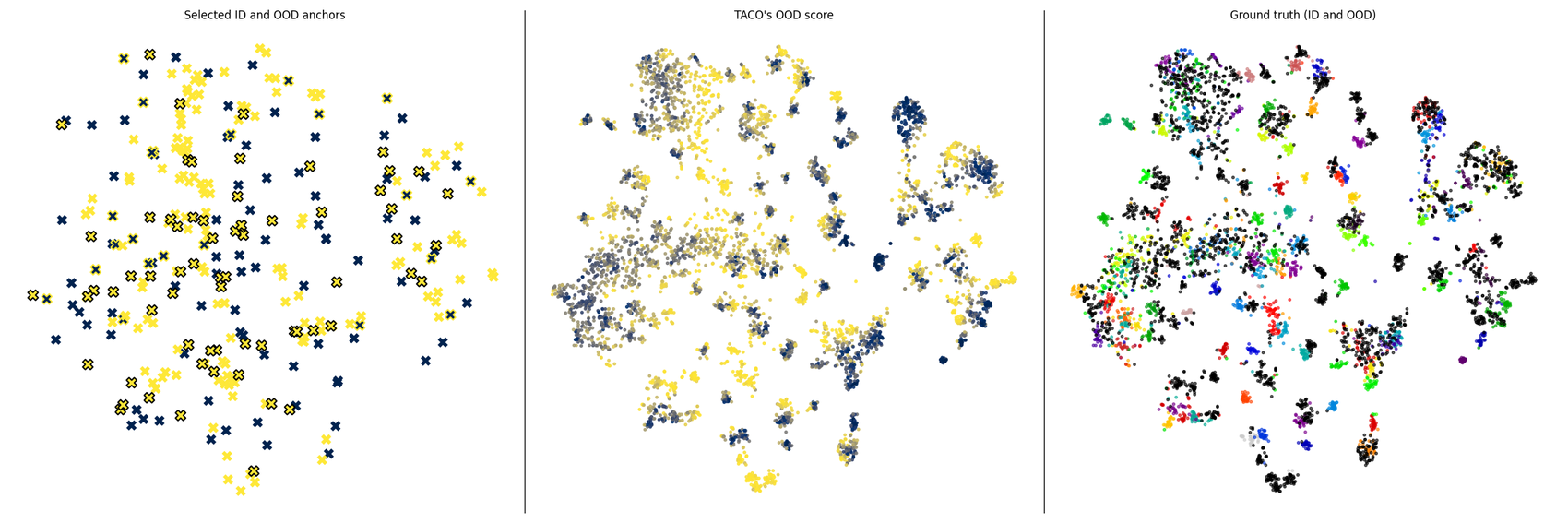}
    InMaP
    \includegraphics[width=1\linewidth]{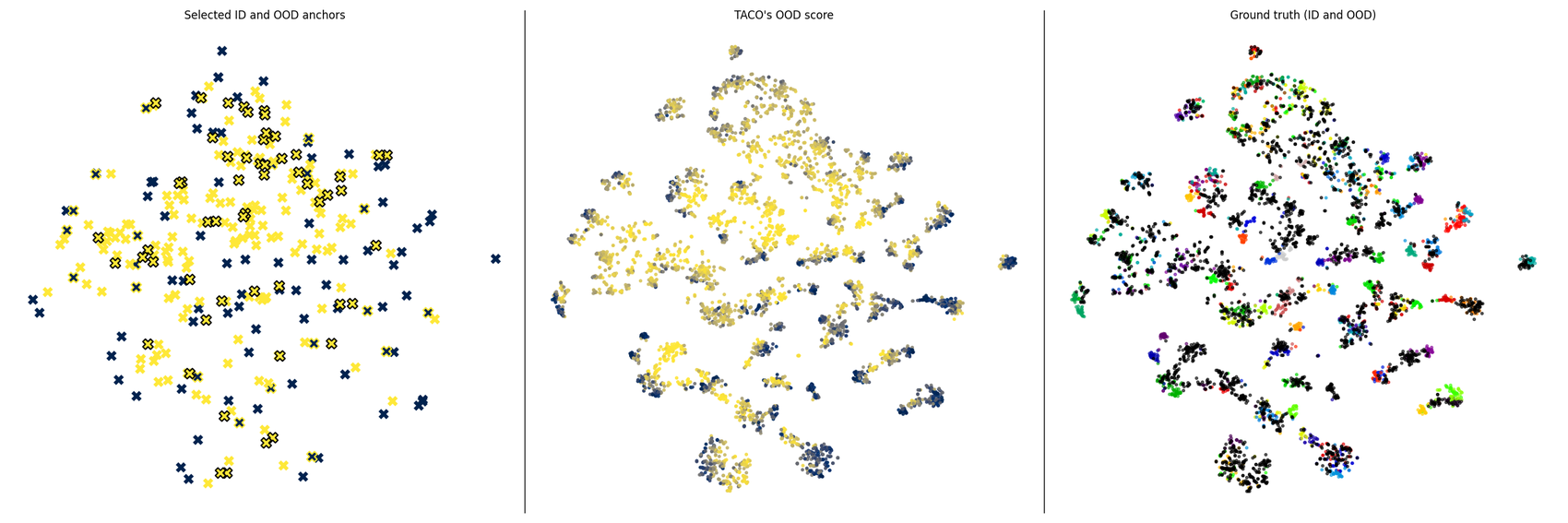}
    InMaP+ZLaP
    \hfill\includegraphics[width=1\linewidth]{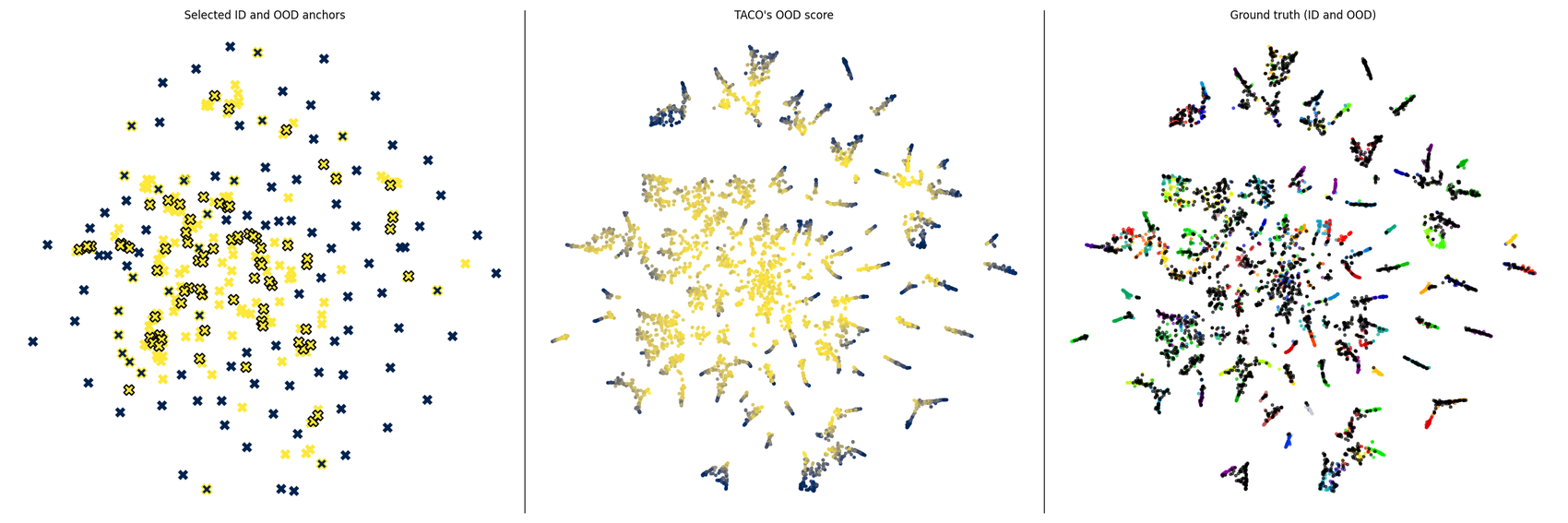}
    TransCLIP
    \hfill\includegraphics[width=1\linewidth]{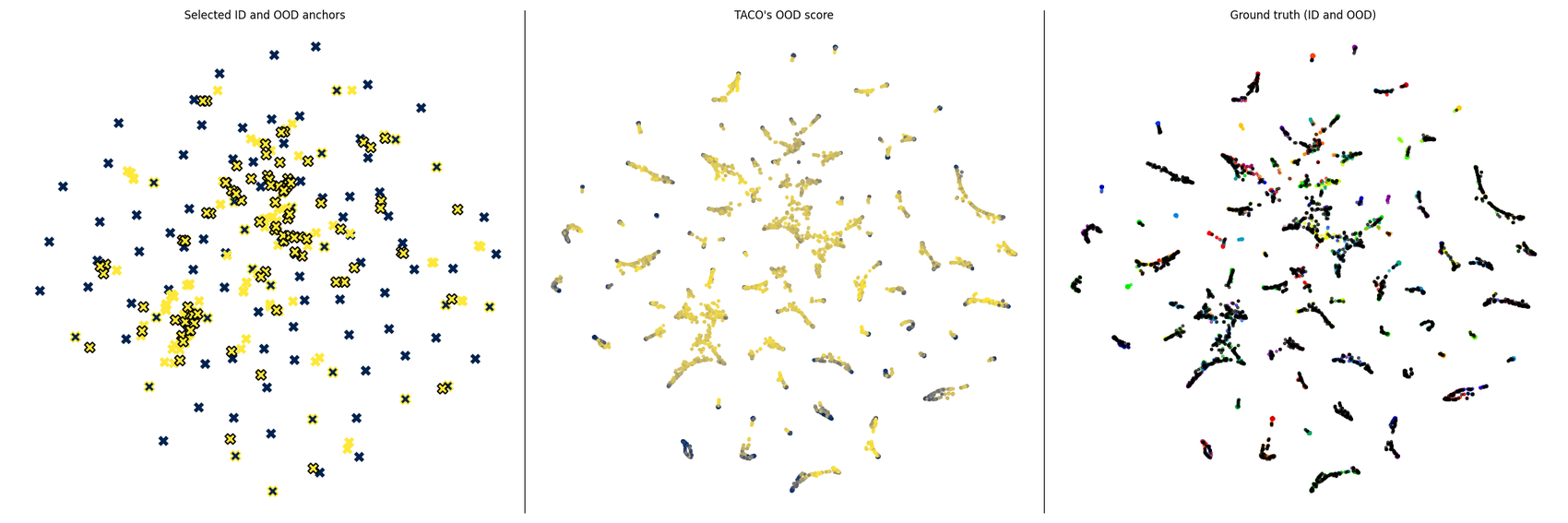}
    Frolic
    \hfill\includegraphics[width=1\linewidth]{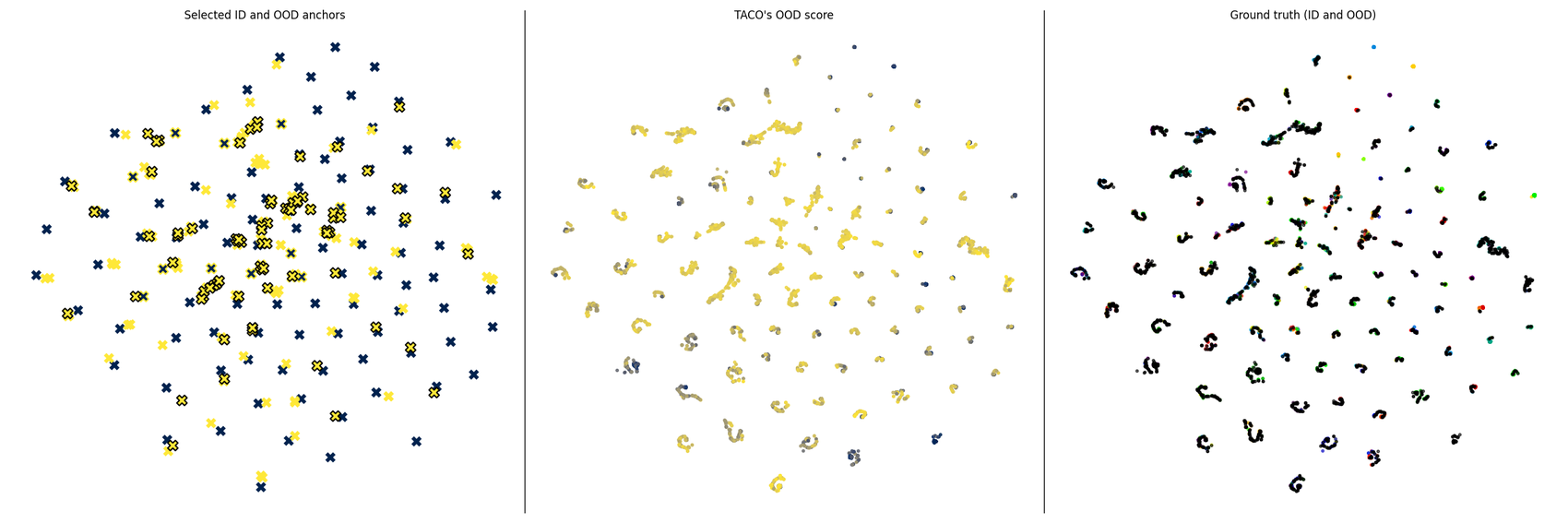}
    Conf-OT
    \hfill\includegraphics[width=1\linewidth]{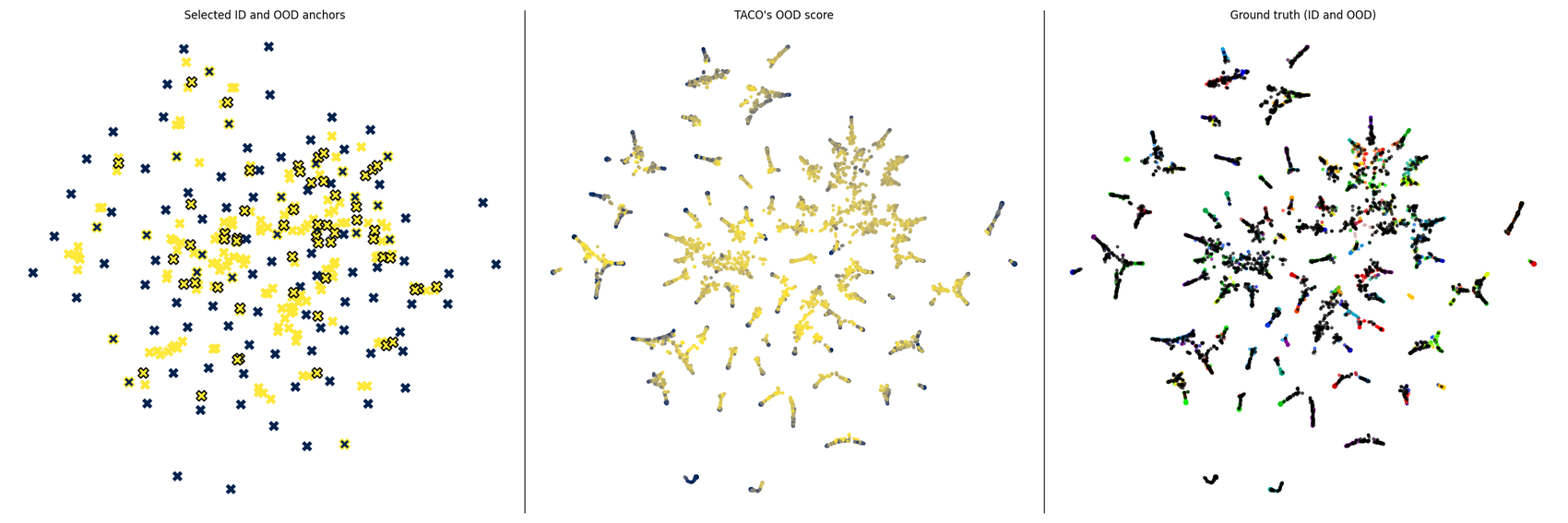}
    \caption{CUB}
    \label{fig:supp:anchor-tsne3}
    \end{subfigure}%
    \hfill
    \begin{subfigure}{0.42\textwidth}
    \centering
    ZLaP
    \includegraphics[width=1\linewidth]{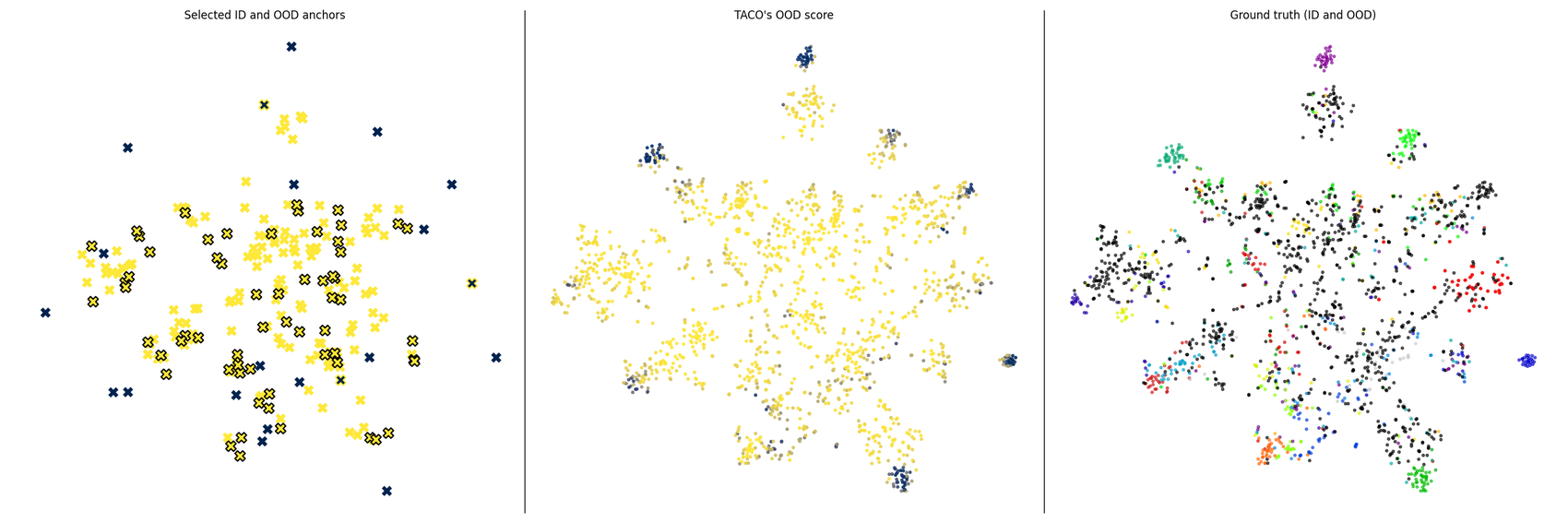}
    InMaP
    \includegraphics[width=1\linewidth]{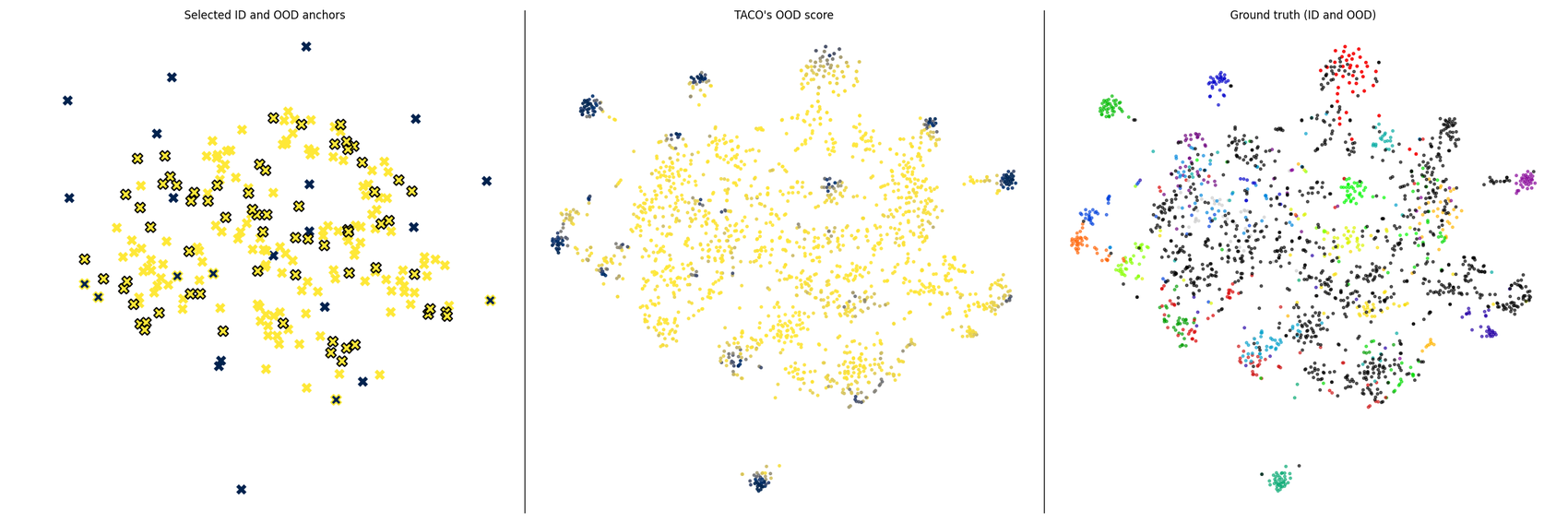}
    InMaP+ZLaP
    \hfill\includegraphics[width=1\linewidth]{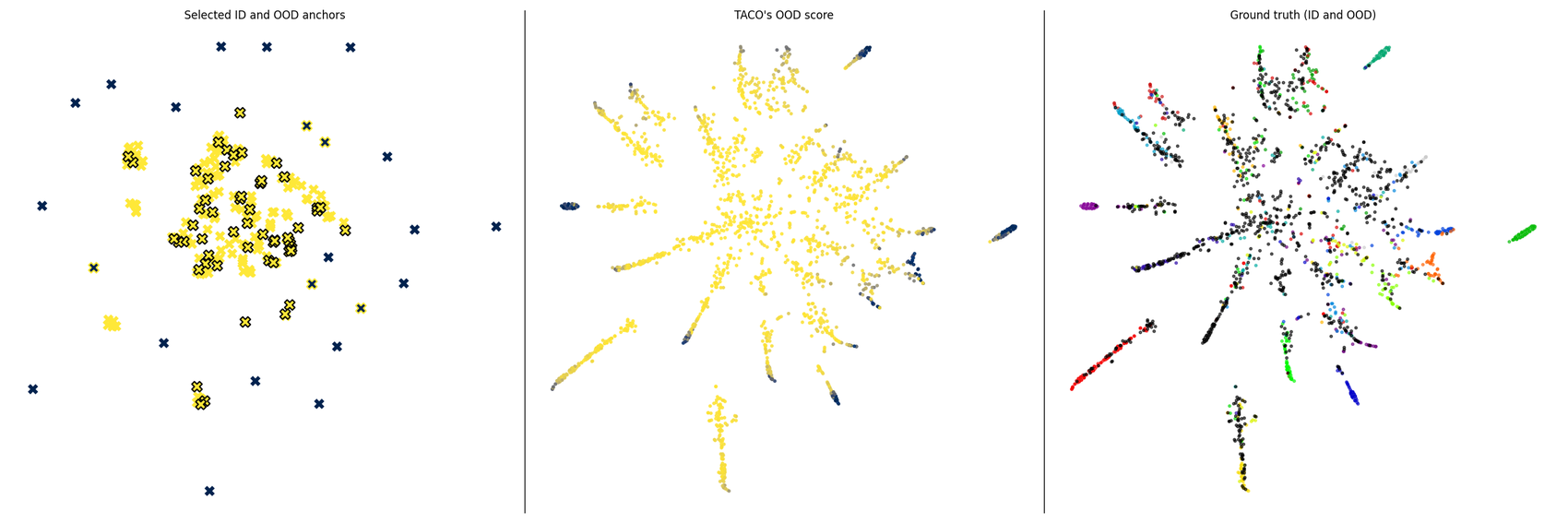}
    TransCLIP
    \hfill\includegraphics[width=1\linewidth]{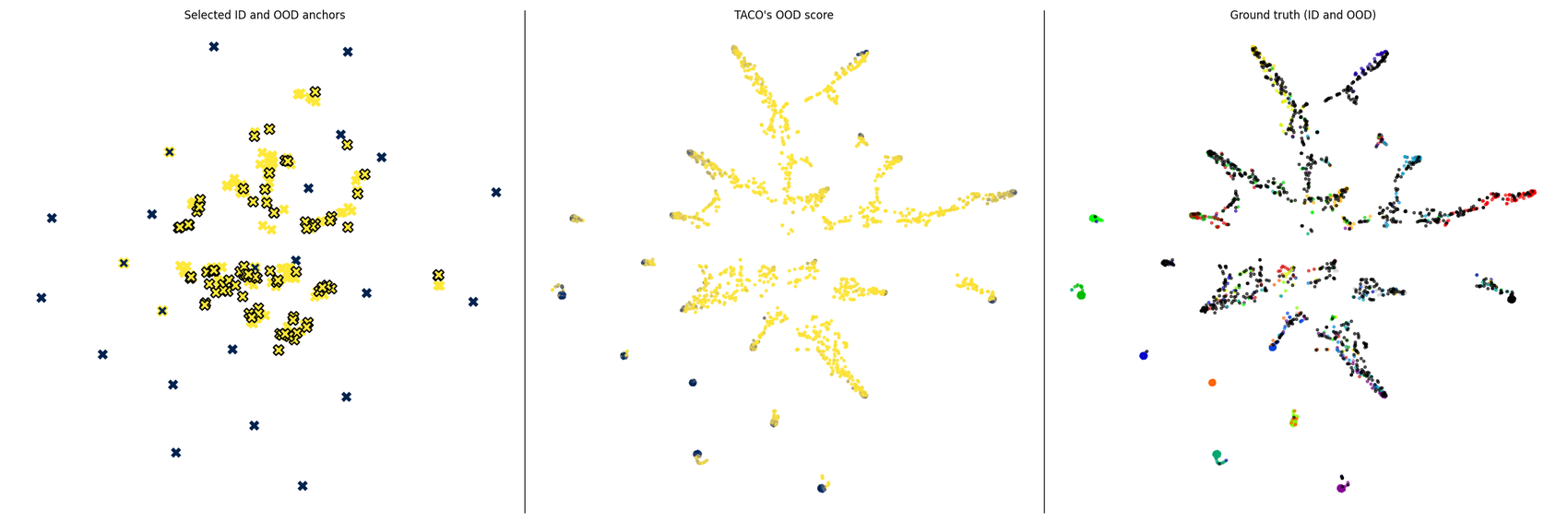}
    Frolic
    \hfill\includegraphics[width=1\linewidth]{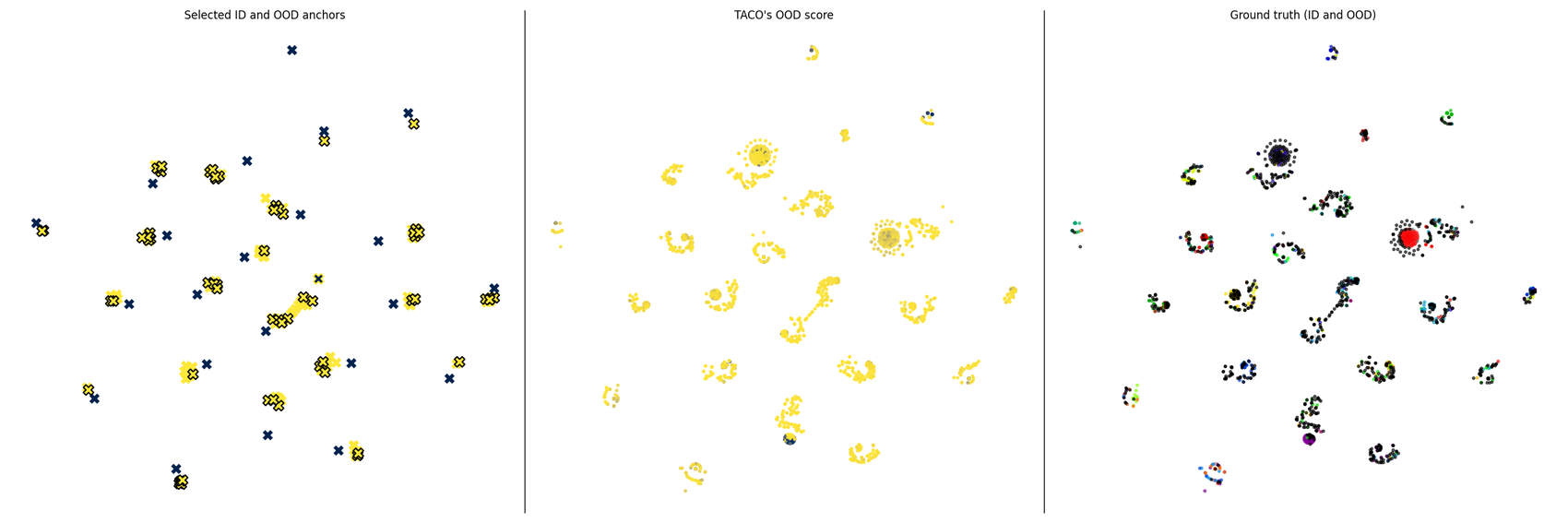}
    Conf-OT
    \hfill\includegraphics[width=1\linewidth]{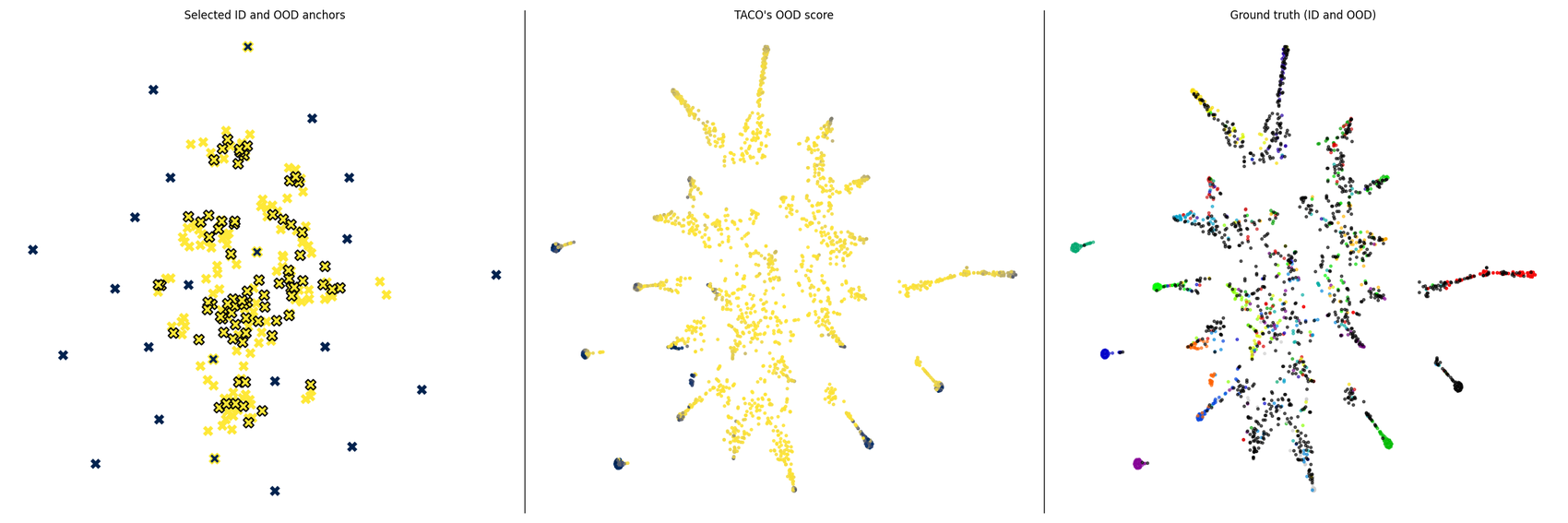}
    \caption{Textures}
    \label{fig:supp:anchor-tsne4}
    \end{subfigure}
    \caption{Anchor selection process on OSR benchmarks (fine-grained)}
    \label{fig:supp:anchors2}
\end{figure}

\clearpage
\paragraph{Qualitative examples} In Figures \ref{fig:supp:anchors1} and \ref{fig:supp:anchors2}, we qualitatively show how we select the anchors and how they influence the modeling of the ID and the OOD space. To generate these plots, we used 2D t-SNE~\cite{tsne_2008}, as implemented in scikit-learn, with PCA initialization and perplexity=30. We fit the t-SNE once per dataset using the probabilities generated from the logits of each classifier (the exact same thing TACO uses to select the anchors) and show, highlighted in three different plots: the anchors selected by TACO, the OOD score generated by TACO, and the ground truth with the ID samples colored by class and OOD samples in black. Results are based on CLIP B/16.

In these figures, we included near-OOD (ImageNet200 vs. NINCO), far-OOD (ImageNet200 vs. Textures), and OSR (SSB CUB and OODDB Textures) pairs. Despite substantial differences in the underlying space structures across the methods, TACO reliably maps out ID and and OOD regions.

\clearpage

\subsection{OOD score distribution}\label{supp:oodscore}

\begin{figure}[b]
    \centering
    
    \begin{subfigure}{0.3\textwidth}
    \centering
    ZLaP
    \includegraphics[width=1\linewidth]{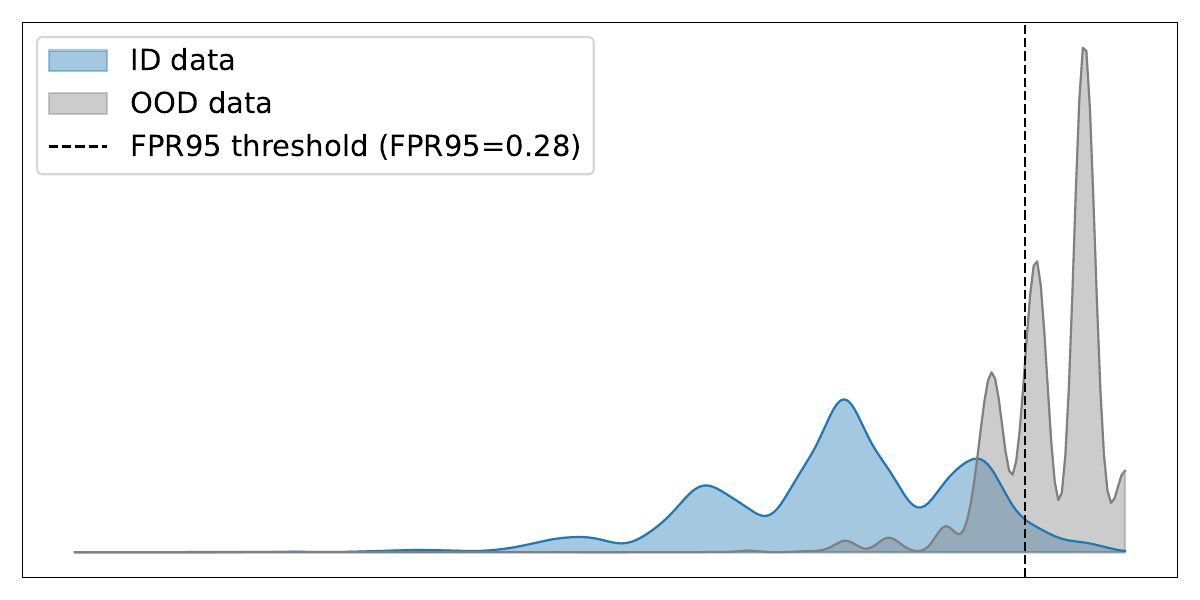}
    InMaP
    \includegraphics[width=1\linewidth]{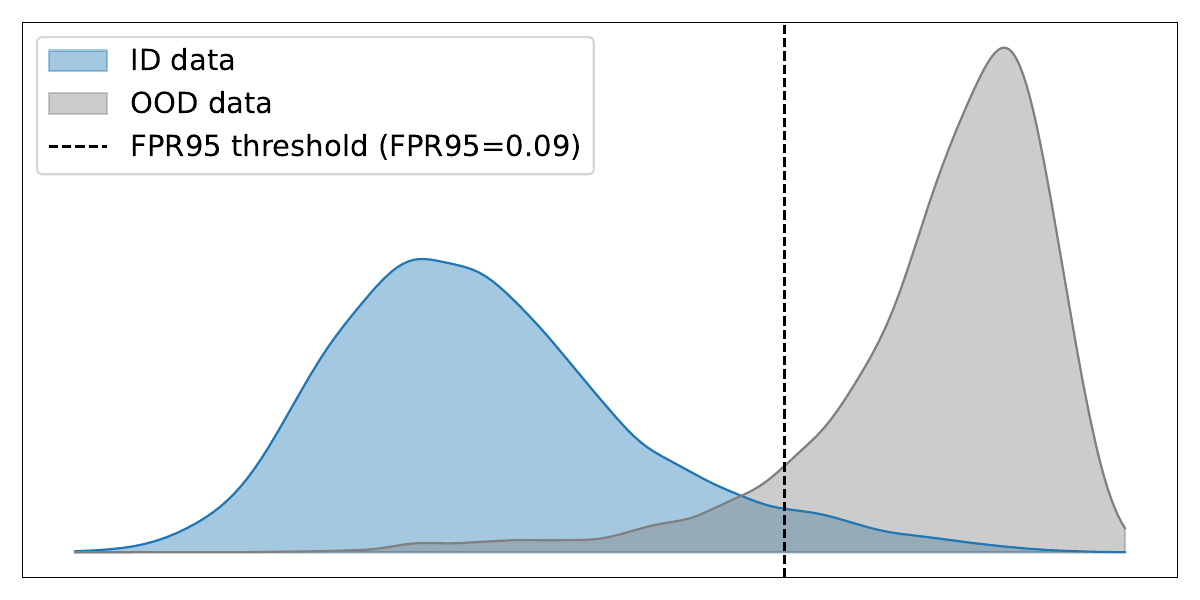}
    InMaP+ZLaP
    \hfill\includegraphics[width=1\linewidth]{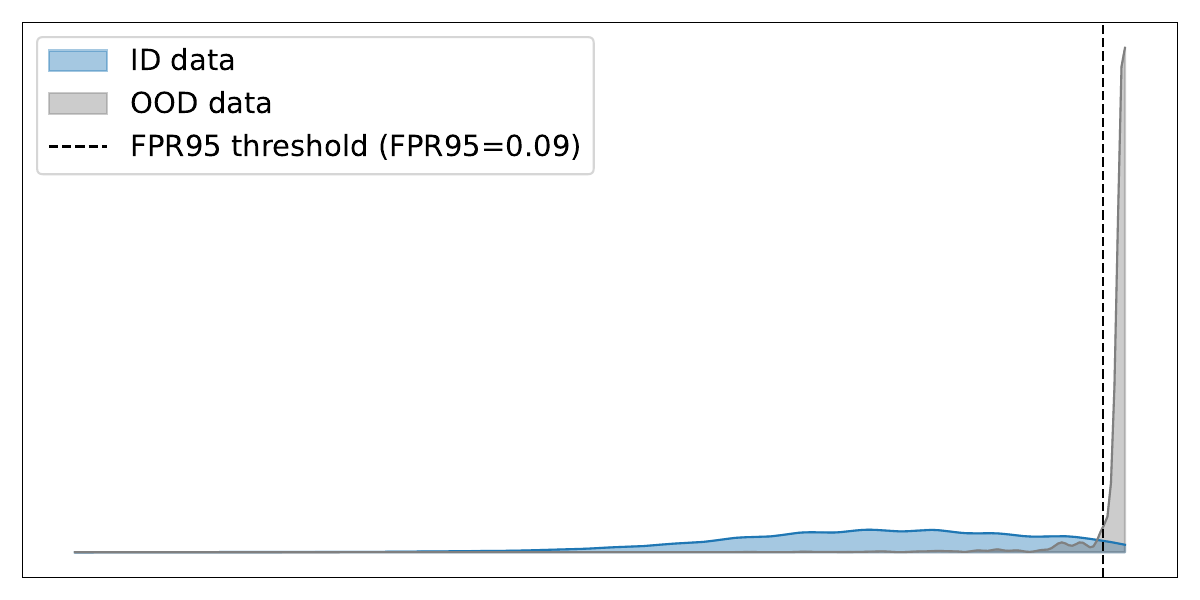}
    TransCLIP
    \hfill\includegraphics[width=1\linewidth]{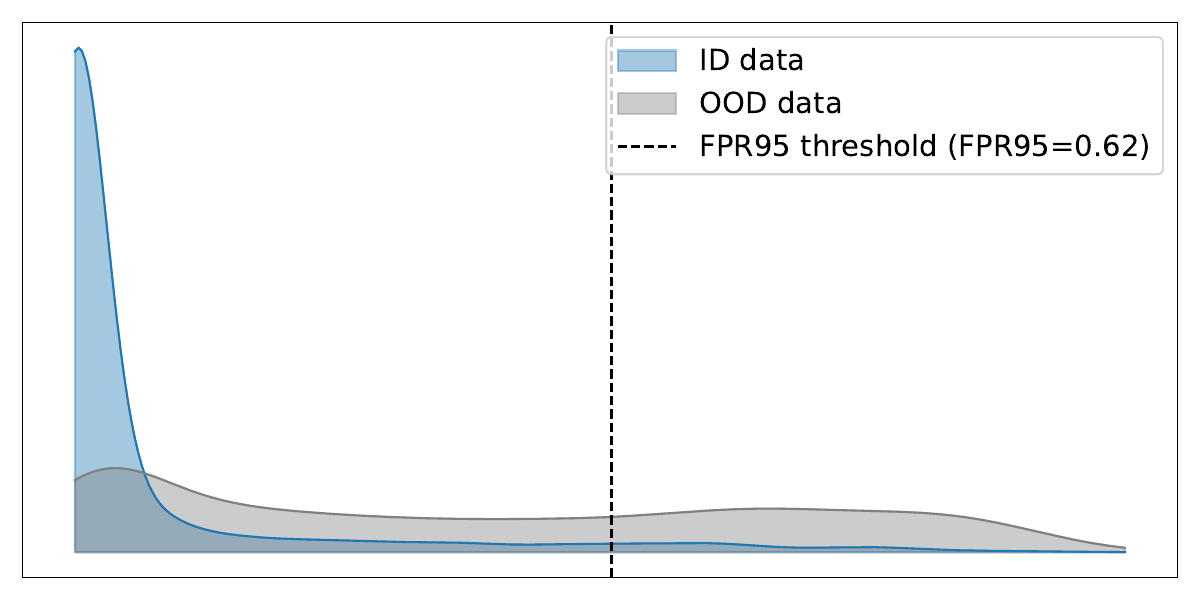}
    Frolic
    \hfill\includegraphics[width=1\linewidth]{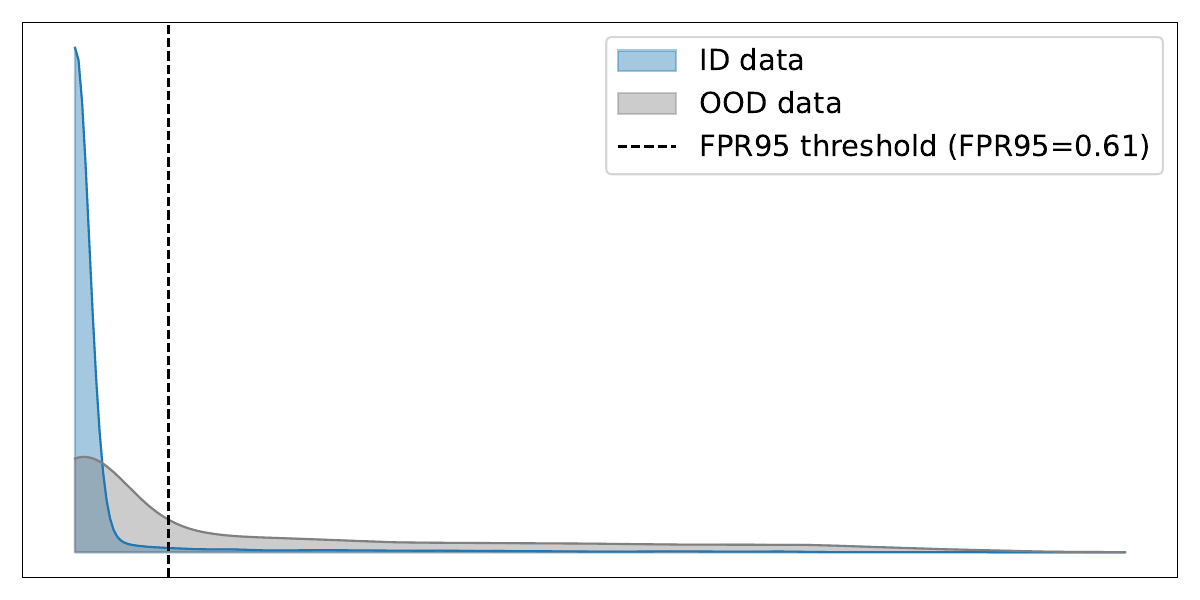}
    Conf-OT
    \hfill\includegraphics[width=1\linewidth]{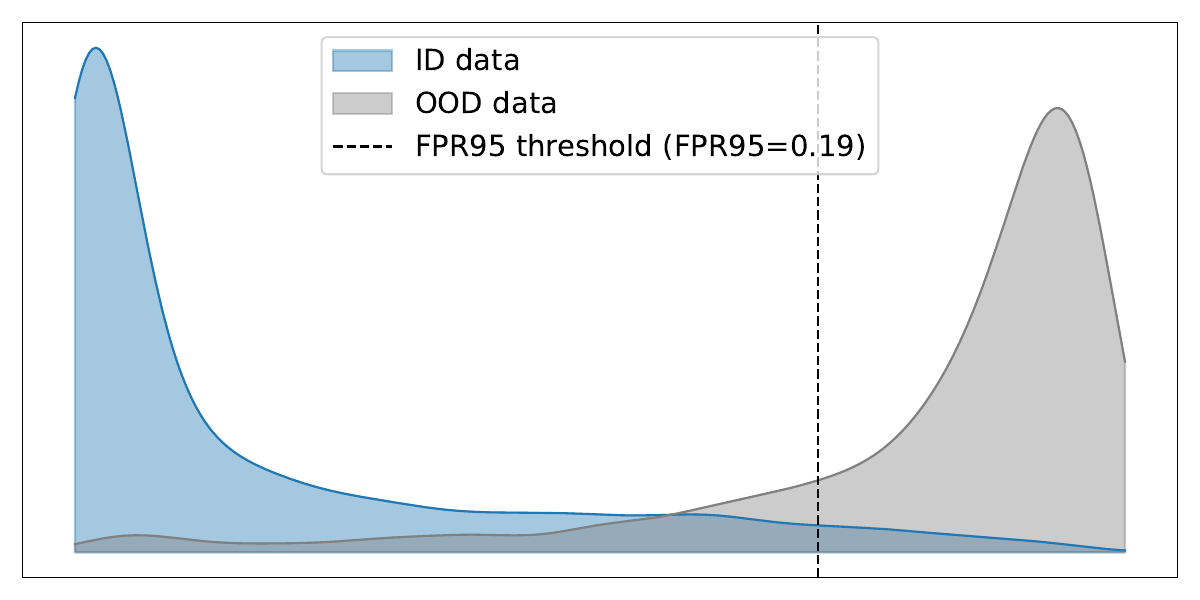}
    \caption{Before TACO}
    \label{fig:supp:before_dist}
    \end{subfigure}%
    \hspace{2em}
    \begin{subfigure}{0.3\textwidth}
    \centering
    ZLaP + \textbf{TACO}
    \includegraphics[width=1\linewidth]{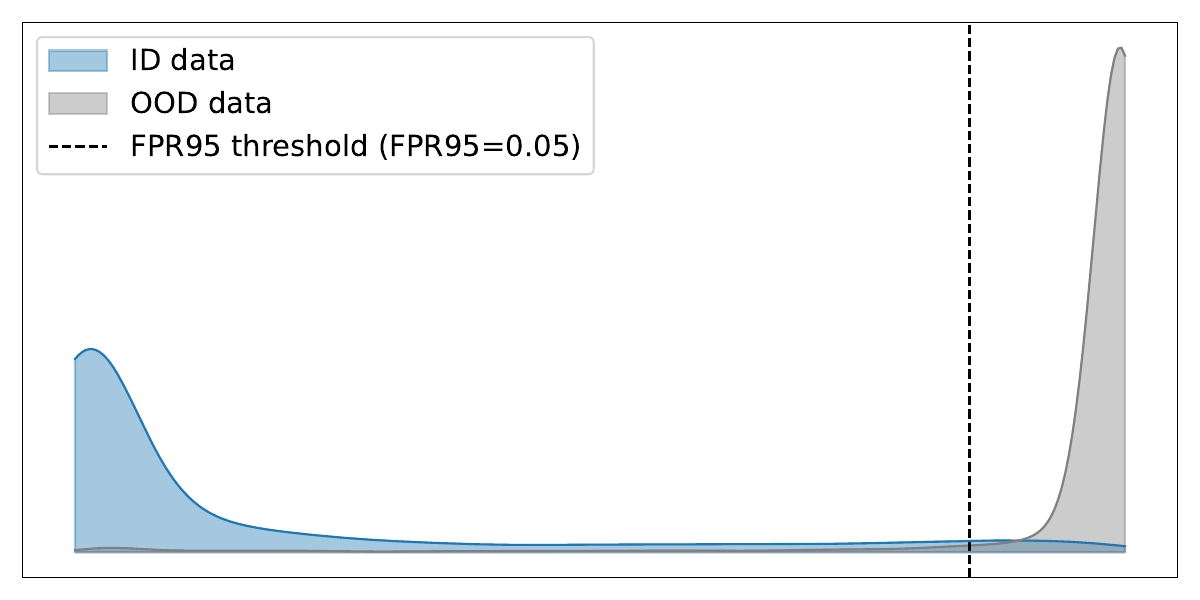}
    InMaP + \textbf{TACO}
    \includegraphics[width=1\linewidth]{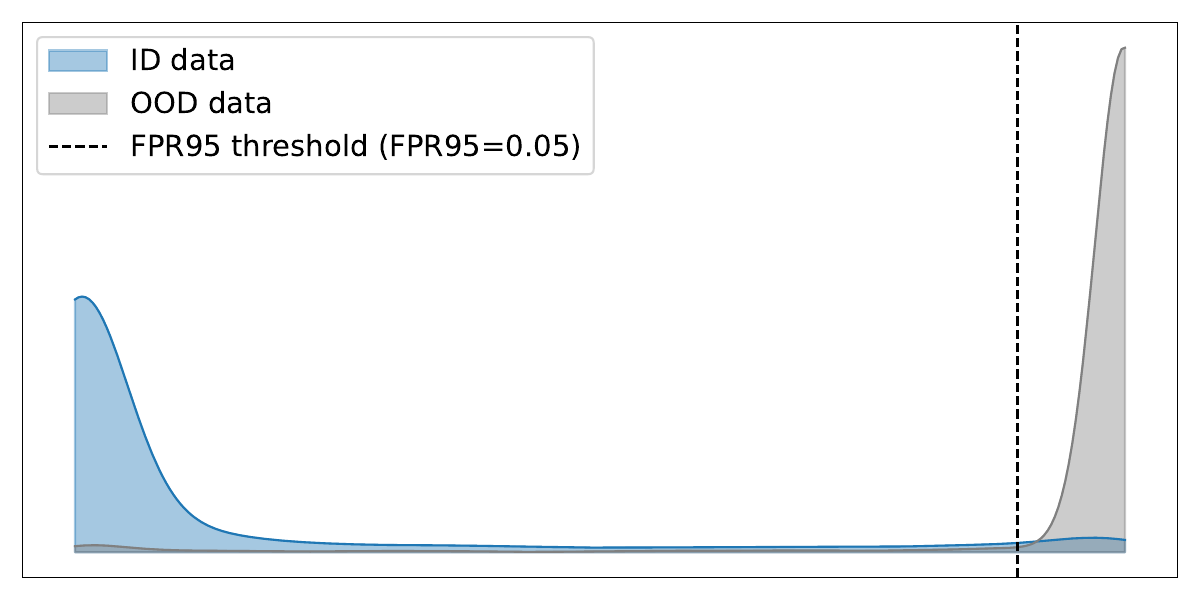}
    InMaP+ZLaP + \textbf{TACO}
    \hfill\includegraphics[width=1\linewidth]{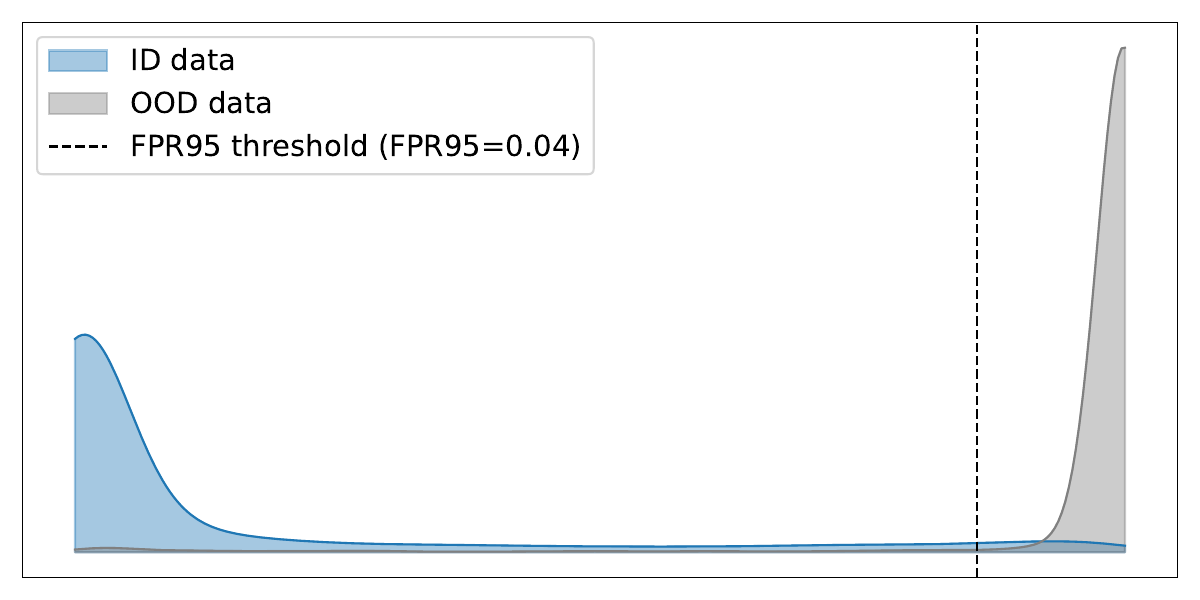}
    TransCLIP + \textbf{TACO}
    \hfill\includegraphics[width=1\linewidth]{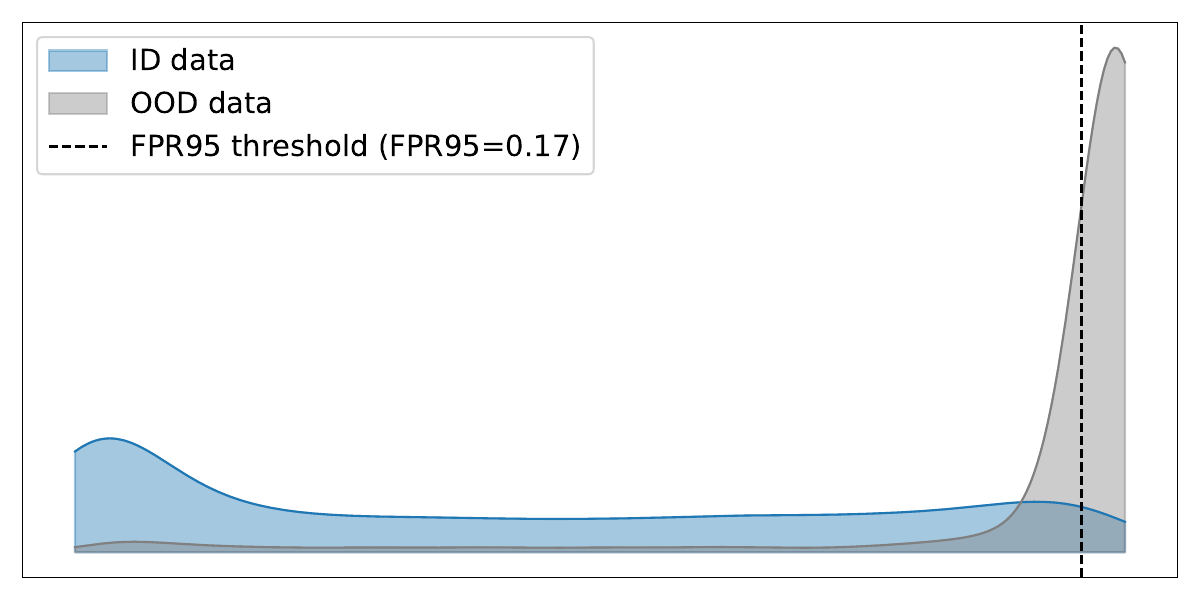}
    Frolic + \textbf{TACO}
    \hfill\includegraphics[width=1\linewidth]{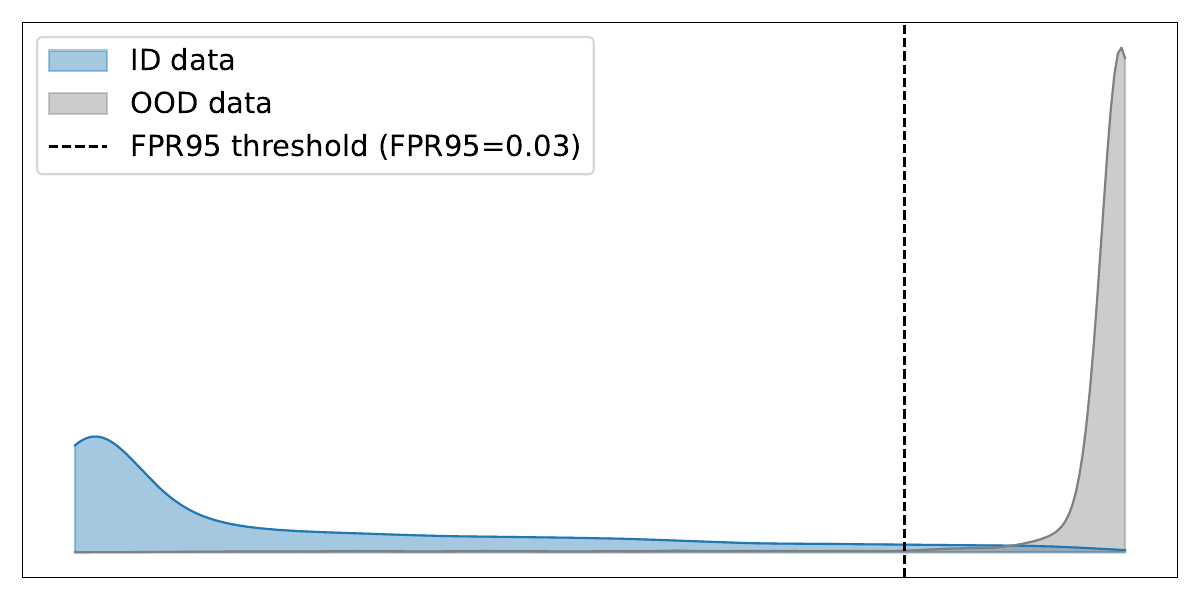}
    Conf-OT + \textbf{TACO}
    \hfill\includegraphics[width=1\linewidth]{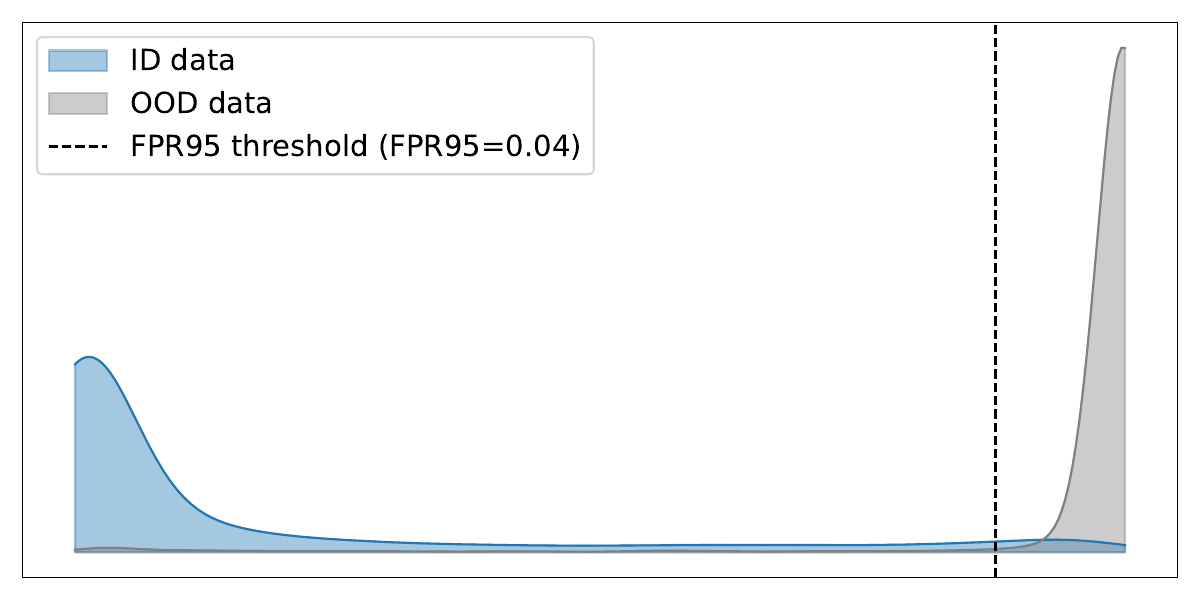}
    \caption{After TACO}
    \label{fig:supp:after_dist}
    \end{subfigure}
    \caption{ImageNet200 vs Textures}
    \label{fig:supp:dist1}
\end{figure}

\begin{figure}[b]
    \centering
    
    \begin{subfigure}{0.3\textwidth}
    \centering
    ZLaP
    \includegraphics[width=1\linewidth]{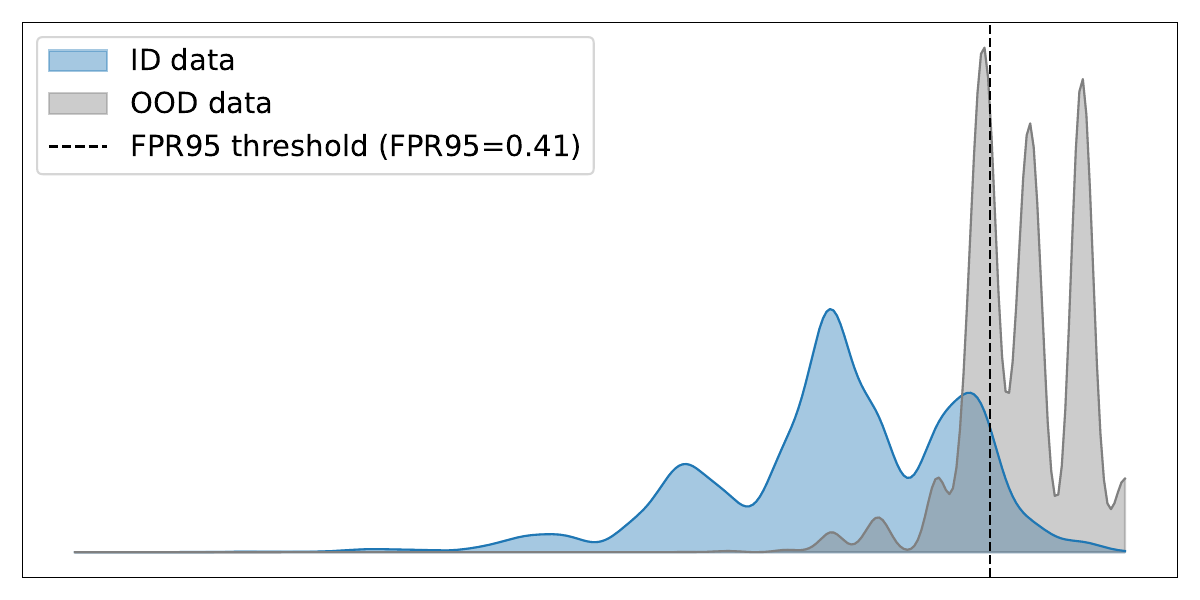}
    InMaP
    \includegraphics[width=1\linewidth]{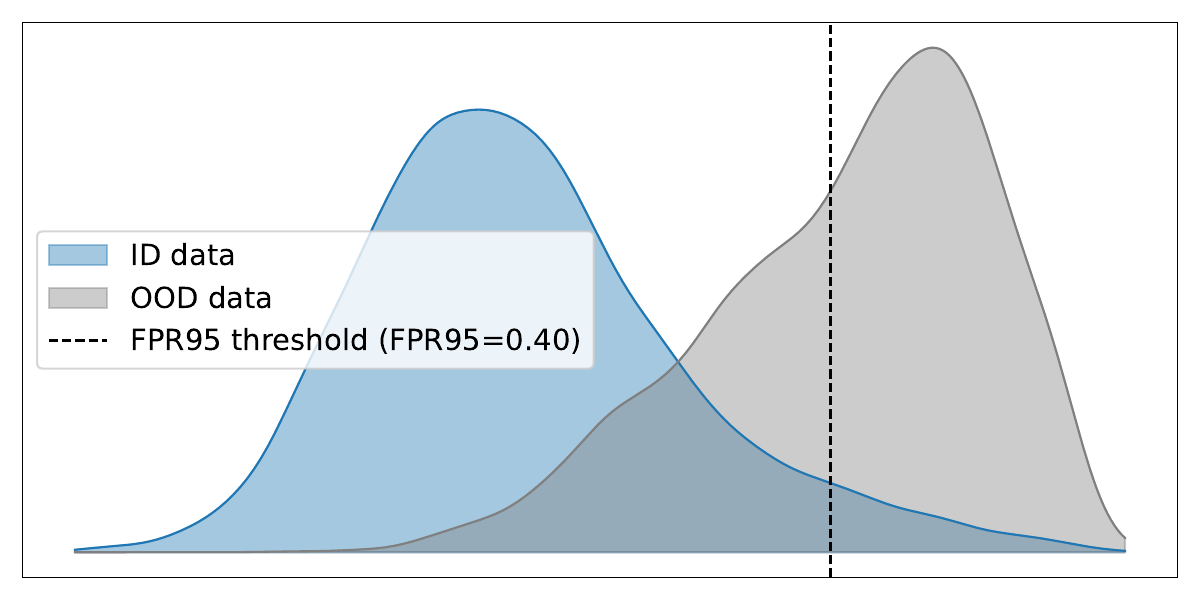}
    InMaP+ZLaP
    \hfill\includegraphics[width=1\linewidth]{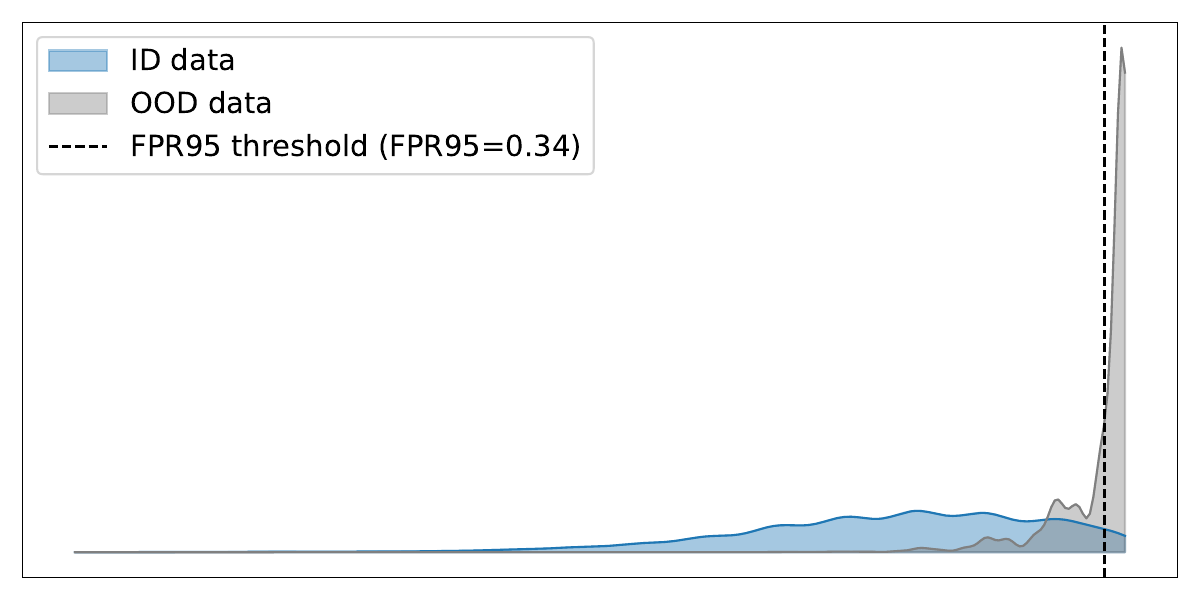}
    TransCLIP
    \hfill\includegraphics[width=1\linewidth]{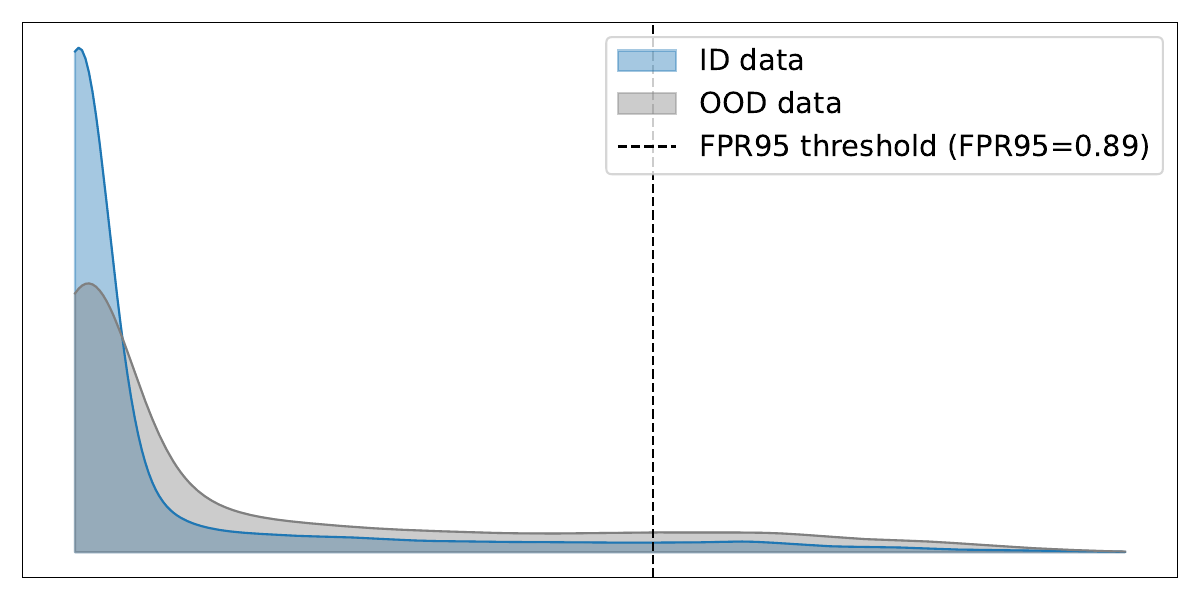}
    Frolic
    \hfill\includegraphics[width=1\linewidth]{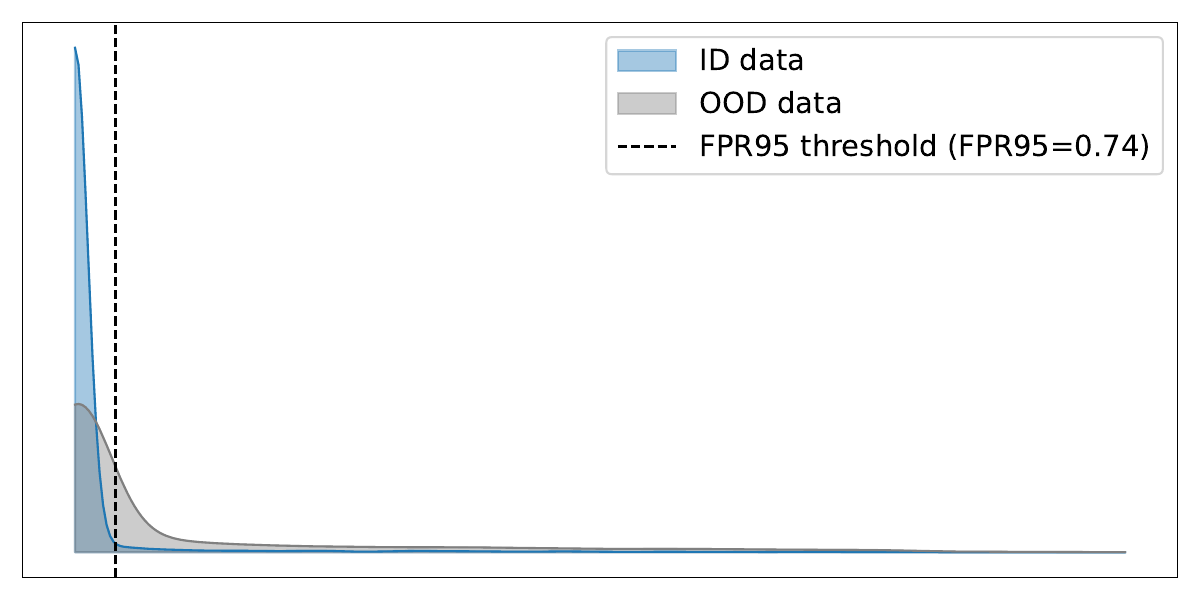}
    Conf-OT
    \hfill\includegraphics[width=1\linewidth]{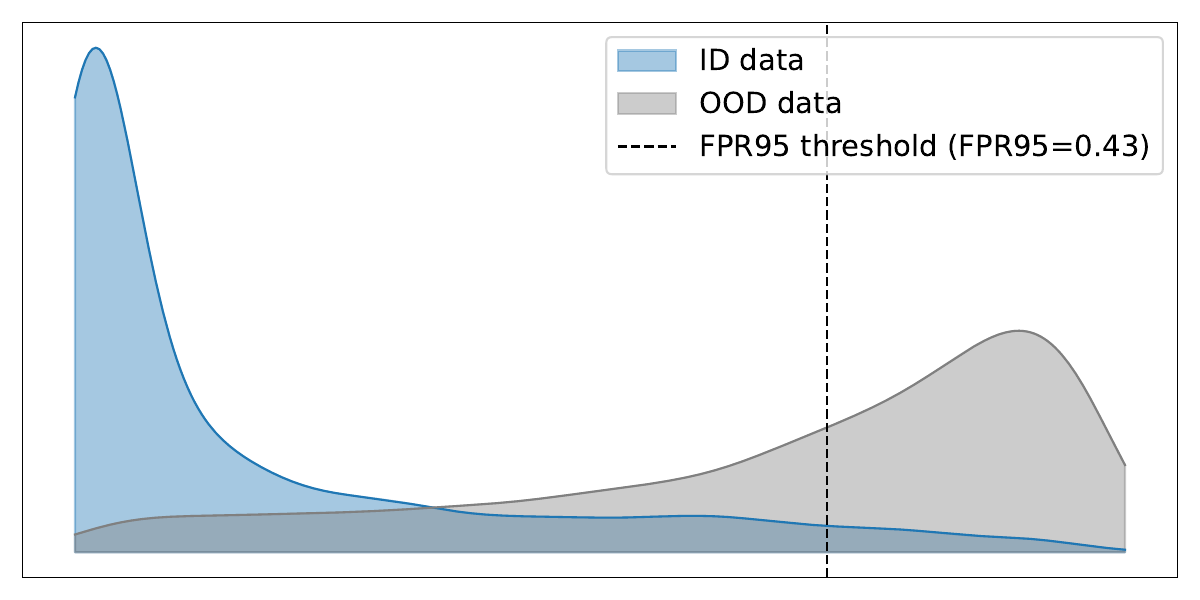}
    \caption{Before TACO}
    \label{fig:supp:before_dist2}
    \end{subfigure}%
    \hspace{2em}
    \begin{subfigure}{0.3\textwidth}
    \centering
    ZLaP + \textbf{TACO}
    \includegraphics[width=1\linewidth]{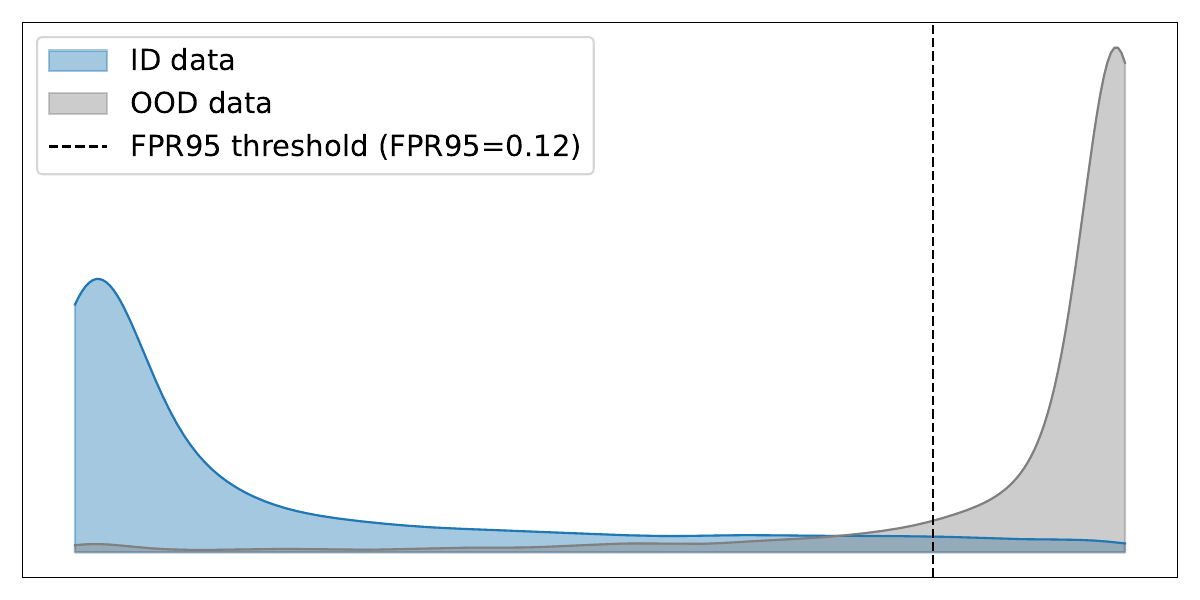}
    InMaP + \textbf{TACO}
    \includegraphics[width=1\linewidth]{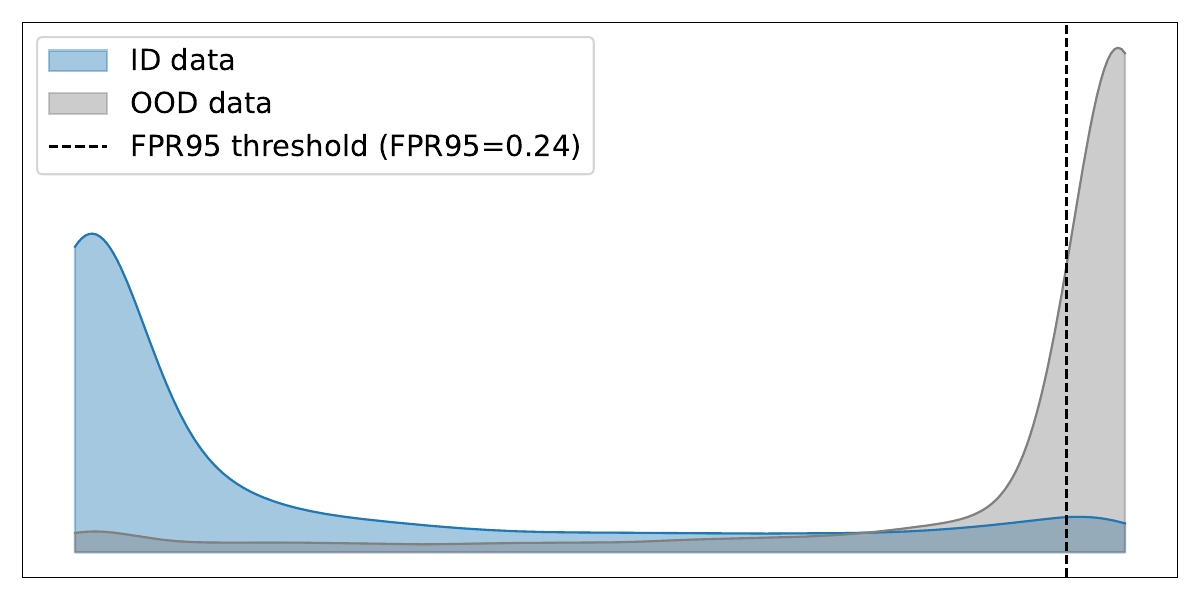}
    InMaP+ZLaP + \textbf{TACO}
    \hfill\includegraphics[width=1\linewidth]{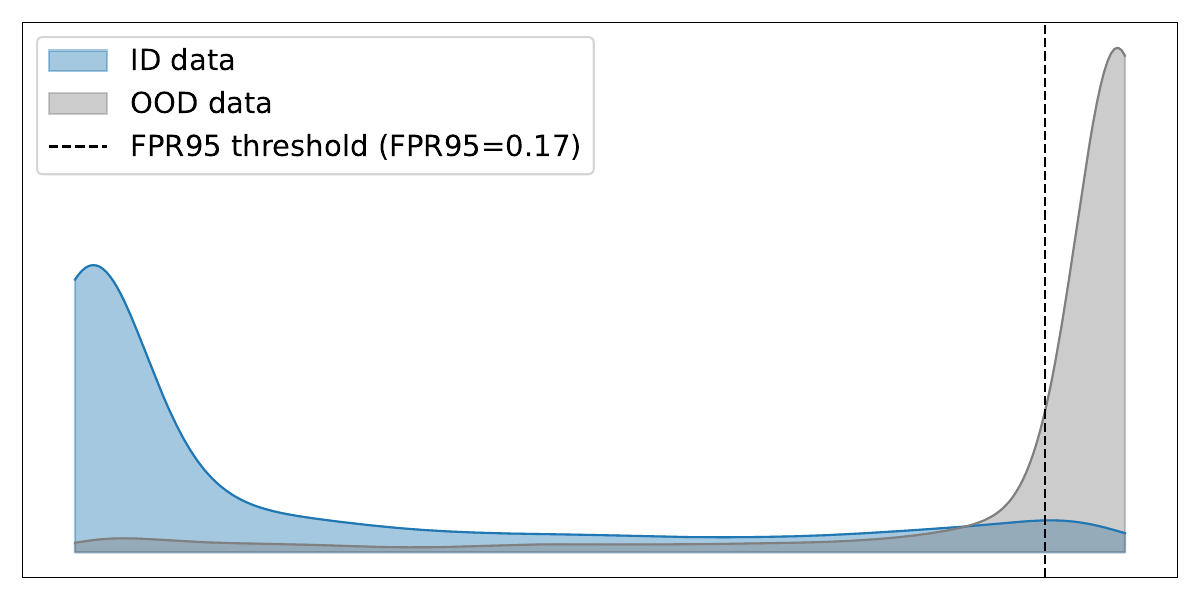}
    TransCLIP + \textbf{TACO}
    \hfill\includegraphics[width=1\linewidth]{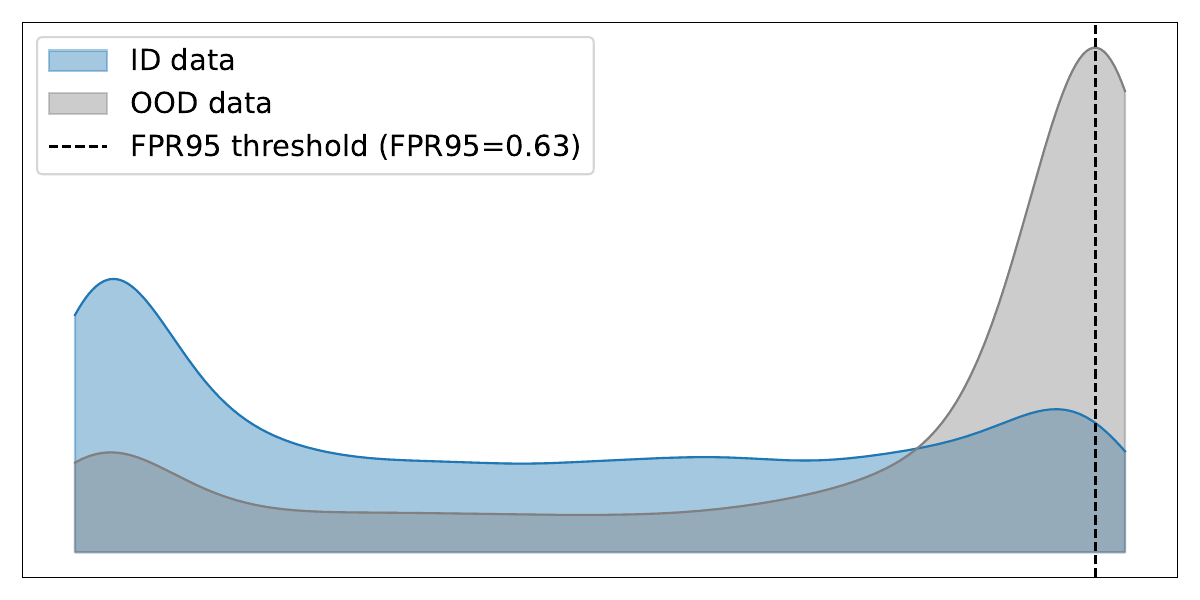}
    Frolic + \textbf{TACO}
    \hfill\includegraphics[width=1\linewidth]{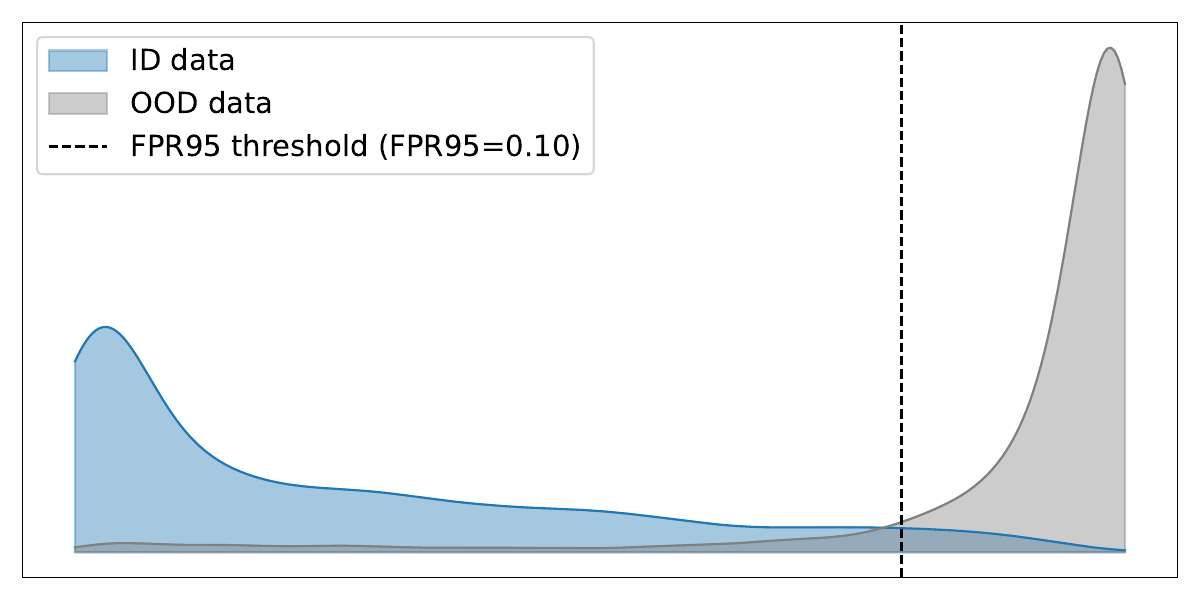}
    Conf-OT + \textbf{TACO}
    \hfill\includegraphics[width=1\linewidth]{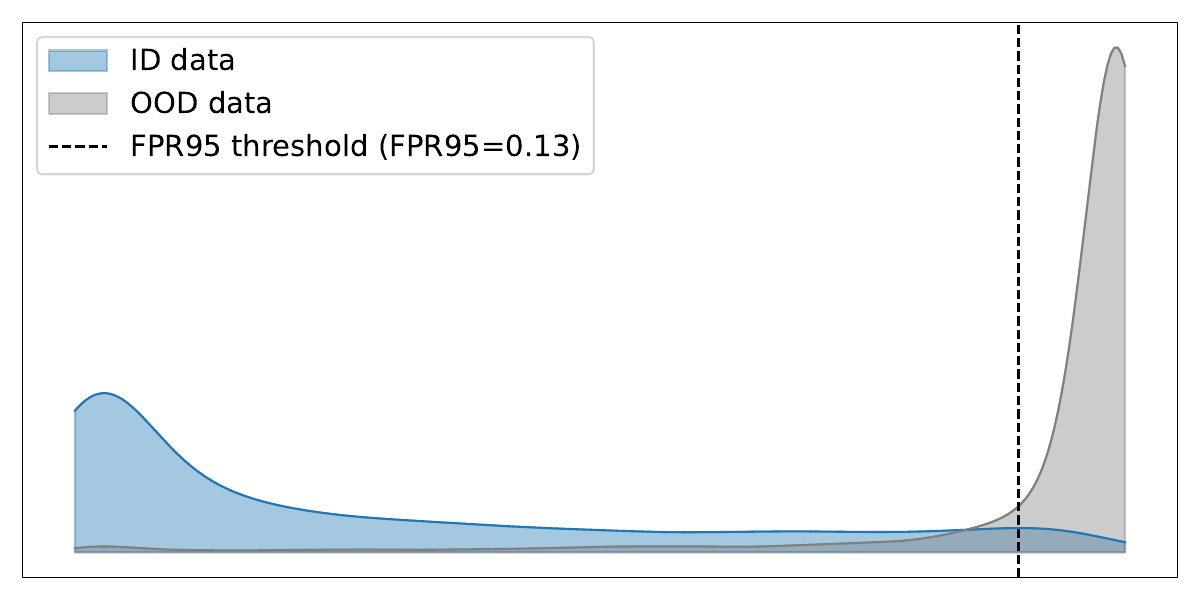}
    \caption{After TACO}
    \label{fig:supp:after_dist2}
    \end{subfigure}
    \caption{ImageNet200 vs. NINCO}
    \label{fig:supp:dist2}
\end{figure}

In Figure~\ref{fig:supp:dist1} and~\ref{fig:supp:dist2}, we show the distribution of OOD scores produced by some transductive classifiers (ZLaP, InMaP, TransCLIP, Frolic and Conf-OT) and by TACO on top of them across the full test set. The X-axis represents the OOD score and the Y-axis the density. All results are based on CLIP ViT-B/16. TACO promotes separability between ID and OOD samples.

\clearpage

\subsection{Compute requirements}\label{supp:compute}

In Table~\ref{tab:inference_measurements} we measure the inference time and peak VRAM consumption of our approach vs. baselines on the same computing hardware (described above), with ViT-B/16, a fixed batch size of 64 for feature extraction, and on 2 different open-set test sets (the smallest and largest ones in our experiments). For methods that explicitly require LLM descriptions (GTA-CLIP, Frolic), we do \textbf{not} include the description/attribute generation in the measurement.

\begin{table}[h]
\caption{Inference measurements for different methods and the smallest / largest test sets (Textures (OODDB) with 1920 samples and ImageNet-1K + SSB-Hard with 94000 samples). Worst performing values are highlighted in red.}
\centering
\label{tab:inference_measurements}
\resizebox{0.6\linewidth}{!}{\begin{tabular}{lccc}
\toprule
Method & Peak GPU Memory (GB) & Peak CPU Memory (GB) & Wall Time (s) \\

\midrule
GL-MCM & 1.82 / 3.94 & 6.96 / 7.17 & 26.30 / 319.03 \\
ADAPT & 1.70 / 6.92 & 11.35 / 11.55 & 13.90 / 105.20 \\
InMaP & 1.60 / 4.30 & 11.65 / 11.72 & 18.10 / 113.72 \\
Frolic & 2.60 / \textcolor{red}{73.50} & 11.86 / 12.39 & 16.93 / 134.55 \\
EM-Dirichlet & 1.63 / 1.63 & 11.13 / \textcolor{red}{363.15} & 16.61 / 1827.78 \\
StatA & 1.85 / 46.56 & 11.65 / 36.90 & 18.78 / 144.99 \\
GTA-CLIP & \textcolor{red}{3.61} / 39.82 & \textcolor{red}{13.06} / 37.34 & \textcolor{red}{307.66} / \textcolor{red}{12448.11} \\
ZLaP & 2.02 / 2.62 & 6.44 / 6.66 & 20.44 / 178.42 \\
TransCLIP & 2.02 / 37.32 & 6.26 / 35.84 & 12.93 / 439.12 \\
InMaP+ZLaP & 2.02 / 4.42 & 6.44 / 6.63 & 19.48 / 175.02 \\
{InMaP+ZLaP} + TACO & 3.15 / 37.49 & 6.52 / 9.78 & 19.25 / 398.71 \\
\hspace{2cm} TACO & 1.13 / 33.07 & 0.08 / 3.15 & 0.23 / 223.69 \\
\bottomrule
\end{tabular}}
\end{table}

\subsection{Different backbones}\label{supp:backbones}

\begin{figure}[h]
    \centering
    \includegraphics[width=\linewidth,trim={3cm 6cm 1cm 0},clip]{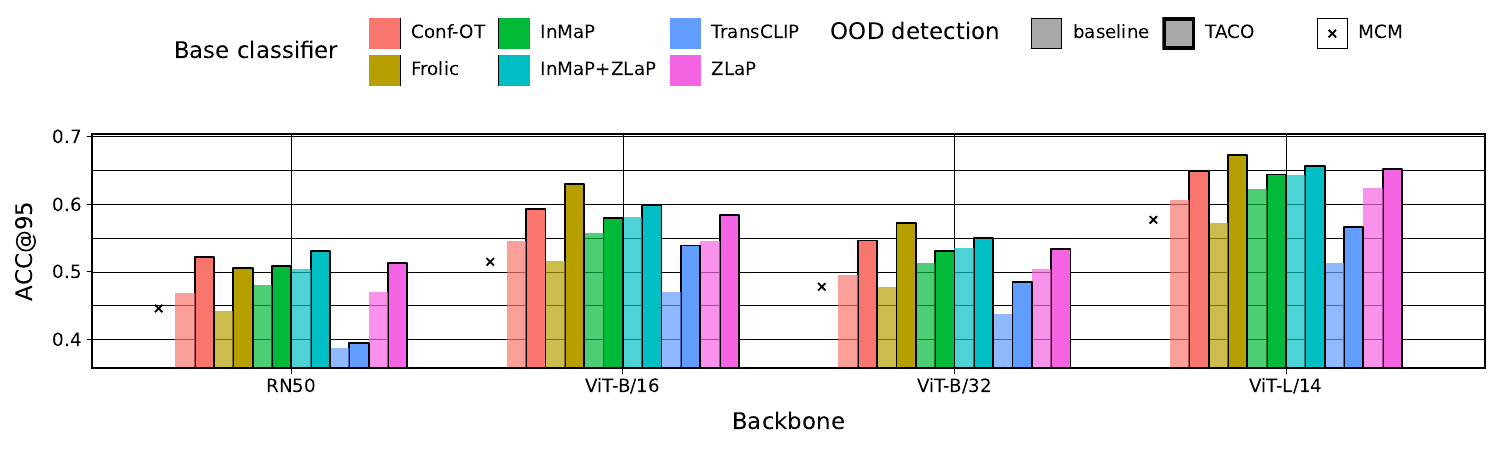}
    
    \includegraphics[width=0.47\linewidth]{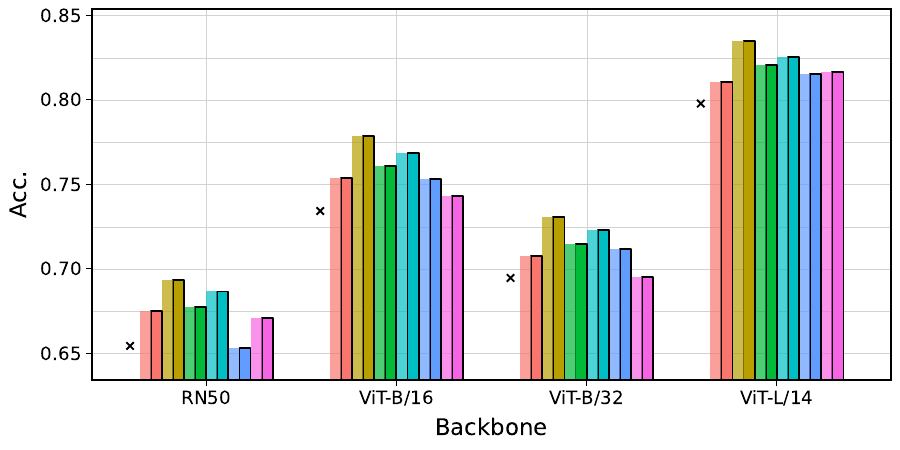}\hfill\includegraphics[width=0.47\linewidth]{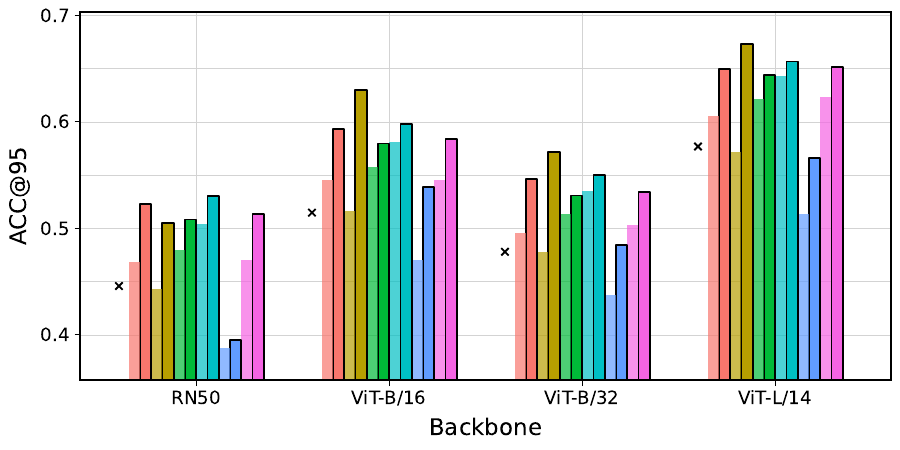}

    \includegraphics[width=0.47\linewidth]{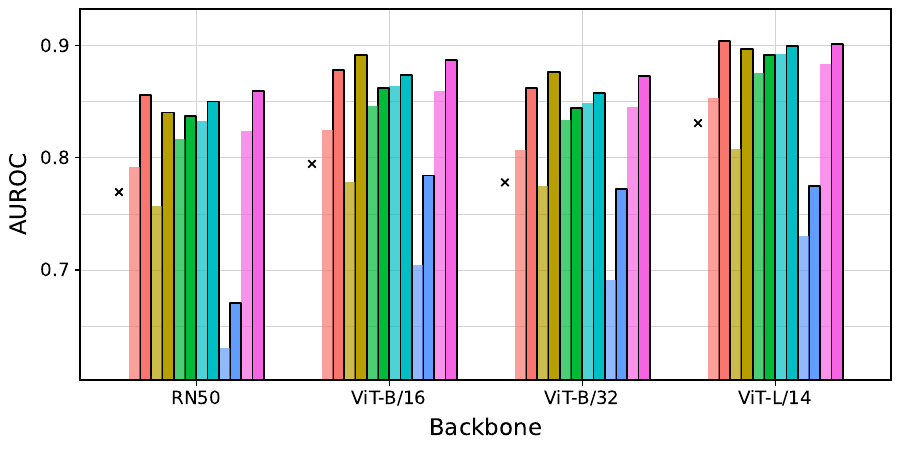}\hfill\includegraphics[width=0.47\linewidth]{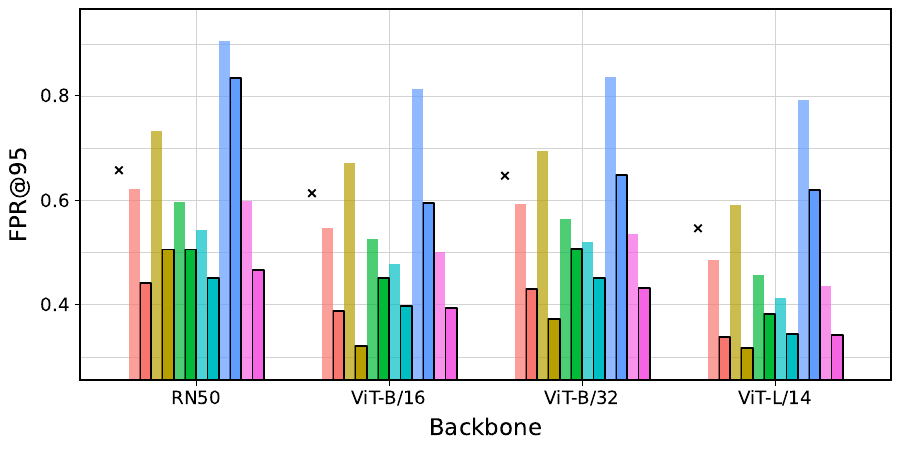}

    \caption{Performance of our approach vs. closely related baselines for different CLIP backbones across 15 test sets and 3 seeds (using basic prompt templates).}
    \label{fig:ablation_backbones}
\end{figure}

Figure~\ref{fig:ablation_backbones} shows TACO's aggregate performance across different CLIP backbones, which consistently exceeds transductive base classifiers' performance by a large margin, especially in FPR@95 (OOD detection performance at a fixed threshold).

\begin{figure*}[h]
    \centering
    \includegraphics[width=0.55\linewidth,trim={7cm 13cm 23.5cm 0},clip]{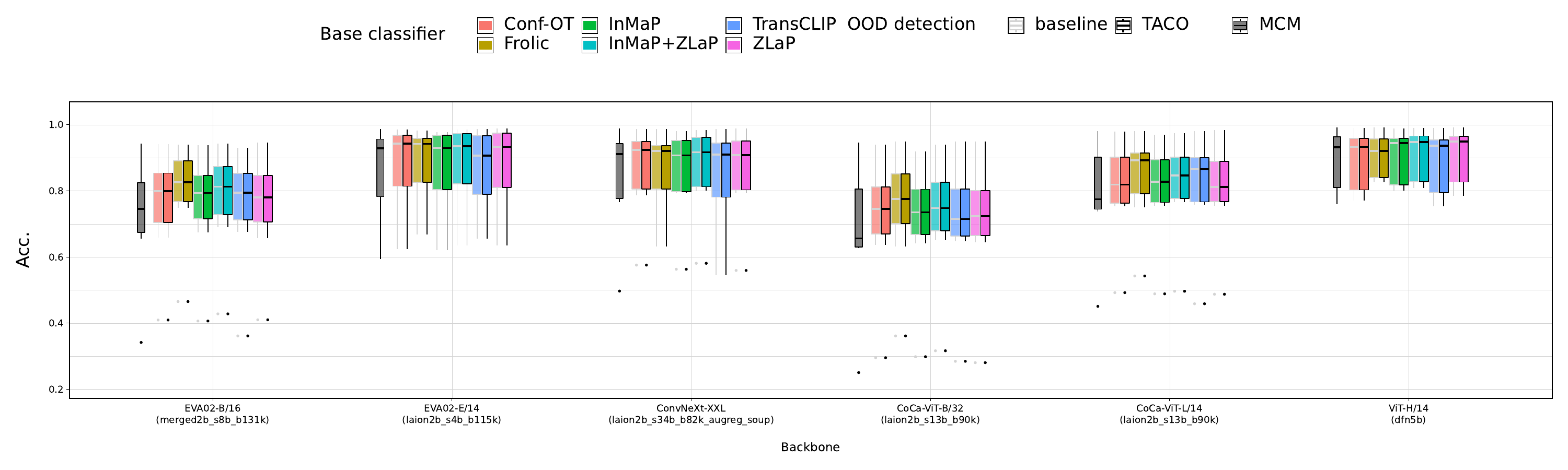}\hfill\includegraphics[width=0.4\linewidth,trim={27.3cm 13cm 7cm 0},clip]{figures/ablations_backbones/ablation_openclip_Accuracy_compressed.pdf}
    
    \includegraphics[width=\linewidth,trim={0 1cm 0 2.5cm},clip]{figures/ablations_backbones/ablation_openclip_Accuracy_compressed.pdf}
    \includegraphics[width=\linewidth,trim={0 1cm 0 2.5cm},clip]{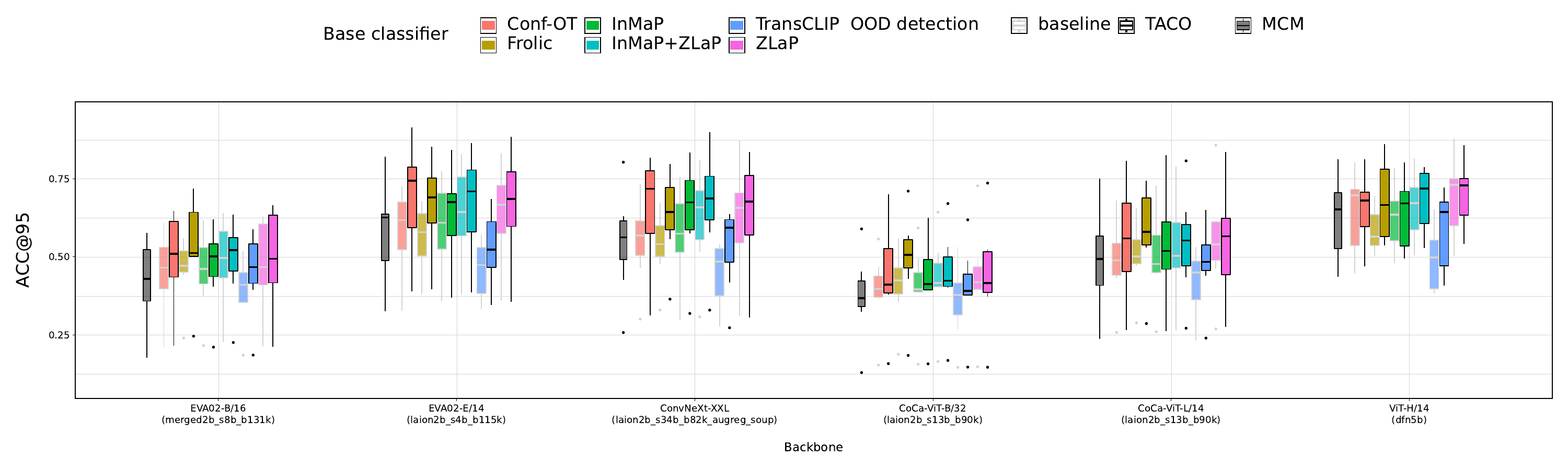}
    \includegraphics[width=\linewidth,trim={0 1cm 0 2.5cm},clip]{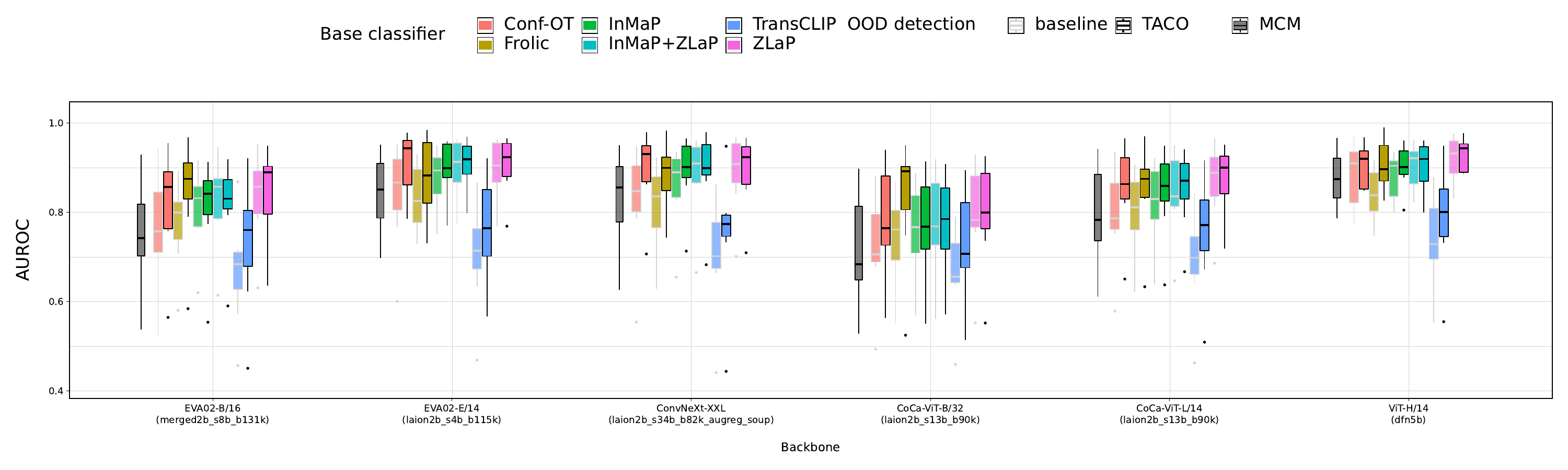}
    \includegraphics[width=\linewidth,trim={0 0 0 2.5cm},clip]{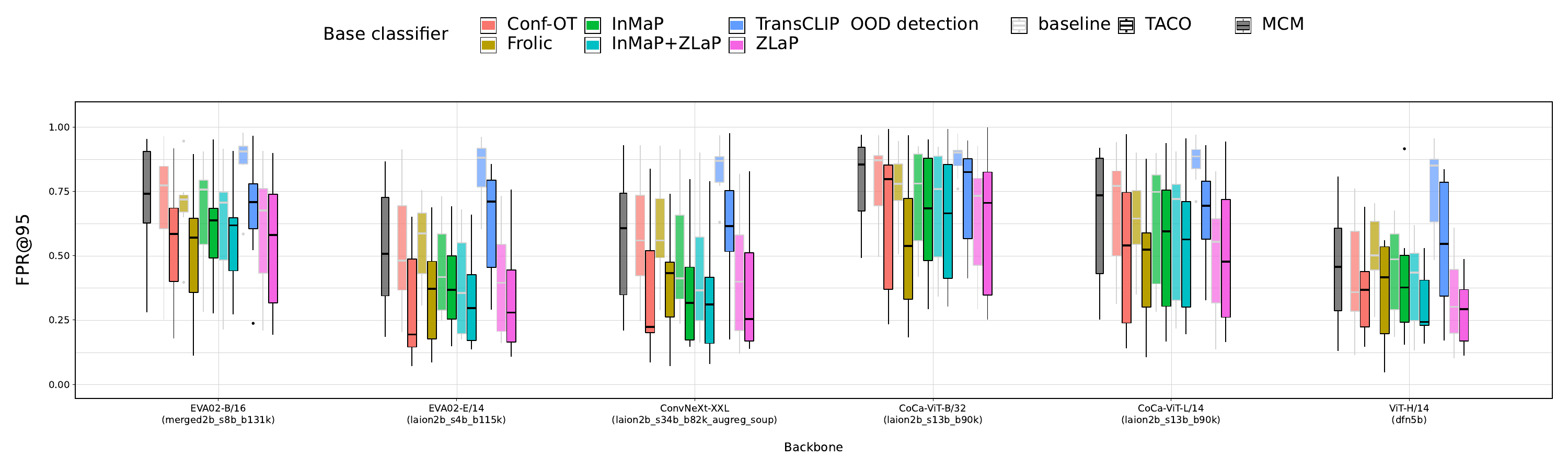}
    \caption{Performance of our approach vs. MCM and base transductive classifiers for different backbones and pre-training weights across 7 test sets (ImageNet1K+OODMix, ImageNet200+OODMix, and the other test sets from SSB and OODDB).}
    \label{fig:ablation_openclip}
\end{figure*}

\begin{figure*}[t]
    \centering
    \includegraphics[width=\linewidth]{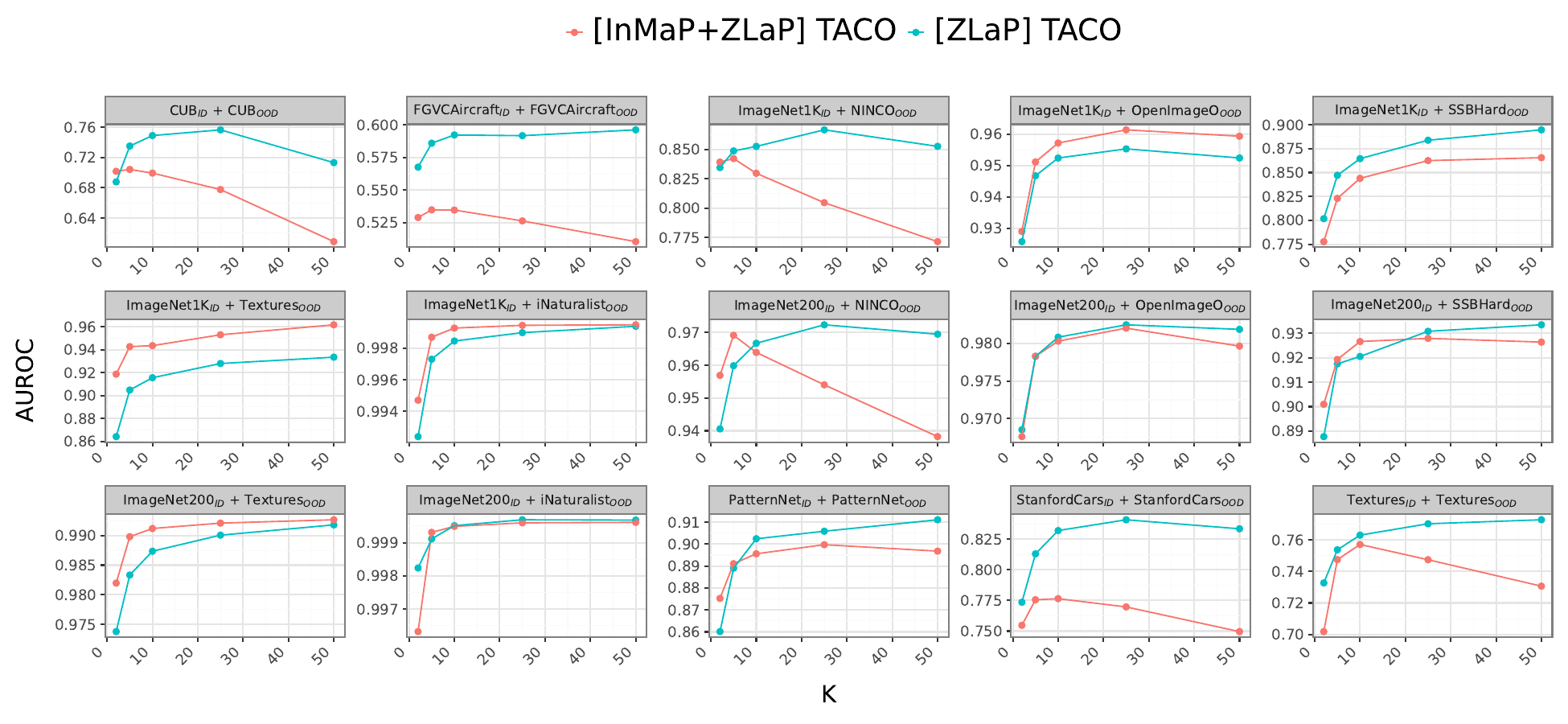}
    
    \includegraphics[width=\linewidth,trim={0 0 0 2cm},clip]{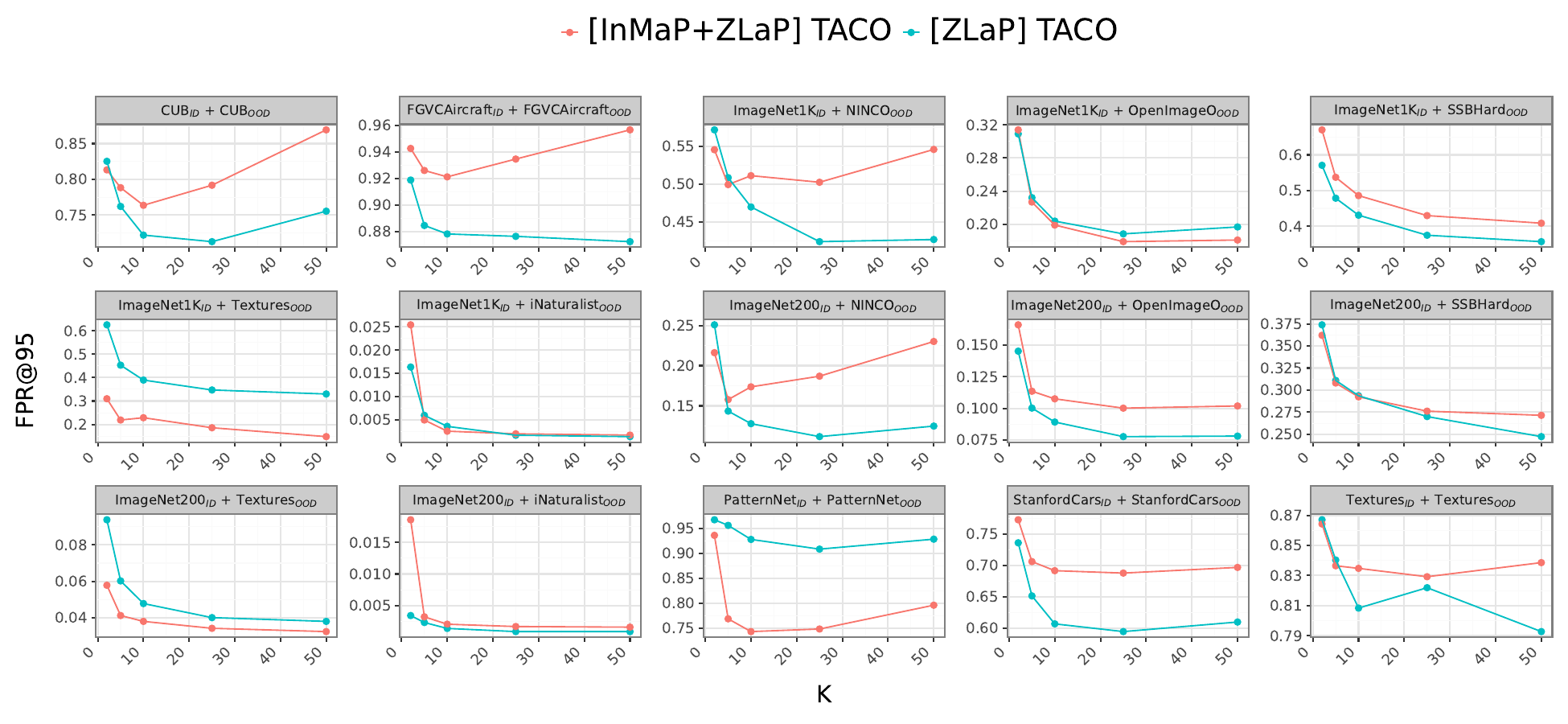}

    \includegraphics[width=\linewidth,trim={0 0 0 2cm},clip]{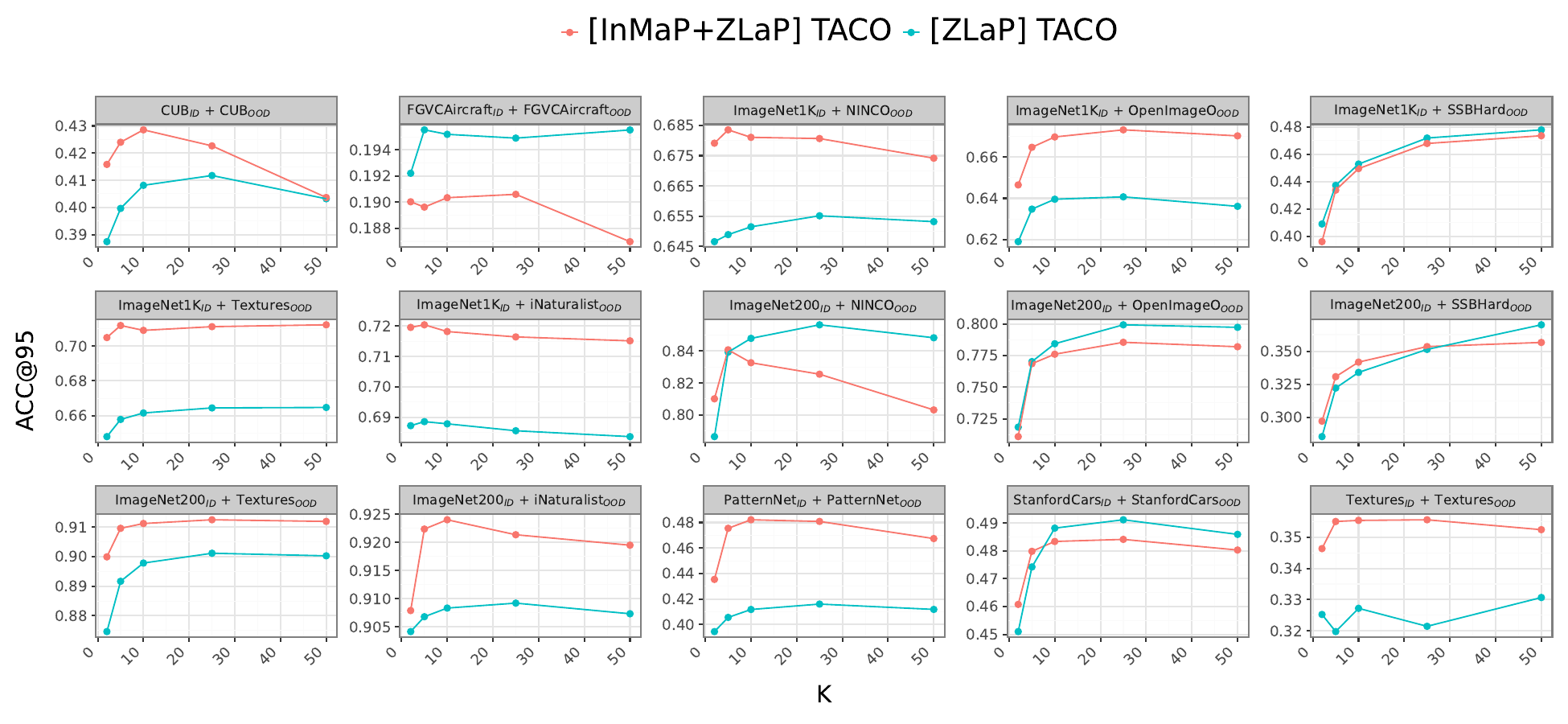}
    \caption{Effect of $k$ (number of support samples per anchor) on the performance (reported as the average across runs). Note that we use $k=10$ as the default value across all the experiments. Each set of plots shows a different metric. Note that ID classification performance (ACC\textsubscript{ID}) is not affected by $k$, thus we omit it here.}
    \label{fig:ablations_k_per_idood}
\end{figure*}

\begin{figure*}[t]
    \centering
    \includegraphics[width=\linewidth]{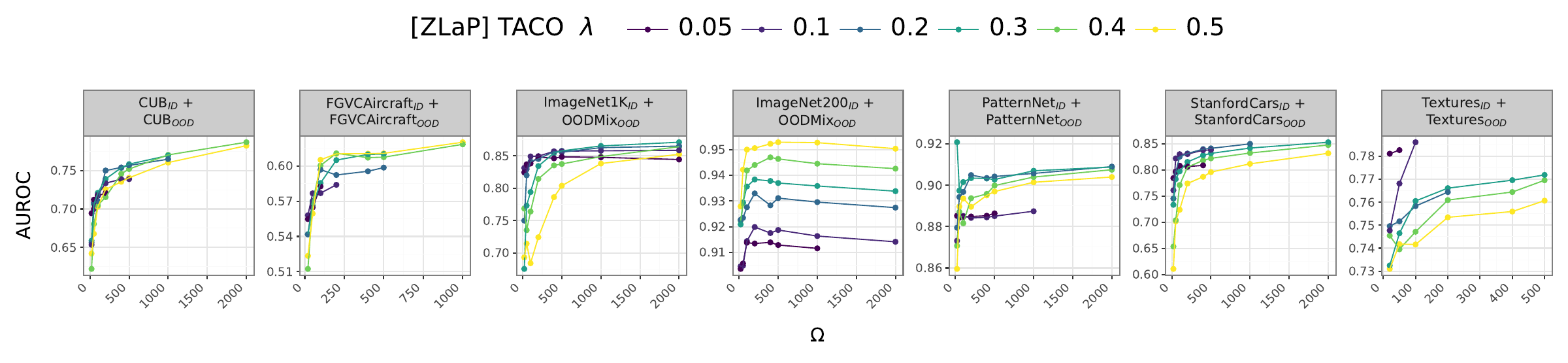}
    
    \includegraphics[width=\linewidth,trim={0 0 0 2cm},clip]{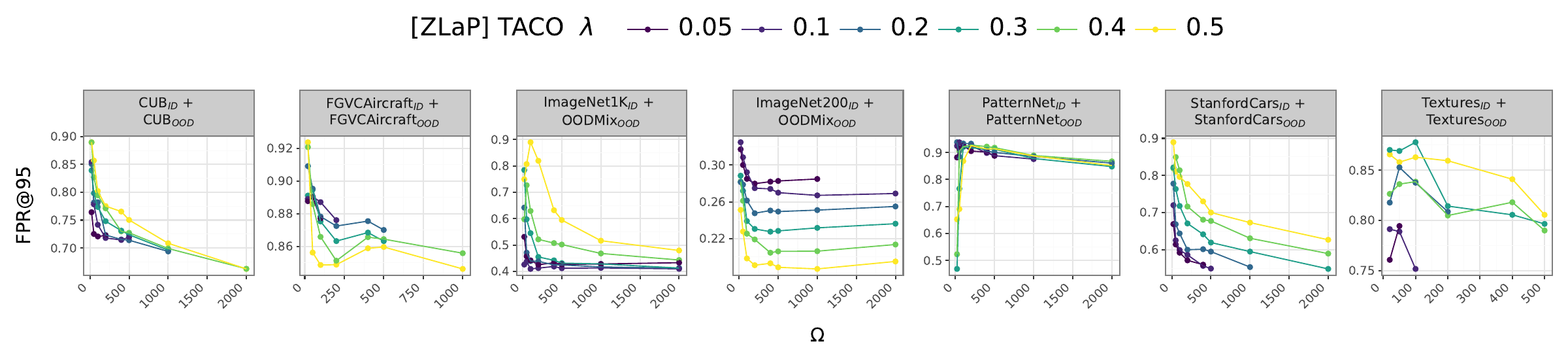}

    \includegraphics[width=\linewidth,trim={0 0 0 2cm},clip]{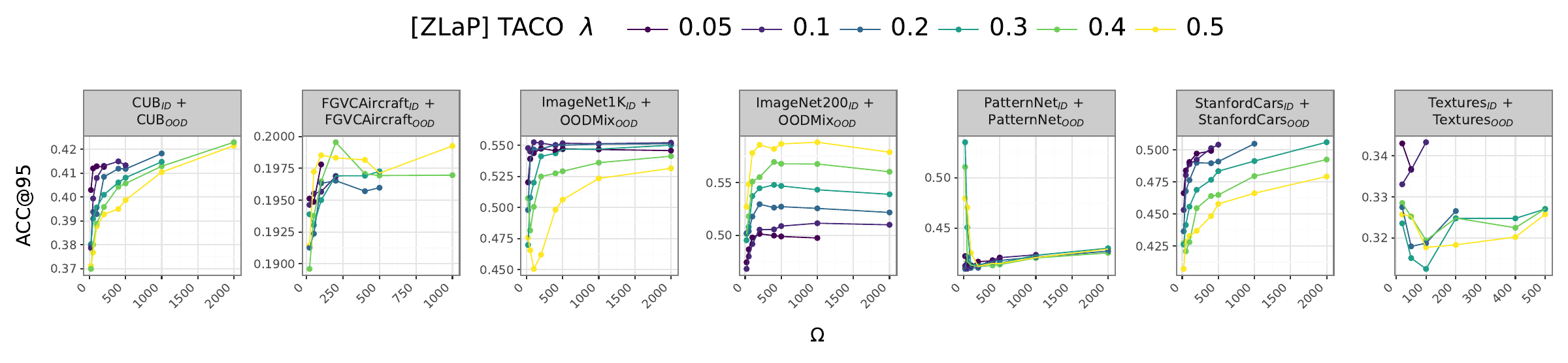}

    \vspace{2em}

    \includegraphics[width=\linewidth]{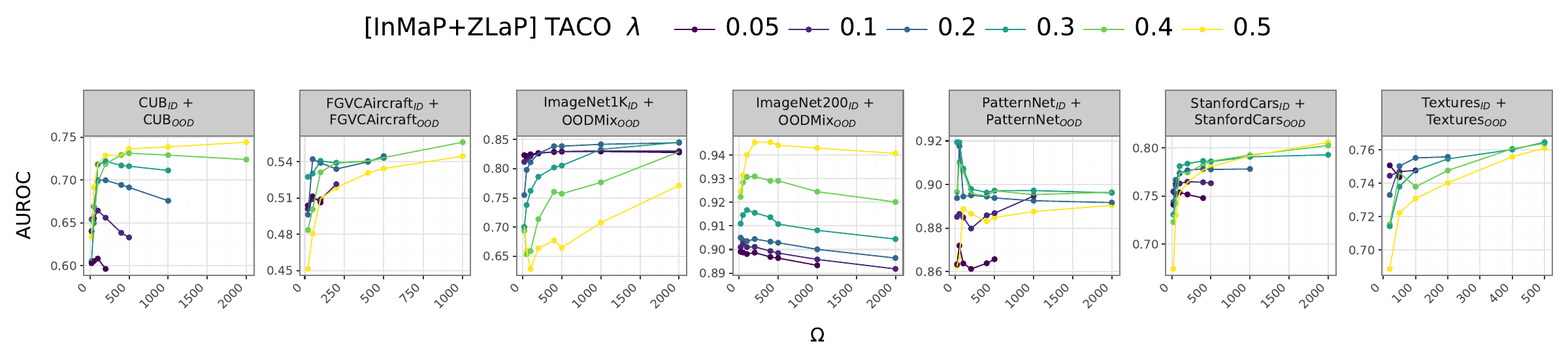}
    
    \includegraphics[width=\linewidth,trim={0 0 0 2cm},clip]{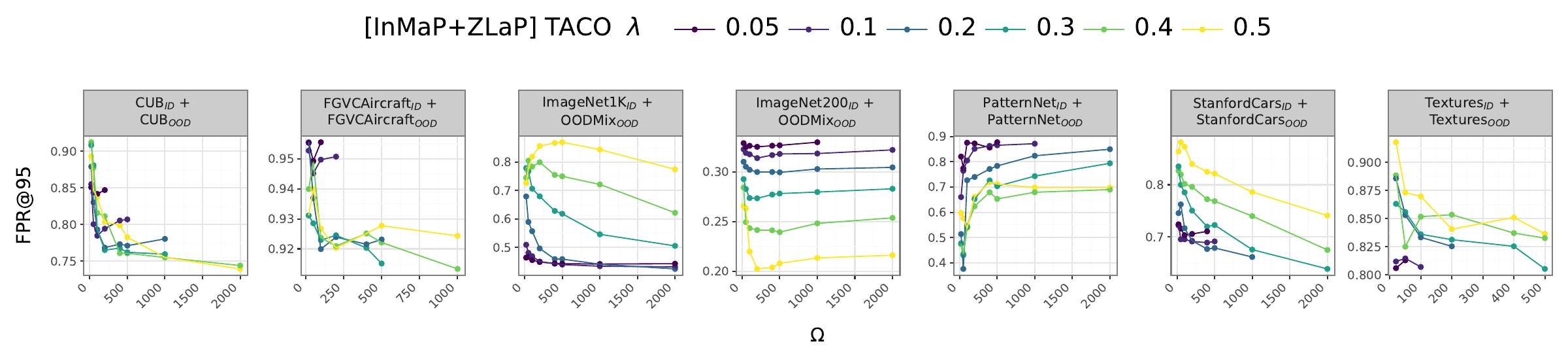}

    \includegraphics[width=\linewidth,trim={0 0 0 2cm},clip]{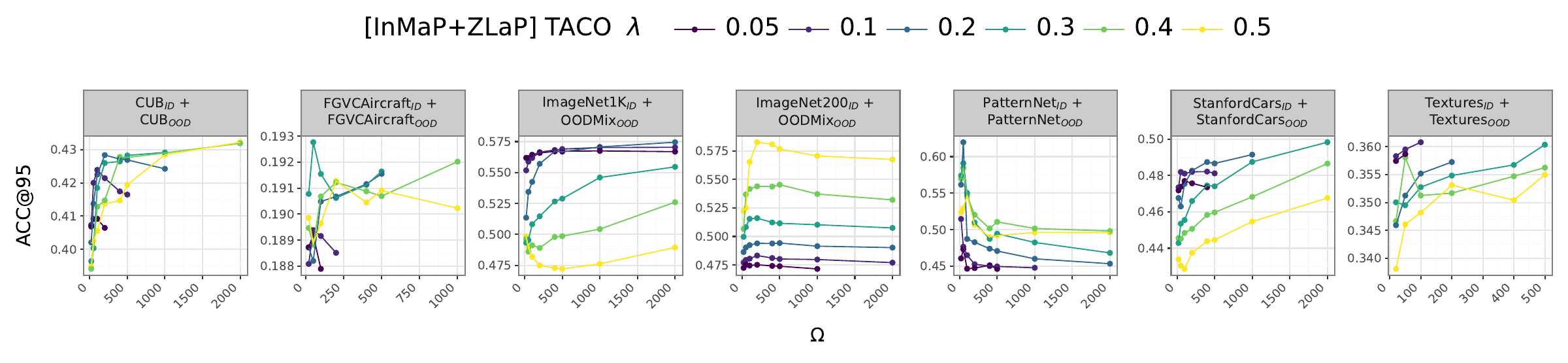}

    \caption{Effect of $\Omega$ (number of OOD anchors) and $\lambda$ (ratio of the test set used for anchor selection) on the performance (reported as the average across runs). Note that we use $k=10$ as the default value across all the experiments. Each set of plots shows a different metric, and the evaluation of the ZLaP variant and the InMaP+ZLaP variant are plotted separately. Note that ID classification performance (ACC\textsubscript{ID}) is not affected by $\lambda$ or $\Omega$, thus we omit it here.}
    \label{fig:ablations_omega_per_idood}
\end{figure*}

In addition to OpenAI CLIP backbones, TACO is also compatible and competitive when using other backbones and pre-training objectives, as shown in Figure~\ref{fig:ablation_openclip}.

\twocolumn

\begin{table*}[ht!]
\caption{Results table for ID group: ImageNet-1K}
\label{tab:results_raw_ImageNet-1K}
\resizebox{\textwidth}{!}{%
\begin{tabular}{lcccccccccccccccccccc}
\toprule
Benchmark & \multicolumn{20}{c}{\textbf{ImageNet-1K}} \\
OOD Dataset & \multicolumn{4}{c}{NINCO} & \multicolumn{4}{c}{SSB-Hard} & \multicolumn{4}{c}{OpenImage-O} & \multicolumn{4}{c}{iNaturalist} & \multicolumn{4}{c}{Textures} \\
Metric & \makecell{ACC\\ID} & \makecell{AUROC} & \makecell{FPR\\@95} & \makecell{ACC\\@95} & \makecell{ACC\\ID} & \makecell{AUROC} & \makecell{FPR\\@95} & \makecell{ACC\\@95} & \makecell{ACC\\ID} & \makecell{AUROC} & \makecell{FPR\\@95} & \makecell{ACC\\@95} & \makecell{ACC\\ID} & \makecell{AUROC} & \makecell{FPR\\@95} & \makecell{ACC\\@95} & \makecell{ACC\\ID} & \makecell{AUROC} & \makecell{FPR\\@95} & \makecell{ACC\\@95} \\
\midrule
\multicolumn{21}{l}{\textbf{Inductive Methods}} \\
MCM & 66.73 & 73.66 & 80.42 & 61.70 & 66.72 & 65.27 & 88.69 & 34.01 & 66.72 & 91.28 & 45.00 & 58.72 & 66.72 & 94.20 & 33.84 & 63.49 & 66.73 & 86.88 & 58.54 & 63.99 \\
GL-MCM &  & 76.01 & 74.38 & 62.39 &  & 66.10 & 87.40 & 34.36 &  & 92.96 & 34.31 & 61.00 &  & 96.47 & 17.35 & 66.09 &  & 86.67 & 52.77 & 64.66 \\
NegLabel &  & 76.89 & 70.69 & 60.85 &  & 67.88 & 87.26 & 33.38 &  & 91.59 & 33.97 & 59.28 &  & 99.64 & 1.17 & 66.58 &  & 88.52 & 50.27 & 62.94 \\
CLIPScope &  & 77.43 & 77.61 & 61.78 &  & 82.22 & 69.56 & 38.00 &  & 91.16 & 38.19 & 59.86 &  & 96.74 & 16.40 & 65.79 &  & 80.49 & 73.55 & 62.77 \\
LogitGap &  & 76.35 & 76.87 & 62.53 &  & 65.01 & 87.92 & 34.44 &  & 92.44 & 38.98 & 60.40 &  & 94.12 & 32.49 & 64.26 &  & 86.95 & 56.01 & 64.76 \\
\midrule
\multicolumn{21}{l}{\textbf{Transductive Methods}} \\
EM-Dirichlet & 39.05 & \cellcolor[HTML]{DC373A}49.77 & \cellcolor[HTML]{DC373A}96.36 & \cellcolor[HTML]{DC373A}35.52 & 37.01 & \cellcolor[HTML]{DC373A}50.49 & \cellcolor[HTML]{F1AF8A}94.19 & \cellcolor[HTML]{DC373A}18.42 & 38.28 & \cellcolor[HTML]{DC373A}52.83 & \cellcolor[HTML]{DC373A}89.96 & \cellcolor[HTML]{DC373A}29.65 & 38.49 & \cellcolor[HTML]{DC373A}52.57 & \cellcolor[HTML]{DC373A}90.95 & \cellcolor[HTML]{DC373A}32.75 & 39.30 & \cellcolor[HTML]{DC373A}51.97 & \cellcolor[HTML]{DC373A}91.82 & \cellcolor[HTML]{DC373A}36.50 \\
\rowcolor{gray!15}
\quad+ \textbf{TACO} &  & \cellcolor[HTML]{F1AF8A}54.98 & 83.75 & \cellcolor[HTML]{E67362}35.99 &  & 84.62 & \cellcolor[HTML]{37AA58}38.93 & \cellcolor[HTML]{E67362}25.96 &  & 90.57 & 25.82 & \cellcolor[HTML]{E67362}35.91 &  & 98.77 & 3.96 & \cellcolor[HTML]{E67362}39.36 &  & 87.87 & 31.83 & \cellcolor[HTML]{E67362}39.03 \\
StatA & 53.87 & 56.64 & \cellcolor[HTML]{F1AF8A}94.17 & \cellcolor[HTML]{F1AF8A}49.66 & 55.36 & \cellcolor[HTML]{E67362}57.70 & \cellcolor[HTML]{DC373A}94.40 & \cellcolor[HTML]{F1AF8A}27.73 & 50.47 & \cellcolor[HTML]{F1AF8A}76.02 & \cellcolor[HTML]{E67362}78.51 & \cellcolor[HTML]{F1AF8A}40.71 & 60.55 & \cellcolor[HTML]{E67362}73.40 & \cellcolor[HTML]{E67362}86.03 & \cellcolor[HTML]{F1AF8A}52.42 & 43.19 & \cellcolor[HTML]{E67362}69.36 & \cellcolor[HTML]{E67362}85.19 & \cellcolor[HTML]{F1AF8A}40.84 \\
\rowcolor{gray!15}
\quad+ \textbf{TACO} &  & 64.50 & 74.66 & 50.50 &  & 72.42 & 62.64 & 33.11 &  & 84.29 & 52.65 & 43.42 &  & 86.42 & 52.93 & 55.25 &  & 75.01 & 68.55 & 41.54 \\
InMaP & 71.07 & 81.90 & 72.70 & 66.74 & 67.52 & 80.19 & 72.63 & 38.06 & 70.19 & 92.48 & 36.86 & 63.65 & 70.36 & 98.51 & 6.89 & \cellcolor[HTML]{AFDD96}71.42 & 71.17 & 90.30 & 47.30 & \cellcolor[HTML]{AFDD96}69.50 \\
\rowcolor{gray!15}
\quad+ \textbf{TACO} &  & 81.12 & 59.22 & \cellcolor[HTML]{AFDD96}67.07 &  & 81.08 & 64.03 & 39.81 &  & 94.02 & 28.39 & 64.61 &  & 99.67 & 1.34 & 71.35 &  & 89.91 & 50.43 & 68.55 \\
InMaP+ZLaP & 71.09 & \cellcolor[HTML]{AFDD96}84.79 & 65.49 & \cellcolor[HTML]{73C477}67.63 & 68.36 & 83.19 & 65.54 & 40.43 & 70.72 & 93.19 & 32.96 & \cellcolor[HTML]{AFDD96}65.27 & 71.02 & 98.89 & 5.57 & \cellcolor[HTML]{37AA58}72.58 & 71.10 & 90.57 & 42.01 & \cellcolor[HTML]{73C477}70.17 \\
\rowcolor{gray!15}
\quad+ \textbf{TACO} &  & 82.97 & \cellcolor[HTML]{AFDD96}51.10 & \cellcolor[HTML]{37AA58}68.11 &  & 84.39 & 48.58 & \cellcolor[HTML]{AFDD96}44.95 &  & \cellcolor[HTML]{73C477}95.71 & \cellcolor[HTML]{73C477}19.92 & \cellcolor[HTML]{37AA58}66.98 &  & \cellcolor[HTML]{37AA58}99.93 & \cellcolor[HTML]{37AA58}0.26 & \cellcolor[HTML]{73C477}71.82 &  & \cellcolor[HTML]{73C477}94.34 & \cellcolor[HTML]{73C477}22.86 & \cellcolor[HTML]{37AA58}70.89 \\
ZLaP & 68.33 & 84.40 & 64.87 & 64.49 & 66.75 & \cellcolor[HTML]{AFDD96}85.07 & 61.19 & 40.16 & 67.97 & 90.29 & 38.99 & 60.96 & 68.04 & 97.81 & 10.75 & 68.16 & 68.28 & 83.81 & 63.90 & 65.14 \\
\rowcolor{gray!15}
\quad+ \textbf{TACO} &  & \cellcolor[HTML]{73C477}85.25 & \cellcolor[HTML]{73C477}46.97 & 65.15 &  & \cellcolor[HTML]{73C477}86.46 & \cellcolor[HTML]{AFDD96}43.08 & \cellcolor[HTML]{73C477}45.28 &  & \cellcolor[HTML]{AFDD96}95.24 & \cellcolor[HTML]{AFDD96}20.39 & 63.96 &  & \cellcolor[HTML]{AFDD96}99.85 & \cellcolor[HTML]{AFDD96}0.36 & 68.79 &  & \cellcolor[HTML]{AFDD96}91.55 & 38.93 & 66.16 \\
TransCLIP & 69.67 & \cellcolor[HTML]{E67362}54.04 & \cellcolor[HTML]{E67362}95.08 & 63.79 & 68.39 & \cellcolor[HTML]{F1AF8A}58.02 & \cellcolor[HTML]{E67362}94.36 & 34.05 & 68.67 & \cellcolor[HTML]{E67362}75.05 & \cellcolor[HTML]{F1AF8A}78.38 & 55.14 & 69.17 & \cellcolor[HTML]{F1AF8A}74.89 & \cellcolor[HTML]{F1AF8A}84.53 & 59.81 & 69.72 & \cellcolor[HTML]{F1AF8A}70.83 & \cellcolor[HTML]{F1AF8A}81.73 & 65.75 \\
\rowcolor{gray!15}
\quad+ \textbf{TACO} &  & 62.23 & 82.77 & 64.04 &  & 73.40 & 66.24 & 39.84 &  & 85.93 & 54.90 & 58.46 &  & 86.31 & 61.09 & 62.10 &  & 80.59 & 61.52 & 66.54 \\
ADAPT & 70.32 & 75.89 & 76.66 & 64.94 & 69.30 & 63.35 & 86.56 & 35.57 & 69.58 & 89.14 & 52.10 & 59.58 & 69.97 & 91.18 & 52.58 & 63.64 & 70.30 & 75.60 & 81.34 & 65.40 \\
\rowcolor{gray!15}
\quad+ \textbf{TACO} &  & 76.57 & 59.51 & 66.42 &  & 78.25 & 56.46 & 42.88 &  & 93.34 & 23.73 & \cellcolor[HTML]{73C477}65.40 &  & 98.13 & 6.61 & 70.47 &  & 90.15 & \cellcolor[HTML]{AFDD96}29.19 & 69.44 \\
D2O & 69.92 & 76.17 & 75.66 & 64.61 & 68.90 & 61.84 & 86.90 & 35.24 & 69.21 & 88.06 & 53.90 & 58.86 & 69.60 & 91.02 & 51.21 & 63.42 & 69.96 & 75.62 & 80.74 & 65.03 \\
\rowcolor{gray!15}
\quad+ \textbf{TACO} &  & 76.04 & 61.67 & 65.92 &  & 77.70 & 57.40 & 42.43 &  & 93.05 & 25.15 & 64.72 &  & 97.72 & 8.54 & 69.80 &  & 90.02 & 29.64 & 69.06 \\
Conf-OT & 68.56 & 81.24 & 69.23 & 64.91 & 67.60 & 77.74 & 71.28 & 38.58 & 68.53 & 89.74 & 39.76 & 61.88 & 68.39 & 96.66 & 14.28 & 68.57 & 68.58 & 85.35 & 52.73 & 66.88 \\
\rowcolor{gray!15}
\quad+ \textbf{TACO} &  & \cellcolor[HTML]{37AA58}85.31 & \cellcolor[HTML]{37AA58}45.62 & 66.12 &  & \cellcolor[HTML]{37AA58}86.69 & \cellcolor[HTML]{73C477}40.87 & \cellcolor[HTML]{37AA58}47.10 &  & \cellcolor[HTML]{37AA58}95.97 & \cellcolor[HTML]{37AA58}19.28 & 65.05 &  & \cellcolor[HTML]{73C477}99.91 & \cellcolor[HTML]{73C477}0.31 & 69.30 &  & \cellcolor[HTML]{37AA58}94.55 & \cellcolor[HTML]{37AA58}19.17 & 68.54 \\
\midrule
\midrule
\multicolumn{21}{l}{\textbf{Transductive Methods w/ LLM desc}} \\
InMaP+ZLaP\textsubscript{LLM} & 71.20 & 83.49 & 68.09 & \cellcolor[HTML]{73C477}67.55 & 68.00 & 81.99 & 66.52 & 39.96 & 71.12 & 92.51 & 34.56 & 65.34 & 71.26 & \cellcolor[HTML]{AFDD96}98.88 & 5.96 & \cellcolor[HTML]{37AA58}72.78 & 71.51 & 90.23 & 42.03 & \cellcolor[HTML]{73C477}70.58 \\
\rowcolor{gray!15}
\quad+ \textbf{TACO} &  & 81.26 & \cellcolor[HTML]{AFDD96}51.86 & \cellcolor[HTML]{37AA58}68.18 &  & \cellcolor[HTML]{AFDD96}83.11 & \cellcolor[HTML]{AFDD96}52.20 & \cellcolor[HTML]{AFDD96}43.53 &  & \cellcolor[HTML]{73C477}95.31 & \cellcolor[HTML]{AFDD96}22.26 & \cellcolor[HTML]{37AA58}66.92 &  & \cellcolor[HTML]{37AA58}99.91 & \cellcolor[HTML]{37AA58}0.33 & \cellcolor[HTML]{73C477}72.24 &  & \cellcolor[HTML]{AFDD96}94.01 & \cellcolor[HTML]{AFDD96}23.31 & \cellcolor[HTML]{37AA58}71.22 \\
ZLaP\textsubscript{LLM} & 69.56 & \cellcolor[HTML]{AFDD96}84.32 & 66.74 & 65.47 & 68.39 & \cellcolor[HTML]{73C477}86.98 & 55.59 & 42.80 & 69.60 & 93.62 & 27.28 & 64.89 & 69.44 & 98.53 & 6.54 & 70.22 & 69.56 & 86.95 & 55.70 & 66.96 \\
\rowcolor{gray!15}
\quad+ \textbf{TACO} &  & \cellcolor[HTML]{73C477}84.95 & \cellcolor[HTML]{73C477}46.69 & 66.25 &  & \cellcolor[HTML]{37AA58}87.61 & \cellcolor[HTML]{37AA58}42.68 & \cellcolor[HTML]{37AA58}46.58 &  & \cellcolor[HTML]{37AA58}96.39 & \cellcolor[HTML]{37AA58}16.56 & \cellcolor[HTML]{73C477}66.38 &  & \cellcolor[HTML]{73C477}99.85 & \cellcolor[HTML]{73C477}0.57 & \cellcolor[HTML]{AFDD96}70.29 &  & \cellcolor[HTML]{73C477}94.64 & \cellcolor[HTML]{73C477}21.78 & 68.85 \\
GTA-CLIP & 64.22 & \cellcolor[HTML]{DC373A}55.87 & \cellcolor[HTML]{DC373A}94.04 & \cellcolor[HTML]{DC373A}58.97 & 61.72 & \cellcolor[HTML]{E67362}57.16 & \cellcolor[HTML]{DC373A}93.82 & \cellcolor[HTML]{DC373A}30.83 & 64.19 & \cellcolor[HTML]{DC373A}61.36 & \cellcolor[HTML]{DC373A}88.72 & \cellcolor[HTML]{DC373A}50.04 & 64.53 & \cellcolor[HTML]{DC373A}63.91 & \cellcolor[HTML]{DC373A}90.24 & \cellcolor[HTML]{DC373A}55.21 & 63.31 & \cellcolor[HTML]{DC373A}65.39 & \cellcolor[HTML]{DC373A}87.67 & \cellcolor[HTML]{DC373A}59.35 \\
\rowcolor{gray!15}
\quad+ \textbf{TACO} &  & \cellcolor[HTML]{F1AF8A}68.13 & 74.45 & \cellcolor[HTML]{E67362}59.75 &  & 75.60 & 63.29 & \cellcolor[HTML]{F1AF8A}36.53 &  & 88.36 & 39.68 & \cellcolor[HTML]{E67362}57.34 &  & 93.22 & 26.74 & \cellcolor[HTML]{E67362}62.26 &  & 87.31 & 36.40 & \cellcolor[HTML]{E67362}62.26 \\
ADAPT\textsubscript{LLM} & 70.04 & 74.95 & \cellcolor[HTML]{F1AF8A}79.18 & 64.58 & 69.58 & 69.42 & 81.52 & 36.81 & 69.85 & \cellcolor[HTML]{F1AF8A}87.90 & \cellcolor[HTML]{F1AF8A}56.42 & 59.06 & 70.04 & \cellcolor[HTML]{F1AF8A}90.94 & \cellcolor[HTML]{F1AF8A}52.61 & 63.74 & 70.22 & \cellcolor[HTML]{E67362}76.16 & \cellcolor[HTML]{E67362}81.03 & 65.39 \\
\rowcolor{gray!15}
\quad+ \textbf{TACO} &  & 78.54 & 57.47 & 66.36 &  & 76.85 & 60.45 & 41.91 &  & 92.89 & 26.30 & 65.10 &  & 97.17 & 9.96 & 70.07 &  & 89.51 & 29.38 & \cellcolor[HTML]{AFDD96}69.32 \\
D2O\textsubscript{LLM} & 69.90 & 75.70 & 78.23 & 64.47 & 69.25 & \cellcolor[HTML]{F1AF8A}68.22 & \cellcolor[HTML]{F1AF8A}81.64 & 36.57 & 69.68 & \cellcolor[HTML]{E67362}86.63 & \cellcolor[HTML]{E67362}58.08 & \cellcolor[HTML]{F1AF8A}58.55 & 69.84 & 90.97 & 50.31 & 63.81 & 70.06 & \cellcolor[HTML]{F1AF8A}76.23 & \cellcolor[HTML]{F1AF8A}80.27 & \cellcolor[HTML]{F1AF8A}65.21 \\
\rowcolor{gray!15}
\quad+ \textbf{TACO} &  & 79.04 & 53.80 & 66.57 &  & 76.90 & 61.49 & 41.47 &  & 93.04 & 25.98 & 65.11 &  & 97.39 & 9.46 & 69.99 &  & 89.36 & 33.48 & 68.79 \\
Frolic & 68.74 & \cellcolor[HTML]{E67362}65.23 & \cellcolor[HTML]{E67362}89.20 & \cellcolor[HTML]{F1AF8A}63.34 & 68.89 & \cellcolor[HTML]{DC373A}55.88 & \cellcolor[HTML]{E67362}91.58 & \cellcolor[HTML]{E67362}34.68 & 68.84 & 88.74 & 52.39 & 59.48 & 68.89 & \cellcolor[HTML]{E67362}89.02 & \cellcolor[HTML]{E67362}59.67 & \cellcolor[HTML]{F1AF8A}62.38 & 68.89 & 83.95 & 62.67 & 66.23 \\
\rowcolor{gray!15}
\quad+ \textbf{TACO} &  & \cellcolor[HTML]{37AA58}90.49 & \cellcolor[HTML]{37AA58}30.56 & \cellcolor[HTML]{AFDD96}67.33 &  & 82.39 & \cellcolor[HTML]{73C477}48.50 & \cellcolor[HTML]{73C477}45.26 &  & \cellcolor[HTML]{AFDD96}95.09 & \cellcolor[HTML]{73C477}18.31 & \cellcolor[HTML]{AFDD96}65.98 &  & 98.73 & \cellcolor[HTML]{AFDD96}3.88 & 69.82 &  & \cellcolor[HTML]{37AA58}95.17 & \cellcolor[HTML]{37AA58}13.28 & 69.24 \\
\bottomrule
\end{tabular}
}
\end{table*}

\begin{table*}[ht!]
\caption{Results table for ID group: ImageNet-200}
\label{tab:results_raw_ImageNet-200}
\resizebox{\textwidth}{!}{%
\begin{tabular}{lcccccccccccccccccccc}
\toprule
Benchmark & \multicolumn{20}{c}{\textbf{ImageNet-200}} \\
OOD Dataset & \multicolumn{4}{c}{NINCO} & \multicolumn{4}{c}{SSB-Hard} & \multicolumn{4}{c}{OpenImage-O} & \multicolumn{4}{c}{iNaturalist} & \multicolumn{4}{c}{Textures} \\
Metric & \makecell{ACC\\ID} & \makecell{AUROC} & \makecell{FPR\\@95} & \makecell{ACC\\@95} & \makecell{ACC\\ID} & \makecell{AUROC} & \makecell{FPR\\@95} & \makecell{ACC\\@95} & \makecell{ACC\\ID} & \makecell{AUROC} & \makecell{FPR\\@95} & \makecell{ACC\\@95} & \makecell{ACC\\ID} & \makecell{AUROC} & \makecell{FPR\\@95} & \makecell{ACC\\@95} & \makecell{ACC\\ID} & \makecell{AUROC} & \makecell{FPR\\@95} & \makecell{ACC\\@95} \\
\midrule
\multicolumn{21}{l}{\textbf{Inductive Methods}} \\
MCM & 91.39 & 86.90 & 54.39 & 67.68 & 91.39 & 82.54 & 62.61 & 20.30 & 91.40 & 96.19 & 20.11 & 67.72 & 91.39 & 98.29 & 6.12 & 86.75 & 91.37 & 95.77 & 21.49 & 82.28 \\
GL-MCM &  & 88.35 & 46.76 & 70.55 &  & 83.17 & 55.23 & 22.38 &  & 96.83 & 14.84 & 73.09 &  & 98.93 & 3.31 & 89.75 &  & 95.62 & 17.95 & 84.12 \\
NegLabel &  & 86.92 & 59.65 & 64.54 &  & 80.87 & 72.01 & 17.75 &  & 95.15 & 24.46 & 62.60 &  & 99.81 & 0.50 & 90.49 &  & 95.82 & 17.93 & 82.13 \\
CLIPScope &  & 88.38 & 52.70 & 68.08 &  & 90.72 & 41.14 & 27.64 &  & 96.01 & 21.94 & 65.90 &  & 98.35 & 7.09 & 85.61 &  & 94.07 & 29.50 & 78.65 \\
LogitGap &  & 89.20 & 46.40 & 70.98 &  & 83.71 & 54.33 & 22.76 &  & 96.78 & 15.86 & 72.34 &  & 98.58 & 4.61 & 88.84 &  & 95.03 & 22.69 & 82.35 \\
\midrule
\multicolumn{21}{l}{\textbf{Transductive Methods}} \\
EM-Dirichlet & 69.02 & \cellcolor[HTML]{DC373A}51.07 & \cellcolor[HTML]{DC373A}94.37 & \cellcolor[HTML]{DC373A}43.45 & 54.46 & \cellcolor[HTML]{DC373A}54.98 & \cellcolor[HTML]{DC373A}91.76 & \cellcolor[HTML]{DC373A}9.02 & 58.83 & \cellcolor[HTML]{DC373A}68.81 & \cellcolor[HTML]{DC373A}76.30 & \cellcolor[HTML]{DC373A}25.27 & 55.48 & \cellcolor[HTML]{DC373A}63.44 & \cellcolor[HTML]{DC373A}78.32 & \cellcolor[HTML]{DC373A}30.13 & 73.57 & \cellcolor[HTML]{DC373A}65.83 & \cellcolor[HTML]{DC373A}75.45 & \cellcolor[HTML]{DC373A}52.51 \\
\rowcolor{gray!15}
\quad+ \textbf{TACO} &  & \cellcolor[HTML]{E67362}69.11 & 71.28 & \cellcolor[HTML]{E67362}47.92 &  & \cellcolor[HTML]{E67362}72.40 & 75.52 & \cellcolor[HTML]{E67362}10.39 &  & 93.20 & 32.73 & \cellcolor[HTML]{E67362}37.49 &  & 94.54 & 23.86 & \cellcolor[HTML]{E67362}44.57 &  & 95.10 & 18.17 & \cellcolor[HTML]{E67362}68.29 \\
StatA & 90.83 & 73.65 & \cellcolor[HTML]{F1AF8A}84.03 & 59.23 & 83.34 & \cellcolor[HTML]{F1AF8A}72.41 & \cellcolor[HTML]{E67362}83.14 & \cellcolor[HTML]{F1AF8A}14.95 & 90.02 & \cellcolor[HTML]{F1AF8A}90.55 & \cellcolor[HTML]{F1AF8A}51.43 & 47.49 & 88.19 & \cellcolor[HTML]{E67362}93.32 & \cellcolor[HTML]{E67362}43.95 & \cellcolor[HTML]{F1AF8A}60.06 & 91.23 & \cellcolor[HTML]{F1AF8A}89.44 & \cellcolor[HTML]{F1AF8A}53.90 & 70.77 \\
\rowcolor{gray!15}
\quad+ \textbf{TACO} &  & 80.01 & 52.03 & 67.49 &  & 83.00 & 50.89 & 21.57 &  & 95.80 & 21.11 & 65.85 &  & 96.28 & 17.98 & 74.98 &  & 95.62 & 12.03 & 86.62 \\
InMaP & 91.23 & 92.06 & 40.72 & 73.17 & 89.84 & 85.00 & 57.01 & 21.64 & 91.27 & 95.99 & 19.07 & 69.03 & 90.67 & 99.10 & 3.07 & 89.67 & 91.59 & 97.50 & 9.81 & 88.44 \\
\rowcolor{gray!15}
\quad+ \textbf{TACO} &  & 95.12 & 25.50 & 79.10 &  & 90.55 & 38.91 & 28.36 &  & 98.00 & 9.76 & 78.50 &  & 99.80 & 0.70 & 91.42 &  & 98.61 & 4.99 & 90.29 \\
InMaP+ZLaP & 91.54 & 94.75 & 28.63 & 78.52 & 89.72 & 89.70 & 44.21 & 26.09 & 91.79 & 97.38 & 12.97 & 75.70 & 91.43 & 99.61 & 1.73 & \cellcolor[HTML]{AFDD96}91.94 & 91.83 & 98.32 & 6.91 & \cellcolor[HTML]{AFDD96}90.41 \\
\rowcolor{gray!15}
\quad+ \textbf{TACO} &  & 96.39 & 17.36 & 83.27 &  & \cellcolor[HTML]{73C477}92.66 & 29.23 & 34.18 &  & 98.03 & 10.75 & 77.60 &  & \cellcolor[HTML]{37AA58}99.95 & \cellcolor[HTML]{AFDD96}0.21 & \cellcolor[HTML]{37AA58}92.40 &  & \cellcolor[HTML]{37AA58}99.12 & \cellcolor[HTML]{73C477}3.79 & \cellcolor[HTML]{37AA58}91.12 \\
ZLaP & 91.24 & 93.53 & 35.23 & 74.57 & 88.68 & 90.93 & 43.19 & 25.83 & 90.23 & 95.76 & 22.22 & 64.89 & 89.79 & 98.81 & 5.16 & 85.82 & 91.23 & 95.45 & 24.22 & 80.73 \\
\rowcolor{gray!15}
\quad+ \textbf{TACO} &  & \cellcolor[HTML]{AFDD96}96.67 & \cellcolor[HTML]{AFDD96}12.78 & \cellcolor[HTML]{AFDD96}84.79 &  & 92.05 & 29.36 & 33.40 &  & 98.08 & 8.92 & 78.43 &  & \cellcolor[HTML]{37AA58}99.95 & \cellcolor[HTML]{37AA58}0.14 & 90.83 &  & \cellcolor[HTML]{AFDD96}98.73 & \cellcolor[HTML]{AFDD96}4.77 & 89.78 \\
TransCLIP & 90.86 & \cellcolor[HTML]{F1AF8A}70.33 & \cellcolor[HTML]{E67362}88.23 & \cellcolor[HTML]{F1AF8A}58.12 & 88.87 & 72.61 & \cellcolor[HTML]{F1AF8A}83.07 & 15.92 & 91.34 & \cellcolor[HTML]{E67362}90.21 & \cellcolor[HTML]{E67362}53.02 & \cellcolor[HTML]{F1AF8A}47.35 & 89.62 & \cellcolor[HTML]{F1AF8A}93.95 & \cellcolor[HTML]{F1AF8A}39.54 & 63.16 & 91.43 & \cellcolor[HTML]{E67362}87.29 & \cellcolor[HTML]{E67362}62.36 & \cellcolor[HTML]{F1AF8A}68.35 \\
\rowcolor{gray!15}
\quad+ \textbf{TACO} &  & 77.22 & 56.17 & 66.31 &  & 83.97 & 48.17 & 23.91 &  & 97.37 & 12.03 & 75.88 &  & 98.16 & 10.21 & 81.82 &  & 93.40 & 20.72 & 82.68 \\
ADAPT & 91.76 & 87.70 & 51.88 & 68.66 & 89.93 & 81.15 & 62.11 & 20.09 & 90.76 & 94.77 & 28.29 & 60.58 & 90.79 & 96.48 & 18.39 & 75.88 & 91.67 & 91.22 & 48.06 & 72.13 \\
\rowcolor{gray!15}
\quad+ \textbf{TACO} &  & \cellcolor[HTML]{73C477}96.75 & \cellcolor[HTML]{73C477}12.75 & \cellcolor[HTML]{73C477}85.53 &  & 92.28 & \cellcolor[HTML]{AFDD96}26.51 & \cellcolor[HTML]{AFDD96}36.31 &  & \cellcolor[HTML]{73C477}98.27 & \cellcolor[HTML]{37AA58}8.57 & \cellcolor[HTML]{73C477}79.68 &  & 99.71 & 1.23 & 91.15 &  & 97.57 & 5.45 & 90.24 \\
D2O & 91.53 & 88.09 & 50.71 & 68.89 & 89.91 & 80.94 & 62.52 & 19.99 & 90.67 & 94.41 & 29.91 & 59.30 & 90.58 & 96.31 & 19.81 & 74.75 & 91.79 & 91.27 & 47.62 & 72.27 \\
\rowcolor{gray!15}
\quad+ \textbf{TACO} &  & 96.03 & 15.59 & 83.89 &  & \cellcolor[HTML]{AFDD96}92.59 & \cellcolor[HTML]{73C477}26.23 & \cellcolor[HTML]{73C477}36.53 &  & \cellcolor[HTML]{AFDD96}98.19 & \cellcolor[HTML]{AFDD96}8.88 & \cellcolor[HTML]{AFDD96}79.13 &  & 99.70 & 1.11 & 91.15 &  & 97.39 & 5.47 & 90.40 \\
Conf-OT & 91.04 & 91.18 & 42.90 & 72.52 & 90.14 & 87.92 & 50.27 & 23.96 & 91.32 & 95.62 & 22.14 & 66.68 & 91.00 & 98.71 & 5.98 & 87.67 & 91.28 & 96.11 & 18.45 & 84.59 \\
\rowcolor{gray!15}
\quad+ \textbf{TACO} &  & \cellcolor[HTML]{37AA58}97.02 & \cellcolor[HTML]{37AA58}12.38 & \cellcolor[HTML]{37AA58}85.66 &  & \cellcolor[HTML]{37AA58}94.04 & \cellcolor[HTML]{37AA58}24.19 & \cellcolor[HTML]{37AA58}38.48 &  & \cellcolor[HTML]{37AA58}98.41 & \cellcolor[HTML]{73C477}8.77 & \cellcolor[HTML]{37AA58}79.82 &  & \cellcolor[HTML]{37AA58}99.95 & \cellcolor[HTML]{73C477}0.20 & \cellcolor[HTML]{73C477}92.12 &  & \cellcolor[HTML]{73C477}99.01 & \cellcolor[HTML]{37AA58}3.63 & \cellcolor[HTML]{73C477}90.74 \\
\midrule
\midrule
\multicolumn{21}{l}{\textbf{Transductive Methods w/ LLM desc}} \\
InMaP+ZLaP\textsubscript{LLM} & 91.53 & 93.78 & 31.28 & 77.37 & 89.74 & 87.95 & 51.35 & 23.37 & 91.81 & 96.78 & 15.49 & 73.04 & 91.14 & 99.58 & 1.87 & 91.58 & 91.99 & 98.09 & 7.24 & 90.26 \\
\rowcolor{gray!15}
\quad+ \textbf{TACO} &  & \cellcolor[HTML]{73C477}96.19 & \cellcolor[HTML]{AFDD96}16.50 & \cellcolor[HTML]{AFDD96}83.70 &  & 91.35 & 28.45 & 34.72 &  & 97.90 & 11.18 & 77.05 &  & \cellcolor[HTML]{73C477}99.94 & \cellcolor[HTML]{73C477}0.26 & 92.11 &  & \cellcolor[HTML]{73C477}99.15 & 4.10 & 90.93 \\
ZLaP\textsubscript{LLM} & 92.10 & 94.16 & 30.85 & 77.24 & 90.36 & 92.64 & 34.76 & 30.64 & 91.59 & 97.69 & 11.42 & 76.77 & 91.31 & 99.40 & 1.91 & 90.56 & 91.97 & 96.99 & 12.95 & 86.61 \\
\rowcolor{gray!15}
\quad+ \textbf{TACO} &  & \cellcolor[HTML]{AFDD96}96.04 & \cellcolor[HTML]{73C477}16.33 & \cellcolor[HTML]{73C477}83.91 &  & \cellcolor[HTML]{73C477}92.93 & 27.81 & 35.13 &  & \cellcolor[HTML]{AFDD96}98.51 & \cellcolor[HTML]{AFDD96}8.09 & \cellcolor[HTML]{AFDD96}80.61 &  & \cellcolor[HTML]{37AA58}99.95 & \cellcolor[HTML]{37AA58}0.12 & \cellcolor[HTML]{AFDD96}92.14 &  & \cellcolor[HTML]{37AA58}99.29 & \cellcolor[HTML]{AFDD96}3.63 & \cellcolor[HTML]{AFDD96}90.98 \\
GTA-CLIP & 87.58 & \cellcolor[HTML]{DC373A}69.75 & \cellcolor[HTML]{DC373A}87.70 & \cellcolor[HTML]{DC373A}56.32 & 84.72 & \cellcolor[HTML]{DC373A}70.59 & \cellcolor[HTML]{DC373A}85.82 & \cellcolor[HTML]{DC373A}14.77 & 85.30 & \cellcolor[HTML]{DC373A}82.60 & \cellcolor[HTML]{DC373A}74.81 & \cellcolor[HTML]{DC373A}36.88 & 86.18 & \cellcolor[HTML]{DC373A}83.26 & \cellcolor[HTML]{DC373A}75.10 & \cellcolor[HTML]{DC373A}47.33 & 88.20 & \cellcolor[HTML]{DC373A}75.12 & \cellcolor[HTML]{DC373A}82.40 & \cellcolor[HTML]{DC373A}60.75 \\
\rowcolor{gray!15}
\quad+ \textbf{TACO} &  & \cellcolor[HTML]{F1AF8A}81.93 & 45.50 & \cellcolor[HTML]{F1AF8A}67.45 &  & 85.31 & 44.98 & 24.26 &  & 95.91 & 22.12 & 61.77 &  & \cellcolor[HTML]{E67362}92.26 & \cellcolor[HTML]{E67362}39.23 & \cellcolor[HTML]{E67362}60.57 &  & \cellcolor[HTML]{E67362}89.54 & 33.27 & \cellcolor[HTML]{E67362}74.69 \\
ADAPT\textsubscript{LLM} & 91.67 & 87.29 & \cellcolor[HTML]{F1AF8A}53.78 & 68.08 & 90.26 & 83.51 & 56.13 & 21.81 & 90.92 & 94.05 & 31.90 & 58.14 & 91.26 & \cellcolor[HTML]{F1AF8A}95.58 & \cellcolor[HTML]{F1AF8A}27.52 & \cellcolor[HTML]{F1AF8A}70.18 & 92.17 & 92.64 & \cellcolor[HTML]{F1AF8A}36.07 & 76.86 \\
\rowcolor{gray!15}
\quad+ \textbf{TACO} &  & 86.87 & 45.25 & 70.93 &  & 92.42 & \cellcolor[HTML]{AFDD96}24.48 & \cellcolor[HTML]{AFDD96}38.15 &  & \cellcolor[HTML]{37AA58}98.68 & \cellcolor[HTML]{37AA58}6.83 & \cellcolor[HTML]{37AA58}82.01 &  & \cellcolor[HTML]{AFDD96}99.86 & \cellcolor[HTML]{AFDD96}0.50 & \cellcolor[HTML]{73C477}92.32 &  & 99.04 & \cellcolor[HTML]{37AA58}2.50 & \cellcolor[HTML]{37AA58}92.15 \\
D2O\textsubscript{LLM} & 91.66 & 87.94 & 53.00 & 68.28 & 90.14 & \cellcolor[HTML]{F1AF8A}83.22 & \cellcolor[HTML]{F1AF8A}57.00 & \cellcolor[HTML]{F1AF8A}21.54 & 91.02 & \cellcolor[HTML]{F1AF8A}93.62 & \cellcolor[HTML]{F1AF8A}33.64 & \cellcolor[HTML]{F1AF8A}56.99 & 91.21 & 95.66 & 25.71 & 71.27 & 92.18 & 92.54 & \cellcolor[HTML]{E67362}36.92 & \cellcolor[HTML]{F1AF8A}76.50 \\
\rowcolor{gray!15}
\quad+ \textbf{TACO} &  & 85.63 & 50.55 & 68.93 &  & \cellcolor[HTML]{AFDD96}92.90 & \cellcolor[HTML]{73C477}23.94 & \cellcolor[HTML]{73C477}38.57 &  & \cellcolor[HTML]{73C477}98.60 & \cellcolor[HTML]{73C477}6.98 & \cellcolor[HTML]{73C477}81.86 &  & \cellcolor[HTML]{AFDD96}99.86 & 0.52 & \cellcolor[HTML]{37AA58}92.35 &  & \cellcolor[HTML]{AFDD96}99.08 & \cellcolor[HTML]{73C477}2.98 & \cellcolor[HTML]{73C477}91.77 \\
Frolic & 92.06 & \cellcolor[HTML]{E67362}77.99 & \cellcolor[HTML]{E67362}70.30 & \cellcolor[HTML]{E67362}63.43 & 90.86 & \cellcolor[HTML]{E67362}74.97 & \cellcolor[HTML]{E67362}68.24 & \cellcolor[HTML]{E67362}18.91 & 90.91 & \cellcolor[HTML]{E67362}90.89 & \cellcolor[HTML]{E67362}48.82 & \cellcolor[HTML]{E67362}48.79 & 90.66 & 96.53 & 18.84 & 75.88 & 91.89 & \cellcolor[HTML]{F1AF8A}92.01 & 33.74 & 77.83 \\
\rowcolor{gray!15}
\quad+ \textbf{TACO} &  & \cellcolor[HTML]{37AA58}97.02 & \cellcolor[HTML]{37AA58}9.41 & \cellcolor[HTML]{37AA58}87.54 &  & \cellcolor[HTML]{37AA58}93.47 & \cellcolor[HTML]{37AA58}21.79 & \cellcolor[HTML]{37AA58}40.98 &  & 98.11 & 9.55 & 78.64 &  & 99.66 & 1.03 & 90.98 &  & 98.72 & 4.19 & 90.89 \\
\bottomrule
\end{tabular}
}
\end{table*}

\begin{table*}[ht!]
\caption{Results table for ID group: PatternNet, Textures, FGVC-Aircraft, Stanford Cars, CUB}
\label{tab:results_raw_PatternNet_Textures_FGVC-Aircraft_Stanford_Cars_CUB}
\resizebox{\textwidth}{!}{%
\begin{tabular}{lcccccccccccccccccccc}
\toprule
Benchmark & \multicolumn{4}{c}{\textbf{CUB}} & \multicolumn{4}{c}{\textbf{FGVC-Aircraft}} & \multicolumn{4}{c}{\textbf{PatternNet}} & \multicolumn{4}{c}{\textbf{Stanford Cars}} & \multicolumn{4}{c}{\textbf{Textures}} \\
OOD Dataset & \multicolumn{4}{c}{CUB} & \multicolumn{4}{c}{FGVC-Aircraft} & \multicolumn{4}{c}{PatternNet} & \multicolumn{4}{c}{Stanford Cars} & \multicolumn{4}{c}{Textures} \\
Metric & \makecell{ACC\\ID} & \makecell{AUROC} & \makecell{FPR\\@95} & \makecell{ACC\\@95} & \makecell{ACC\\ID} & \makecell{AUROC} & \makecell{FPR\\@95} & \makecell{ACC\\@95} & \makecell{ACC\\ID} & \makecell{AUROC} & \makecell{FPR\\@95} & \makecell{ACC\\@95} & \makecell{ACC\\ID} & \makecell{AUROC} & \makecell{FPR\\@95} & \makecell{ACC\\@95} & \makecell{ACC\\ID} & \makecell{AUROC} & \makecell{FPR\\@95} & \makecell{ACC\\@95} \\
\midrule
\multicolumn{21}{l}{\textbf{Inductive Methods}} \\
MCM & 69.06 & 62.84 & 90.66 & \cellcolor[HTML]{F1AF8A}36.13 & 32.89 & 48.40 & 96.50 & 16.88 & 70.08 & 71.19 & \cellcolor[HTML]{E67362}93.33 & \cellcolor[HTML]{E67362}37.09 & 79.64 & 71.84 & 79.76 & 43.54 & 59.10 & 66.27 & 88.65 & 31.61 \\
GL-MCM &  & \cellcolor[HTML]{E67362}61.31 & 90.17 & 36.27 &  & 47.85 & 96.82 & 16.11 &  & 73.97 & 92.34 & \cellcolor[HTML]{F1AF8A}37.26 &  & 67.02 & 82.19 & 43.04 &  & \cellcolor[HTML]{F1AF8A}65.44 & 87.81 & \cellcolor[HTML]{E67362}31.00 \\
NegLabel &  & 66.32 & 81.48 & 37.93 &  & 53.71 & 91.11 & \cellcolor[HTML]{E67362}15.50 &  & \cellcolor[HTML]{DC373A}63.75 & \cellcolor[HTML]{DC373A}95.05 & 37.30 &  & 71.19 & 82.53 & \cellcolor[HTML]{F1AF8A}42.19 &  & \cellcolor[HTML]{DC373A}53.40 & \cellcolor[HTML]{DC373A}92.50 & \cellcolor[HTML]{F1AF8A}31.17 \\
CLIPScope &  & \cellcolor[HTML]{AFDD96}72.99 & 84.31 & 37.80 &  & 54.92 & 92.21 & 17.15 &  & \cellcolor[HTML]{E67362}70.11 & 82.50 & 38.57 &  & \cellcolor[HTML]{AFDD96}82.44 & 69.17 & 46.15 &  & 70.53 & 86.42 & 31.89 \\
LogitGap &  & 62.98 & 90.34 & 36.70 &  & 47.66 & 97.00 & 16.68 &  & 72.67 & \cellcolor[HTML]{F1AF8A}93.14 & \cellcolor[HTML]{DC373A}36.87 &  & 71.47 & 82.46 & 43.43 &  & \cellcolor[HTML]{E67362}63.77 & 89.69 & 31.42 \\
\midrule
\multicolumn{21}{l}{\textbf{Transductive Methods}} \\
EM-Dirichlet & 64.94 & \cellcolor[HTML]{DC373A}53.95 & \cellcolor[HTML]{DC373A}93.99 & \cellcolor[HTML]{DC373A}33.45 & 29.92 & 49.32 & 95.38 & \cellcolor[HTML]{DC373A}15.35 & 81.72 & 76.04 & 89.34 & 43.24 & 69.15 & \cellcolor[HTML]{DC373A}57.48 & \cellcolor[HTML]{DC373A}88.17 & \cellcolor[HTML]{DC373A}36.24 & 57.81 & 65.85 & 90.10 & \cellcolor[HTML]{DC373A}30.60 \\
\rowcolor{gray!15}
\quad+ \textbf{TACO} &  & 67.19 & 86.74 & \cellcolor[HTML]{E67362}34.67 &  & \cellcolor[HTML]{AFDD96}56.08 & 92.89 & \cellcolor[HTML]{F1AF8A}15.58 &  & 85.78 & \cellcolor[HTML]{37AA58}58.83 & \cellcolor[HTML]{37AA58}52.01 &  & 80.26 & \cellcolor[HTML]{AFDD96}64.54 & \cellcolor[HTML]{E67362}41.83 &  & 69.98 & 89.44 & 31.23 \\
StatA & 72.05 & 61.84 & \cellcolor[HTML]{F1AF8A}92.68 & 37.59 & 32.79 & 45.37 & 95.92 & 16.81 & 75.04 & 76.55 & 89.88 & 39.65 & 82.07 & \cellcolor[HTML]{F1AF8A}65.49 & \cellcolor[HTML]{F1AF8A}86.32 & 43.52 & 63.96 & 66.55 & 88.33 & 34.32 \\
\rowcolor{gray!15}
\quad+ \textbf{TACO} &  & 67.24 & 81.11 & 39.37 &  & 44.74 & \cellcolor[HTML]{E67362}97.36 & 16.71 &  & 87.23 & \cellcolor[HTML]{73C477}65.54 & 45.92 &  & 74.96 & 74.83 & 46.11 &  & 71.67 & 81.77 & 35.31 \\
InMaP & 74.45 & 66.68 & 89.06 & 39.31 & 37.41 & 55.57 & 95.12 & 19.34 & 81.55 & 82.59 & 81.14 & 45.35 & 80.71 & 78.67 & 70.67 & 46.84 & 62.12 & 73.07 & 89.17 & 33.21 \\
\rowcolor{gray!15}
\quad+ \textbf{TACO} &  & 71.66 & \cellcolor[HTML]{AFDD96}76.21 & 41.98 &  & 52.34 & 93.67 & 19.44 &  & \cellcolor[HTML]{AFDD96}89.06 & 82.57 & 45.32 &  & 79.65 & 67.94 & 47.48 &  & 72.73 & \cellcolor[HTML]{AFDD96}80.62 & 35.07 \\
InMaP+ZLaP & 75.60 & 69.87 & 87.74 & 40.37 & 36.37 & 55.19 & 95.38 & 18.84 & 84.37 & 84.56 & 78.63 & \cellcolor[HTML]{AFDD96}47.35 & 82.84 & 80.68 & 67.03 & \cellcolor[HTML]{73C477}49.21 & 64.44 & \cellcolor[HTML]{AFDD96}74.45 & 83.51 & 35.57 \\
\rowcolor{gray!15}
\quad+ \textbf{TACO} &  & 69.94 & 76.37 & \cellcolor[HTML]{37AA58}42.85 &  & 53.47 & 92.11 & 19.03 &  & \cellcolor[HTML]{73C477}89.56 & \cellcolor[HTML]{AFDD96}74.30 & \cellcolor[HTML]{73C477}48.22 &  & 77.64 & 69.13 & 48.34 &  & \cellcolor[HTML]{73C477}75.71 & 83.47 & 35.54 \\
ZLaP & 70.99 & \cellcolor[HTML]{37AA58}75.73 & 79.92 & 39.55 & 36.47 & \cellcolor[HTML]{37AA58}59.29 & 91.21 & 19.33 & 77.33 & 82.45 & 77.33 & 44.51 & 80.04 & \cellcolor[HTML]{37AA58}83.42 & \cellcolor[HTML]{37AA58}55.75 & \cellcolor[HTML]{37AA58}50.61 & 60.94 & 72.52 & \cellcolor[HTML]{73C477}80.03 & 33.86 \\
\rowcolor{gray!15}
\quad+ \textbf{TACO} &  & \cellcolor[HTML]{73C477}74.89 & \cellcolor[HTML]{37AA58}72.20 & 40.81 &  & \cellcolor[HTML]{73C477}59.22 & \cellcolor[HTML]{37AA58}87.81 & \cellcolor[HTML]{AFDD96}19.52 &  & \cellcolor[HTML]{37AA58}90.24 & 92.78 & 41.17 &  & \cellcolor[HTML]{73C477}83.20 & \cellcolor[HTML]{73C477}60.66 & \cellcolor[HTML]{AFDD96}48.82 &  & \cellcolor[HTML]{37AA58}76.30 & 80.83 & 32.72 \\
TransCLIP & 74.93 & \cellcolor[HTML]{F1AF8A}61.68 & \cellcolor[HTML]{E67362}93.48 & 38.90 & 33.47 & 45.85 & 96.40 & 17.06 & 76.06 & \cellcolor[HTML]{F1AF8A}70.41 & 91.54 & 39.75 & 82.19 & \cellcolor[HTML]{E67362}64.61 & \cellcolor[HTML]{E67362}87.17 & 43.58 & 66.39 & 66.95 & \cellcolor[HTML]{F1AF8A}90.59 & 35.24 \\
\rowcolor{gray!15}
\quad+ \textbf{TACO} &  & 66.25 & 82.91 & 40.52 &  & \cellcolor[HTML]{E67362}43.62 & 96.80 & 17.09 &  & 80.33 & 92.25 & 40.53 &  & 72.63 & 80.51 & 44.59 &  & 73.17 & \cellcolor[HTML]{37AA58}79.38 & \cellcolor[HTML]{73C477}37.28 \\
ADAPT & 75.35 & 69.86 & 80.07 & 41.34 & 35.01 & 54.71 & \cellcolor[HTML]{73C477}88.77 & 18.35 & 80.36 & 71.52 & 82.88 & 44.42 & 83.92 & 75.75 & 69.78 & 48.26 & 67.60 & 67.20 & 88.02 & 35.52 \\
\rowcolor{gray!15}
\quad+ \textbf{TACO} &  & 70.14 & 77.46 & \cellcolor[HTML]{AFDD96}42.22 &  & \cellcolor[HTML]{F1AF8A}43.78 & \cellcolor[HTML]{DC373A}98.08 & 17.90 &  & 83.07 & 89.26 & 43.58 &  & 76.22 & 73.69 & 47.51 &  & 73.39 & 84.38 & \cellcolor[HTML]{AFDD96}37.17 \\
D2O & 75.87 & 70.17 & 79.83 & 41.63 & 35.31 & 55.59 & \cellcolor[HTML]{AFDD96}89.25 & 18.59 & 80.58 & 71.15 & 82.71 & 44.50 & 83.89 & 76.17 & 68.56 & 48.54 & 68.02 & 67.34 & 88.12 & 35.72 \\
\rowcolor{gray!15}
\quad+ \textbf{TACO} &  & 69.26 & 80.95 & 41.66 &  & \cellcolor[HTML]{DC373A}43.46 & \cellcolor[HTML]{F1AF8A}97.12 & 18.05 &  & 80.56 & 89.14 & 43.71 &  & 76.85 & 73.98 & 47.47 &  & 73.31 & 84.17 & \cellcolor[HTML]{37AA58}37.50 \\
Conf-OT & 73.75 & 68.17 & 89.21 & 39.15 & 38.49 & 49.27 & 96.58 & \cellcolor[HTML]{73C477}19.76 & 78.86 & 79.03 & 76.68 & 44.98 & 80.93 & 71.81 & 79.99 & 44.78 & 61.98 & 68.13 & \cellcolor[HTML]{E67362}91.35 & 32.63 \\
\rowcolor{gray!15}
\quad+ \textbf{TACO} &  & 72.19 & \cellcolor[HTML]{73C477}72.92 & \cellcolor[HTML]{73C477}42.62 &  & 53.09 & 93.89 & \cellcolor[HTML]{37AA58}19.91 &  & 89.05 & 85.29 & 42.73 &  & 80.70 & 67.50 & 47.59 &  & 71.12 & 86.18 & 33.42 \\
\midrule
\midrule
\multicolumn{21}{l}{\textbf{Transductive Methods w/ LLM desc}} \\
InMaP+ZLaP\textsubscript{LLM} & 80.07 & 71.36 & 84.19 & 43.47 & 42.69 & 56.85 & 93.89 & 22.32 & 91.74 & 89.11 & 57.45 & 58.35 & 83.21 & 80.29 & 69.07 & 48.77 & 75.00 & \cellcolor[HTML]{AFDD96}79.29 & 79.27 & 42.21 \\
\rowcolor{gray!15}
\quad+ \textbf{TACO} &  & 71.20 & \cellcolor[HTML]{73C477}76.70 & \cellcolor[HTML]{37AA58}45.13 &  & 56.52 & 88.85 & \cellcolor[HTML]{73C477}22.82 &  & 92.71 & \cellcolor[HTML]{73C477}40.42 & \cellcolor[HTML]{73C477}65.52 &  & 77.58 & 68.31 & 48.71 &  & \cellcolor[HTML]{73C477}79.37 & \cellcolor[HTML]{73C477}73.51 & \cellcolor[HTML]{73C477}43.35 \\
ZLaP\textsubscript{LLM} & 74.39 & \cellcolor[HTML]{37AA58}75.79 & 79.38 & \cellcolor[HTML]{E67362}41.39 & 40.41 & \cellcolor[HTML]{73C477}61.46 & 90.07 & \cellcolor[HTML]{F1AF8A}21.53 & 87.24 & 84.19 & 66.36 & 52.67 & 81.40 & \cellcolor[HTML]{37AA58}83.56 & \cellcolor[HTML]{AFDD96}62.77 & 48.95 & 70.21 & 74.71 & \cellcolor[HTML]{AFDD96}74.62 & 40.23 \\
\rowcolor{gray!15}
\quad+ \textbf{TACO} &  & \cellcolor[HTML]{73C477}73.65 & \cellcolor[HTML]{37AA58}73.67 & 42.53 &  & \cellcolor[HTML]{37AA58}62.58 & \cellcolor[HTML]{37AA58}86.37 & 22.02 &  & 91.69 & \cellcolor[HTML]{AFDD96}43.76 & \cellcolor[HTML]{AFDD96}61.21 &  & \cellcolor[HTML]{73C477}82.46 & \cellcolor[HTML]{73C477}61.97 & \cellcolor[HTML]{73C477}49.26 &  & 78.79 & 75.45 & \cellcolor[HTML]{F1AF8A}39.54 \\
GTA-CLIP & 78.62 & \cellcolor[HTML]{DC373A}61.58 & \cellcolor[HTML]{DC373A}93.09 & \cellcolor[HTML]{DC373A}40.88 & 38.49 & 48.20 & \cellcolor[HTML]{F1AF8A}96.54 & \cellcolor[HTML]{E67362}19.91 & 91.93 & \cellcolor[HTML]{F1AF8A}72.61 & \cellcolor[HTML]{F1AF8A}85.38 & \cellcolor[HTML]{F1AF8A}49.74 & 82.19 & \cellcolor[HTML]{DC373A}64.55 & \cellcolor[HTML]{DC373A}88.58 & \cellcolor[HTML]{DC373A}43.07 & 71.88 & \cellcolor[HTML]{DC373A}66.02 & \cellcolor[HTML]{DC373A}89.65 & \cellcolor[HTML]{DC373A}38.20 \\
\rowcolor{gray!15}
\quad+ \textbf{TACO} &  & \cellcolor[HTML]{E67362}64.27 & \cellcolor[HTML]{F1AF8A}86.29 & 41.78 &  & \cellcolor[HTML]{F1AF8A}48.19 & 95.94 & \cellcolor[HTML]{DC373A}19.83 &  & 77.54 & 65.51 & 55.11 &  & \cellcolor[HTML]{E67362}71.61 & \cellcolor[HTML]{E67362}80.16 & \cellcolor[HTML]{E67362}44.76 &  & \cellcolor[HTML]{E67362}67.21 & \cellcolor[HTML]{E67362}82.78 & \cellcolor[HTML]{E67362}39.07 \\
ADAPT\textsubscript{LLM} & 79.54 & 69.87 & 79.73 & 43.72 & 43.29 & 58.81 & \cellcolor[HTML]{AFDD96}87.57 & \cellcolor[HTML]{37AA58}22.94 & 89.67 & \cellcolor[HTML]{E67362}68.95 & \cellcolor[HTML]{E67362}86.96 & \cellcolor[HTML]{E67362}47.13 & 84.19 & 76.66 & 73.32 & 47.27 & 74.90 & \cellcolor[HTML]{F1AF8A}69.48 & 80.83 & 41.47 \\
\rowcolor{gray!15}
\quad+ \textbf{TACO} &  & 71.67 & \cellcolor[HTML]{AFDD96}77.38 & \cellcolor[HTML]{AFDD96}44.29 &  & \cellcolor[HTML]{DC373A}46.74 & \cellcolor[HTML]{E67362}97.66 & 22.33 &  & \cellcolor[HTML]{AFDD96}93.15 & 56.75 & 58.08 &  & 78.48 & 68.47 & \cellcolor[HTML]{AFDD96}49.06 &  & 74.99 & 80.28 & 41.90 \\
D2O\textsubscript{LLM} & 80.06 & 70.18 & 79.21 & 44.14 & 42.87 & \cellcolor[HTML]{AFDD96}59.19 & \cellcolor[HTML]{73C477}87.33 & \cellcolor[HTML]{AFDD96}22.77 & 89.68 & \cellcolor[HTML]{DC373A}68.25 & \cellcolor[HTML]{DC373A}87.79 & \cellcolor[HTML]{DC373A}46.85 & 83.76 & 77.20 & 72.10 & 47.40 & 74.79 & 69.56 & 80.52 & 41.48 \\
\rowcolor{gray!15}
\quad+ \textbf{TACO} &  & 72.99 & 78.03 & \cellcolor[HTML]{73C477}44.72 &  & \cellcolor[HTML]{E67362}47.08 & \cellcolor[HTML]{DC373A}97.72 & 22.10 &  & \cellcolor[HTML]{73C477}93.44 & 50.59 & 60.39 &  & 77.17 & 70.09 & 48.52 &  & 75.64 & 77.95 & \cellcolor[HTML]{AFDD96}42.40 \\
Frolic & 78.95 & \cellcolor[HTML]{F1AF8A}65.86 & \cellcolor[HTML]{E67362}88.97 & \cellcolor[HTML]{F1AF8A}41.66 & 42.27 & 52.37 & 95.92 & 21.87 & 88.63 & 84.58 & 65.50 & 53.41 & 83.49 & \cellcolor[HTML]{F1AF8A}71.94 & \cellcolor[HTML]{F1AF8A}79.43 & \cellcolor[HTML]{F1AF8A}45.73 & 74.27 & 77.74 & \cellcolor[HTML]{F1AF8A}82.08 & 41.12 \\
\rowcolor{gray!15}
\quad+ \textbf{TACO} &  & \cellcolor[HTML]{AFDD96}73.39 & 78.26 & 44.14 &  & 52.66 & 94.03 & 22.06 &  & \cellcolor[HTML]{37AA58}97.07 & \cellcolor[HTML]{37AA58}17.35 & \cellcolor[HTML]{37AA58}76.38 &  & \cellcolor[HTML]{AFDD96}81.27 & \cellcolor[HTML]{37AA58}61.85 & \cellcolor[HTML]{37AA58}50.73 &  & \cellcolor[HTML]{37AA58}83.52 & \cellcolor[HTML]{37AA58}67.53 & \cellcolor[HTML]{37AA58}44.61 \\
\bottomrule
\end{tabular}
}
\end{table*}

\begin{table*}[t]
\centering
\small
\caption{Prompt templates used for each dataset. [article] is either "a" or "an", and [category] is the ID class name.}
\label{tab:prompt_templates}
\begin{tabular}{lp{12.5cm}}
\toprule
\textbf{Dataset} & \textbf{Prompt templates} \\
\midrule

ImageNet &
\makecell[tl]{
Describe what [article] [category] looks like\\
How can you identify [article] [category]?\\
What does [article] [category] look like?\\
Describe an image from the internet of [article] [category]\\
A caption of an image of [article] [category]:
} \\
\midrule

Stanford Cars &
\makecell[tl]{
How can you identify [article] [category]?\\
Description of [article] [category], a type of car.\\
A caption of a photo of [article] [category]:\\
What are the primary characteristics of [article] [category]?\\
Description of the exterior of [article] [category]\\
What are the identifying characteristics of [article] [category], a type of car?\\
Describe an image from the internet of [article] [category]\\
What does [article] [category] look like?\\
Describe what [article] [category], a type of car, looks like
} \\
\midrule

FGVC Aircraft &
\makecell[tl]{
Describe [article] [category] aircraft\\
Describe the [category] aircraft
} \\
\midrule

DTD / Textures &
\makecell[tl]{
What does ``[category]'' material look like?\\
What does a ``[category]'' texture look like?\\
What does a ``[category]'' pattern look like?\\
What does a ``[category]'' surface look like?\\
What does a ``[category]'' object look like?\\
What does a ``[category]'' thing look like?
} \\
\midrule

CUB &
\makecell[tl]{
Describe what the bird [category] looks like:\\
Describe the bird [category]:\\
What are the identifying characteristics of the bird [category]?
} \\
\midrule

PatternNet &
\makecell[tl]{
Describe what [article] [category] looks like from the sky\\
How can you identify [article] [category] in a satellite image?\\
What does [article] [category] look like viewed from above?\\
Describe a satellite image of [article] [category]\\
A caption of a satellite image of [article] [category]:
} \\
\bottomrule
\end{tabular}
\end{table*}

\onecolumn
\begin{longtable}{p{0.1\textwidth}p{0.9\textwidth}}
\caption{Classnames for each ID dataset used in the experiments.} \label{tab:classnames} \\
\toprule
Dataset & Classnames \\
\midrule
\endfirsthead
\caption[]{Classnames for each ID dataset used in the experiments.} \\
\toprule
Dataset & Classnames \\
\midrule
\endhead
\midrule
\multicolumn{2}{r}{Continued on next page} \\
\midrule
\endfoot
\bottomrule
\endlastfoot
OpenOOD ImageNet200 & {goldfish, great white shark, hammerhead shark, stingray, hen, ostrich, goldfinch, junco, bald eagle, vulture, smooth newt, axolotl, tree frog, green iguana, chameleon, Indian cobra, scorpion, tarantula, centipede, peafowl, lorikeet, hummingbird, toucan, duck, goose, black swan, koala, jellyfish, snail, American lobster, hermit crab, flamingo, great egret, pelican, king penguin, grey whale, killer whale, sea lion, Chihuahua, Shih Tzu, Afghan Hound, Basset Hound, Beagle, Bloodhound, Italian Greyhound, Whippet, Weimaraner, Yorkshire Terrier, Boston Terrier, Scottish Terrier, West Highland White Terrier, Golden Retriever, Labrador Retriever, Cocker Spaniel, collie, Border Collie, Rottweiler, German Shepherd Dog, Boxer, French Bulldog, St. Bernard, Siberian Husky, Dalmatian, pug, Pomeranian, Chow Chow, Pembroke Welsh Corgi, Toy Poodle, Standard Poodle, grey wolf, hyena, red fox, tabby cat, leopard, snow leopard, lion, tiger, cheetah, polar bear, meerkat, ladybug, fly, bee, ant, grasshopper, cockroach, praying mantis, dragonfly, monarch butterfly, starfish, cottontail rabbit, porcupine, fox squirrel, beaver, guinea pig, zebra, pig, hippopotamus, bison, gazelle, llama, skunk, badger, orangutan, gorilla, chimpanzee, gibbon, baboon, giant panda, eel, clownfish, pufferfish, accordion, ambulance, assault rifle, backpack, barn, wheelbarrow, basketball, bathtub, lighthouse, beer glass, binoculars, birdhouse, bow tie, broom, bucket, cauldron, candle, cannon, canoe, carousel, castle, mobile phone, cowboy hat, electric guitar, fire truck, flute, gas mask or respirator, grand piano, guillotine, hammer, harmonica, harp, hatchet, jeep, joystick, lab coat, lawn mower, lipstick, mailbox, missile, mitten, parachute, pickup truck, pirate ship, revolver, rugby ball, sandal, saxophone, school bus, schooner, shield, soccer ball, space shuttle, spider web, steam locomotive, scarf, submarine, tank, tennis ball, tractor, trombone, vase, violin, military aircraft, wine bottle, ice cream, bagel, pretzel, cheeseburger, hot dog, cabbage, broccoli, cucumber, bell pepper, mushroom, Granny Smith apple, strawberry, lemon, pineapple, banana, pomegranate, pizza, burrito, espresso, volcano, baseball player, scuba diver, acorn} \\
\midrule
ImageNet Protocols P1 & {Chihuahua, Japanese Chin, Maltese, Pekingese, Shih Tzu, King Charles Spaniel, Papillon, toy terrier, Rhodesian Ridgeback, Afghan Hound, Basset Hound, Beagle, Bloodhound, Bluetick Coonhound, Black and Tan Coonhound, Treeing Walker Coonhound, English foxhound, Redbone Coonhound, borzoi, Irish Wolfhound, Ibizan Hound, Norwegian Elkhound, Otterhound, Saluki, Scottish Deerhound, Weimaraner, Staffordshire Bull Terrier, American Staffordshire Terrier, Bedlington Terrier, Border Terrier, Kerry Blue Terrier, Irish Terrier, Norfolk Terrier, Norwich Terrier, Yorkshire Terrier, Wire Fox Terrier, Lakeland Terrier, Sealyham Terrier, Airedale Terrier, Cairn Terrier, Australian Terrier, Dandie Dinmont Terrier, Boston Terrier, Miniature Schnauzer, Giant Schnauzer, Standard Schnauzer, Scottish Terrier, Tibetan Terrier, Australian Silky Terrier, Soft-coated Wheaten Terrier, West Highland White Terrier, Lhasa Apso, Flat-Coated Retriever, Curly-coated Retriever, Golden Retriever, Labrador Retriever, Chesapeake Bay Retriever, German Shorthaired Pointer, Vizsla, English Setter, Irish Setter, Gordon Setter, Brittany dog, Clumber Spaniel, English Springer Spaniel, Welsh Springer Spaniel, Cocker Spaniel, Sussex Spaniel, Irish Water Spaniel, Kuvasz, Schipperke, Groenendael dog, Malinois, Briard, Australian Kelpie, Komondor, Old English Sheepdog, Shetland Sheepdog, collie, Border Collie, Bouvier des Flandres dog, Rottweiler, German Shepherd Dog, Dobermann, Miniature Pinscher, Greater Swiss Mountain Dog, Bernese Mountain Dog, Appenzeller Sennenhund, Entlebucher Sennenhund, Boxer, Bullmastiff, Tibetan Mastiff, French Bulldog, Great Dane, St. Bernard, husky, Alaskan Malamute, Siberian Husky, Dalmatian, Affenpinscher, Basenji, pug, Leonberger, Newfoundland dog, Great Pyrenees dog, Samoyed, Pomeranian, Chow Chow, Keeshond, brussels griffon, Pembroke Welsh Corgi, Cardigan Welsh Corgi, Toy Poodle, Miniature Poodle, Standard Poodle, Mexican hairless dog (xoloitzcuintli)} \\
\midrule
FGVC Aircraft & {707-320, 727-200, 737-200, 737-300, 737-400, 737-500, 747-100, 747-200, 757-200, 767-200, 767-300, 777-200, A300B4, A310, A318, A319, A330-200, A330-300, A340-200, A340-300, A380, An-12, BAE 146-200, BAE 146-300, BAE-125, Boeing 717, C-47, CRJ-200, CRJ-700, CRJ-900, Cessna 172, Cessna 208, DC-10, DC-3, DC-9-30, DH-82, DHC-1, Dornier 328, E-170, E-190, E-195, EMB-120, Eurofighter Typhoon, F/A-18, Fokker 100, Fokker 50, Global Express, SR-20, Spitfire, Yak-42} \\
\midrule
CUB & {Black footed Albatross, Least Auklet, Rhinoceros Auklet, Red winged Blackbird, Yellow headed Blackbird, Bobolink, Painted Bunting, Spotted Catbird, Gray Catbird, Yellow breasted Chat, Red faced Cormorant, Shiny Cowbird, Brown Creeper, American Crow, Black billed Cuckoo, Mangrove Cuckoo, Purple Finch, Least Flycatcher, Olive sided Flycatcher, Scissor tailed Flycatcher, Yellow bellied Flycatcher, Frigatebird, Northern Fulmar, Boat tailed Grackle, Horned Grebe, Pied billed Grebe, Blue Grosbeak, Pine Grosbeak, Rose breasted Grosbeak, Herring Gull, Slaty backed Gull, Ruby throated Hummingbird, Green Violetear, Long tailed Jaeger, Blue Jay, Green Jay, Tropical Kingbird, Gray Kingbird, Green Kingfisher, Pied Kingfisher, Ringed Kingfisher, White breasted Kingfisher, Horned Lark, Western Meadowlark, Hooded Merganser, Red breasted Merganser, Nighthawk, White breasted Nuthatch, Baltimore Oriole, Hooded Oriole, Scott Oriole, Ovenbird, Brown Pelican, Common Raven, Great Grey Shrike, Clay colored Sparrow, Fox Sparrow, Harris Sparrow, Le Conte Sparrow, Lincoln Sparrow, Savannah Sparrow, Tree Sparrow, White crowned Sparrow, Cape Glossy Starling, Bank Swallow, Barn Swallow, Cliff Swallow, Tree Swallow, Black Tern, Common Tern, Elegant Tern, Least Tern, Green tailed Towhee, Sage Thrasher, Black capped Vireo, Warbling Vireo, Bay breasted Warbler, Black and white Warbler, Canada Warbler, Cape May Warbler, Cerulean Warbler, Hooded Warbler, Kentucky Warbler, Magnolia Warbler, Nashville Warbler, Orange crowned Warbler, Pine Warbler, Prothonotary Warbler, Swainson Warbler, Tennessee Warbler, Wilson Warbler, Bohemian Waxwing, American Three toed Woodpecker, Red cockaded Woodpecker, Red headed Woodpecker, Cactus Wren, Marsh Wren, Rock Wren, Winter Wren, Common Yellowthroat} \\
\midrule
Stanford Cars & {2000 AM General Hummer SUV, 2012 Acura RL Sedan, 2012 Acura TL Sedan, 2012 Aston Martin V8 Vantage Convertible, 2012 Aston Martin Virage Convertible, 2008 Audi RS 4 Convertible, 1994 Audi 100 Sedan, 2012 Audi S5 Convertible, 2012 Audi S4 Sedan, 2012 BMW ActiveHybrid 5 Sedan, 2012 BMW 1 Series Convertible, 2012 BMW 3 Series Sedan, 2012 Bentley Continental Supersports Conv. Convertible, 2012 Bentley Continental GT Coupe, 2009 Bugatti Veyron 16.4 Convertible, 2012 Buick Regal GS, 2012 Cadillac CTS-V Sedan, 2012 Chevrolet Silverado 1500 Hybrid Crew Cab, 2012 Chevrolet Corvette Convertible, 2009 Chrysler Aspen SUV, 2002 Daewoo Nubira Wagon, 2012 Dodge Caliber Wagon, 1997 Dodge Caravan Minivan, 2012 Dodge Durango SUV, 2012 Dodge Charger Sedan, 1998 Eagle Talon Hatchback, 2012 FIAT 500 Abarth, 2012 Ferrari FF Coupe, 2012 Ferrari 458 Italia Convertible, 2012 Fisker Karma Sedan, 2012 Ford F-450 Super Duty Crew Cab, 2012 Ford F-150 Regular Cab, 2012 GMC Terrain SUV, 1993 Geo Metro Convertible, 2010 HUMMER H3T Crew Cab, 2012 Honda Odyssey Minivan, 2012 Honda Accord Coupe, 2012 Hyundai Veloster Hatchback, 2012 Hyundai Sonata Hybrid Sedan, 2007 Hyundai Elantra Sedan, 2012 Hyundai Accent Sedan, 2012 Hyundai Genesis Sedan, 2012 Hyundai Sonata Sedan, 2012 Hyundai Elantra Touring Hatchback, 2012 Hyundai Azera Sedan, 2012 Infiniti G Coupe IPL, 2011 Infiniti QX56 SUV, 2008 Isuzu Ascender SUV, 2012 Jaguar XK XKR, 2012 Jeep Patriot SUV, 2012 Jeep Wrangler SUV, 2012 Jeep Liberty SUV, 2012 Jeep Grand Cherokee SUV, 2012 Jeep Compass SUV, 2008 Lamborghini Reventon Coupe, 2012 Lamborghini Aventador Coupe, 2012 Lamborghini Gallardo LP 570-4 Superleggera, 2001 Lamborghini Diablo Coupe, 2012 Land Rover Range Rover SUV, 2012 Land Rover LR2 SUV, 2011 Lincoln Town Car Sedan, 2012 MINI Cooper Roadster Convertible, 2012 Maybach Landaulet Convertible, 2011 Mazda Tribute SUV, 2012 McLaren MP4-12C Coupe, 1993 Mercedes-Benz 300-Class Convertible, 2012 Mercedes-Benz C-Class Sedan, 2009 Mercedes-Benz SL-Class Coupe, 2012 Mercedes-Benz E-Class Sedan, 2012 Mercedes-Benz S-Class Sedan, 2012 Mercedes-Benz Sprinter Van, 2012 Mitsubishi Lancer Sedan, 2012 Nissan Leaf Hatchback, 2012 Nissan NV Passenger Van, 2012 Nissan Juke Hatchback, 1998 Nissan 240SX Coupe, 1999 Plymouth Neon Coupe, 2012 Porsche Panamera Sedan, 2012 Ram C/V Cargo Van Minivan, 2012 Rolls-Royce Phantom Drophead Coupe Convertible, 2012 Rolls-Royce Ghost Sedan, 2012 Rolls-Royce Phantom Sedan, 2012 Scion xD Hatchback, 2009 Spyker C8 Convertible, 2007 Suzuki Aerio Sedan, 2012 Suzuki Kizashi Sedan, 2012 Suzuki SX4 Hatchback, 2012 Tesla Model S Sedan, 2012 Toyota Sequoia SUV, 2012 Toyota Camry Sedan, 2012 Toyota Corolla Sedan, 2012 Toyota 4Runner SUV, 2012 Volkswagen Golf Hatchback, 2012 Volkswagen Beetle Hatchback, 2012 Volvo C30 Hatchback, 1993 Volvo 240 Sedan, 2007 Volvo XC90 SUV, 2012 smart fortwo Convertible} \\
\midrule
OODDB PatternNet & {oil well, overpass, railway, basketball court, river, wastewater treatment plant, christmas tree farm, sparse residential, chaparral, solar panel, parking lot, airplane, golf course, bridge, freeway, transformer station, mobile home park, nursing home, beach} \\
\midrule
OODDB Textures & {crystalline, fibrous, spiralled, stratified, matted, porous, scaly, stained, pleated, flecked, pitted, meshed, freckled, waffled, cracked, potholed, cobwebbed, swirly, polka-dotted, striped, studded, grooved, woven} \\
\end{longtable}\twocolumn

\toftagstop{supplementary}


\end{document}